\documentclass[11pt]{article}

\usepackage[final]{acl}

\usepackage{times}
\usepackage{latexsym}

\usepackage[T1]{fontenc}

\usepackage[utf8]{inputenc}

\usepackage{microtype}

\usepackage{inconsolata}

\usepackage[many]{tcolorbox}
\tcbuselibrary{breakable, skins}
\usepackage{fvextra} %
\usepackage[normalem]{ulem}

\usepackage{graphicx}
\usepackage{booktabs}
\usepackage{pifont}
\usepackage{amssymb}
\usepackage{amsthm}

\theoremstyle{remark}

\usepackage{graphicx}
\usepackage{algorithm}
\usepackage{algpseudocode}
\usepackage{amsmath}
\usepackage{booktabs}

\usepackage{url}
\usepackage{pgfplots}
\usepackage{siunitx}
\usepackage{makecell}
\usepackage{caption}
\usepackage{subcaption}
\usepackage{tabularray}
\usepackage{enumitem}
\usepackage{multirow}

\newcounter{prompt}

\title{Copying Verbatim Is Not Trivial: Token Misalignment in Substring-Constrained Decoding}

\author{
  Martin Docekal, Martin Fajcik, Pavel Smrz
  \\
  Brno University of Technology
  \\
  \texttt{\{idocekal, ifajcik, smrz\}@fit.vut.cz}
}

\begin{document}
\maketitle
\begin{abstract}

Large language models (LLMs) often fail to copy text from their input verbatim, which matters for extractive tasks and for grounding generated text in source documents. Constrained decoding can guarantee verbatim copies by restricting the output to substrings of the input, but a copied text can be tokenized differently than in the input, so constraints built on the input's own token sequence block valid outputs. We study how much this token misalignment matters. We compile a byte-level suffix automaton of the input into token transitions in linear time and space, allowing every tokenization of every substring. The automaton is compiled offline and reused across decoding steps, requiring recompilation only when the source text changes. We extend it to free-form generation in which only the spans marked by the model are constrained. Across six models from 0.5B to 70B parameters and six tasks, including OARelatedWork-anchors, a new benchmark of copying the text around an anchor, we find that the effect of misalignment depends on the task. Ignoring it lowers exact match on SQuAD from 47.4 to 15.2, whereas handling it reaches 48.6. On LegalBench, it has little effect. On copying text around an anchor, ignoring it is worse than unconstrained decoding, while handling it improves the hit rate by up to 8 points (up to 3.4 when the output must also contain context beyond the anchor). On grounded generation, marking and constraining copied text improves FactsGrounding by 12.2 points, but marking alone yields the whole gain. Constraining guarantees verbatim copies at a small cost.

\end{abstract}

\section{Introduction}\label{sec:introduction}
Generative language models often fail to copy text exactly; they rephrase or alter it \cite{Jarolim2025CanLE, semin2026strategiesspanlabelinglarge, fan-etal-2024-evaluating}. Encoder models such as ModernBERT \cite{warner-etal-2025-smarter} can label input tokens directly. Decoder-only transformers \cite{Vaswani2017AttentionIA, Radford2018ImprovingLU} have no such mechanism, unlike pointer networks \cite{NIPS2015_29921001}. Adapting them, e.g., by removing the causal mask \cite{dukic-snajder-2024-looking}, requires changes to the model.

Standard decoding, such as greedy decoding, beam search or nucleus sampling \cite{holtzman2020curiouscaseneuraltext}, can produce any token sequence. Constrained decoding restricts the allowed tokens at each step to those that follow a formal grammar. It is widely used for structured outputs such as JSON, e.g., in Outlines \cite{willard2023efficient}, Guidance \cite{guidance} and LMQL \cite{beurer2022prompting}.

First, the substrings of a text form a regular language, but a regex for them grows quadratically with the text. Guidance has a dedicated substring construct, matched on bytes \emph{online}---at every decoding step \cite{llguidance}. \citet{koo2024automatabasedconstraintslanguagemodel} support substring constraints in a general automata framework. It relies on generic determinization, and its cost for substrings is neither analyzed nor evaluated. We build on the suffix automaton \cite{BLUMER198531}, which is deterministic by construction, and compile it directly (offline) into token transitions in linear time and space.\footnote{\label{fn:code}Our code is available at \url{https://github.com/KNOT-FIT-BUT/extractively_guided_decoding}.}

A second problem is tokenization. Subword tokenizers such as BPE \cite{sennrich2016neural} can split the same text into different token sequences \cite{provilkov-etal-2020-bpe}. A constraint that allows only one of them masks out equally valid ones and can disrupt generation. This is known as the \emph{token misalignment} problem \cite{10.5555/3692070.3692216}. Methods that constrain generation to substrings of a corpus or a retrieved context work on its token sequence \cite{seal, riches, retrollm, chyd}, so they are exposed to it. \citet{chyd}, for example, report that their extraction mode fails to start when the model merges the trigger with the following text. To our knowledge, how much misalignment affects substring-constrained decoding has not been systematically measured across models and tasks.

In this paper, we measure it. We compile a byte-level suffix automaton of the input into token transitions that allow every tokenization of every substring. We compare it with the same constraint restricted to the input's token sequence and with Guidance. We evaluate on extractive tasks and on free-form generation in which the model marks the text it copies. Our contributions are:
\begin{itemize}
\item A systematic study of token misalignment in substring-constrained decoding: six models from 0.5B to 70B parameters, six tasks, and a comparison with Guidance.
\item A suffix-automaton-based constrained decoding pipeline that resolves misalignment and is compiled in linear time and space.
\item An extension to free-form generation, where only the spans marked by the model are constrained, evaluated for factual grounding.
\item OARelatedWork-anchors, a new benchmark of copying the text around an anchor.
\end{itemize}

\section{Methodology: Extractive Context Automata}\label{sec:methodology}

We build on the suffix automaton (SAM) \cite{BLUMER198531}, which represents all substrings of a string of length $n$ over a constant-size alphabet in $O(n)$ space and is constructed in $O(n)$ time.

\subsection{The Token Misalignment Problem}\label{sec:methodology-token-misalignment-problem}

Let $\Sigma$ be the byte alphabet and $\mathcal{V}$ the token vocabulary of the language model, and let $\operatorname{dec} : \mathcal{V}^{*} \to \Sigma^{*}$ denote the detokenization function that maps a token sequence to the byte sequence it encodes. Let $c \in \Sigma^{*}$ be the source context and $S = \{\, s \in \Sigma^{*} \mid \exists\, u, v \in \Sigma^{*} : usv = c \,\}$ the set of all its substrings. We define \emph{constrained extractive decoding} as the requirement that the model generate a token sequence $t \in \mathcal{V}^{*}$ such that $\operatorname{dec}(t) \in S$, and we write
\[
  T \;=\; \{\, t \in \mathcal{V}^{*} \mid \operatorname{dec}(t) \in S \,\}
\]
for the set of all admissible token sequences.

Traditionally \cite{seal, riches, retrollm, chyd}, this constraint is enforced by tokenizing the input string $c$ into its canonical token sequence $t_c$ and restricting generation to contiguous subsequences of $t_c$. This is strictly more restrictive than the definition above: many token sequences in $T$ decode to substrings of $c$ without appearing as a contiguous subsequence of $t_c$, because the tokenizer's segmentation of $c$ is only one of many valid token sequences that decode to substrings of $c$. We refer to this gap as the \emph{token misalignment problem}.

\subsection{Byte-Level SAM Construction}\label{sec:methodology-byte-level-sam-construction}
Since we assume a BPE tokenizer, we must operate at the byte level, as subword tokenization can decompose down to individual bytes. To this end, we construct a byte-level Suffix Automaton, $\text{SAM}_{\text{byte}}(c)$, over the byte sequence of $c$. The resulting automaton forms a Directed Acyclic Word Graph (DAWG) in which every path starting from the initial state (terminating at any state) spells out a contiguous byte-span (i.e., a substring) of $c$.

\subsection{Byte-to-Token Transformation}\label{sec:methodology-byte-to-token-transformation}
To allow the LLM to navigate $\text{SAM}_{\text{byte}}(c)$, we compile it into a token-level transition graph $\delta_{token}$. We traverse the states of $\text{SAM}_{\text{byte}}(c)$ in topological order. At each state, starting in the init state, we initialize a prefix tree (to gracefully absorb isolated bytes), build over the $\mathcal{V}$ at byte level, and propagate accepted byte sequences forward. Once a propagated sequence forms a valid token $t \in \mathcal{V}$, we create a transition edge bridging the origin state to the destination state (Algorithm \ref{alg:compilation} in Appendix~\ref{app:byte-to-token-transition}). This ensures that regardless of how the LLM chunks the subwords, as long as the underlying characters form a valid substring of $c$, the generation is permitted.

We confirm its soundness empirically: on the extractive tasks, every non-empty output of our method with the fix is a substring of the input at the byte level.

\paragraph{Complexity.} Compiling the constraint for an input of $n$ bytes takes $O(n)$ time and space. Appendix~\ref{app:complexity} gives the derivation, which rests on three facts. First, the byte-level SAM has at most $2n-1$ states and is constructed in $O(n)$ time. Second, the compilation visits each state once, in topological order. Third, the partial matches propagated from a state are bounded by the size of the vocabulary prefix tree, which does not depend on $n$. The prefix tree is built once per model.

\subsection{Tag-Triggered Extractive Generation}
\label{sec:tag-triggered}
While strict extraction is suitable for datasets like SQuAD~\cite{rajpurkar-etal-2016-squad}, LegalBench~\cite{guha2023legalbenchcollaborativelybuiltbenchmark} and OARelatedWork-anchors, other tasks require free text intertwined with copied spans. We implement a composite automaton to support Tag-Triggered Extraction.
The generation begins in a free-form state $\mathcal{F}$. When the LLM generates a designated trigger tag (e.g., \texttt{<ext>}), the state machine transitions into the compiled $\text{SAM}_{\text{byte}}(c)$, strictly forcing the subsequent tokens to form a valid substring of $c$. Upon generating the closing tag (e.g., \texttt{</ext>}), the automaton returns to $\mathcal{F}$. Without the misalignment fix, the tags are recognized only as specific token sequences. With the fix, any tokenization of the tags triggers the transition, even a token that spans free text, a tag and copied text (Appendix~\ref{app:tag-automaton}). On UniversalNER, we use the same mechanism with the comma that separates the entity type from the entity name as the opening tag and the end of the line as the closing tag, so only the entity names are constrained. Our method is not a general grammar framework, so the CSV format and the entity types are not enforced, whereas the Guidance grammar enforces them (Section~\ref{sec:configurations}).

Post-processing removes these tags, yielding fluent text with mathematically guaranteed extractive grounding. Models are instructed to generate those tags in a form that will give fluent text after removal.

\section{Experimental Setup}
\label{sec:experimental-setup}

\subsection{Models}\label{sec:models}
We evaluate our approach across six modern instruction-tuned models from various families to assess scalability and robustness: Qwen2.5-0.5B \cite{qwen2.5, qwen2}, Llama-3.2-3B \cite{grattafiori2024llama3herdmodels}, Qwen3.5-9B \cite{qwen3.5}, GPT-OSS-20B \cite{openai2025gptoss120bgptoss20bmodel}, Olmo-3.1-32B-Instruct \cite{olmo2025olmo3}, and Llama-3.3-70B \cite{grattafiori2024llama3herdmodels}. Olmo-3.1-32B-Instruct and Llama-3.3-70B are loaded in 4-bit precision, and GPT-OSS-20B reasons before answering, while the thinking mode of Qwen3.5-9B is disabled. Appendix~\ref{app:models} gives the details. The LLM judges are gpt-oss-20b and gemma-4-31B-it \cite{gemmateam2026gemma4} for FactsGrounding and gemma-4-31B-it for OARelatedWork (Section~\ref{sec:metrics}).

\subsection{Guidance Baseline}\label{sec:guidance}
Guidance \citep{guidance} is a general constrained decoding library; we use version 0.3.1 with the llguidance backend \citep{llguidance}. It works online: at every decoding step, a parser of the grammar computes which tokens can continue a valid output, matching the grammar on the tokens' bytes, so any grammar can be used with any tokenizer.

One property of Guidance matters for our comparison: once the output may end, Guidance does not renormalize over the allowed tokens but replaces a forbidden choice of the model with the end-of-sequence token, which makes it stop early, sometimes with an empty output (Appendix~\ref{app:guidance-early-stop}). With Qwen3.5-9B, Guidance also gives anomalously low results on SQuAD, UniversalNER and OARelatedWork-anchors. We could not establish the cause and report the results as they are.

We use it unmodified, as practitioners would, to show how a widely used engine designed for structured outputs behaves on substring extraction.

A speed and memory comparison (Appendix~\ref{app:speed-comparison}) shows that our method invests more work upfront in compilation but needs less time per masking step than Guidance.

\subsection{Datasets}\label{sec:datasets}
We use six tasks, from classic extraction to grounded generation from long documents; details are in Appendix~\ref{app:datasets} and prompts in Appendix~\ref{app:prompts}.

\paragraph{SQuAD.} SQuAD v1.1~\cite{rajpurkar-etal-2016-squad} contains questions about Wikipedia passages whose answers are spans of the passage. We use 2{,}000 random questions from the validation set.

\paragraph{LegalBench.} We use the \emph{definition extraction} task of LegalBench~\cite{guha2023legalbenchcollaborativelybuiltbenchmark}: given a sentence defining a term, output the term. As the labels contain typos, formatting artifacts and abstractive answers, we curate the test split, keeping the 603 of 687 samples whose label occurs in the input.\footnote{Available at \url{https://huggingface.co/datasets/mdocekal/legalbench}.}

\paragraph{UniversalNER.} UniversalNER~\cite{mayhew2024universal} is a multilingual named entity recognition benchmark with persons, organizations and locations. We use 2{,}000 test sentences in 12 languages, sampled stratified by dataset. Models output one CSV line with the type and surface form per entity.

\paragraph{OARelatedWork-anchors.} We create a new benchmark of copying the text around an anchor. From papers in the training split of OARelatedWork~\cite{docekal2026oarelatedworklargescaledatasetrelated}, we draw an anchor of 5 to 50 characters that occurs exactly once in the input. Anchors are taken at the character level, so they may begin or end inside a word. The model must return, verbatim, the anchor extended by about five words on each side. We use two subsets of 1{,}200 samples: single paragraphs and whole papers of at most 32k characters.\footnote{Available at \url{https://huggingface.co/datasets/mdocekal/oarelatedwork_anchors}.}

\paragraph{FactsGrounding.}\label{sec:facts-grounding} We use the 856 public requests of FACTS Grounding~\cite{kaggle-FACTS-leaderboard, cheng2025factsleaderboardcomprehensivebenchmark} to answer questions about or transform a long document from five domains, evaluated for grounding in the document.

\paragraph{OARelatedWork.} OARelatedWork~\cite{docekal2026oarelatedworklargescaledatasetrelated} asks for the related work section of a paper given the rest of the paper and the full texts of the cited papers; its authors show that extractive approaches dominate generative ones in factual grounding. Following \citet{liu-etal-2025-select}, who evaluate on a random 10\% subset of the test set, we use a random 30\% (563 samples) of the test split, and we truncate the inputs to the model's context window.

\subsection{Evaluation Metrics}\label{sec:metrics}
All metrics are computed for each model and then averaged over the models. On UniversalNER, they are computed from the entity counts summed over the sentences and on the other tasks as averages over the examples.

\paragraph{Exact match.} On SQuAD and LegalBench, EM is the share of predictions equal to a gold answer. EM\textsubscript{norm} compares them after normalization: lower-casing and removing punctuation, articles and extra whitespace on SQuAD, and lower-casing only on LegalBench.

\paragraph{Substring rate.} Sub measures extractiveness: the share of predictions that are a verbatim substring of the input, and on UniversalNER, the share of predicted entities that are a substring of the sentence. Empty predictions do not count as substrings.

\paragraph{UniversalNER.} F1 is the standard entity-level micro F1, for which the predicted entities are converted to tags by locating their text in the sentence. Entities that cannot be located are silently dropped by this conversion, so they are never counted as errors. Strict F1 (F1\textsubscript{s}) therefore counts each distinct such entity as a false positive.

\paragraph{OARelatedWork-anchors.} Hit is the share of predictions that are a verbatim substring of the text, contain the anchor, and extend it by at most ten words on each side, twice the five words requested. Longer predictions count as misses, as otherwise copying the whole text would always be correct. This metric is accompanied with share of hits having anchor only predictions (AO). As Hit sets no minimum, repeating only the anchor also counts as a hit. Hit$_{\geq k}$ therefore additionally requires at least $k$ added words on each side, or all the words the text has on that side if it has fewer.

\paragraph{FactsGrounding.} We follow the official two-stage evaluation with the official judge prompts (Prompts~\ref{prompt:judge-facts-quality} and~\ref{prompt:judge-facts-grounding})~\cite{kaggle-FACTS-leaderboard, cheng2025factsleaderboardcomprehensivebenchmark}. First, each judge rates the instruction following of a response against its own response to the same request, and a response rated as having major issues by all judges scores zero. Second, each judge labels every sentence of the remaining responses as supported by the context document, not supported, or not requiring support. A response is grounded if no sentence is unsupported. The score is the share of grounded responses, averaged over the judges. The official judges are closed-weight models that are no longer all available, so we use the open-weight gpt-oss-20b and gemma-4-31B-it.

\paragraph{OARelatedWork.} Following \cite{docekal2026oarelatedworklargescaledatasetrelated}, a judge (gemma-4-31B-it) extracts the factual statements of the generated section and classifies each against the paper and the cited papers as true, true but with a wrong citation, unverifiable, or false (Prompt~\ref{prompt:judge-oarw}). True is the share of statements classified as true per response. A response without any statement, almost always a failed generation, scores zero. Stmts is the number of statements per response.

\subsection{Configurations}\label{sec:configurations}
We compare unconstrained decoding with our method, extractively guided decoding (\textsc{Egd}), each with the model's \textit{default} generation configuration (sampling for all models except Qwen3.5-9B, which provides none and thus decodes greedily) and with \textit{greedy} decoding. Our method is run without and with the tokenization misalignment fix (\textsc{Fix}, Section~\ref{sec:methodology}).

As a baseline, we express the constraint as a grammar for the \texttt{guidance} library (\textsc{Gui}), without changes to its decoding and always greedy. On SQuAD, LegalBench and OARelatedWork-anchors, the output must be a substring of the input. For UniversalNER the output must consist of CSV lines containing an entity type (PER, ORG or LOC) and a substring of the sentence. On FactsGrounding and OARelatedWork, the text inside \texttt{<ext>} tags must be a substring of the input material, while the rest is unconstrained. On these two tasks, the prompts of our method and Guidance additionally ask the model to mark copied text with \texttt{<ext>} tags, while unconstrained decoding uses the original prompt. To separate the effect of this prompt from that of the constraint, we also run unconstrained greedy decoding with the tagged prompt (\textsc{Tag}).

In total, we evaluate 7 configurations with 6 models on 6 tasks, one of them with two subsets (294 runs, about 354k generations), and the \textsc{Tag} ablation (12 runs).

\section{Results and Analysis}
\label{sec:results}
\providecommand{\cmark}{\ding{51}}
\providecommand{\xmark}{\ding{55}}
\providecommand{\ci}[2]{$^{\textrm{\tiny #2}}_{\textrm{\tiny #1}}$}

\begin{table*}[t]
\centering
\footnotesize
\setlength{\tabcolsep}{2pt}
\begin{tabular}{ccccrrrrrrrrrrr}
\toprule
&&&& \multicolumn{2}{c}{SQuAD} & \multicolumn{2}{c}{LegalBench} & \multicolumn{3}{c}{UniversalNER} & \multicolumn{2}{c}{Anchors: Para.} & \multicolumn{2}{c}{Anchors: $\leq$32k} \\
\cmidrule(lr){5-6}\cmidrule(lr){7-8}\cmidrule(lr){9-11}\cmidrule(lr){12-13}\cmidrule(lr){14-15}
\textsc{Egd} & Dec. & \textsc{Fix} & \textsc{Gui} & EM & Sub & EM & Sub & F1 & F1\textsubscript{s} & Sub & Hit & Hit$_{\geq 1}$ & Hit & Hit$_{\geq 1}$ \\
\midrule
\xmark & def. & \xmark & \xmark & 47.2\ci{45.8}{48.6} & 87.6\ci{87.0}{88.1} & 64.1\ci{62.0}{66.2} & 88.9\ci{87.9}{89.9} & 52.6\ci{51.1}{54.0} & 42.3\ci{40.9}{43.7} & 58.4\ci{54.7}{63.2} & 32.0\ci{30.6}{33.5} & 24.0\ci{22.7}{25.3} & 13.0\ci{12.2}{13.9} & 4.4\ci{3.9}{4.8} \\
\xmark & gr. & \xmark & \xmark & 47.4\ci{46.0}{48.8} & 88.3\ci{87.8}{88.9} & 67.1\ci{65.0}{69.2} & 89.3\ci{88.3}{90.4} & \textbf{53.7}\ci{52.2}{55.3} & 43.6\ci{42.1}{45.0} & 56.8\ci{52.4}{63.1} & 32.9\ci{31.4}{34.4} & 24.5\ci{23.1}{25.8} & 14.2\ci{13.3}{15.0} & 4.6\ci{4.1}{5.0} \\
\midrule
\cmark & def. & \xmark & \xmark & 15.1\ci{13.8}{16.5} & 99.7\ci{99.6}{99.8} & 69.1\ci{66.1}{72.1} & \textbf{100.0}\ci{100.0}{100.0} & 48.0\ci{46.6}{49.4} & 44.0\ci{42.6}{45.4} & 93.7\ci{91.1}{95.5} & 28.9\ci{27.1}{30.6} & 25.9\ci{24.3}{27.6} & 4.4\ci{4.0}{4.9} & 3.2\ci{2.8}{3.5} \\
\cmark & def. & \cmark & \xmark & 48.4\ci{47.0}{49.8} & \textbf{99.9}\ci{99.8}{99.9} & 68.7\ci{66.5}{70.8} & \textbf{100.0}\ci{100.0}{100.0} & 48.6\ci{47.2}{50.0} & 46.2\ci{44.8}{47.6} & 92.8\ci{88.6}{96.8} & 38.8\ci{37.2}{40.3} & 27.5\ci{26.1}{28.9} & 20.4\ci{19.3}{21.4} & 5.4\ci{4.9}{6.0} \\
\cmark & gr. & \xmark & \xmark & 15.2\ci{13.8}{16.5} & 99.7\ci{99.6}{99.8} & 70.6\ci{67.6}{73.6} & \textbf{100.0}\ci{100.0}{100.0} & 48.0\ci{46.6}{49.5} & 44.4\ci{43.0}{45.9} & \textbf{94.6}\ci{92.9}{95.7} & 29.5\ci{27.8}{31.3} & 26.7\ci{25.0}{28.4} & 4.9\ci{4.4}{5.3} & 3.4\ci{3.0}{3.8} \\
\cmark & gr. & \cmark & \xmark & \textbf{48.6}\ci{47.2}{50.0} & \textbf{99.9}\ci{99.9}{100.0} & 71.3\ci{69.1}{73.4} & \textbf{100.0}\ci{100.0}{100.0} & 49.0\ci{47.5}{50.4} & \textbf{46.5}\ci{45.0}{47.9} & 89.7\ci{84.7}{94.8} & \textbf{39.8}\ci{38.2}{41.4} & \textbf{27.9}\ci{26.4}{29.3} & \textbf{22.2}\ci{21.1}{23.3} & \textbf{5.6}\ci{5.1}{6.1} \\
\midrule
\xmark & gr. & \xmark & \cmark & 41.6\ci{40.3}{42.9} & 97.8\ci{97.5}{98.1} & \textbf{72.9}\ci{70.6}{75.2} & 97.8\ci{97.2}{98.3} & 41.9\ci{40.6}{43.1} & 37.8\ci{36.6}{39.0} & 67.1\ci{60.7}{75.9} & 37.6\ci{36.0}{39.1} & 25.2\ci{23.8}{26.7} & 18.5\ci{17.5}{19.5} & 5.0\ci{4.5}{5.5} \\
\bottomrule
\end{tabular}
\caption{Results on the extractive tasks, averaged over the six models. Super- and subscripts: 95\% bootstrap confidence interval (10{,}000 resamples of the examples; the same examples are resampled for all models). \textsc{Egd}: our method; Dec.: \textit{def.} uses the model's own generation configuration (sampling for all models except Qwen3.5-9B, which provides none and decodes greedily), \textit{gr.} greedy decoding; \textsc{Fix}: misalignment fix; \textsc{Gui}: Guidance baseline (always greedy). Sub: share of predictions (on UniversalNER, of predicted entities) that are a substring of the input; empty predictions do not count. F1\textsubscript{s}: strict F1. Anchors: OARelatedWork-anchors on single paragraphs (Para.) and on texts of up to 32k characters; Hit$_{\geq 1}$: Hit that adds at least one word on each side of the anchor (Section~\ref{sec:metrics}; Hit$_{\geq 3}$ and AO in Table~\ref{tab:oarw_anchors_context}). Best value per column in bold. }
\label{tab:main_extraction}
\end{table*}

\subsection{SQuAD}\label{sec:squad-results}

Table~\ref{tab:main_extraction} shows the SQuAD results averaged over the six models. Per-model results are in Appendix~\ref{app:squad-detailed-results} (Table~\ref{tab:squad_per_model}). \uline{Constraining the decoding without the misalignment fix severely hurts this task}: exact match drops from 47.2 to 15.1 with default decoding and from 47.4 to 15.2 with greedy decoding. With the fix, our method reaches 48.4 (default) and 48.6 (greedy) EM. A paired bootstrap test (Table~\ref{tab:squad_significance} in Appendix~\ref{app:squad-detailed-results}) shows that it \uline{improves EM over unconstrained decoding with the same decoding setting by 1.2 points in both cases}, significantly ($\alpha=5\%$) after Holm--Bonferroni correction. The gains in normalized EM (0.3 and 0.4 points) are not significant after the correction. This suggests that the improvement comes mainly from reproducing the exact surface form of the answer rather than from selecting a different answer span.

The Guidance baseline has a lower average EM than unconstrained greedy decoding (41.6 vs.\ 47.4) because of the anomaly with Qwen3.5-9B (14.3 vs.\ 58.4 EM; Section~\ref{sec:guidance}), whose guided answers are often longer. Without this model, our method with the fix and Guidance do not differ significantly in exact match (46.6 vs.\ 47.1, $p = 0.13$; Table~\ref{tab:squad_main_without_qwen35}), but Guidance more often produces an empty output, which lowers its substring rate.

Per model, the \uline{fix helps the smaller models the most}: with greedy decoding, EM improves by 3.5 points for Qwen2.5-0.5B and 1.7 for Llama-3.2-3B, and by 0.1 to 1.0 points for the larger models (Table~\ref{tab:squad_significance} in Appendix~\ref{app:squad-detailed-results}).

\subsection{LegalBench}\label{sec:legalbench-results}
Table~\ref{tab:main_extraction} shows the LegalBench results averaged over models. Per-model results and the paired bootstrap comparison are in Appendix~\ref{app:legalbench-detailed-results} (Tables~\ref{tab:legalbench_per_model} and~\ref{tab:legalbench_significance}). Our method with the \uline{fix improves EM over unconstrained decoding} with the same decoding setting by 4.6 points with default decoding and by 4.2 points with greedy decoding, both significant, and all of its predictions are substrings of the context, compared with 88.9\% and 89.3\% for unconstrained decoding. The gain is largest for the Qwen3.5-9B model whose unconstrained answers are often not extractive ($+15.9$ EM with greedy decoding; only 68.2\% of its unconstrained answers are substrings).

\uline{Unlike on SQuAD, omitting the misalignment fix does not hurt on average} (70.6 vs.\ 71.3 EM with greedy decoding). The answers in this dataset are mostly defined terms in quotation marks, which are tokenized in the context in the same way as at the start of an answer, so 83.8\% of the gold answers remain producible without the fix, compared with 23.4\% on SQuAD. The restriction even steers the models towards these quoted terms (Table~\ref{tab:misalignment_evidence} in Appendix~\ref{app:legalbench-detailed-results}).

The Guidance baseline achieves the highest average EM (72.9), 1.6 points more than our method with greedy decoding and the fix. This difference is driven by Qwen2.5-0.5B ($+4.5$) and Qwen3.5-9B ($+6.5$). As on SQuAD, Guidance occasionally produces empty outputs, so only 97.8\% of its predictions are substrings of the context, whereas our method always produces one.

\subsection{UniversalNER}\label{sec:universalner-results}
Table~\ref{tab:main_extraction} shows the UniversalNER results averaged over models. Per-model results, the paired bootstrap comparison and per-language results are in Appendix~\ref{app:universalner-detailed-results}. \uline{With standard scoring, our method with greedy decoding and the fix lowers F1 compared with unconstrained greedy decoding} (49.0 vs.\ 53.7), because precision drops by 8.5 points while recall rises by 2.7. At the same time, the share of predicted entities that occur in the sentence rises from 56.8\% to 89.7\%. All non-empty entity names produced by our method are substrings of the sentence.\footnote{Except for a few names (four of Llama-3.2-3B with greedy decoding) that end in the middle of a multi-byte character. Their bytes still occur in the sentence. Restricting where a span may start and end rules this out (Appendix~\ref{app:utf8}).} The remaining entities have an empty name.

\uline{Standard scoring hides most of the errors that our method prevents.} It converts the predicted entities to BIO tags by locating their text in the sentence, so an entity that cannot be found produces no tag and never counts as a false positive. We therefore also report F1\textsubscript{s}, which counts every distinct predicted entity that cannot be placed in the sentence as a false positive. Under this metric, our method with the \uline{fix improves over unconstrained decoding significantly} (43.6 to 46.5 with greedy decoding; Appendix~\ref{app:universalner-detailed-results}).

The per-language results (see Appendix~\ref{app:universalner-detailed-results} Table~\ref{tab:universalner_languages}) show that the gains are largest for Croatian ($+8.7$ F1\textsubscript{s}), Russian ($+8.3$) and Slovak ($+6.4$). A plausible explanation is inflection: \uline{unconstrained models often write a name in a form that does not occur in the sentence}, e.g., its base form, whereas our method has to copy the form used in the text. In Croatian, Serbian, Russian and Slovak, 28.7\% of the unconstrained non-substring entities are another form of a gold entity, e.g., \textit{Kosovo} for \textit{Kosovu} (0.4\% elsewhere; Appendix~\ref{app:universalner-inflection}). Both metrics decrease only for Danish, Tagalog, and Cebuano, due to a format artifact  (see Appendix~\ref{app:universalner-header}).

The Guidance baseline is the weakest configuration (37.8 F1\textsubscript{s}). Most of the gap to our method comes from two models: Llama-3.2-3B produces an empty output for almost every sentence (0.1 F1), and Qwen3.5-9B often outputs only an entity type. Both stem largely from the way Guidance enforces the grammar: whenever the output may already end, it replaces any disallowed token with EOS instead of choosing the most probable allowed token (Appendix~\ref{app:guidance-early-stop}).

\subsection{OARelatedWork-anchors}\label{sec:oarelatedwork-anchors-results}

Table~\ref{tab:main_extraction} shows the OARelatedWork-anchors results, for single paragraphs and for texts of up to 32k characters. Detailed per-model results and the paired bootstrap comparison are in Appendix~\ref{app:oarw-anchors-detailed-results}. Our method with greedy decoding and the fix \uline{achieves the highest Hit on both subsets}, improving over unconstrained greedy decoding from 32.9 to 39.8 on paragraphs and from 14.2 to 22.2 on long texts.

\uline{Without the fix, our method falls below unconstrained decoding} (29.5 Hit on paragraphs and 4.9 on long texts). It starts copying at a different place (on paragraphs mostly at their beginning: 64.5\% of the predictions, vs. 28.7\% without the constraint) and does not stop: it returns the whole paragraph in 43.0\% of the non-empty predictions on paragraphs, and on long texts it copies a passage that does not contain the anchor in 66.8\% of them (8.5\% without the constraint). The fix removes this problem ($+10.3$ points on paragraphs and $+17.3$ on long texts). Its gain is largest for anchors that start and end inside a word ($+13.2$ on paragraphs and $+22.4$ on long texts), but it also helps when both ends lie at word boundaries ($+6.1$ and $+8.4$).

The Guidance baseline (37.6 and 18.5) also improves over unconstrained decoding but stays below our method with the fix.

Many hits, however, only repeat the anchor: AO is 17--21\% on paragraphs and 63--67\% on long texts for all configurations except ours without the fix (Table~\ref{tab:oarw_anchors_context}). Requiring context therefore lowers all scores, especially on long texts. Our method with the fix still achieves the highest Hit$_{\geq 1}$ (27.9 and 5.6) and improves significantly over unconstrained greedy decoding ($+3.4$ and $+1.0$), whereas Guidance does not. \uline{Without the fix, our method rarely returns the anchor alone}, as the anchor itself starts and ends on the source's token boundaries for only 7.6\% of the paragraph anchors.

Hit decreases with the length of the text for all configurations, but the gain of our method with the fix is similar across lengths and anchor positions (Figure~\ref{fig:oarw_anchors_length} in Appendix~\ref{app:oarw-anchors-detailed-results}).

\subsection{FactsGrounding}\label{sec:facts-grounding-results}

\begin{table}[t]
\centering
\footnotesize
\setlength{\tabcolsep}{2pt}
\begin{tabular}{cccccrrr}
\toprule
&&&&& \multicolumn{1}{c}{FactsGr.} & \multicolumn{2}{c}{OARelatedWork} \\
\cmidrule(lr){6-6}\cmidrule(lr){7-8}
\textsc{Egd} & Dec. & \textsc{Fix} & \textsc{Gui} & \textsc{Tag} & Score & True & Stmts \\
\midrule
\xmark & def. & \xmark & \xmark & \xmark & 37.8\ci{36.3}{39.4} & 79.1\ci{78.3}{80.0} & 10.0\ci{9.7}{10.3} \\
\xmark & gr. & \xmark & \xmark & \xmark & 39.0\ci{37.3}{40.6} & 81.8\ci{80.9}{82.7} & 9.6\ci{9.3}{9.8} \\
\xmark & gr. & \xmark & \xmark & \cmark & \textbf{52.8}\ci{51.2}{54.5} & 86.0\ci{85.2}{86.9} & 14.1\ci{13.6}{14.6} \\
\midrule
\cmark & def. & \xmark & \xmark & \cmark & 50.1\ci{48.5}{51.7} & 83.8\ci{82.8}{84.7} & 13.4\ci{13.0}{13.9} \\
\cmark & def. & \cmark & \xmark & \cmark & 48.2\ci{46.6}{49.8} & 84.2\ci{83.3}{85.0} & 13.1\ci{12.7}{13.5} \\
\cmark & gr. & \xmark & \xmark & \cmark & \textbf{52.8}\ci{51.2}{54.4} & 85.8\ci{85.0}{86.7} & 13.7\ci{13.3}{14.2} \\
\cmark & gr. & \cmark & \xmark & \cmark & 51.2\ci{49.5}{52.8} & 85.4\ci{84.5}{86.2} & 13.1\ci{12.7}{13.5} \\
\midrule
\xmark & gr. & \xmark & \cmark & \cmark & 51.4\ci{49.6}{53.1} & \textbf{86.8}\ci{85.9}{87.6} & 13.5\ci{13.1}{13.9} \\
\bottomrule
\end{tabular}
\caption{Results on grounded generation, averaged over the six models; confidence intervals and configurations as in Table~\ref{tab:main_extraction}. FactsGr.: FactsGrounding score of both judges combined (per-judge scores in Appendix~\ref{app:factsgrounding-detailed-results}); True: share of statements judged true per response; Stmts: statements per response. \textsc{Tag}: the prompt instructs the model to mark copied text (always with our method and Guidance; the third row is the unconstrained \textsc{Tag} ablation).}
\label{tab:main_generation}
\end{table}

Table~\ref{tab:main_generation} shows the FactsGrounding results averaged over the six models. Per-model results, the paired bootstrap comparison and results per domain and task type are in Appendix~\ref{app:factsgrounding-detailed-results}. \uline{Our method strongly improves the grounding score}: with greedy decoding from 39.0 to 51.2 with the fix and to 52.8 without it, and similarly with default decoding. The gains are significant for the average and for each judge alone, and hold in all domains and tasks.

However, our method and Guidance also instruct the model to mark copied text with \texttt{<ext>} tags, whereas plain decoding uses the original prompt. \uline{The \textsc{Tag} ablation shows that this extractive formulation alone yields the whole gain}: with the tagged prompt, unconstrained greedy decoding reaches 52.8, the same as our method without the fix. Without the fix, the start tag is recognized only as its own token sequence, so the constraint is rarely applied (in 13\% of the responses in a re-run on 100 examples per model). With the fix, every tagged span is constrained and thus guaranteed to be a verbatim copy, at a small cost in grounding ($-1.6$ against \textsc{Tag}, significant after Holm--Bonferroni correction).

The Guidance baseline is not significantly different from our method with the fix.

\subsection{OARelatedWork}\label{sec:oarelatedwork-results}
Table~\ref{tab:main_generation} shows the OARelatedWork results averaged over the models. Per-model results and the paired bootstrap comparison are in Appendix~\ref{app:oarw-detailed-results}. We report the share of statements judged true per response, where a response without any statement (almost always a failed generation) scores zero. Our method raises this share from 81.8\% to 85.4\% with greedy decoding and the fix, while the sections contain more statements (13.1 vs.\ 9.6), so the gain does not come from saying less. The gains are significant for Olmo-3.1-32B-Instruct (75.7 to 88.6) and Qwen3.5-9B (95.5 to 98.3); for the other four models, the differences are not significant.

\uline{As on FactsGrounding, the gain comes from the extractive formulation}: the \textsc{Tag} ablation reaches 86.0 ($+4.2$ over plain greedy decoding), and enforcing the copies adds nothing on top of it ($-0.2$ without and $-0.6$ with the fix, both not significant; Appendix~\ref{app:oarw-detailed-results}). Moreover, 56\% of the responses of our method contain no marked span at all (Table~\ref{tab:oarw_ext_tags} in Appendix~\ref{app:oarw-detailed-results}), which suggests that in this long-context task the models often do not follow the instruction to mark copied text.

The Guidance baseline scores slightly higher (86.8\%), as it fails less often for the two smallest models; for the four larger models, our method is equal or better. 

\section{Related Work}
\label{sec:related-work}
\paragraph{Constrained decoding and tokenization.} Constrained decoding is widely used to enforce structured outputs such as JSON \cite{willard2023efficient, beurer2022prompting, guidance, dong2024xgrammar}, to solve structured NLP tasks \cite{geng2023gcd} and to call tools \cite{zhang2023tooldec}. Its main difficulty is that constraints are defined over characters, while the model generates subword tokens whose segmentation of a text is ambiguous. Early approaches build the constraint from one tokenization of the allowed strings, e.g., a trie of tokenized names \cite{decao2021genre, zhang2023tooldec}. \citet{geng2023gcd} point out that this excludes valid tokenizations and resort to a tokenizer-specific workaround, which they call not principled. Principled solutions compose the constraint with a detokenizing transducer \cite{koo2024automatabasedconstraintslanguagemodel}, align it to subwords in advance \cite{10.5555/3692070.3692216}, or match it on the bytes of the tokens at every decoding step \cite{llguidance}. We focus on substring constraints and measure what handling misalignment changes in practice.

\paragraph{Constraining to substrings.} Substring constraints have mostly been used for retrieval: GENRE \cite{decao2021genre} constrains generation to entity names, and SEAL, RICHES and RetroLLM \cite{seal, riches, retrollm} generate substrings of a corpus using an FM-index over its token sequence. In concurrent work, \citet{chyd} restrict spans enclosed in brackets to the retrieved context with a suffix tree over its tokens and report failures when the model merges the opening bracket with the following text. These methods correspond to our configuration without the misalignment fix. \citet{semin2026strategiesspanlabelinglarge} constrain the spans of a JSON output to input substrings by checking characters, which handles misalignment, but over substrings enumerated up to a fixed length and with tokens decoded one by one, so that characters encoded only by byte-level tokens, common in Chinese, cannot be copied. \citet{koo2024automatabasedconstraintslanguagemodel} support substring constraints within their framework but do not evaluate them or release an implementation, and our attempt to contact the authors was unsuccessful. We therefore compare with Guidance, whose substring construct works on bytes. Our approach works on bytes as well, but compiles the constraint before decoding, in linear time.

\paragraph{Copying from the input.} LLMs often fail to copy their input verbatim, even when instructed \cite{Jarolim2025CanLE, semin2026strategiesspanlabelinglarge, fan-etal-2024-evaluating}. Copying is also exploited to speed up decoding: PLD+ \cite{somasundaram2024pldplus} and SAM Decoding \cite{hu2024samdecoding} draft continuations from matches in the input or a corpus, the latter with a suffix automaton. They match token sequences, so a different tokenization only reduces the speedup, whereas for a constraint it blocks valid outputs.

\section{Conclusion}
\label{sec:conclusion}
We studied token misalignment in substring-constrained decoding, compiling a byte-level suffix automaton of the input into token transitions that allow every tokenization of every substring, in linear time and space. Our experiments with six models on six tasks show that the effect of misalignment depends on the task. Restricting the output to the token sequence of the source text, as previous substring-constrained methods do \cite{seal, riches, retrollm, chyd}, lowers exact match on SQuAD from 47.4 to 15.2, as only 23.4\% of its gold answers can be produced in this way, and Hit on OARelatedWork-anchors below unconstrained decoding, whereas allowing all tokenizations raises exact match to 48.6 and improves Hit by 6.9 and 8.0 points on paragraphs and long documents. When the output must also contain context beyond the anchor, the gains shrink to 3.4 and 1.0 points but remain significant. On LegalBench, where 83.8\% of the gold answers can be produced from the input's token sequence, misalignment has little effect. On UniversalNER, the constraint lowers the standard F1 but improves strict F1, which also counts the entities that standard F1 silently drops. On grounded generation, letting the model mark copied text and constraining the marked spans improves FactsGrounding by 12.2 points and the share of true statements on OARelatedWork by 3.6 points, but the same prompt without any constraint gives equal or larger gains: enforcing the marked spans guarantees that they are verbatim, at a cost of 1.6 points on FactsGrounding. The byte-level Guidance library, which also allows all tokenizations, is a strong baseline but tends to stop early, cutting its output short.

Future work could train models to mark the text they copy, as more than half of the OARelatedWork responses mark none, or use the automaton to speed up decoding, similarly to speculative decoding from the input \cite{hu2024samdecoding, somasundaram2024pldplus}.

\section*{Limitations}
\label{sec:limitations}
\paragraph{Judges.} The official FactsGrounding evaluation uses closed-weight judges that are no longer all available, so we use the open-weight gpt-oss-20b and gemma-4-31B-it, and our scores are not directly comparable to the official leaderboard. Several observations support our conclusions: the two judges agree on 80.7\% of the responses (Cohen's $\kappa = 0.61$), their scores of the 42 model--configuration pairs are strongly correlated (Pearson $r = 0.99$), and the gains of our method are significant for each judge alone. Moreover, the findings on FactsGrounding, averaged over six models, agree with those on the related OARelatedWork task, judged by gemma-4-31B-it following \citet{docekal2026oarelatedworklargescaledatasetrelated}, where the extractive formulation also brings the gain.

\paragraph{Models.} Due to budget and computational constraints, we run each configuration once. With sampling, a single run per example is an unbiased estimate of the expected score; the bootstrap over examples then also covers the sampling variance, and greedy decoding leads to the same conclusions. We evaluate open-weight models of up to 70B parameters without testing larger or closed-weight models; the latter also do not expose the logits our method needs.

\section*{Ethical Considerations}
We use publicly available datasets and models according to their licenses. Our method guarantees that the copied text occurs in the input, not that it is true or relevant: a verbatim quote can still be taken out of context, and the input itself may be wrong.

\bibliography{custom}

\appendix
\section{Byte-to-Token Transition Compilation}\label{app:byte-to-token-transition}
Algorithm~\ref{alg:compilation} gives the pseudocode of the compilation described in Section~\ref{sec:methodology-byte-to-token-transformation}.

\begin{algorithm*}[t]
\caption{Byte-to-Token Transition Compilation}
\label{alg:compilation}
\begin{algorithmic}[1]
\Require Byte-level suffix automaton $\text{SAM}_{\text{byte}}(c) = (Q, q_0, \delta_{\text{byte}})$ over source $c$
\Require Token vocabulary $\mathcal{V}$
\Require Byte-level prefix tree (trie) $\mathcal{T}$ constructed from the byte representations of all $t \in \mathcal{V}$
\Ensure Token-level transition function $\delta_{\text{token}} : Q \times \mathcal{V} \to Q$
\State Initialize $\delta_{\text{token}} \gets \emptyset$
\State Compute topological order $\pi$ of states in $\text{SAM}_{\text{byte}}(c)$
\For{each state $q \in \pi$}
    \State $\mathcal{F}_q \gets \{(r_{\mathcal{T}}, q)\}$ \Comment{Frontier: (trie node, SAM origin state) pairs}
\EndFor
\For{each state $q \in \pi$ in topological order}
    \For{each pair $(n, q_{\text{src}}) \in \mathcal{F}_q$}
        \For{each byte $b$ such that $\delta_{\text{byte}}(q, b) = q'$}
            \If{$n$ has a child $n'$ via byte $b$ in $\mathcal{T}$}
                \If{$n'$ corresponds to a complete token $t \in \mathcal{V}$}
                    \State $\delta_{\text{token}}(q_{\text{src}}, t) \gets q'$ \Comment{Bridge origin to destination}
                \EndIf
                \State $\mathcal{F}_{q'} \gets \mathcal{F}_{q'} \cup \{(n', q_{\text{src}})\}$ \Comment{Propagate partial match}
            \EndIf
        \EndFor
    \EndFor
\EndFor
\State \Return $\delta_{\text{token}}$
\end{algorithmic}
\end{algorithm*}

\section{Complexity of the Compilation}\label{app:complexity}
\paragraph{Time Complexity}\label{sec:methodology-time-complexity}
The $\text{SAM}_{\text{byte}}(c)$ can be constructed in $O(n)$ time. The time complexity of building the prefix tree for model's vocabulary is $O(|V|b)$, b is maximum byte length of a token in vocabulary. However, this is not limiting factor as it can be pre-built once for a model before the generation starts.

Before the start of the traversal we do the topological sort, this could be done for SAM in $O(|Q|)$, where $Q$ is set of states, the cardinality is linearly bound to input length ($2n-1$ for $n \geq 2$). 

Now let's take a look at the work associated with the frontier $\mathcal{F}_q$. The frontier consists of tuples $(r, q_{\text{src}}) \in V(\mathcal{T}) \times Q$, where $V(\mathcal{T})$ is set of all nodes in the prefix-tree. We analyze the total number of valid search paths originating from any given source state $q_{\text{src}}$. A path originating at $q_{\text{src}}$ is only propagated forward if the corresponding byte sequence matches a valid path descending from the root of the vocabulary prefix tree $\mathcal{T}$. Because $\mathcal{T}$ is a tree structure, every valid byte sequence corresponds to exactly one unique node in $\mathcal{T}$. Therefore, the maximum number of successful propagations originating from a single state $q_{\text{src}}$ is strictly bounded by the total number of nodes in the prefix tree, $|\mathcal{T}|$. \footnote{In practice, it is expected that the number of explored paths originating from a given state is vastly smaller than $|\mathcal{T}|$. Most byte sequences in natural text quickly hit dead ends in the vocabulary trie, terminating the search early. We use $|\mathcal{T}|$ here strictly to establish a mathematical, worst-case upper bound.}

Summing across all possible origin states $q_{\text{src}} \in Q$, the absolute maximum number of frontier entries generated and processed throughout the entire execution of the algorithm is bounded by $|Q| \cdot |\mathcal{T}|$.

For each active frontier entry, the algorithm evaluates transitions across at most $|\Sigma|$ possible bytes. 

Because it is impossible for two different paths originating from the same $q_{\text{src}}$ to arrive at the same state with the exact same trie node, the algorithm's union operation can be implemented as an $O(1)$ list append.

The total work performed by the nested loops in Algorithm \ref{alg:compilation} is thus bounded by:
\begin{equation}
    O(|Q| \cdot |\mathcal{T}| \cdot |\Sigma|)
\end{equation}
Since $|Q| \leq 2n - 1$, and both the prefix tree size $|\mathcal{T}|$ and the alphabet size $|\Sigma|$ (which is 256 for bytes) are constants that depend strictly on the fixed model vocabulary rather than the input sequence, they are independent of $n$. Therefore, the total work for the transition compilation simplifies to $O(n)$.

\paragraph{Total Complexity:} 
Combining the $O(n)$ SAM construction, the $O(n)$ topological sort, and the $O(n)$ byte-to-token compilation, the overall time complexity of the extractive context preparation is strictly $O(n)$. Omitting the prefix-tree construction as it can be pre-constructed once for a given model.

\paragraph{Space Complexity}\label{sec:methodology-space-complexity}

The space complexity is determined by the size of the pre-constructed models, the intermediate structures maintained during traversal, and the resulting transition graph. The $\text{SAM}_{\text{byte}}(c)$ requires $O(n)$ space. The vocabulary prefix tree $\mathcal{T}$ requires $O(|V|b)$ space. During compilation, the algorithm maintains frontier sets $\mathcal{F}_q$. Because any path originating from a state $q_{\text{src}}$ uniquely maps to a node in $\mathcal{T}$, the total number of frontier tuples across all states is strictly bounded by $|Q| \cdot |\mathcal{T}|$. Moreover, once a state has been processed in topological order its frontier can be released. Similarly, the maximum number of generated edges in $\delta_{\text{token}}$ is bounded by $|Q| \cdot |V|$. Since $|Q| \leq 2n - 1$, and both $|\mathcal{T}|$ and $|V|$ are constants independent of $n$, the memory footprint for both the active frontiers and the resulting token transitions scales linearly with the input. Therefore, the overall space complexity of the algorithm is strictly $O(n)$.

\section{Tag-Triggered Composite Automaton}\label{app:tag-automaton}
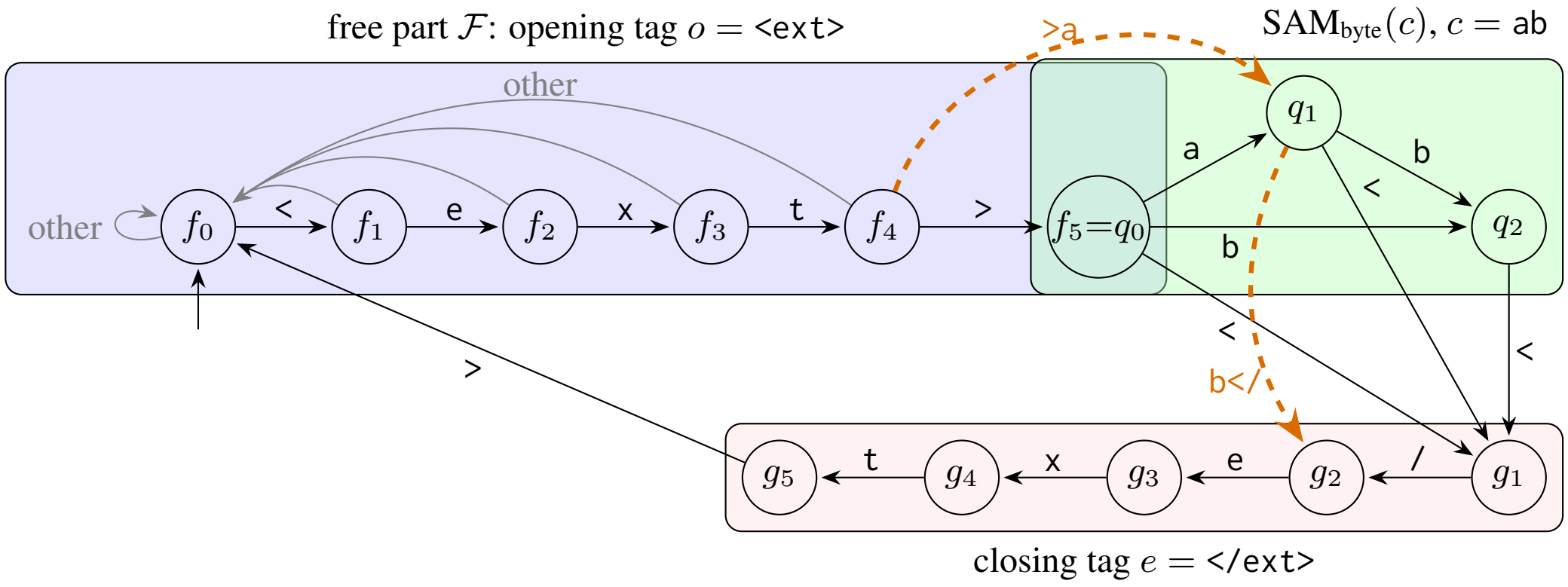
\begin{figure*}[t]
\centering
\usetikzlibrary{arrows.meta,fit,backgrounds}
\begin{tikzpicture}[
    >=Stealth, shorten >=1pt, auto, font=\footnotesize,
    st/.style={circle, draw, minimum size=6.5mm, inner sep=0pt},
    back/.style={->, gray},
    tok/.style={->, very thick, dashed, orange!85!black},
    lab/.style={font=\footnotesize\ttfamily, inner sep=1.5pt},
  ]
  \node[st] (f0) at (0,0) {$f_0$};
  \draw[->] (0,-0.9) -- (f0);  %
  \node[st] (f1) at (1.5,0) {$f_1$};
  \node[st] (f2) at (3.0,0) {$f_2$};
  \node[st] (f3) at (4.5,0) {$f_3$};
  \node[st] (f4) at (6.0,0) {$f_4$};
  \node[st, minimum size=8mm] (q0) at (7.9,0) {$f_5{=}q_0$};
  \node[st] (q1) at (9.7,1.0) {$q_1$};
  \node[st] (q2) at (11.5,0) {$q_2$};
  \node[st] (g1) at (11.5,-2.2) {$g_1$};
  \node[st] (g2) at (9.9,-2.2) {$g_2$};
  \node[st] (g3) at (8.3,-2.2) {$g_3$};
  \node[st] (g4) at (6.7,-2.2) {$g_4$};
  \node[st] (g5) at (5.1,-2.2) {$g_5$};

  \begin{scope}[on background layer]
    \node[draw, rounded corners, fill=blue!25, fill opacity=0.4, fit={(-1.55,0)(q0)(0,1.3)}, inner sep=4pt,
          label={[font=\footnotesize]above:{free part $\mathcal{F}$: opening tag $o=\texttt{<ext>}$}}] {};
    \node[draw, rounded corners, fill=green!30, fill opacity=0.4, fit=(q0)(q1)(q2), inner sep=4pt,
          label={[font=\footnotesize, anchor=south east]north east:{$\text{SAM}_{\text{byte}}(c)$, $c=\texttt{ab}$}}] {};
    \node[draw, rounded corners, fill=red!5, fit=(g1)(g5), inner sep=4pt,
          label={[font=\footnotesize]below:{closing tag $e=\texttt{</ext>}$}}] {};
  \end{scope}

  \draw[->] (f0) edge node[lab] {<} (f1)
            (f1) edge node[lab] {e} (f2)
            (f2) edge node[lab] {x} (f3)
            (f3) edge node[lab] {t} (f4)
            (f4) edge node[lab] {>} (q0);
  \draw[back] (f0) edge[loop left] node[text=gray] {other} (f0);
  \foreach \s in {f1,f2,f3}
    \draw[back] (\s) to[bend right=35] (f0);
  \draw[back] (f4) to[bend right=35] node[pos=0.5, above, text=gray, inner sep=1pt] {other} (f0);

  \draw[->] (q0) edge node[lab] {a} (q1)
            (q1) edge node[lab] {b} (q2)
            (q0) edge node[lab, swap, pos=0.25] {b} (q2);

  \draw[->] (q0) edge node[lab, swap, pos=0.3] {<} (g1)
            (q1) edge node[lab, pos=0.2] {<} (g1)
            (q2) edge node[lab] {<} (g1)
            (g1) edge node[lab, swap] {/} (g2)
            (g2) edge node[lab, swap] {e} (g3)
            (g3) edge node[lab, swap] {x} (g4)
            (g4) edge node[lab, swap] {t} (g5)
            (g5) edge node[lab] {>} (f0);

  \draw[tok] (f4) to[bend left=55] node[lab, above, text=orange!85!black] {>a} (q1);
  \draw[tok] (q1) to[bend right=30] node[lab, pos=0.78, left, text=orange!85!black] {b</} (g2);
\end{tikzpicture}
\caption{Composite automaton for the tags \texttt{<ext>} and \texttt{</ext>} and the source $c=\texttt{ab}$, before compilation. Solid arrows are byte transitions. Gray arrows lead back to $f_0$ on any byte other than the next byte of the opening tag (from every $f_i$, the byte \texttt{<} also leads to $f_1$; not drawn). The opening tag ends in $f_5$, which is the initial state $q_0$ of $\text{SAM}_{\text{byte}}(c)$ (the overlap of the two parts); the closing tag can start in every SAM state and returns to $f_0$. Dashed orange arrows are two of the token transitions created by the compilation, for tokens that cross part boundaries: \texttt{>a} from $f_4$ to $q_1$, and \texttt{b</} from $q_1$ to $g_2$.}
\label{fig:tag-automaton}
\end{figure*}

This appendix specifies the composite automaton of Section~\ref{sec:tag-triggered}. Let $o$ and $e$ be the byte sequences of the opening and closing tags (e.g., \texttt{<ext>} and \texttt{</ext>}). With the misalignment fix, we build one byte-level automaton from three parts:
\begin{enumerate}[nosep,leftmargin=*]
\item a \emph{free} part $\mathcal{F}$ with states $f_0, \ldots, f_{|o|}$, where $f_i$ means that the first $i$ bytes of $o$ have just been generated. From $f_i$, the byte $o_{i+1}$ leads to $f_{i+1}$, the byte $o_1$ to $f_1$, and any other byte back to $f_0$, so $\mathcal{F}$ accepts any text;
\item $\text{SAM}_{\text{byte}}(c)$, whose initial state is identified with $f_{|o|}$, so completing the opening tag enters the copied span;
\item the closing tag: from every state of $\text{SAM}_{\text{byte}}(c)$, the bytes of $e$ lead to a final state that is identified with $f_0$, so the closing tag can follow any substring of $c$ and returns to free text.
\end{enumerate}
Figure~\ref{fig:tag-automaton} shows the composite automaton for a toy source. It is compiled into token transitions with the trie walk of Algorithm~\ref{alg:compilation}: from every state, we follow the trie along the byte paths that start there, and each complete token adds a transition to the state where its path ends. Algorithm~\ref{alg:compilation} visits the states in topological order, which the composite automaton lacks, because $\mathcal{F}$ and the return to $f_0$ form cycles. We therefore compile it as two parts, which are connected through $q_0$ and $f_0$: $\mathcal{F}$, which ends in $q_0$, and $\text{SAM}_{\text{byte}}(c)$ together with the closing-tag states, which ends in $f_0$. The closing-tag states belong to the second part: we append them to $\text{SAM}_{\text{byte}}(c)$, where they come after all its states in the topological order, so one run of Algorithm~\ref{alg:compilation} covers both. $\mathcal{F}$ itself has cycles, so instead of Algorithm~\ref{alg:compilation}, we walk the trie from each of its states directly. A walk that reaches the end of its part while its trie node is not yet a complete token, i.e., the bytes read so far are only a prefix of longer tokens, overflows: it continues from the start state of the other part ($q_0$ or $f_0$) with the same trie node and source state. The compilation takes two passes. In the first pass, we walk the trie from every state of $\mathcal{F}$ and then run Algorithm~\ref{alg:compilation} from every state of the second part, together with the walks that overflowed from $\mathcal{F}$ into $q_0$. The second pass starts no new walks; it only continues the walks that overflowed from the closing tag into $f_0$, first through $\mathcal{F}$ and then, if they overflow into $q_0$ again, through the second part.\footnote{A walk that overflows into $f_0$ again in the second pass would need a third pass, and our implementation stops with an error instead. This happens only if a path passes the end of the closing tag twice within one token, which never happened in our experiments.\label{fn:closing-twice}} A token is therefore allowed exactly when its bytes form a path in the composite automaton, even if the path crosses part boundaries. 

If the first byte of $e$ also continues a substring of $c$, the automaton is nondeterministic, and the decoder keeps the set of its current states. Generation starts in $f_0$. The mask at each step allows the tokens with a transition from the current state. In $\mathcal{F}$, these include tokens that complete the opening tag or continue past it; a token is masked only if its bytes after the opening tag do not form a path in the rest of the automaton, i.e., a substring of $c$, possibly followed by the closing tag and free text.

Without the fix, the same composition is built over token ids instead of bytes: the tags are recognized only as their canonical token sequences, and the copied part is the token-level suffix automaton of the canonical token sequence $t_c$ (Section~\ref{sec:methodology-token-misalignment-problem}).

\paragraph{Complexity.} Appendix~\ref{app:complexity} bounds the work of the compilation by $O(|Q|\cdot|\mathcal{T}|\cdot|\Sigma|)$, by counting the frontier entries $(r, q_{\text{src}})$: an entry records that a walk from the source state $q_{\text{src}}$ has read the bytes of the trie node $r$ and stands in some state of the automaton. Because $\text{SAM}_{\text{byte}}(c)$ is deterministic, the bytes of $r$ determine this state, so there is at most one entry per trie node and source state, and each source state contributes at most $1\cdot|\mathcal{T}|$ entries. The composite automaton has $|Q|+|o|+|e|-1$ states, and its cycles in $\mathcal{F}$ cause no loops, because each step descends one level in the trie. The same counting thus gives $O((|Q|+|o|+|e|)\cdot k\cdot|\mathcal{T}|\cdot|\Sigma|)$, where $k$ is the maximum number of entries per trie node and source state. The only difference is that $k=1$ no longer holds, because the composite automaton is not deterministic for every $c$. We now derive an upper bound on $k$; it is a worst case, which assumes that the entries split wherever they can and all of them survive to the deepest trie nodes.

If $c$ contains a prefix of $e$ as a substring, in the extreme case the whole closing tag, a state of $\text{SAM}_{\text{byte}}(c)$ can have two transitions on the first byte of $e$: one continues the copied text and the other starts the closing tag. When the walk reads this byte in such a state, the entry splits in two, and the given trie is walked once from each of the two resulting states. All other steps are deterministic and do not split an entry. The entries for the same $r$ and $q_{\text{src}}$ therefore differ only in the bytes of $r$ at which they started the closing tag. An entry can start the closing tag a second time only after it has finished the first one, opened the tag again and copied (even empty) again, and it cannot start it a third time, because it would have to finish the closing tag twice within one token, which our implementation forbids (footnote~\ref{fn:closing-twice}). For a trie node $r$ at depth $d$, we can thus count the entries as follows. One entry never starts the closing tag (continues copy). It can also split at each of the $d$ bytes of $r$, which gives at most $d$ entries that start the closing tag once. Each of these $d$ entries can, after it has returned through $f_0$ and copied again, split once more at each of the following bytes of $r$, so it ends as itself and at most $d$ further entries, i.e., at most $d+1$ entries. Together, this gives $k \le 1+d(d+1) \le (d+1)^2$, and since $d \le b$, $k \le (b+1)^2$. For example, for $e=c=\texttt{<{}<{}<{}<}$ and the token \texttt{<{}<{}<} ($d=3$), the bound allows $1+3\cdot 4=13$ entries from $q_0$, but only four exist: one copies all three bytes, and three start the closing tag at the first, second or third byte. None of them can start the closing tag a second time, because finishing \texttt{<{}<{}<{}<} alone takes four bytes. In practice, we expect far fewer entries, because most splits are cut after a few bytes: an entry in the closing tag survives only while the next bytes continue $e$, and a second start needs at least $|e|+|o|$ bytes after the first. Moreover, splits need $c$ to contain a prefix of $e$, which we consider a special case. We chose XML-like tags because LLMs can produce them easily. For example, unused special token used as the tag might avoid the splits altogether, but such tokens are undertrained. With $k \le (b+1)^2$, the total work is $O((|Q|+|o|+|e|)\cdot(b+1)^2\cdot|\mathcal{T}|\cdot|\Sigma|)$. Since $|o|$, $|e|$ and $b$ do not depend on $n$, the compilation still takes $O(n)$ time and space.

\section{UTF-8 Character Boundaries}\label{app:utf8}
$\text{SAM}_{\text{byte}}(c)$ accepts every byte substring of $c$, including substrings that start or end inside a multi-byte UTF-8 character. In our experiments, the constraint left it to the model not to stop or close the tag in the middle of a character. The following restriction enforces character boundaries; we did not use it in our experiments.

Let $c$ be valid UTF-8. A UTF-8 character is either a single ASCII byte or a lead byte followed by one to three continuation bytes (\texttt{0x80}--\texttt{0xBF}). A byte substring $w$ of $c$ is valid UTF-8 exactly when it is not cut inside a character, i.e., when two conditions hold: (i)~$w$ does not start with a continuation byte, so it does not start inside a character, and (ii)~the byte that follows $w$ in $c$ is not a continuation byte, or $w$ ends at the end of $c$, so it does not end inside a character. We expect $c$ to be valid UTF-8 byte representation. Condition~(i) is enforced by removing the transitions on continuation bytes from the initial state. For condition~(ii), recall that all strings of a SAM state have the same set of end positions in $c$. After the change for condition~(i), every state that is still reachable is reached by a string that starts with a non-continuation byte, i.e., at the start of a character in each of its occurrences. The bytes of this string then determine whether it ends inside a character, because the lead byte of each character gives the character's length, so the string splits into characters in the same way at each of its occurrences. Condition~(ii) thus holds either at all end positions of the state or at none of them. Each state is therefore either a boundary state or not, which can be stored when the automaton is built. The end of generation (the end-of-sequence token, or the closing tag in Section~\ref{sec:tag-triggered}) is then allowed only in boundary states. Generation never gets stuck: from a state that is not a boundary state, the remaining bytes of the character are always allowed and lead to a boundary state. Both changes can be made in the byte automaton before compilation, so Algorithm~\ref{alg:compilation} carries them over to tokens, including tokens that contain the last bytes of a span together with the closing tag.

\section{Dataset Details}\label{app:datasets}
This appendix gives the full description of the datasets summarized in Section~\ref{sec:datasets}.

\subsection{SQuAD}
The Stanford Question Answering Dataset (SQuAD) v1.1~\cite{rajpurkar-etal-2016-squad} contains more than 100{,}000 questions about Wikipedia articles, where each answer is a span of the corresponding passage. Its extractive nature makes it a natural fit for our setup.

The official release provides training and validation sets with 87{,}599 and 10{,}570 samples, respectively. To keep the computational cost manageable, we run all experiments on a random subset of 2{,}000 samples from the validation set (sampled with a fixed seed). The prompt is given in Appendix~\ref{app:prompts} (Prompt~\ref{prompt:squad}).

\subsection{LegalBench}

LegalBench~\cite{guha2023legalbenchcollaborativelybuiltbenchmark} is a collaboratively built benchmark for legal reasoning consisting of many tasks. We use the \emph{definition extraction} task, in which the input is a sentence defining a term and the goal is to output the defined term. The task tests extraction in a specialized domain in which the exact form of the generated term matters.

Upon manual inspection, we observed significant noise in the ground-truth labels, including typographical errors (e.g., ``false makiing''), formatting artifacts (e.g., trailing apostrophes), and abstractive answers not present in the source text.
To evaluate extraction rather than the ability to reproduce annotation errors, we curate the test split\footnote{Available at \url{https://huggingface.co/datasets/mdocekal/legalbench}.} as follows.

We keep only label terms that occur as whole words in the input text (matched case-insensitively) and drop samples for which no label term remains, which reduces the test set from 687 to 603 samples.

We further replace each label by its surface form in the input text so that its casing matches. If the term occurs in the text in multiple case variants, all of them are accepted as correct answers.

The prompt is given in Appendix~\ref{app:prompts} (Prompt~\ref{prompt:legalbench}).

\subsection{UniversalNER}
Universal Named Entity Recognition (UNER)~\cite{mayhew2024universal} is a multilingual named entity recognition benchmark with gold-standard annotations of persons (PER), organizations (ORG), and locations (LOC). We use the publicly available Hugging Face release,\footnote{\url{https://huggingface.co/datasets/universalner/universal_ner}} which spans 18 datasets in 12 languages: Cebuano, Chinese, Croatian, Danish, English, German, Portuguese, Russian, Serbian, Slovak, Swedish, and Tagalog.\footnote{The original paper reports 19 datasets in 13 languages. The Hugging Face release does not include the NArabizi (Maghrebi Arabic--French) dataset.}

We evaluate on 2{,}000 sentences sampled from the test split (15{,}155 sentences in total), stratified by dataset to preserve the original distribution. The benchmark allows us to evaluate models on this classic NLP task and to compare their performance across languages.

Models are prompted zero-shot with the sentence and its language code and are instructed to output one entity per line in a two-column CSV format containing the entity type and its surface form. The prompt is given in Appendix~\ref{app:prompts} (Prompt~\ref{prompt:universalner}).

\subsection{FactsGrounding}
The FACTS Grounding benchmark~\cite{kaggle-FACTS-leaderboard, cheng2025factsleaderboardcomprehensivebenchmark} evaluates the ability of large language models to produce factually correct responses grounded in long-form documents. We use all 856 samples of its public set. The samples cover five domains (medical, legal, financial, internet/technology, and retail/product, with 24 samples of unknown domain) and ten task types, such as fact finding, summarization, and concept comparison. The task types fall into two high-level categories: question answering (508 samples) and text transformation (348 samples).

The prompt is given in Appendix~\ref{app:prompts} (Prompt~\ref{prompt:factsgrounding}). In configurations with constrained decoding, we additionally instruct the model to wrap verbatim statements taken from the document in dedicated tags (\texttt{<ext>} and \texttt{</ext>}). The opening tag triggers extractive decoding, which constrains the generated text to a substring of the document until the closing tag is produced, so that the enclosed content is grounded by construction. Outside the tags, generation is unconstrained. The model is instructed to place the tags so that the text remains fluent after the tags are removed in post-processing.

\subsection{OARelatedWork-anchors}

To investigate the ability of models to extract a specific span of text from a document, we created a dataset for a task in which the model is asked to extract the surrounding context of an anchor text that is unique within the given input. The dataset is derived from the training split of OARelatedWork~\cite{docekal2026oarelatedworklargescaledatasetrelated}, which contains full texts of open-access scientific papers. For each sample, we randomly select a document and draw an anchor length uniformly from 5 to 50 characters. We then look for an anchor of that length by sampling random start positions and accepting the first candidate substring that occurs exactly once in the input. If no unique substring is found after 50 attempts, the document is discarded.
Anchors are taken at the character level, so they may begin or end in the middle of a word. This prevents the model from finding the anchor through word-level cues alone.

We use two configurations, each with 1{,}200 samples drawn from distinct documents: \emph{paragraphs}, where the input is a single randomly selected paragraph (mean length 565 characters), and \emph{documents}, which uses whole papers of at most 32k characters (mean length 21.4k characters). The distribution of input lengths is shown in Figure~\ref{fig:anchors_stats}; further statistics are given in Appendix~\ref{app:anchors}.

The model receives the text together with the anchor and is instructed to return, verbatim, the span of the text that contains the anchor extended by roughly five words on each side, without any additional formatting or commentary.

We make the dataset available at \url{https://huggingface.co/datasets/mdocekal/oarelatedwork_anchors}.

\subsection{OARelatedWork}
OARelatedWork~\cite{docekal2026oarelatedworklargescaledatasetrelated} is a dataset for related work section generation. Each sample provides the full texts of the cited papers together with the rest of the target paper, which places high demands on a model's ability to produce a factually correct related work section from very long inputs. We truncate each input from the right to fit the model's context window: the body of the target paper receives up to 25\% of the available token budget (at most 16{,}384 tokens), and the remaining budget is split equally among the cited papers.

The authors of the dataset compare extractive approaches with generative models and show that extractive approaches dominate with respect to factual grounding, as extracted statements are grounded by construction. We exploit this property by letting the model decide when to switch into extractive mode, using the same technique as for FACTS Grounding (Section~\ref{sec:facts-grounding}), with the concatenation of the target paper and the cited papers serving as the source for extraction.

Following \citet{liu-etal-2025-select}, who evaluate on a random 10\% subset of the test set, we run our experiments on a random subset of 563 samples, which corresponds to 30\% of the 1{,}878-sample test split. The prompt is given in Appendix~\ref{app:prompts} (Prompt~\ref{prompt:oarelatedwork}).

\section{OARelatedWork-anchors Details}\label{app:anchors}

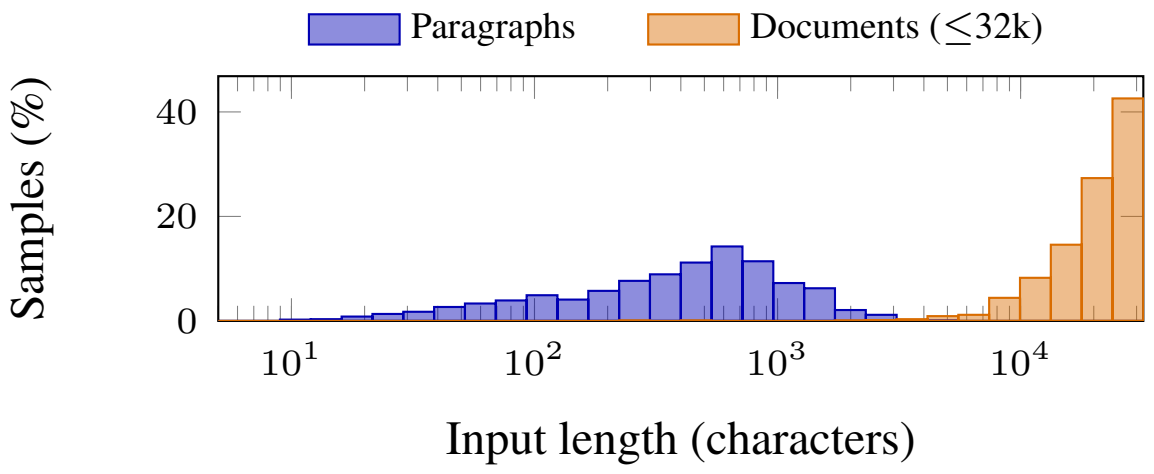
\begin{figure}[t]
\centering
\begin{tikzpicture}
\begin{axis}[
    width=\linewidth, height=3.2cm,
    xmode=log, log basis x=10,
    xmin=5, xmax=31986,
    ymin=0,
    xlabel={Input length (characters)},
    ylabel={Samples (\%)},
    legend style={at={(0.5,1.03)}, anchor=south, legend columns=2, font=\scriptsize, draw=none,
                  /tikz/every even column/.append style={column sep=0.4cm}},
    legend cell align=left,
    area legend,
    tick label style={font=\scriptsize},
    label style={font=\small},
]
    \addplot+[ybar interval, mark=none, draw=blue!70!black, fill=blue!70!black, fill opacity=0.45] coordinates {(5,0.0000) (6.69632,0.0000) (8.96815,0.2500) (12.0107,0.3333) (16.0855,0.8333) (21.5428,1.3333) (28.8515,1.7500) (38.6398,2.6667) (51.7488,3.3333) (69.3054,3.9167) (92.8182,4.9167) (124.308,4.0833) (166.481,5.7500) (222.963,7.6667) (298.606,8.9167) (399.912,11.1667) (535.589,14.2500) (717.295,11.4167) (960.647,7.2500) (1286.56,6.2500) (1723.05,2.0833) (2307.61,1.1667) (3090.5,0.0833) (4139,0.0833) (5543.22,0.0000) (7423.83,0.0000) (9942.48,0.0000) (13315.6,0.0000) (17833.1,0.0000) (23883.3,0.0000) (31986,0.0000)};
    \addlegendentry{Paragraphs}
    \addplot+[ybar interval, mark=none, draw=orange!85!black, fill=orange!85!black, fill opacity=0.45] coordinates {(5,0.0000) (6.69632,0.0000) (8.96815,0.0000) (12.0107,0.0000) (16.0855,0.0000) (21.5428,0.0000) (28.8515,0.0000) (38.6398,0.0000) (51.7488,0.0000) (69.3054,0.0000) (92.8182,0.0000) (124.308,0.0000) (166.481,0.0000) (222.963,0.0833) (298.606,0.0000) (399.912,0.0833) (535.589,0.0000) (717.295,0.0000) (960.647,0.0000) (1286.56,0.0000) (1723.05,0.0833) (2307.61,0.1667) (3090.5,0.3333) (4139,0.9167) (5543.22,1.1667) (7423.83,4.4167) (9942.48,8.2500) (13315.6,14.5833) (17833.1,27.3333) (23883.3,42.5833) (31986,0.0000)};
    \addlegendentry{Documents ($\leq$32k)}
\end{axis}
\end{tikzpicture}
\caption{Distribution of input lengths in characters (log scale) for both configurations of the OARelatedWork Anchors dataset.}
\label{fig:anchors_stats}
\end{figure}
This appendix gives additional statistics of the OARelatedWork Anchors dataset.

Table~\ref{tab:anchors_stats} shows input and anchor lengths for both configurations. In the \emph{paragraphs} configuration, an input can be as short as the anchor itself, in which case the anchor covers the whole paragraph; this happens in only 10 samples (0.8\%). It does not occur in the \emph{documents} configuration, where the shortest input has 275 characters.

\begin{figure}[h]
\centering
\begin{tikzpicture}
\begin{axis}[
    width=\linewidth, height=3.2cm,
    xmin=0, xmax=1, ymin=0,
    xtick={0,0.25,0.5,0.75,1},
    xlabel={Relative anchor start position},
    ylabel={Samples (\%)},
    legend style={at={(0.5,1.03)}, anchor=south, legend columns=2, font=\scriptsize, draw=none,
                  /tikz/every even column/.append style={column sep=0.4cm}},
    legend cell align=left,
    area legend,
    tick label style={font=\scriptsize},
    label style={font=\small},
]
    \addplot+[ybar interval, mark=none, draw=blue!70!black, fill=blue!70!black, fill opacity=0.45] coordinates {(0,11.1667) (0.1,9.0833) (0.2,10.6667) (0.3,9.6667) (0.4,9.5000) (0.5,9.8333) (0.6,10.2500) (0.7,9.8333) (0.8,9.4167) (0.9,10.5833) (1,0.0000)};
    \addlegendentry{Paragraphs}
    \addplot+[ybar interval, mark=none, draw=orange!85!black, fill=orange!85!black, fill opacity=0.45] coordinates {(0,11.4167) (0.1,9.0833) (0.2,10.3333) (0.3,10.3333) (0.4,9.8333) (0.5,8.8333) (0.6,10.5000) (0.7,10.9167) (0.8,9.0000) (0.9,9.7500) (1,0.0000)};
    \addlegendentry{Documents ($\leq$32k)}
\end{axis}
\end{tikzpicture}
\caption{Distribution of the relative anchor start position in the input (0 = beginning, 1 = end) in the OARelatedWork Anchors dataset.}
\label{fig:anchors_position}
\end{figure}
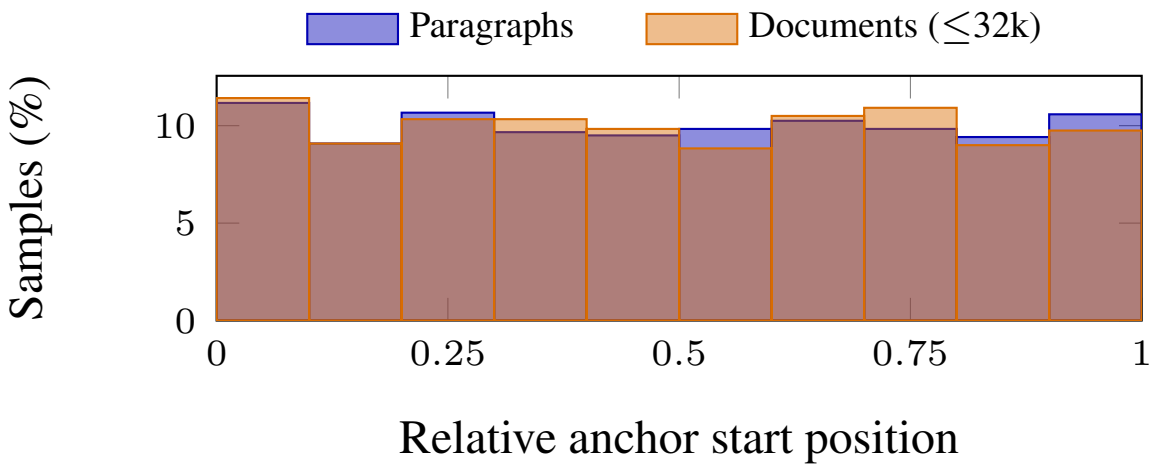

Figure~\ref{fig:anchors_position} shows where anchors start, relative to the length of the input. In both configurations they are spread approximately uniformly, so the task does not favour any particular part of the input.
 
\begin{table*}[h]
\centering\small
\begin{tabular}{lrrrrrr}
\toprule
 & & \multicolumn{3}{c}{Input length (chars)} & \multicolumn{2}{c}{Anchor length (chars)} \\
\cmidrule(lr){3-5} \cmidrule(lr){6-7}
Configuration & Samples & Mean & Median & Range & Mean & Range \\
\midrule
Paragraphs & 1{,}200 & 565 & 442 & 5--4{,}688 & 26.9 & 5--50 \\
Documents ($\leq$32k) & 1{,}200 & 21{,}435 & 22{,}398 & 275--31{,}986 & 27.1 & 5--50 \\
\bottomrule
\end{tabular}

\caption{Statistics of the OARelatedWork Anchors dataset. Lengths are in characters.}
\label{tab:anchors_stats}
\end{table*}

\section{Model Details}\label{app:models}

\begin{table}[t]
\centering
\footnotesize
\setlength{\tabcolsep}{3pt}
\begin{tabular}{lll}
\toprule
Model & Weights & Thinking \\
\midrule
Qwen/Qwen2.5-0.5B-Instruct & bf16 & -- \\
meta-llama/Llama-3.2-3B-Instruct & bf16 & -- \\
Qwen/Qwen3.5-9B & bf16 & disabled \\
openai/gpt-oss-20b & MXFP4 & low effort \\
allenai/Olmo-3.1-32B-Instruct & NF4 & -- \\
meta-llama/Llama-3.3-70B-Instruct & NF4 & -- \\
\midrule
\multicolumn{3}{l}{\textit{Judges}} \\
openai/gpt-oss-20b & MXFP4 & on \\
QuantTrio/gemma-4-31B-it-AWQ & AWQ & on / off \\
\bottomrule
\end{tabular}
\caption{Evaluated models and judges (Hugging Face identifiers), their weight precision (NF4: 4-bit bitsandbytes quantization; AWQ: 4-bit AWQ quantization) and thinking mode (for gemma-4-31B-it: on for FactsGrounding, off for OARelatedWork).}
\label{tab:models}
\end{table}

Table~\ref{tab:models} lists the evaluated models. All run with Hugging Face Transformers in bfloat16, except that Olmo-3.1-32B-Instruct and Llama-3.3-70B are quantized to 4 bits with bitsandbytes (NF4, double quantization, bfloat16 computation), and GPT-OSS-20B keeps its native MXFP4 weights. GPT-OSS-20B always reasons; we use the low reasoning effort. On SQuAD, LegalBench, UniversalNER and OARelatedWork-anchors, both our method and Guidance constrain only its final answer, not the reasoning. On FactsGrounding and OARelatedWork, where the constraint applies to the text inside \texttt{<ext>} tags, it also applies to tagged spans in the reasoning. The thinking mode of Qwen3.5-9B is disabled; the other models have none. The models generate at most 4{,}096 new tokens, except Olmo-3.1-32B-Instruct on OARelatedWork-anchors with texts of up to 32k characters (512 tokens; Appendix~\ref{app:oarw-anchors-detailed-results}). Inputs that do not fit the context window together with the output are truncated. On OARelatedWork, we set the context window of Qwen3.5-9B to 40{,}960 tokens. The judges, gpt-oss-20b and gemma-4-31B-it in a 4-bit AWQ version, are served with vLLM and sample with temperature 1.0. Both judge FactsGrounding with reasoning enabled. The gemma-4-31B-it judges OARelatedWork with thinking disabled as advised in \citet{docekal2026oarelatedworklargescaledatasetrelated}.

\clearpage
\section{SQuAD Detailed Results}\label{app:squad-detailed-results}

\begin{table}[t]
\centering
\small
\setlength{\tabcolsep}{2.5pt}
\begin{tabular}{ccccrrr}
\toprule
\textsc{Egd} & Decoding & \textsc{Fix} & \textsc{Gui} & EM & EM\textsubscript{norm} & Sub \\
\midrule
\xmark & default & \xmark & \xmark & 47.2\ci{45.8}{48.6} & 51.5\ci{50.2}{52.9} & 87.6\ci{87.0}{88.1} \\
\xmark & greedy & \xmark & \xmark & 47.4\ci{46.0}{48.8} & 51.6\ci{50.2}{52.9} & 88.3\ci{87.8}{88.9} \\
\midrule
\cmark & default & \xmark & \xmark & 15.1\ci{13.8}{16.5} & 34.7\ci{33.3}{36.1} & 99.7\ci{99.6}{99.8} \\
\cmark & default & \cmark & \xmark & 48.4\ci{47.0}{49.8} & 51.9\ci{50.6}{53.2} & \textbf{99.9}\ci{99.8}{99.9} \\
\cmark & greedy & \xmark & \xmark & 15.2\ci{13.8}{16.5} & 34.8\ci{33.4}{36.2} & 99.7\ci{99.6}{99.8} \\
\cmark & greedy & \cmark & \xmark & \textbf{48.6}\ci{47.2}{50.0} & \textbf{52.0}\ci{50.6}{53.4} & \textbf{99.9}\ci{99.9}{100.0} \\
\midrule
\xmark & greedy & \xmark & \cmark & 41.6\ci{40.3}{42.9} & 44.4\ci{43.2}{45.7} & 97.8\ci{97.5}{98.1} \\
\bottomrule
\end{tabular}
\caption{SQuAD results averaged over 6 models (macro average of per-model scores over 2{,}000 questions). Super- and subscripts: 95\% bootstrap confidence interval (10{,}000 resamples of the questions); the same questions are resampled for all models. \textsc{Egd}: extractively guided decoding; Decoding: \textit{default} uses the model's own generation configuration (sampling for all models except Qwen3.5-9B, which ships none and decodes greedily), \textit{greedy} disables sampling; \textsc{Fix}: tokenization misalignment fix; \textsc{Gui}: constrained decoding baseline with the \texttt{guidance} library (always greedy). Sub: prediction is a substring of the context; empty predictions are not counted as substrings, which is why constrained decoding can score below 100.}
\label{tab:squad_main}
\end{table}
This section provides detailed results of the SQuAD experiment. Table~\ref{tab:squad_per_model} lists the results of each model, using the same configurations and columns as Table~\ref{tab:squad_main}.

Table~\ref{tab:squad_main_without_qwen35} reports the averages over the remaining models, excluding Qwen3.5-9B. We provide it because of an anomaly with the Guidance library for this model: its exact match drops from 58.4 with greedy decoding to 14.3 with Guidance, while the other models do not show such a drop. A similar drop for this model occurs on UniversalNER and OARelatedWork-anchors, but not on LegalBench, FactsGrounding and OARelatedWork, and for no other model. We could not establish its cause (Section~\ref{sec:guidance}).

Table~\ref{tab:squad_significance} shows the results of the paired bootstrap comparison. Each row compares a method with plain decoding (without our method and without Guidance) that uses the same decoding setting; the plain decoding configurations themselves are therefore not listed. Guidance always decodes greedily, so it is compared with plain greedy decoding. Both configurations of a comparison are evaluated on the same questions, so we resample the 2 000 questions with replacement 1 000 000 times and compute the difference between the two configurations on each resample. For the average over models, the same resampled questions are used for all models. Because the table contains 105 tests, we apply the Holm--Bonferroni correction, which keeps the probability of any false positive in the table below 5\%. Differences that remain significant at $p<0.05$ after the correction are in bold.

\begin{table*}[t]
\centering
\footnotesize
\setlength{\tabcolsep}{2.5pt}
\begin{tabular}[t]{ccccrrr}
\toprule
\textsc{Egd} & Decoding & \textsc{Fix} & \textsc{Gui} & EM & EM\textsubscript{norm} & Sub \\
\midrule
\multicolumn{7}{c}{\textit{Qwen2.5-0.5B}} \\
\midrule
\xmark & default & \xmark & \xmark & 18.2\ci{16.5}{19.9} & 20.2\ci{18.4}{21.9} & 51.1\ci{48.9}{53.3} \\
\xmark & greedy & \xmark & \xmark & 20.6\ci{18.9}{22.4} & 22.1\ci{20.3}{23.9} & 53.2\ci{51.1}{55.4} \\
\cmidrule(lr){1-7}
\cmark & default & \xmark & \xmark & 10.1\ci{8.8}{11.4} & 11.6\ci{10.2}{13.0} & \textbf{100.0}\ci{100.0}{100.0} \\
\cmark & default & \cmark & \xmark & 23.3\ci{21.4}{25.1} & 24.4\ci{22.5}{26.3} & \textbf{100.0}\ci{100.0}{100.0} \\
\cmark & greedy & \xmark & \xmark & 11.2\ci{9.8}{12.6} & 13.1\ci{11.6}{14.6} & \textbf{100.0}\ci{100.0}{100.0} \\
\cmark & greedy & \cmark & \xmark & 24.1\ci{22.3}{26.0} & \textbf{25.2}\ci{23.3}{27.1} & \textbf{100.0}\ci{100.0}{100.0} \\
\cmidrule(lr){1-7}
\xmark & greedy & \xmark & \cmark & \textbf{24.2}\ci{22.4}{26.1} & 25.1\ci{23.2}{27.0} & 93.0\ci{91.9}{94.1} \\
\midrule
\multicolumn{7}{c}{\textit{Llama-3.2-3B}} \\
\midrule
\xmark & default & \xmark & \xmark & 43.3\ci{41.1}{45.4} & 47.8\ci{45.6}{50.0} & 87.8\ci{86.3}{89.2} \\
\xmark & greedy & \xmark & \xmark & 44.1\ci{41.9}{46.2} & 49.3\ci{47.1}{51.5} & 89.1\ci{87.7}{90.5} \\
\cmidrule(lr){1-7}
\cmark & default & \xmark & \xmark & 16.1\ci{14.5}{17.8} & 27.0\ci{25.0}{29.0} & \textbf{100.0}\ci{100.0}{100.0} \\
\cmark & default & \cmark & \xmark & 44.8\ci{42.6}{47.0} & 47.2\ci{45.1}{49.4} & \textbf{100.0}\ci{100.0}{100.0} \\
\cmark & greedy & \xmark & \xmark & 16.5\ci{14.9}{18.1} & 28.4\ci{26.4}{30.3} & \textbf{100.0}\ci{100.0}{100.0} \\
\cmark & greedy & \cmark & \xmark & 45.7\ci{43.5}{47.9} & 48.6\ci{46.4}{50.8} & \textbf{100.0}\ci{100.0}{100.0} \\
\cmidrule(lr){1-7}
\xmark & greedy & \xmark & \cmark & \textbf{53.2}\ci{51.0}{55.4} & \textbf{56.0}\ci{53.8}{58.2} & 97.3\ci{96.6}{98.0} \\
\midrule
\multicolumn{7}{c}{\textit{Qwen3.5-9B}} \\
\midrule
\xmark & default & \xmark & \xmark & \textbf{58.4}\ci{56.2}{60.5} & \textbf{62.8}\ci{60.7}{64.9} & 99.2\ci{98.8}{99.5} \\
\xmark & greedy & \xmark & \xmark & \textbf{58.4}\ci{56.2}{60.5} & \textbf{62.8}\ci{60.7}{64.9} & 99.2\ci{98.8}{99.5} \\
\cmidrule(lr){1-7}
\cmark & default & \xmark & \xmark & 17.4\ci{15.7}{19.1} & 33.5\ci{31.4}{35.6} & 98.7\ci{98.1}{99.2} \\
\cmark & default & \cmark & \xmark & \textbf{58.4}\ci{56.3}{60.6} & \textbf{62.8}\ci{60.7}{64.9} & \textbf{100.0}\ci{100.0}{100.0} \\
\cmark & greedy & \xmark & \xmark & 17.4\ci{15.7}{19.1} & 33.5\ci{31.4}{35.6} & 98.7\ci{98.1}{99.2} \\
\cmark & greedy & \cmark & \xmark & \textbf{58.4}\ci{56.3}{60.6} & \textbf{62.8}\ci{60.7}{64.9} & \textbf{100.0}\ci{100.0}{100.0} \\
\cmidrule(lr){1-7}
\xmark & greedy & \xmark & \cmark & 14.3\ci{12.8}{15.9} & 15.6\ci{14.0}{17.2} & 98.3\ci{97.7}{98.8} \\
\bottomrule
\end{tabular}
\hfill
\begin{tabular}[t]{ccccrrr}
\toprule
\textsc{Egd} & Decoding & \textsc{Fix} & \textsc{Gui} & EM & EM\textsubscript{norm} & Sub \\
\midrule
\multicolumn{7}{c}{\textit{GPT-OSS-20B}} \\
\midrule
\xmark & default & \xmark & \xmark & \textbf{50.6}\ci{48.4}{52.8} & \textbf{55.8}\ci{53.7}{58.0} & 96.0\ci{95.2}{96.9} \\
\xmark & greedy & \xmark & \xmark & 47.9\ci{45.7}{50.1} & 52.2\ci{50.0}{54.3} & 96.7\ci{95.9}{97.5} \\
\cmidrule(lr){1-7}
\cmark & default & \xmark & \xmark & 13.7\ci{12.2}{15.2} & 48.3\ci{46.1}{50.6} & \textbf{99.8}\ci{99.5}{100.0} \\
\cmark & default & \cmark & \xmark & 50.3\ci{48.1}{52.5} & 55.1\ci{52.9}{57.2} & 99.2\ci{98.8}{99.6} \\
\cmark & greedy & \xmark & \xmark & 12.7\ci{11.2}{14.1} & 45.5\ci{43.3}{47.6} & 99.5\ci{99.1}{99.8} \\
\cmark & greedy & \cmark & \xmark & 48.9\ci{46.7}{51.0} & 52.9\ci{50.7}{55.1} & 99.5\ci{99.1}{99.8} \\
\cmidrule(lr){1-7}
\xmark & greedy & \xmark & \cmark & 50.1\ci{47.9}{52.3} & 54.2\ci{52.0}{56.3} & 99.3\ci{98.9}{99.7} \\
\midrule
\multicolumn{7}{c}{\textit{Olmo-3.1-32B-Instruct}} \\
\midrule
\xmark & default & \xmark & \xmark & 61.6\ci{59.5}{63.7} & \textbf{66.3}\ci{64.3}{68.4} & 96.1\ci{95.3}{97.0} \\
\xmark & greedy & \xmark & \xmark & 61.3\ci{59.3}{63.4} & \textbf{66.3}\ci{64.3}{68.3} & 96.2\ci{95.3}{97.0} \\
\cmidrule(lr){1-7}
\cmark & default & \xmark & \xmark & 18.2\ci{16.5}{19.9} & 46.4\ci{44.2}{48.6} & 99.9\ci{99.8}{100.0} \\
\cmark & default & \cmark & \xmark & 61.4\ci{59.4}{63.5} & 65.2\ci{63.2}{67.3} & \textbf{100.0}\ci{100.0}{100.0} \\
\cmark & greedy & \xmark & \xmark & 18.3\ci{16.6}{20.0} & 47.1\ci{44.9}{49.2} & 99.9\ci{99.8}{100.0} \\
\cmark & greedy & \cmark & \xmark & \textbf{62.1}\ci{60.0}{64.2} & 66.0\ci{63.9}{68.0} & \textbf{100.0}\ci{100.0}{100.0} \\
\cmidrule(lr){1-7}
\xmark & greedy & \xmark & \cmark & 59.5\ci{57.3}{61.6} & 63.2\ci{61.1}{65.3} & 99.2\ci{98.8}{99.6} \\
\midrule
\multicolumn{7}{c}{\textit{Llama-3.3-70B}} \\
\midrule
\xmark & default & \xmark & \xmark & 51.4\ci{49.2}{53.6} & 56.4\ci{54.2}{58.6} & 95.3\ci{94.3}{96.2} \\
\xmark & greedy & \xmark & \xmark & 52.1\ci{49.9}{54.3} & \textbf{56.8}\ci{54.6}{59.0} & 95.6\ci{94.7}{96.5} \\
\cmidrule(lr){1-7}
\cmark & default & \xmark & \xmark & 15.3\ci{13.7}{16.8} & 41.5\ci{39.3}{43.6} & \textbf{100.0}\ci{100.0}{100.0} \\
\cmark & default & \cmark & \xmark & 52.4\ci{50.2}{54.6} & 56.6\ci{54.5}{58.8} & \textbf{100.0}\ci{100.0}{100.0} \\
\cmark & greedy & \xmark & \xmark & 15.0\ci{13.4}{16.5} & 41.4\ci{39.2}{43.5} & \textbf{100.0}\ci{100.0}{100.0} \\
\cmark & greedy & \cmark & \xmark & \textbf{52.5}\ci{50.4}{54.8} & 56.6\ci{54.5}{58.8} & \textbf{100.0}\ci{100.0}{100.0} \\
\cmidrule(lr){1-7}
\xmark & greedy & \xmark & \cmark & 48.5\ci{46.3}{50.7} & 52.7\ci{50.5}{54.9} & 99.7\ci{99.5}{99.9} \\
\bottomrule
\end{tabular}
\caption{SQuAD results per model (2{,}000 questions each). Columns as in Table~\ref{tab:squad_main}. Super- and subscripts: 95\% bootstrap confidence interval (10{,}000 resamples of the questions). Best value per model and column in bold. Qwen3.5-9B ships no generation config, so its default decoding is greedy and the \textit{default} and \textit{greedy} rows are identical.}
\label{tab:squad_per_model}
\end{table*}

\begin{table}[t]
\centering
\small
\setlength{\tabcolsep}{2.5pt}
\begin{tabular}{ccccrrr}
\toprule
\textsc{Egd} & Decoding & \textsc{Fix} & \textsc{Gui} & EM & EM\textsubscript{norm} & Sub \\
\midrule
\xmark & default & \xmark & \xmark & 45.0\ci{43.6}{46.4} & 49.3\ci{48.0}{50.7} & 85.2\ci{84.6}{85.9} \\
\xmark & greedy & \xmark & \xmark & 45.2\ci{43.8}{46.6} & 49.3\ci{48.0}{50.7} & 86.1\ci{85.5}{86.8} \\
\midrule
\cmark & default & \xmark & \xmark & 14.7\ci{13.3}{16.0} & 35.0\ci{33.6}{36.4} & \textbf{99.9}\ci{99.9}{100.0} \\
\cmark & default & \cmark & \xmark & 46.4\ci{45.0}{47.8} & 49.7\ci{48.3}{51.0} & 99.8\ci{99.8}{99.9} \\
\cmark & greedy & \xmark & \xmark & 14.7\ci{13.4}{16.1} & 35.1\ci{33.7}{36.4} & \textbf{99.9}\ci{99.8}{99.9} \\
\cmark & greedy & \cmark & \xmark & 46.6\ci{45.2}{48.0} & 49.8\ci{48.5}{51.2} & \textbf{99.9}\ci{99.8}{100.0} \\
\midrule
\xmark & greedy & \xmark & \cmark & \textbf{47.1}\ci{45.6}{48.5} & \textbf{50.2}\ci{48.8}{51.6} & 97.7\ci{97.4}{98.0} \\
\bottomrule
\end{tabular}
\caption{SQuAD results averaged over the 5 models other than Qwen3.5-9B, whose \textsc{Gui} result is anomalous (see Table~\ref{tab:squad_per_model}); otherwise as in Table~\ref{tab:squad_main}. Super- and subscripts: 95\% bootstrap confidence interval (10{,}000 resamples of the questions); the same questions are resampled for all models. Best value per column in bold.}
\label{tab:squad_main_without_qwen35}
\end{table}

\begin{table*}[t]
\centering
\footnotesize
\setlength{\tabcolsep}{1.5pt}
\begin{tabular}[t]{ccccrrr}
\toprule
& & & & \multicolumn{3}{c}{$\Delta$ (percentage points)} \\
\cmidrule(lr){5-7}
\textsc{Egd} & Decoding & \textsc{Fix} & \textsc{Gui} & EM & EM\textsubscript{norm} & Sub \\
\midrule
\multicolumn{7}{c}{\textit{Average}} \\
\midrule
\cmark & default & \xmark & \xmark & \textbf{$-$32.1}\ci{$-$33.8}{$-$30.4} & \textbf{$-$16.8}\ci{$-$18.1}{$-$15.5} & \textbf{+12.2}\ci{+11.6}{+12.7} \\
\cmark & default & \cmark & \xmark & \textbf{+1.2}\ci{+0.6}{+1.8} & +0.3\ci{$-$0.3}{+0.9} & \textbf{+12.3}\ci{+11.7}{+12.9} \\
\cmark & greedy & \xmark & \xmark & \textbf{$-$32.2}\ci{$-$33.9}{$-$30.5} & \textbf{$-$16.8}\ci{$-$18.1}{$-$15.5} & \textbf{+11.4}\ci{+10.8}{+11.9} \\
\cmark & greedy & \cmark & \xmark & \textbf{+1.2}\ci{+1.0}{+1.5} & +0.4\ci{+0.2}{+0.7} & \textbf{+11.6}\ci{+11.1}{+12.2} \\
\xmark & greedy & \xmark & \cmark & \textbf{$-$5.8}\ci{$-$6.4}{$-$5.2} & \textbf{$-$7.1}\ci{$-$7.7}{$-$6.5} & \textbf{+9.5}\ci{+8.9}{+10.0} \\
\midrule
\multicolumn{7}{c}{\textit{Qwen2.5-0.5B}} \\
\midrule
\cmark & default & \xmark & \xmark & \textbf{$-$8.2}\ci{$-$10.0}{$-$6.4} & \textbf{$-$8.6}\ci{$-$10.5}{$-$6.8} & \textbf{+48.9}\ci{+46.7}{+51.1} \\
\cmark & default & \cmark & \xmark & \textbf{+5.1}\ci{+3.5}{+6.6} & \textbf{+4.2}\ci{+2.6}{+5.8} & \textbf{+48.9}\ci{+46.7}{+51.1} \\
\cmark & greedy & \xmark & \xmark & \textbf{$-$9.5}\ci{$-$11.3}{$-$7.7} & \textbf{$-$9.1}\ci{$-$10.9}{$-$7.2} & \textbf{+46.8}\ci{+44.6}{+49.0} \\
\cmark & greedy & \cmark & \xmark & \textbf{+3.5}\ci{+2.7}{+4.4} & \textbf{+3.1}\ci{+2.3}{+3.9} & \textbf{+46.8}\ci{+44.6}{+49.0} \\
\xmark & greedy & \xmark & \cmark & \textbf{+3.6}\ci{+2.5}{+4.7} & \textbf{+3.0}\ci{+1.8}{+4.2} & \textbf{+39.8}\ci{+37.6}{+42.0} \\
\midrule
\multicolumn{7}{c}{\textit{Llama-3.2-3B}} \\
\midrule
\cmark & default & \xmark & \xmark & \textbf{$-$27.2}\ci{$-$29.5}{$-$24.9} & \textbf{$-$20.8}\ci{$-$23.1}{$-$18.5} & \textbf{+12.3}\ci{+10.9}{+13.7} \\
\cmark & default & \cmark & \xmark & +1.5\ci{$-$0.1}{+3.1} & $-$0.6\ci{$-$2.3}{+1.1} & \textbf{+12.3}\ci{+10.9}{+13.7} \\
\cmark & greedy & \xmark & \xmark & \textbf{$-$27.6}\ci{$-$29.8}{$-$25.4} & \textbf{$-$21.0}\ci{$-$23.2}{$-$18.8} & \textbf{+10.9}\ci{+9.6}{+12.3} \\
\cmark & greedy & \cmark & \xmark & \textbf{+1.7}\ci{+1.1}{+2.3} & $-$0.8\ci{$-$1.5}{0.0} & \textbf{+10.9}\ci{+9.6}{+12.3} \\
\xmark & greedy & \xmark & \cmark & \textbf{+9.2}\ci{+7.5}{+10.9} & \textbf{+6.7}\ci{+5.0}{+8.5} & \textbf{+8.2}\ci{+6.9}{+9.6} \\
\midrule
\multicolumn{7}{c}{\textit{Qwen3.5-9B}} \\
\midrule
\cmark & default & \xmark & \xmark & \textbf{$-$41.0}\ci{$-$43.5}{$-$38.5} & \textbf{$-$29.3}\ci{$-$31.8}{$-$26.9} & $-$0.5\ci{$-$1.2}{+0.2} \\
\cmark & default & \cmark & \xmark & +0.1\ci{0.0}{+0.2} & 0.0\ci{$-$0.2}{+0.2} & \textbf{+0.9}\ci{+0.5}{+1.3} \\
\cmark & greedy & \xmark & \xmark & \textbf{$-$41.0}\ci{$-$43.5}{$-$38.5} & \textbf{$-$29.3}\ci{$-$31.8}{$-$26.9} & $-$0.5\ci{$-$1.2}{+0.2} \\
\cmark & greedy & \cmark & \xmark & +0.1\ci{0.0}{+0.2} & 0.0\ci{$-$0.2}{+0.2} & \textbf{+0.9}\ci{+0.5}{+1.3} \\
\xmark & greedy & \xmark & \cmark & \textbf{$-$44.1}\ci{$-$46.4}{$-$41.7} & \textbf{$-$47.2}\ci{$-$49.6}{$-$44.9} & $-$0.9\ci{$-$1.6}{$-$0.2} \\
\bottomrule
\end{tabular}
\hfill
\begin{tabular}[t]{ccccrrr}
\toprule
& & & & \multicolumn{3}{c}{$\Delta$ (percentage points)} \\
\cmidrule(lr){5-7}
\textsc{Egd} & Decoding & \textsc{Fix} & \textsc{Gui} & EM & EM\textsubscript{norm} & Sub \\
\midrule
\multicolumn{7}{c}{\textit{GPT-OSS-20B}} \\
\midrule
\cmark & default & \xmark & \xmark & \textbf{$-$36.9}\ci{$-$39.3}{$-$34.5} & \textbf{$-$7.5}\ci{$-$9.8}{$-$5.3} & \textbf{+3.8}\ci{+2.9}{+4.7} \\
\cmark & default & \cmark & \xmark & $-$0.3\ci{$-$2.3}{+1.7} & $-$0.8\ci{$-$2.8}{+1.3} & \textbf{+3.2}\ci{+2.4}{+4.1} \\
\cmark & greedy & \xmark & \xmark & \textbf{$-$35.3}\ci{$-$37.6}{$-$33.0} & \textbf{$-$6.7}\ci{$-$8.3}{$-$5.2} & \textbf{+2.8}\ci{+2.1}{+3.5} \\
\cmark & greedy & \cmark & \xmark & +1.0\ci{0.0}{+1.9} & +0.7\ci{$-$0.3}{+1.7} & \textbf{+2.8}\ci{+2.1}{+3.5} \\
\xmark & greedy & \xmark & \cmark & \textbf{+2.2}\ci{+1.1}{+3.4} & \textbf{+2.0}\ci{+0.9}{+3.2} & \textbf{+2.6}\ci{+1.9}{+3.4} \\
\midrule
\multicolumn{7}{c}{\textit{Olmo-3.1-32B-Instruct}} \\
\midrule
\cmark & default & \xmark & \xmark & \textbf{$-$43.4}\ci{$-$45.7}{$-$41.0} & \textbf{$-$19.9}\ci{$-$22.1}{$-$17.7} & \textbf{+3.8}\ci{+3.0}{+4.7} \\
\cmark & default & \cmark & \xmark & $-$0.2\ci{$-$1.5}{+1.2} & $-$1.1\ci{$-$2.4}{+0.2} & \textbf{+3.9}\ci{+3.1}{+4.8} \\
\cmark & greedy & \xmark & \xmark & \textbf{$-$43.0}\ci{$-$45.4}{$-$40.7} & \textbf{$-$19.2}\ci{$-$21.4}{$-$17.1} & \textbf{+3.8}\ci{+2.9}{+4.7} \\
\cmark & greedy & \cmark & \xmark & \textbf{+0.8}\ci{+0.4}{+1.2} & $-$0.3\ci{$-$0.8}{+0.2} & \textbf{+3.9}\ci{+3.1}{+4.7} \\
\xmark & greedy & \xmark & \cmark & \textbf{$-$1.9}\ci{$-$2.9}{$-$0.9} & \textbf{$-$3.1}\ci{$-$4.2}{$-$2.0} & \textbf{+3.1}\ci{+2.3}{+3.9} \\
\midrule
\multicolumn{7}{c}{\textit{Llama-3.3-70B}} \\
\midrule
\cmark & default & \xmark & \xmark & \textbf{$-$36.1}\ci{$-$38.6}{$-$33.6} & \textbf{$-$14.9}\ci{$-$17.3}{$-$12.6} & \textbf{+4.8}\ci{+3.9}{+5.7} \\
\cmark & default & \cmark & \xmark & +1.0\ci{$-$0.1}{+2.1} & +0.2\ci{$-$1.0}{+1.4} & \textbf{+4.8}\ci{+3.9}{+5.7} \\
\cmark & greedy & \xmark & \xmark & \textbf{$-$37.1}\ci{$-$39.6}{$-$34.6} & \textbf{$-$15.4}\ci{$-$17.7}{$-$13.1} & \textbf{+4.5}\ci{+3.6}{+5.4} \\
\cmark & greedy & \cmark & \xmark & \textbf{+0.5}\ci{+0.2}{+0.8} & $-$0.2\ci{$-$0.6}{+0.3} & \textbf{+4.5}\ci{+3.6}{+5.4} \\
\xmark & greedy & \xmark & \cmark & \textbf{$-$3.6}\ci{$-$4.7}{$-$2.6} & \textbf{$-$4.1}\ci{$-$5.2}{$-$3.0} & \textbf{+4.2}\ci{+3.3}{+5.1} \\
\bottomrule
\end{tabular}
\caption{Paired bootstrap comparison on SQuAD. $\Delta$: difference in percentage points between the configuration and plain decoding with the same decoding (no \textsc{Egd}{,} no \textsc{Gui}{,} same Decoding){,} measured on the same questions. Super- and subscripts: 95\% paired bootstrap confidence interval of the difference (1{,}000{,}000 resamples of the questions; for the average{,} the same questions are resampled for all models). Bold: significant at $p<0.05$ after Holm--Bonferroni correction over all 105 tests in the table. Columns as in Table~\ref{tab:squad_main}.}
\label{tab:squad_significance}
\end{table*}

\clearpage
\section{LegalBench Detailed Results}\label{app:legalbench-detailed-results}

\begin{table}[t]
\centering
\small
\setlength{\tabcolsep}{2.2pt}
\begin{tabular}{ccccrrr}
\toprule
\textsc{Egd} & Decoding & \textsc{Fix} & \textsc{Gui} & EM & EM\textsubscript{norm} & Sub \\
\midrule
\xmark & default & \xmark & \xmark & 64.1\ci{62.0}{66.2} & 66.0\ci{63.9}{68.1} & 88.9\ci{87.9}{89.9} \\
\xmark & greedy & \xmark & \xmark & 67.1\ci{65.0}{69.2} & 69.0\ci{66.9}{71.0} & 89.3\ci{88.3}{90.4} \\
\midrule
\cmark & default & \xmark & \xmark & 69.1\ci{66.1}{72.1} & 69.2\ci{66.2}{72.2} & \textbf{100.0}\ci{100.0}{100.0} \\
\cmark & default & \cmark & \xmark & 68.7\ci{66.5}{70.8} & 68.8\ci{66.6}{70.9} & \textbf{100.0}\ci{100.0}{100.0} \\
\cmark & greedy & \xmark & \xmark & 70.6\ci{67.6}{73.6} & 70.6\ci{67.6}{73.6} & \textbf{100.0}\ci{100.0}{100.0} \\
\cmark & greedy & \cmark & \xmark & 71.3\ci{69.1}{73.4} & 71.4\ci{69.2}{73.4} & \textbf{100.0}\ci{100.0}{100.0} \\
\midrule
\xmark & greedy & \xmark & \cmark & \textbf{72.9}\ci{70.6}{75.2} & \textbf{73.0}\ci{70.8}{75.2} & 97.8\ci{97.2}{98.3} \\
\bottomrule
\end{tabular}
\caption{LegalBench results averaged over 6 models (macro average of per-model scores over 603 examples). Super- and subscripts: 95\% bootstrap confidence interval (10{,}000 resamples of the examples); the same examples are resampled for all models. \textsc{Egd}: extractively guided decoding; Decoding: \textit{default} uses the model's own generation configuration (sampling for all models except Qwen3.5-9B, which ships none and decodes greedily), \textit{greedy} disables sampling; \textsc{Fix}: tokenization misalignment fix; \textsc{Gui}: constrained decoding baseline with the \texttt{guidance} library (always greedy). EM\textsubscript{norm}: case-insensitive exact match. Sub: prediction is a substring of the context; empty predictions are not counted as substrings, which is why constrained decoding can score below 100. }
\label{tab:legalbench_main}

\end{table}
This section provides detailed results of the LegalBench experiment. The Table~\ref{tab:legalbench_main} shows results for each configuration averaged over models. Table~\ref{tab:legalbench_per_model} lists the results of each model. As on SQuAD, the \textit{default} and \textit{greedy} rows of Qwen3.5-9B are identical because the model default is greedy.

Table~\ref{tab:legalbench_significance} shows the paired bootstrap comparison, computed in the same way as for SQuAD (Appendix~\ref{app:squad-detailed-results}): each row compares a method with plain decoding that uses the same decoding setting, and differences that remain significant after the Holm--Bonferroni correction over all 105 tests are in bold.
 
Table~\ref{tab:misalignment_evidence} analyzes why our method without the misalignment fix fails on SQuAD but not on LegalBench. For each model, it reports the share of examples whose gold answer can be produced at all without the fix, i.e., the answer starts and ends on a token boundary of the tokenized context, together with the exact match of our method without and with the fix. On LegalBench, it additionally reports how often the predicted answers are spans directly following an opening quotation mark or bracket, which shows that decoding without the fix steers the models towards quoted terms.

\begin{table*}[t]
\centering
\footnotesize
\setlength{\tabcolsep}{2.5pt}
\begin{tabular}[t]{ccccrrr}
\toprule
\textsc{Egd} & Decoding & \textsc{Fix} & \textsc{Gui} & EM & EM\textsubscript{norm} & Sub \\
\midrule
\multicolumn{7}{c}{\textit{Qwen2.5-0.5B}} \\
\midrule
\xmark & default & \xmark & \xmark & 55.6\ci{51.6}{59.5} & 60.2\ci{56.4}{64.0} & 84.7\ci{81.8}{87.6} \\
\xmark & greedy & \xmark & \xmark & 57.7\ci{53.7}{61.7} & 63.3\ci{59.5}{67.2} & 86.4\ci{83.6}{89.1} \\
\cmidrule(lr){1-7}
\cmark & default & \xmark & \xmark & 68.7\ci{65.0}{72.5} & 68.8\ci{65.0}{72.5} & \textbf{100.0}\ci{100.0}{100.0} \\
\cmark & default & \cmark & \xmark & 60.9\ci{57.0}{64.7} & 61.0\ci{57.2}{64.8} & \textbf{100.0}\ci{100.0}{100.0} \\
\cmark & greedy & \xmark & \xmark & \textbf{68.8}\ci{65.2}{72.5} & \textbf{69.0}\ci{65.3}{72.6} & \textbf{100.0}\ci{100.0}{100.0} \\
\cmark & greedy & \cmark & \xmark & 63.3\ci{59.5}{67.3} & 63.5\ci{59.7}{67.5} & \textbf{100.0}\ci{100.0}{100.0} \\
\cmidrule(lr){1-7}
\xmark & greedy & \xmark & \cmark & 67.8\ci{64.2}{71.6} & 68.0\ci{64.3}{71.8} & 95.2\ci{93.4}{96.8} \\
\midrule
\multicolumn{7}{c}{\textit{Llama-3.2-3B}} \\
\midrule
\xmark & default & \xmark & \xmark & 70.0\ci{66.3}{73.6} & 75.8\ci{72.3}{79.3} & 92.5\ci{90.4}{94.5} \\
\xmark & greedy & \xmark & \xmark & 72.8\ci{69.3}{76.3} & \textbf{77.6}\ci{74.3}{80.9} & 93.9\ci{91.9}{95.7} \\
\cmidrule(lr){1-7}
\cmark & default & \xmark & \xmark & 68.0\ci{64.3}{71.6} & 68.2\ci{64.5}{71.8} & \textbf{100.0}\ci{100.0}{100.0} \\
\cmark & default & \cmark & \xmark & 73.8\ci{70.3}{77.3} & 74.1\ci{70.6}{77.6} & \textbf{100.0}\ci{100.0}{100.0} \\
\cmark & greedy & \xmark & \xmark & 69.8\ci{66.2}{73.5} & 70.0\ci{66.3}{73.6} & \textbf{100.0}\ci{100.0}{100.0} \\
\cmark & greedy & \cmark & \xmark & \textbf{75.0}\ci{71.5}{78.3} & 75.3\ci{71.8}{78.6} & \textbf{100.0}\ci{100.0}{100.0} \\
\cmidrule(lr){1-7}
\xmark & greedy & \xmark & \cmark & 73.0\ci{69.3}{76.6} & 73.3\ci{69.8}{76.8} & 97.3\ci{96.0}{98.5} \\
\midrule
\multicolumn{7}{c}{\textit{Qwen3.5-9B}} \\
\midrule
\xmark & default & \xmark & \xmark & 45.8\ci{41.8}{49.8} & 45.8\ci{41.8}{49.8} & 68.2\ci{64.3}{71.8} \\
\xmark & greedy & \xmark & \xmark & 45.8\ci{41.8}{49.8} & 45.8\ci{41.8}{49.8} & 68.2\ci{64.3}{71.8} \\
\cmidrule(lr){1-7}
\cmark & default & \xmark & \xmark & 65.3\ci{61.5}{69.2} & 65.3\ci{61.5}{69.2} & \textbf{100.0}\ci{100.0}{100.0} \\
\cmark & default & \cmark & \xmark & 61.7\ci{57.7}{65.5} & 61.7\ci{57.7}{65.5} & \textbf{100.0}\ci{100.0}{100.0} \\
\cmark & greedy & \xmark & \xmark & 65.3\ci{61.5}{69.2} & 65.3\ci{61.5}{69.2} & \textbf{100.0}\ci{100.0}{100.0} \\
\cmark & greedy & \cmark & \xmark & 61.7\ci{57.7}{65.5} & 61.7\ci{57.7}{65.5} & \textbf{100.0}\ci{100.0}{100.0} \\
\cmidrule(lr){1-7}
\xmark & greedy & \xmark & \cmark & \textbf{68.2}\ci{64.3}{71.8} & \textbf{68.2}\ci{64.3}{71.8} & 95.4\ci{93.7}{96.8} \\
\bottomrule
\end{tabular}
\hfill
\begin{tabular}[t]{ccccrrr}
\toprule
\textsc{Egd} & Decoding & \textsc{Fix} & \textsc{Gui} & EM & EM\textsubscript{norm} & Sub \\
\midrule
\multicolumn{7}{c}{\textit{GPT-OSS-20B}} \\
\midrule
\xmark & default & \xmark & \xmark & 68.2\ci{64.5}{72.0} & 68.2\ci{64.5}{72.0} & 98.3\ci{97.2}{99.3} \\
\xmark & greedy & \xmark & \xmark & 77.4\ci{74.1}{80.8} & 77.6\ci{74.3}{80.9} & 98.0\ci{96.8}{99.0} \\
\cmidrule(lr){1-7}
\cmark & default & \xmark & \xmark & 67.3\ci{63.7}{71.1} & 67.3\ci{63.7}{71.1} & \textbf{100.0}\ci{100.0}{100.0} \\
\cmark & default & \cmark & \xmark & 67.8\ci{64.2}{71.6} & 67.8\ci{64.2}{71.6} & \textbf{100.0}\ci{100.0}{100.0} \\
\cmark & greedy & \xmark & \xmark & 73.1\ci{69.7}{76.8} & 73.1\ci{69.7}{76.8} & \textbf{100.0}\ci{100.0}{100.0} \\
\cmark & greedy & \cmark & \xmark & 77.4\ci{74.1}{80.8} & 77.4\ci{74.1}{80.8} & \textbf{100.0}\ci{100.0}{100.0} \\
\cmidrule(lr){1-7}
\xmark & greedy & \xmark & \cmark & \textbf{79.8}\ci{76.6}{83.1} & \textbf{79.8}\ci{76.6}{83.1} & \textbf{100.0}\ci{100.0}{100.0} \\
\midrule
\multicolumn{7}{c}{\textit{Olmo-3.1-32B-Instruct}} \\
\midrule
\xmark & default & \xmark & \xmark & 68.8\ci{65.0}{72.5} & 69.2\ci{65.3}{72.8} & 95.4\ci{93.5}{97.0} \\
\xmark & greedy & \xmark & \xmark & 70.5\ci{66.8}{74.1} & 70.8\ci{67.2}{74.5} & 95.4\ci{93.5}{97.0} \\
\cmidrule(lr){1-7}
\cmark & default & \xmark & \xmark & 72.0\ci{68.3}{75.5} & 72.0\ci{68.3}{75.5} & \textbf{100.0}\ci{100.0}{100.0} \\
\cmark & default & \cmark & \xmark & 68.7\ci{64.7}{72.5} & 68.7\ci{64.7}{72.5} & \textbf{100.0}\ci{100.0}{100.0} \\
\cmark & greedy & \xmark & \xmark & \textbf{72.1}\ci{68.5}{75.6} & \textbf{72.1}\ci{68.5}{75.6} & \textbf{100.0}\ci{100.0}{100.0} \\
\cmark & greedy & \cmark & \xmark & 70.8\ci{67.0}{74.5} & 70.8\ci{67.0}{74.5} & \textbf{100.0}\ci{100.0}{100.0} \\
\cmidrule(lr){1-7}
\xmark & greedy & \xmark & \cmark & 69.3\ci{65.5}{73.0} & 69.3\ci{65.5}{73.0} & 99.3\ci{98.7}{99.8} \\
\midrule
\multicolumn{7}{c}{\textit{Llama-3.3-70B}} \\
\midrule
\xmark & default & \xmark & \xmark & 76.5\ci{73.0}{79.8} & 76.8\ci{73.5}{80.1} & 94.4\ci{92.4}{96.2} \\
\xmark & greedy & \xmark & \xmark & 78.3\ci{75.0}{81.6} & 78.6\ci{75.3}{81.9} & 94.2\ci{92.2}{96.0} \\
\cmidrule(lr){1-7}
\cmark & default & \xmark & \xmark & 73.5\ci{69.8}{76.9} & 73.5\ci{69.8}{76.9} & \textbf{100.0}\ci{100.0}{100.0} \\
\cmark & default & \cmark & \xmark & \textbf{79.4}\ci{76.1}{82.8} & \textbf{79.4}\ci{76.1}{82.8} & \textbf{100.0}\ci{100.0}{100.0} \\
\cmark & greedy & \xmark & \xmark & 74.3\ci{70.6}{77.8} & 74.3\ci{70.6}{77.8} & \textbf{100.0}\ci{100.0}{100.0} \\
\cmark & greedy & \cmark & \xmark & \textbf{79.4}\ci{76.1}{82.6} & \textbf{79.4}\ci{76.1}{82.6} & \textbf{100.0}\ci{100.0}{100.0} \\
\cmidrule(lr){1-7}
\xmark & greedy & \xmark & \cmark & \textbf{79.4}\ci{76.1}{82.8} & \textbf{79.4}\ci{76.1}{82.8} & 99.3\ci{98.7}{99.8} \\
\bottomrule
\end{tabular}
\caption{LegalBench results per model (603 examples each). Columns as in Table~\ref{tab:legalbench_main}. Super- and subscripts: 95\% bootstrap confidence interval (10{,}000 resamples of the examples). Best value per model and column in bold. Qwen3.5-9B ships no generation config, so its default decoding is greedy and the \textit{default} and \textit{greedy} rows are identical.}
\label{tab:legalbench_per_model}
\end{table*}
\begin{table*}[t]
\centering
\footnotesize
\setlength{\tabcolsep}{1.5pt}
\begin{tabular}[t]{ccccrrr}
\toprule
& & & & \multicolumn{3}{c}{$\Delta$ (percentage points)} \\
\cmidrule(lr){5-7}
\textsc{Egd} & Decoding & \textsc{Fix} & \textsc{Gui} & EM & EM\textsubscript{norm} & Sub \\
\midrule
\multicolumn{7}{c}{\textit{Average}} \\
\midrule
\cmark & default & \xmark & \xmark & \textbf{+5.0}\ci{+2.2}{+7.7} & +3.2\ci{+0.4}{+6.0} & \textbf{+11.1}\ci{+10.1}{+12.1} \\
\cmark & default & \cmark & \xmark & \textbf{+4.6}\ci{+3.4}{+5.7} & \textbf{+2.8}\ci{+1.6}{+4.1} & \textbf{+11.1}\ci{+10.1}{+12.1} \\
\cmark & greedy & \xmark & \xmark & +3.5\ci{+0.8}{+6.1} & +1.7\ci{$-$1.0}{+4.3} & \textbf{+10.7}\ci{+9.6}{+11.7} \\
\cmark & greedy & \cmark & \xmark & \textbf{+4.2}\ci{+3.5}{+4.9} & \textbf{+2.4}\ci{+1.6}{+3.2} & \textbf{+10.7}\ci{+9.6}{+11.7} \\
\xmark & greedy & \xmark & \cmark & \textbf{+5.8}\ci{+4.6}{+7.0} & \textbf{+4.0}\ci{+2.7}{+5.4} & \textbf{+8.4}\ci{+7.5}{+9.4} \\
\midrule
\multicolumn{7}{c}{\textit{Qwen2.5-0.5B}} \\
\midrule
\cmark & default & \xmark & \xmark & \textbf{+13.1}\ci{+8.8}{+17.4} & \textbf{+8.6}\ci{+4.1}{+13.1} & \textbf{+15.3}\ci{+12.4}{+18.2} \\
\cmark & default & \cmark & \xmark & +5.3\ci{+2.0}{+8.6} & +0.8\ci{$-$2.7}{+4.3} & \textbf{+15.3}\ci{+12.4}{+18.2} \\
\cmark & greedy & \xmark & \xmark & \textbf{+11.1}\ci{+7.0}{+15.4} & +5.6\ci{+1.3}{+10.0} & \textbf{+13.6}\ci{+10.9}{+16.4} \\
\cmark & greedy & \cmark & \xmark & \textbf{+5.6}\ci{+3.8}{+7.6} & +0.2\ci{$-$2.0}{+2.3} & \textbf{+13.6}\ci{+10.9}{+16.4} \\
\xmark & greedy & \xmark & \cmark & \textbf{+10.1}\ci{+7.1}{+13.1} & +4.6\ci{+1.2}{+8.1} & \textbf{+8.8}\ci{+6.6}{+11.1} \\
\midrule
\multicolumn{7}{c}{\textit{Llama-3.2-3B}} \\
\midrule
\cmark & default & \xmark & \xmark & $-$2.0\ci{$-$5.5}{+1.5} & \textbf{$-$7.6}\ci{$-$10.9}{$-$4.3} & \textbf{+7.5}\ci{+5.5}{+9.6} \\
\cmark & default & \cmark & \xmark & +3.8\ci{+1.5}{+6.1} & $-$1.7\ci{$-$4.1}{+0.8} & \textbf{+7.5}\ci{+5.5}{+9.6} \\
\cmark & greedy & \xmark & \xmark & $-$3.0\ci{$-$6.1}{+0.2} & \textbf{$-$7.6}\ci{$-$10.6}{$-$4.6} & \textbf{+6.1}\ci{+4.3}{+8.1} \\
\cmark & greedy & \cmark & \xmark & +2.2\ci{+0.8}{+3.6} & \textbf{$-$2.3}\ci{$-$3.8}{$-$1.0} & \textbf{+6.1}\ci{+4.3}{+8.1} \\
\xmark & greedy & \xmark & \cmark & +0.2\ci{$-$2.2}{+2.5} & \textbf{$-$4.3}\ci{$-$7.0}{$-$1.8} & \textbf{+3.5}\ci{+2.0}{+5.1} \\
\midrule
\multicolumn{7}{c}{\textit{Qwen3.5-9B}} \\
\midrule
\cmark & default & \xmark & \xmark & \textbf{+19.6}\ci{+15.1}{+24.0} & \textbf{+19.6}\ci{+15.1}{+24.0} & \textbf{+31.8}\ci{+28.2}{+35.7} \\
\cmark & default & \cmark & \xmark & \textbf{+15.9}\ci{+13.1}{+18.9} & \textbf{+15.9}\ci{+13.1}{+18.9} & \textbf{+31.8}\ci{+28.2}{+35.7} \\
\cmark & greedy & \xmark & \xmark & \textbf{+19.6}\ci{+15.1}{+24.0} & \textbf{+19.6}\ci{+15.1}{+24.0} & \textbf{+31.8}\ci{+28.2}{+35.7} \\
\cmark & greedy & \cmark & \xmark & \textbf{+15.9}\ci{+13.1}{+18.9} & \textbf{+15.9}\ci{+13.1}{+18.9} & \textbf{+31.8}\ci{+28.2}{+35.7} \\
\xmark & greedy & \xmark & \cmark & \textbf{+22.4}\ci{+17.4}{+27.4} & \textbf{+22.4}\ci{+17.4}{+27.4} & \textbf{+27.2}\ci{+23.2}{+31.2} \\
\bottomrule
\end{tabular}
\hfill
\begin{tabular}[t]{ccccrrr}
\toprule
& & & & \multicolumn{3}{c}{$\Delta$ (percentage points)} \\
\cmidrule(lr){5-7}
\textsc{Egd} & Decoding & \textsc{Fix} & \textsc{Gui} & EM & EM\textsubscript{norm} & Sub \\
\midrule
\multicolumn{7}{c}{\textit{GPT-OSS-20B}} \\
\midrule
\cmark & default & \xmark & \xmark & $-$0.8\ci{$-$5.3}{+3.6} & $-$0.8\ci{$-$5.3}{+3.6} & \textbf{+1.7}\ci{+0.7}{+2.8} \\
\cmark & default & \cmark & \xmark & $-$0.3\ci{$-$4.3}{+3.6} & $-$0.3\ci{$-$4.3}{+3.6} & \textbf{+1.7}\ci{+0.7}{+2.8} \\
\cmark & greedy & \xmark & \xmark & $-$4.3\ci{$-$7.1}{$-$1.5} & $-$4.5\ci{$-$7.3}{$-$1.7} & \textbf{+2.0}\ci{+1.0}{+3.2} \\
\cmark & greedy & \cmark & \xmark & 0.0\ci{0.0}{0.0} & $-$0.2\ci{$-$0.5}{0.0} & \textbf{+2.0}\ci{+1.0}{+3.2} \\
\xmark & greedy & \xmark & \cmark & +2.3\ci{$-$0.2}{+4.8} & +2.2\ci{$-$0.3}{+4.6} & \textbf{+2.0}\ci{+1.0}{+3.2} \\
\midrule
\multicolumn{7}{c}{\textit{Olmo-3.1-32B-Instruct}} \\
\midrule
\cmark & default & \xmark & \xmark & +3.2\ci{$-$1.0}{+7.3} & +2.8\ci{$-$1.3}{+7.0} & \textbf{+4.6}\ci{+3.0}{+6.5} \\
\cmark & default & \cmark & \xmark & $-$0.2\ci{$-$2.8}{+2.5} & $-$0.5\ci{$-$3.2}{+2.2} & \textbf{+4.6}\ci{+3.0}{+6.5} \\
\cmark & greedy & \xmark & \xmark & +1.7\ci{$-$2.3}{+5.6} & +1.3\ci{$-$2.7}{+5.3} & \textbf{+4.6}\ci{+3.0}{+6.5} \\
\cmark & greedy & \cmark & \xmark & +0.3\ci{0.0}{+0.8} & 0.0\ci{$-$0.7}{+0.7} & \textbf{+4.6}\ci{+3.0}{+6.5} \\
\xmark & greedy & \xmark & \cmark & $-$1.2\ci{$-$2.7}{+0.3} & $-$1.5\ci{$-$3.2}{0.0} & \textbf{+4.0}\ci{+2.5}{+5.6} \\
\midrule
\multicolumn{7}{c}{\textit{Llama-3.3-70B}} \\
\midrule
\cmark & default & \xmark & \xmark & $-$3.0\ci{$-$6.3}{+0.3} & $-$3.3\ci{$-$6.6}{0.0} & \textbf{+5.6}\ci{+3.8}{+7.6} \\
\cmark & default & \cmark & \xmark & \textbf{+3.0}\ci{+1.7}{+4.5} & \textbf{+2.7}\ci{+1.3}{+4.1} & \textbf{+5.6}\ci{+3.8}{+7.6} \\
\cmark & greedy & \xmark & \xmark & $-$4.0\ci{$-$7.1}{$-$0.8} & $-$4.3\ci{$-$7.5}{$-$1.2} & \textbf{+5.8}\ci{+4.0}{+7.8} \\
\cmark & greedy & \cmark & \xmark & +1.2\ci{+0.3}{+2.2} & +0.8\ci{0.0}{+1.7} & \textbf{+5.8}\ci{+4.0}{+7.8} \\
\xmark & greedy & \xmark & \cmark & +1.2\ci{$-$0.5}{+2.8} & +0.8\ci{$-$0.8}{+2.5} & \textbf{+5.1}\ci{+3.5}{+7.0} \\
\bottomrule
\end{tabular}
\caption{Paired bootstrap comparison on LegalBench. $\Delta$: difference in percentage points between the configuration and plain decoding with the same decoding (no \textsc{Egd}{,} no \textsc{Gui}{,} same Decoding){,} measured on the same examples. Super- and subscripts: 95\% paired bootstrap confidence interval of the difference (1{,}000{,}000 resamples of the examples; for the average{,} the same examples are resampled for all models). Bold: significant at $p<0.05$ after Holm--Bonferroni correction over all 105 tests in the table. Columns as in Table~\ref{tab:legalbench_main}.}
\label{tab:legalbench_significance}

\end{table*}

\begin{table*}[t]
\centering
\footnotesize
\setlength{\tabcolsep}{3pt}
\begin{tabular}{l rrr rrr rrr}
\toprule
 & \multicolumn{3}{c}{SQuAD} & \multicolumn{6}{c}{LegalBench} \\
\cmidrule(lr){2-4}\cmidrule(lr){5-10}
Model & Reach. & EM\textsubscript{w/o} & EM\textsubscript{w/} & Reach. & EM\textsubscript{w/o} & EM\textsubscript{w/} & Q\textsubscript{plain} & Q\textsubscript{w/o} & Q\textsubscript{w/} \\
\midrule
Qwen2.5-0.5B & 23.4 & 11.2 & 24.1 & 83.9 & 68.8 & 63.3 & 53.6 & 81.9 & 58.9 \\
Llama-3.2-3B & 23.4 & 16.5 & 45.7 & 83.7 & 69.8 & 75.0 & 75.5 & 89.2 & 78.1 \\
Qwen3.5-9B & 23.4 & 17.4 & 58.4 & 83.9 & 65.3 & 61.7 & 38.8 & 76.0 & 58.0 \\
GPT-OSS-20B & 23.4 & 12.7 & 48.9 & 83.7 & 73.1 & 77.4 & 71.5 & 78.4 & 71.8 \\
Olmo-3.1-32B-Instruct & 23.4 & 18.3 & 62.1 & 83.9 & 72.1 & 70.8 & 60.4 & 79.8 & 61.0 \\
Llama-3.3-70B & 23.4 & 15.0 & 52.5 & 83.7 & 74.3 & 79.4 & 72.3 & 84.4 & 74.5 \\
\midrule
Average & 23.4 & 15.2 & 48.6 & 83.8 & 70.6 & 71.3 & 62.0 & 81.6 & 67.1 \\
\bottomrule
\end{tabular}
\caption{Why extractively guided decoding without the misalignment fix fails on SQuAD but not on LegalBench (greedy decoding). Reach.: share of examples whose gold answer can be produced at all without the fix, i.e.\ starts and ends on a token boundary of the tokenized context (each model's own tokenizer). EM\textsubscript{w/o}, EM\textsubscript{w/}: exact match of our method without and with the fix. Q\textsubscript{plain}, Q\textsubscript{w/o}, Q\textsubscript{w/}: share (\%) of the models' \emph{predicted} answers that occur in the document directly after an opening quotation mark or bracket, for unconstrained decoding and for our method without and with the fix.}
\label{tab:misalignment_evidence}
\end{table*}

\clearpage
\section{UniversalNER Detailed Results}\label{app:universalner-detailed-results}

\begin{table*}[t]
\centering
\scriptsize
\setlength{\tabcolsep}{4pt}
\begin{tabular}{ccccrrrrrr}
\toprule
\textsc{Egd} & Decoding & \textsc{Fix} & \textsc{Gui} & P & R & F1 & P\textsubscript{s} & F1\textsubscript{s} & Sub \\
\midrule
\multicolumn{10}{c}{\textit{Qwen2.5-0.5B}} \\
\midrule
\xmark & default & \xmark & \xmark & 23.2\ci{20.9}{25.5} & 27.1\ci{24.8}{29.6} & 25.0\ci{22.9}{27.2} & 3.0\ci{2.6}{3.4} & 5.3\ci{4.7}{6.1} & 5.5\ci{3.0}{8.4} \\
\xmark & greedy & \xmark & \xmark & \textbf{23.7}\ci{21.6}{25.9} & 30.7\ci{28.3}{33.1} & \textbf{26.8}\ci{24.7}{28.8} & 4.3\ci{3.7}{4.9} & 7.5\ci{6.6}{8.4} & 4.4\ci{2.7}{6.3} \\
\cmidrule(lr){1-10}
\cmark & default & \xmark & \xmark & 12.8\ci{11.6}{14.1} & 28.1\ci{25.8}{30.4} & 17.6\ci{16.1}{19.1} & 6.3\ci{5.7}{6.9} & 10.3\ci{9.4}{11.2} & 86.2\ci{82.4}{89.7} \\
\cmark & default & \cmark & \xmark & 7.9\ci{7.2}{8.7} & 35.1\ci{32.7}{37.5} & 13.0\ci{11.9}{14.1} & 7.9\ci{7.2}{8.7} & 12.9\ci{11.8}{14.1} & \textbf{99.8}\ci{99.7}{99.9} \\
\cmark & greedy & \xmark & \xmark & 12.6\ci{11.4}{13.9} & 30.6\ci{28.2}{33.0} & 17.9\ci{16.4}{19.4} & 7.3\ci{6.6}{8.0} & 11.8\ci{10.8}{12.9} & 82.1\ci{80.3}{83.8} \\
\cmark & greedy & \cmark & \xmark & 8.7\ci{7.9}{9.5} & \textbf{37.6}\ci{35.2}{40.1} & 14.1\ci{12.9}{15.3} & 8.6\ci{7.9}{9.4} & 14.0\ci{12.9}{15.2} & \textbf{99.8}\ci{99.7}{99.9} \\
\cmidrule(lr){1-10}
\xmark & greedy & \xmark & \cmark & 18.0\ci{16.2}{19.9} & 23.5\ci{21.3}{25.8} & 20.4\ci{18.5}{22.3} & \textbf{11.4}\ci{10.2}{12.6} & \textbf{15.3}\ci{13.9}{16.8} & 66.9\ci{64.9}{68.9} \\
\midrule
\multicolumn{10}{c}{\textit{Llama-3.2-3B}} \\
\midrule
\xmark & default & \xmark & \xmark & 50.8\ci{47.3}{54.4} & 36.5\ci{34.0}{39.1} & 42.5\ci{39.9}{45.1} & 21.1\ci{19.3}{22.8} & 26.7\ci{24.8}{28.7} & 34.3\ci{25.3}{42.2} \\
\xmark & greedy & \xmark & \xmark & \textbf{55.7}\ci{52.3}{59.0} & \textbf{39.5}\ci{36.9}{42.1} & \textbf{46.2}\ci{43.5}{48.7} & 22.4\ci{20.6}{24.2} & \textbf{28.6}\ci{26.6}{30.6} & 34.6\ci{13.6}{61.4} \\
\cmidrule(lr){1-10}
\cmark & default & \xmark & \xmark & 25.5\ci{23.1}{28.0} & 31.6\ci{28.9}{34.3} & 28.2\ci{25.8}{30.6} & 21.5\ci{19.4}{23.6} & 25.5\ci{23.3}{27.8} & 95.7\ci{92.4}{97.2} \\
\cmark & default & \cmark & \xmark & 29.7\ci{27.1}{32.4} & 35.3\ci{32.7}{38.0} & 32.3\ci{29.9}{34.7} & \textbf{22.5}\ci{20.5}{24.6} & 27.5\ci{25.4}{29.7} & 92.1\ci{84.1}{96.0} \\
\cmark & greedy & \xmark & \xmark & 25.2\ci{22.9}{27.7} & 32.3\ci{29.7}{34.8} & 28.3\ci{26.0}{30.6} & 22.0\ci{20.0}{24.2} & 26.2\ci{24.1}{28.3} & \textbf{98.7}\ci{98.1}{99.0} \\
\cmark & greedy & \cmark & \xmark & 31.4\ci{28.7}{34.2} & 33.7\ci{31.1}{36.4} & 32.5\ci{30.0}{35.0} & 22.0\ci{20.0}{24.0} & 26.6\ci{24.5}{28.8} & 78.2\ci{60.3}{94.7} \\
\cmidrule(lr){1-10}
\xmark & greedy & \xmark & \cmark & 25.0\ci{0.0}{100.0} & 0.1\ci{0.0}{0.2} & 0.1\ci{0.0}{0.3} & 6.7\ci{0.0}{25.0} & 0.1\ci{0.0}{0.3} & 26.7\ci{0.0}{62.5} \\
\midrule
\multicolumn{10}{c}{\textit{Qwen3.5-9B}} \\
\midrule
\xmark & default & \xmark & \xmark & \textbf{37.4}\ci{35.1}{39.7} & 77.0\ci{74.8}{79.2} & \textbf{50.3}\ci{48.0}{52.6} & 32.8\ci{30.7}{34.8} & 46.0\ci{43.7}{48.2} & 87.5\ci{85.9}{89.0} \\
\xmark & greedy & \xmark & \xmark & \textbf{37.4}\ci{35.1}{39.7} & 77.0\ci{74.8}{79.2} & \textbf{50.3}\ci{48.0}{52.6} & 32.8\ci{30.7}{34.8} & 46.0\ci{43.7}{48.2} & 87.5\ci{85.9}{89.0} \\
\cmidrule(lr){1-10}
\cmark & default & \xmark & \xmark & 36.7\ci{34.5}{38.9} & 75.1\ci{72.8}{77.4} & 49.3\ci{47.0}{51.5} & 33.3\ci{31.3}{35.3} & 46.2\ci{43.9}{48.3} & 93.3\ci{84.4}{99.2} \\
\cmark & default & \cmark & \xmark & 34.9\ci{32.8}{37.1} & \textbf{79.0}\ci{76.9}{81.1} & 48.5\ci{46.1}{50.7} & \textbf{33.7}\ci{31.6}{35.9} & \textbf{47.3}\ci{45.0}{49.5} & \textbf{97.8}\ci{96.4}{98.6} \\
\cmark & greedy & \xmark & \xmark & 36.7\ci{34.5}{38.9} & 75.1\ci{72.8}{77.4} & 49.3\ci{47.0}{51.5} & 33.3\ci{31.3}{35.3} & 46.2\ci{43.9}{48.3} & 93.3\ci{84.4}{99.2} \\
\cmark & greedy & \cmark & \xmark & 34.9\ci{32.8}{37.1} & \textbf{79.0}\ci{76.9}{81.1} & 48.5\ci{46.1}{50.7} & \textbf{33.7}\ci{31.6}{35.9} & \textbf{47.3}\ci{45.0}{49.5} & \textbf{97.8}\ci{96.4}{98.6} \\
\cmidrule(lr){1-10}
\xmark & greedy & \xmark & \cmark & 35.3\ci{32.4}{38.3} & 33.7\ci{30.7}{36.6} & 34.5\ci{31.8}{37.0} & 19.9\ci{18.1}{21.6} & 25.0\ci{22.9}{27.0} & 49.0\ci{24.9}{78.0} \\
\bottomrule
\end{tabular}
\caption{UniversalNER results per model (2{,}000 sentences each). Columns as in Table~\ref{tab:universalner_main}. P, R, F1: entity-level micro precision, recall and F1 (seqeval). P\textsubscript{s}, F1\textsubscript{s}: as P and F1, but every distinct predicted entity that cannot be placed in the sentence (its text is not a substring, or it is empty) counts as a false positive; standard scoring silently drops such entities. Sub: share of predicted entities whose text is a substring of the sentence (an empty entity name does not count). Super- and subscripts: 95\% bootstrap confidence interval (10{,}000 resamples of the sentences). Best value per model and column in bold. Qwen3.5-9B ships no generation config, so its default decoding is greedy and the \textit{default} and \textit{greedy} rows are identical.}
\label{tab:universalner_per_model}
\end{table*}

\begin{table}[t]
\centering
\small
\setlength{\tabcolsep}{3pt}
\begin{tabular}{ccccrrr}
\toprule
\textsc{Egd} & Decoding & \textsc{Fix} & \textsc{Gui} & F1 & F1\textsubscript{s} & Sub \\
\midrule
\xmark & default & \xmark & \xmark & 52.6\ci{51.1}{54.0} & 42.3\ci{40.9}{43.7} & 58.4\ci{54.7}{63.2} \\
\xmark & greedy & \xmark & \xmark & \textbf{53.7}\ci{52.2}{55.3} & 43.6\ci{42.1}{45.0} & 56.8\ci{52.4}{63.1} \\
\midrule
\cmark & default & \xmark & \xmark & 48.0\ci{46.6}{49.4} & 44.0\ci{42.6}{45.4} & 93.7\ci{91.1}{95.5} \\
\cmark & default & \cmark & \xmark & 48.6\ci{47.2}{50.0} & 46.2\ci{44.8}{47.6} & 92.8\ci{88.6}{96.8} \\
\cmark & greedy & \xmark & \xmark & 48.0\ci{46.6}{49.5} & 44.4\ci{43.0}{45.9} & \textbf{94.6}\ci{92.9}{95.7} \\
\cmark & greedy & \cmark & \xmark & 49.0\ci{47.5}{50.4} & \textbf{46.5}\ci{45.0}{47.9} & 89.7\ci{84.7}{94.8} \\
\midrule
\xmark & greedy & \xmark & \cmark & 41.9\ci{40.6}{43.1} & 37.8\ci{36.6}{39.0} & 67.1\ci{60.7}{75.9} \\
\bottomrule
\end{tabular}
\caption{UniversalNER results averaged over 6 models (macro average of per-model scores over 2{,}000 sentences in 12 languages). Super- and subscripts: 95\% bootstrap confidence interval (10{,}000 resamples of the sentences); the same sentences are resampled for all models. \textsc{Egd}: extractively guided decoding; Decoding: \textit{default} uses the model's own generation configuration (sampling for all models except Qwen3.5-9B, which ships none and decodes greedily), \textit{greedy} disables sampling; \textsc{Fix}: tokenization misalignment fix; \textsc{Gui}: constrained decoding baseline with the \texttt{guidance} library (always greedy). F1: entity-level micro F1 (seqeval). F1\textsubscript{s}: F1 in which every distinct predicted entity that cannot be placed in the sentence (its text is not a substring, or it is empty) counts as a false positive; standard scoring silently drops such entities. Sub: share of predicted entities whose text is a substring of the sentence (an empty entity name does not count). Best value per column in bold.}
\label{tab:universalner_main}
\end{table}
This section provides detailed results of the UniversalNER experiment. The Table~\ref{tab:universalner_main} shows results for each configuration averaged over models. Tables~\ref{tab:universalner_per_model} and~\ref{tab:universalner_per_model_cont} list the results of each model, with precision, recall and F1 and their strict variants, which count every distinct predicted entity that cannot be placed in the sentence as a false positive. All metrics are computed at the corpus level, so the bootstrap resamples the sentences and recomputes the metrics from the resampled counts. As on SQuAD, the \textit{default} and \textit{greedy} rows of Qwen3.5-9B are identical because the model default is greedy decoding.

Table~\ref{tab:universalner_significance} shows the paired bootstrap comparison, computed in the same way as for SQuAD (Appendix~\ref{app:squad-detailed-results}): each row compares a method with plain decoding that uses the same decoding setting, and differences that remain significant after the Holm--Bonferroni correction over all 210 tests are in bold.

Table~\ref{tab:universalner_languages} reports F1 and F1\textsubscript{s} per language with greedy decoding, averaged over the models, together with the paired differences between our method and plain decoding. Here the bootstrap resamples the sentences within each language, and the Holm--Bonferroni correction covers the 24 per-language tests.

\paragraph{Inflection.}\label{app:universalner-inflection}
To test whether inflection explains the per-language differences, we classify the entities of unconstrained greedy decoding that are not substrings of the sentence (distinct entities per sentence; average over models). An entity is \emph{another form of a gold entity} if it has as many words as a gold entity of the sentence and each of its words, or its lemma, equals the lemma of the corresponding gold word. Lemmas come from Stanza \citep{qi-etal-2020-stanza}; the sentence is lemmatized in context on its gold tokens, the entity on its own. Stanza has no model for Tagalog and Cebuano, where we compare the words themselves. In the four Slavic languages (Croatian, Serbian, Russian, Slovak), 37.9\% of the non-empty predicted entities are not substrings of the sentence. These non-substring entities split as follows: 28.7\% are another form of a gold entity (Croatian 33.3\%, Serbian 37.6\%, Russian 32.6\%, Slovak 11.6\%), e.g., \textit{Vladimir Popović} for \textit{Vladimira Popovića}; 6.0\% differ from the sentence only in case; 12.8\% are another form of words of the sentence outside gold entities; the remaining 52.4\% match no part of the sentence even after lemmatization, e.g., names that the sentence does not mention. In the other eight languages, only 0.4\% of the non-substring entities are another form of a gold entity. Finally, we check what our method outputs in these cases. We take the Slavic entities of unconstrained greedy decoding that are another form of a gold entity, and the output of our method with greedy decoding and the fix for the same model and sentence. For 64.9\% of these entities, this output contains the gold entity in the form used in the sentence.

\paragraph{Danish, Tagalog and Cebuano.}\label{app:universalner-header}
These are the only languages where both F1 and F1\textsubscript{s} decrease with our method. Table~\ref{tab:universalner_header} shows that the decreases come from the two smallest models, Qwen2.5-0.5B and Llama-3.2-3B, although the F1 of Qwen2.5-0.5B drops on the other languages as well. Their outputs often start with the header line \texttt{type,entity}, which the prompt forbids (Qwen2.5-0.5B writes it after a Markdown code fence). We count an output as having the header if its first line, after an optional code fence, starts with \texttt{type,}. Only lines labelled PER, ORG or LOC are evaluated, so without the constraint the header is ignored. With our method, the comma after \texttt{type} starts a constrained span: the model has to copy text from the sentence instead of \texttt{entity}, and then often keeps a wrong label on the following lines, e.g., \texttt{type,Herod} instead of \texttt{PER,Herod}. These entities are therefore omitted from the evaluation because of the wrong format.

\begin{table*}[t]
\centering
\scriptsize
\setlength{\tabcolsep}{3pt}
\begin{tabular}{lrrrrrrrrrrrrrrrr}
\toprule
 & \multicolumn{4}{c}{Header, plain (\%)} & \multicolumn{4}{c}{Header + wrong labels, ours (\%)} & \multicolumn{4}{c}{$\Delta$ F1} & \multicolumn{4}{c}{$\Delta$ F1\textsubscript{s}} \\
\cmidrule(lr){2-5}\cmidrule(lr){6-9}\cmidrule(lr){10-13}\cmidrule(lr){14-17}
Model & Da & Tl & Ceb & Oth. & Da & Tl & Ceb & Oth. & Da & Tl & Ceb & Oth. & Da & Tl & Ceb & Oth. \\
\midrule
Qwen2.5-0.5B & 13.5 & 41.4 & 0.0 & 16.2 & 2.7 & 10.3 & 0.0 & 2.7 & $-$24.2 & $-$11.5 & $-$10.2 & $-$12.3 & +3.5 & $-$3.4 & +1.9 & +6.7 \\
Llama-3.2-3B & 78.4 & 34.5 & 68.0 & 30.9 & 41.9 & 20.7 & 48.0 & 15.5 & $-$40.6 & $-$41.9 & $-$41.7 & $-$12.5 & $-$21.9 & $-$18.7 & $-$34.5 & $-$1.1 \\
Qwen3.5-9B & 0.0 & 0.0 & 0.0 & 0.0 & 0.0 & 0.0 & 0.0 & 0.0 & +0.2 & +0.4 & $-$3.3 & $-$2.0 & +1.1 & +0.4 & $-$1.6 & +1.4 \\
GPT-OSS-20B & 0.0 & 0.0 & 0.0 & 0.0 & 0.0 & 0.0 & 0.0 & 0.0 & $-$0.8 & 0.0 & 0.0 & +0.1 & 0.0 & 0.0 & 0.0 & +2.6 \\
Olmo-3.1-32B-Instruct & 0.0 & 0.0 & 0.0 & 0.0 & 0.0 & 0.0 & 0.0 & 0.0 & $-$0.4 & 0.0 & 0.0 & +0.2 & +0.9 & 0.0 & 0.0 & +4.8 \\
Llama-3.3-70B & 0.0 & 0.0 & 0.0 & 0.0 & 0.0 & 0.0 & 0.0 & 0.0 & $-$1.8 & 0.0 & 0.0 & $-$0.6 & $-$0.3 & +0.6 & 0.0 & +4.7 \\
\bottomrule
\end{tabular}
\caption{UniversalNER, greedy decoding: the header-line artifact per model for Danish (Da), Tagalog (Tl), Cebuano (Ceb) and the other nine languages pooled (Oth.). \textit{Header, plain}: share of unconstrained outputs that start with the header line \texttt{type,entity}, which the prompt forbids (possibly after a Markdown code fence). \textit{Header + wrong labels, ours}: share of outputs of our method (with the fix) that start with the header and in which later lines carry a label other than PER, ORG or LOC, e.g., \texttt{type,Herod} instead of \texttt{PER,Herod}; the evaluation reads entities only from lines labelled PER, ORG or LOC, so these entities count as missed. The same share for unconstrained outputs is at most 0.2\% (maximum over the models and the four language groups). $\Delta$: our method (with the fix) minus plain decoding (point estimates). Gold entities: Da 55, Tl 9, Ceb 8, Oth. 1{,}844.}
\label{tab:universalner_header}
\end{table*}

\begin{table*}[t]
\centering
\scriptsize
\setlength{\tabcolsep}{4pt}
\begin{tabular}{ccccrrrrrr}
\toprule
\textsc{Egd} & Decoding & \textsc{Fix} & \textsc{Gui} & P & R & F1 & P\textsubscript{s} & F1\textsubscript{s} & Sub \\
\midrule
\multicolumn{10}{c}{\textit{GPT-OSS-20B}} \\
\midrule
\xmark & default & \xmark & \xmark & \textbf{75.5}\ci{73.1}{77.8} & 75.8\ci{73.5}{78.0} & 75.6\ci{73.5}{77.6} & 67.7\ci{65.3}{70.0} & 71.5\ci{69.3}{73.6} & 89.6\ci{87.9}{91.1} \\
\xmark & greedy & \xmark & \xmark & 75.0\ci{72.2}{77.5} & 78.9\ci{76.7}{81.0} & 76.9\ci{74.7}{78.9} & 70.3\ci{67.6}{72.8} & 74.3\ci{72.1}{76.4} & 93.7\ci{92.4}{95.0} \\
\cmidrule(lr){1-10}
\cmark & default & \xmark & \xmark & 72.6\ci{69.8}{75.2} & 79.6\ci{77.5}{81.7} & 76.0\ci{73.8}{78.1} & 70.8\ci{68.1}{73.5} & 75.0\ci{72.8}{77.1} & 99.0\ci{98.3}{99.4} \\
\cmark & default & \cmark & \xmark & 73.3\ci{70.7}{75.7} & 81.4\ci{79.3}{83.4} & \textbf{77.1}\ci{75.0}{79.2} & \textbf{72.9}\ci{70.4}{75.4} & \textbf{76.9}\ci{74.8}{78.9} & 99.5\ci{99.1}{99.9} \\
\cmark & greedy & \xmark & \xmark & 71.6\ci{68.8}{74.2} & 78.9\ci{76.6}{81.1} & 75.1\ci{72.8}{77.2} & 70.3\ci{67.6}{72.9} & 74.4\ci{72.1}{76.5} & \textbf{99.8}\ci{99.6}{99.9} \\
\cmark & greedy & \cmark & \xmark & 72.7\ci{69.8}{75.3} & \textbf{81.7}\ci{79.5}{83.8} & 76.9\ci{74.6}{79.1} & 72.5\ci{69.6}{75.2} & 76.8\ci{74.5}{79.0} & \textbf{99.8}\ci{99.6}{100.0} \\
\cmidrule(lr){1-10}
\xmark & greedy & \xmark & \cmark & 74.1\ci{71.5}{76.6} & 78.5\ci{76.3}{80.8} & 76.3\ci{74.1}{78.4} & 72.7\ci{70.0}{75.2} & 75.5\ci{73.3}{77.6} & 98.1\ci{97.5}{98.7} \\
\midrule
\multicolumn{10}{c}{\textit{Olmo-3.1-32B-Instruct}} \\
\midrule
\xmark & default & \xmark & \xmark & \textbf{50.3}\ci{47.8}{52.9} & 60.8\ci{58.1}{63.4} & 55.0\ci{52.7}{57.3} & 42.5\ci{40.1}{44.8} & 50.0\ci{47.7}{52.3} & 84.1\ci{82.4}{85.8} \\
\xmark & greedy & \xmark & \xmark & 49.9\ci{47.4}{52.3} & 61.2\ci{58.6}{63.8} & 54.9\ci{52.7}{57.2} & 42.4\ci{40.1}{44.7} & 50.1\ci{47.9}{52.3} & 84.9\ci{83.2}{86.5} \\
\cmidrule(lr){1-10}
\cmark & default & \xmark & \xmark & 44.3\ci{41.8}{46.8} & 62.7\ci{60.2}{65.2} & 51.9\ci{49.7}{54.2} & 41.9\ci{39.6}{44.3} & 50.3\ci{48.0}{52.5} & 96.6\ci{94.6}{97.9} \\
\cmark & default & \cmark & \xmark & 46.3\ci{43.9}{48.7} & 65.2\ci{62.6}{67.8} & 54.2\ci{51.9}{56.5} & 45.8\ci{43.4}{48.2} & 53.8\ci{51.5}{56.1} & \textbf{98.9}\ci{98.4}{99.3} \\
\cmark & greedy & \xmark & \xmark & 44.5\ci{42.1}{46.9} & 64.3\ci{61.8}{66.8} & 52.6\ci{50.4}{54.8} & 42.4\ci{40.1}{44.8} & 51.1\ci{48.9}{53.3} & 98.4\ci{97.1}{99.0} \\
\cmark & greedy & \cmark & \xmark & 46.8\ci{44.4}{49.1} & \textbf{66.9}\ci{64.5}{69.2} & 55.0\ci{52.9}{57.1} & 46.3\ci{44.0}{48.6} & \textbf{54.7}\ci{52.5}{56.8} & \textbf{98.9}\ci{98.5}{99.3} \\
\cmidrule(lr){1-10}
\xmark & greedy & \xmark & \cmark & \textbf{50.3}\ci{47.8}{52.8} & 61.2\ci{58.5}{64.0} & \textbf{55.2}\ci{52.9}{57.6} & \textbf{48.7}\ci{46.3}{51.2} & 54.2\ci{51.9}{56.6} & 96.9\ci{96.1}{97.5} \\
\midrule
\multicolumn{10}{c}{\textit{Llama-3.3-70B}} \\
\midrule
\xmark & default & \xmark & \xmark & 59.8\ci{57.2}{62.4} & 75.6\ci{73.2}{77.9} & 66.8\ci{64.6}{68.9} & 42.1\ci{39.8}{44.4} & 54.1\ci{51.8}{56.3} & 49.8\ci{31.1}{71.0} \\
\xmark & greedy & \xmark & \xmark & \textbf{60.5}\ci{57.8}{63.2} & 76.0\ci{73.6}{78.4} & \textbf{67.4}\ci{65.2}{69.5} & 43.1\ci{40.7}{45.5} & 55.0\ci{52.7}{57.3} & 35.5\ci{22.4}{66.1} \\
\cmidrule(lr){1-10}
\cmark & default & \xmark & \xmark & 56.9\ci{54.3}{59.5} & 76.3\ci{74.0}{78.5} & 65.2\ci{63.0}{67.4} & 45.4\ci{43.0}{47.8} & 56.9\ci{54.6}{59.1} & 91.4\ci{80.4}{96.9} \\
\cmark & default & \cmark & \xmark & 56.6\ci{54.0}{59.3} & \textbf{80.4}\ci{78.3}{82.4} & 66.4\ci{64.2}{68.7} & 46.4\ci{44.0}{48.9} & 58.8\ci{56.6}{61.2} & 68.9\ci{44.8}{91.8} \\
\cmark & greedy & \xmark & \xmark & 56.7\ci{54.2}{59.3} & 76.1\ci{73.8}{78.4} & 65.0\ci{62.8}{67.2} & 45.6\ci{43.2}{48.0} & 57.0\ci{54.8}{59.3} & \textbf{95.1}\ci{92.0}{96.8} \\
\cmark & greedy & \cmark & \xmark & 57.0\ci{54.5}{59.6} & \textbf{80.4}\ci{78.4}{82.5} & 66.7\ci{64.5}{69.0} & \textbf{47.2}\ci{44.7}{49.7} & \textbf{59.5}\ci{57.2}{61.7} & 63.5\ci{39.5}{89.6} \\
\cmidrule(lr){1-10}
\xmark & greedy & \xmark & \cmark & 57.6\ci{55.0}{60.2} & 74.3\ci{71.7}{76.7} & 64.9\ci{62.6}{67.0} & 45.9\ci{43.5}{48.3} & 56.7\ci{54.4}{59.0} & 65.3\ci{51.3}{80.8} \\
\bottomrule
\end{tabular}
\caption{UniversalNER results per model, continued from Table~\ref{tab:universalner_per_model}.}
\label{tab:universalner_per_model_cont}
\end{table*}

\begin{table*}[t]
\centering
\scriptsize
\setlength{\tabcolsep}{4pt}
\begin{tabular}{ccccrrrrrr}
\toprule
& & & & \multicolumn{6}{c}{$\Delta$ (percentage points)} \\
\cmidrule(lr){5-10}
\textsc{Egd} & Decoding & \textsc{Fix} & \textsc{Gui} & P & R & F1 & P\textsubscript{s} & F1\textsubscript{s} & Sub \\
\midrule
\multicolumn{10}{c}{\textit{Average}} \\
\midrule
\cmark & default & \xmark & \xmark & \textbf{$-$8.0}\ci{$-$9.0}{$-$7.1} & +0.1\ci{$-$0.9}{+1.1} & \textbf{$-$4.5}\ci{$-$5.4}{$-$3.6} & \textbf{+1.7}\ci{+1.0}{+2.4} & \textbf{+1.8}\ci{+1.0}{+2.5} & \textbf{+35.3}\ci{+29.6}{+39.4} \\
\cmark & default & \cmark & \xmark & \textbf{$-$8.0}\ci{$-$9.0}{$-$7.1} & \textbf{+3.9}\ci{+2.9}{+5.0} & \textbf{$-$4.0}\ci{$-$4.9}{$-$3.1} & \textbf{+3.4}\ci{+2.7}{+4.1} & \textbf{+4.0}\ci{+3.2}{+4.7} & \textbf{+34.4}\ci{+27.5}{+39.9} \\
\cmark & greedy & \xmark & \xmark & \textbf{$-$9.1}\ci{$-$10.0}{$-$8.3} & $-$1.0\ci{$-$1.9}{$-$0.1} & \textbf{$-$5.7}\ci{$-$6.5}{$-$4.9} & +1.0\ci{+0.4}{+1.6} & +0.9\ci{+0.2}{+1.6} & \textbf{+37.8}\ci{+31.2}{+42.2} \\
\cmark & greedy & \cmark & \xmark & \textbf{$-$8.5}\ci{$-$9.3}{$-$7.7} & \textbf{+2.7}\ci{+1.8}{+3.6} & \textbf{$-$4.8}\ci{$-$5.6}{$-$4.0} & \textbf{+2.5}\ci{+2.0}{+3.1} & \textbf{+2.9}\ci{+2.3}{+3.6} & \textbf{+32.9}\ci{+27.3}{+37.5} \\
\xmark & greedy & \xmark & \cmark & $-$7.0\ci{$-$11.9}{+5.8} & \textbf{$-$15.3}\ci{$-$16.3}{$-$14.3} & \textbf{$-$11.9}\ci{$-$12.8}{$-$11.0} & $-$1.7\ci{$-$3.3}{+1.6} & \textbf{$-$5.8}\ci{$-$6.5}{$-$5.0} & +10.4\ci{+1.5}{+20.0} \\
\midrule
\multicolumn{10}{c}{\textit{Qwen2.5-0.5B}} \\
\midrule
\cmark & default & \xmark & \xmark & \textbf{$-$10.4}\ci{$-$12.5}{$-$8.3} & +0.9\ci{$-$1.7}{+3.5} & \textbf{$-$7.4}\ci{$-$9.5}{$-$5.4} & \textbf{+3.3}\ci{+2.7}{+3.9} & \textbf{+4.9}\ci{+3.9}{+5.9} & \textbf{+80.8}\ci{+75.9}{+85.1} \\
\cmark & default & \cmark & \xmark & \textbf{$-$15.2}\ci{$-$17.4}{$-$13.2} & \textbf{+8.0}\ci{+5.2}{+10.8} & \textbf{$-$12.0}\ci{$-$14.1}{$-$10.0} & \textbf{+5.0}\ci{+4.2}{+5.7} & \textbf{+7.6}\ci{+6.5}{+8.7} & \textbf{+94.4}\ci{+91.4}{+96.8} \\
\cmark & greedy & \xmark & \xmark & \textbf{$-$11.1}\ci{$-$12.7}{$-$9.6} & $-$0.1\ci{$-$1.9}{+1.7} & \textbf{$-$8.9}\ci{$-$10.4}{$-$7.4} & \textbf{+3.1}\ci{+2.4}{+3.7} & \textbf{+4.3}\ci{+3.4}{+5.3} & \textbf{+77.8}\ci{+75.2}{+80.1} \\
\cmark & greedy & \cmark & \xmark & \textbf{$-$15.1}\ci{$-$16.9}{$-$13.3} & \textbf{+6.9}\ci{+4.7}{+9.2} & \textbf{$-$12.7}\ci{$-$14.4}{$-$11.0} & \textbf{+4.4}\ci{+3.6}{+5.1} & \textbf{+6.6}\ci{+5.4}{+7.7} & \textbf{+95.5}\ci{+93.5}{+97.1} \\
\xmark & greedy & \xmark & \cmark & \textbf{$-$5.8}\ci{$-$7.8}{$-$3.7} & \textbf{$-$7.2}\ci{$-$9.7}{$-$4.7} & \textbf{$-$6.4}\ci{$-$8.6}{$-$4.3} & \textbf{+7.1}\ci{+6.0}{+8.2} & \textbf{+7.8}\ci{+6.4}{+9.3} & \textbf{+62.5}\ci{+59.9}{+65.0} \\
\midrule
\multicolumn{10}{c}{\textit{Llama-3.2-3B}} \\
\midrule
\cmark & default & \xmark & \xmark & \textbf{$-$25.3}\ci{$-$28.8}{$-$21.8} & $-$5.0\ci{$-$8.4}{$-$1.5} & \textbf{$-$14.3}\ci{$-$17.4}{$-$11.1} & +0.4\ci{$-$1.6}{+2.4} & $-$1.2\ci{$-$3.6}{+1.3} & \textbf{+61.4}\ci{+52.4}{+70.6} \\
\cmark & default & \cmark & \xmark & \textbf{$-$21.1}\ci{$-$24.7}{$-$17.5} & $-$1.2\ci{$-$4.4}{+2.0} & \textbf{$-$10.2}\ci{$-$13.3}{$-$7.2} & +1.5\ci{$-$0.5}{+3.4} & +0.8\ci{$-$1.5}{+3.1} & \textbf{+57.8}\ci{+45.6}{+68.1} \\
\cmark & greedy & \xmark & \xmark & \textbf{$-$30.5}\ci{$-$33.7}{$-$27.3} & \textbf{$-$7.2}\ci{$-$10.1}{$-$4.3} & \textbf{$-$17.9}\ci{$-$20.5}{$-$15.3} & $-$0.3\ci{$-$2.1}{+1.4} & $-$2.4\ci{$-$4.4}{$-$0.3} & \textbf{+64.1}\ci{+37.9}{+84.9} \\
\cmark & greedy & \cmark & \xmark & \textbf{$-$24.3}\ci{$-$27.5}{$-$21.2} & \textbf{$-$5.7}\ci{$-$8.5}{$-$3.0} & \textbf{$-$13.7}\ci{$-$16.3}{$-$11.1} & $-$0.4\ci{$-$2.0}{+1.2} & $-$1.9\ci{$-$3.9}{0.0} & +43.6\ci{+16.1}{+68.5} \\
\xmark & greedy & \xmark & \cmark & $-$30.7\ci{$-$58.3}{+45.3} & \textbf{$-$39.4}\ci{$-$42.0}{$-$36.8} & \textbf{$-$46.1}\ci{$-$48.7}{$-$43.5} & $-$15.7\ci{$-$23.7}{+3.7} & \textbf{$-$28.5}\ci{$-$30.5}{$-$26.4} & $-$8.0\ci{$-$44.8}{+34.0} \\
\midrule
\multicolumn{10}{c}{\textit{Qwen3.5-9B}} \\
\midrule
\cmark & default & \xmark & \xmark & $-$0.7\ci{$-$1.8}{+0.4} & $-$1.9\ci{$-$3.7}{$-$0.2} & $-$1.0\ci{$-$2.3}{+0.2} & +0.5\ci{$-$0.4}{+1.5} & +0.2\ci{$-$1.0}{+1.4} & +5.8\ci{$-$3.1}{+12.3} \\
\cmark & default & \cmark & \xmark & \textbf{$-$2.5}\ci{$-$3.2}{$-$1.8} & \textbf{+2.0}\ci{+1.2}{+3.0} & \textbf{$-$1.9}\ci{$-$2.7}{$-$1.1} & \textbf{+1.0}\ci{+0.4}{+1.5} & \textbf{+1.3}\ci{+0.7}{+2.0} & \textbf{+10.3}\ci{+8.5}{+11.9} \\
\cmark & greedy & \xmark & \xmark & $-$0.7\ci{$-$1.8}{+0.4} & $-$1.9\ci{$-$3.7}{$-$0.2} & $-$1.0\ci{$-$2.3}{+0.2} & +0.5\ci{$-$0.4}{+1.5} & +0.2\ci{$-$1.0}{+1.4} & +5.8\ci{$-$3.1}{+12.3} \\
\cmark & greedy & \cmark & \xmark & \textbf{$-$2.5}\ci{$-$3.2}{$-$1.8} & \textbf{+2.0}\ci{+1.2}{+3.0} & \textbf{$-$1.9}\ci{$-$2.7}{$-$1.1} & \textbf{+1.0}\ci{+0.4}{+1.5} & \textbf{+1.3}\ci{+0.7}{+2.0} & \textbf{+10.3}\ci{+8.5}{+11.9} \\
\xmark & greedy & \xmark & \cmark & $-$2.1\ci{$-$4.9}{+0.8} & \textbf{$-$43.3}\ci{$-$46.5}{$-$40.1} & \textbf{$-$15.9}\ci{$-$18.8}{$-$13.0} & \textbf{$-$12.9}\ci{$-$14.8}{$-$11.1} & \textbf{$-$21.0}\ci{$-$23.4}{$-$18.6} & \textbf{$-$38.5}\ci{$-$62.3}{$-$9.1} \\
\midrule
\multicolumn{10}{c}{\textit{GPT-OSS-20B}} \\
\midrule
\cmark & default & \xmark & \xmark & $-$2.9\ci{$-$5.3}{$-$0.6} & \textbf{+3.9}\ci{+1.8}{+5.9} & +0.3\ci{$-$1.6}{+2.2} & +3.2\ci{+0.6}{+5.6} & +3.5\ci{+1.4}{+5.5} & \textbf{+9.5}\ci{+7.8}{+11.1} \\
\cmark & default & \cmark & \xmark & $-$2.2\ci{$-$4.4}{0.0} & \textbf{+5.6}\ci{+3.5}{+7.7} & +1.5\ci{$-$0.4}{+3.4} & \textbf{+5.2}\ci{+2.8}{+7.6} & \textbf{+5.4}\ci{+3.3}{+7.5} & \textbf{+10.0}\ci{+8.3}{+11.6} \\
\cmark & greedy & \xmark & \xmark & \textbf{$-$3.3}\ci{$-$5.0}{$-$1.7} & 0.0\ci{$-$1.6}{+1.6} & $-$1.8\ci{$-$3.2}{$-$0.4} & +0.1\ci{$-$1.6}{+1.7} & 0.0\ci{$-$1.5}{+1.5} & \textbf{+6.0}\ci{+4.8}{+7.3} \\
\cmark & greedy & \cmark & \xmark & \textbf{$-$2.3}\ci{$-$3.6}{$-$1.2} & \textbf{+2.8}\ci{+1.8}{+3.9} & 0.0\ci{$-$1.0}{+1.0} & \textbf{+2.2}\ci{+1.0}{+3.3} & \textbf{+2.5}\ci{+1.4}{+3.6} & \textbf{+6.1}\ci{+4.8}{+7.4} \\
\xmark & greedy & \xmark & \cmark & $-$0.8\ci{$-$2.3}{+0.6} & $-$0.3\ci{$-$1.7}{+1.0} & $-$0.6\ci{$-$1.8}{+0.6} & +2.4\ci{+1.0}{+3.9} & +1.2\ci{0.0}{+2.4} & \textbf{+4.4}\ci{+3.2}{+5.6} \\
\midrule
\multicolumn{10}{c}{\textit{Olmo-3.1-32B-Instruct}} \\
\midrule
\cmark & default & \xmark & \xmark & \textbf{$-$6.0}\ci{$-$8.0}{$-$4.0} & +1.9\ci{$-$0.2}{+4.0} & $-$3.1\ci{$-$5.0}{$-$1.3} & $-$0.5\ci{$-$2.3}{+1.3} & +0.3\ci{$-$1.6}{+2.1} & \textbf{+12.6}\ci{+10.0}{+14.6} \\
\cmark & default & \cmark & \xmark & \textbf{$-$4.0}\ci{$-$5.9}{$-$2.1} & \textbf{+4.5}\ci{+2.3}{+6.7} & $-$0.9\ci{$-$2.7}{+0.9} & \textbf{+3.4}\ci{+1.7}{+5.1} & \textbf{+3.8}\ci{+2.0}{+5.6} & \textbf{+14.8}\ci{+13.0}{+16.6} \\
\cmark & greedy & \xmark & \xmark & \textbf{$-$5.4}\ci{$-$6.7}{$-$4.0} & \textbf{+3.1}\ci{+1.6}{+4.7} & \textbf{$-$2.3}\ci{$-$3.6}{$-$1.0} & +0.1\ci{$-$1.2}{+1.3} & +1.1\ci{$-$0.3}{+2.4} & \textbf{+13.5}\ci{+11.6}{+15.3} \\
\cmark & greedy & \cmark & \xmark & \textbf{$-$3.1}\ci{$-$4.1}{$-$2.1} & \textbf{+5.7}\ci{+4.3}{+7.2} & +0.1\ci{$-$1.0}{+1.2} & \textbf{+3.9}\ci{+2.9}{+4.9} & \textbf{+4.6}\ci{+3.5}{+5.8} & \textbf{+14.1}\ci{+12.5}{+15.8} \\
\xmark & greedy & \xmark & \cmark & +0.4\ci{$-$1.0}{+1.9} & 0.0\ci{$-$1.5}{+1.5} & +0.3\ci{$-$1.1}{+1.6} & \textbf{+6.3}\ci{+5.0}{+7.7} & \textbf{+4.2}\ci{+2.9}{+5.5} & \textbf{+12.0}\ci{+10.4}{+13.7} \\
\midrule
\multicolumn{10}{c}{\textit{Llama-3.3-70B}} \\
\midrule
\cmark & default & \xmark & \xmark & \textbf{$-$2.9}\ci{$-$4.5}{$-$1.3} & +0.7\ci{$-$0.7}{+2.2} & $-$1.6\ci{$-$2.9}{$-$0.2} & \textbf{+3.3}\ci{+2.0}{+4.6} & \textbf{+2.8}\ci{+1.6}{+4.1} & \textbf{+41.6}\ci{+14.6}{+63.7} \\
\cmark & default & \cmark & \xmark & \textbf{$-$3.2}\ci{$-$4.9}{$-$1.6} & \textbf{+4.8}\ci{+3.3}{+6.4} & $-$0.4\ci{$-$1.8}{+1.0} & \textbf{+4.3}\ci{+2.9}{+5.8} & \textbf{+4.8}\ci{+3.4}{+6.2} & +19.0\ci{$-$18.4}{+51.3} \\
\cmark & greedy & \xmark & \xmark & \textbf{$-$3.8}\ci{$-$5.2}{$-$2.4} & +0.1\ci{$-$1.2}{+1.5} & \textbf{$-$2.4}\ci{$-$3.6}{$-$1.2} & \textbf{+2.5}\ci{+1.5}{+3.6} & \textbf{+2.0}\ci{+1.0}{+3.2} & \textbf{+59.6}\ci{+28.7}{+72.7} \\
\cmark & greedy & \cmark & \xmark & \textbf{$-$3.5}\ci{$-$4.8}{$-$2.3} & \textbf{+4.4}\ci{+3.0}{+5.9} & $-$0.7\ci{$-$1.8}{+0.5} & \textbf{+4.1}\ci{+3.0}{+5.2} & \textbf{+4.5}\ci{+3.3}{+5.7} & +28.0\ci{+10.5}{+40.7} \\
\xmark & greedy & \xmark & \cmark & \textbf{$-$2.9}\ci{$-$4.4}{$-$1.4} & $-$1.8\ci{$-$3.4}{$-$0.2} & \textbf{$-$2.5}\ci{$-$3.9}{$-$1.2} & \textbf{+2.8}\ci{+1.5}{+4.1} & +1.7\ci{+0.4}{+3.0} & +29.8\ci{$-$1.2}{+53.8} \\
\bottomrule
\end{tabular}
\caption{Paired bootstrap comparison on UniversalNER. $\Delta$: difference in percentage points between the configuration and plain decoding with the same decoding (no \textsc{Egd}{,} no \textsc{Gui}{,} same Decoding){,} measured on the same sentences. Super- and subscripts: 95\% paired bootstrap confidence interval of the difference (1{,}000{,}000 resamples of the sentences; for the average{,} the same sentences are resampled for all models). Bold: significant at $p<0.05$ after Holm--Bonferroni correction over all 210 tests in the table. Columns as in Table~\ref{tab:universalner_per_model}.}
\label{tab:universalner_significance}
\end{table*}

\begin{table*}[t]
\centering
\small
\setlength{\tabcolsep}{3.5pt}
\begin{tabular}{lrrrrrrrrrr}
\toprule
 & & \multicolumn{4}{c}{F1} & \multicolumn{3}{c}{F1\textsubscript{s}} & \multicolumn{2}{c}{$\Delta$} \\
\cmidrule(lr){3-6}\cmidrule(lr){7-9}\cmidrule(lr){10-11}
Language & $n$ & Plain & w/o fix & w/ fix & Gui & Plain & w/ fix & Gui & Ours & Ours\textsubscript{s} \\
\midrule
English & 406 & \textbf{56.6} & 49.2 & 48.9 & 45.8 & 45.7 & \textbf{47.7} & 40.8 & \textbf{$-$7.6}\ci{$-$9.5}{$-$5.7} & +1.9\ci{+0.3}{+3.7} \\
Swedish & 293 & \textbf{52.0} & 45.6 & 45.9 & 42.1 & 40.9 & \textbf{41.7} & 36.5 & \textbf{$-$6.1}\ci{$-$7.8}{$-$4.3} & +0.8\ci{$-$0.2}{+1.9} \\
Portuguese & 286 & \textbf{62.5} & 53.2 & 54.8 & 47.0 & 50.5 & \textbf{50.8} & 41.5 & \textbf{$-$7.6}\ci{$-$9.3}{$-$6.0} & +0.3\ci{$-$1.0}{+1.5} \\
Chinese & 264 & \textbf{50.4} & 46.3 & 47.4 & 37.9 & 45.3 & \textbf{46.6} & 35.6 & \textbf{$-$3.0}\ci{$-$4.1}{$-$2.0} & \textbf{+1.2}\ci{+0.4}{+2.1} \\
Croatian & 150 & 55.6 & 53.2 & \textbf{55.8} & 42.0 & 44.8 & \textbf{53.6} & 38.8 & +0.2\ci{$-$2.6}{+3.1} & \textbf{+8.7}\ci{+6.1}{+11.4} \\
Slovak & 140 & \textbf{48.0} & 43.4 & 46.0 & 40.5 & 36.1 & \textbf{42.5} & 35.5 & $-$2.0\ci{$-$5.1}{+0.9} & \textbf{+6.4}\ci{+4.1}{+8.7} \\
German & 132 & \textbf{49.1} & 44.6 & 45.7 & 39.9 & 41.6 & \textbf{43.5} & 37.3 & \textbf{$-$3.5}\ci{$-$5.6}{$-$1.4} & +1.9\ci{+0.3}{+3.6} \\
Russian & 132 & 41.8 & 36.5 & \textbf{43.1} & 32.6 & 32.7 & \textbf{41.1} & 29.8 & +1.3\ci{$-$2.0}{+4.7} & \textbf{+8.3}\ci{+5.4}{+11.3} \\
Danish & 74 & \textbf{64.4} & 55.2 & 53.2 & 55.1 & \textbf{51.7} & 49.0 & 47.3 & \textbf{$-$11.3}\ci{$-$14.9}{$-$7.4} & $-$2.8\ci{$-$5.3}{$-$0.3} \\
Serbian & 69 & \textbf{51.5} & 51.4 & 48.1 & 37.5 & 40.8 & \textbf{45.7} & 34.8 & $-$3.5\ci{$-$8.3}{+0.9} & \textbf{+4.9}\ci{+1.5}{+8.2} \\
Tagalog & 29 & \textbf{46.8} & 34.9 & 38.0 & 39.3 & \textbf{38.8} & 35.3 & 33.5 & \textbf{$-$8.8}\ci{$-$13.8}{$-$3.6} & \textbf{$-$3.5}\ci{$-$6.2}{$-$1.1} \\
Cebuano & 25 & 52.0 & 46.4 & 42.8 & \textbf{54.0} & \textbf{47.0} & 41.3 & 44.3 & \textbf{$-$9.2}\ci{$-$12.6}{$-$4.0} & \textbf{$-$5.7}\ci{$-$8.8}{$-$1.8} \\
\midrule
All & 2{,}000 & \textbf{53.7} & 48.0 & 49.0 & 41.9 & 43.6 & \textbf{46.5} & 37.8 & \textbf{$-$4.8}\ci{$-$5.6}{$-$4.0} & \textbf{+2.9}\ci{+2.3}{+3.6} \\
\bottomrule
\end{tabular}
\caption{UniversalNER per language (greedy decoding{,} macro average over 6 models). Plain: unconstrained decoding; w/o fix{,} w/ fix: our method without and with the misalignment fix; Gui: the \texttt{guidance} baseline. F1\textsubscript{s} counts predicted entities that cannot be placed in the sentence as false positives. $\Delta$ (percentage points{,} paired bootstrap with 1{,}000{,}000 resamples of the sentences within each language): Ours = our method with the fix minus plain decoding (F1{,} F1\textsubscript{s}). Bold $\Delta$: significant at $p<0.05$ after Holm--Bonferroni correction over the 24 per-language tests; bold score: best per language within each metric.}
\label{tab:universalner_languages}
\end{table*}

\clearpage
\section{FactsGrounding Detailed Results}\label{app:factsgrounding-detailed-results}

\begin{table}[t]
\centering
\small
\setlength{\tabcolsep}{2pt}
\begin{tabular}{ccccrrr}
\toprule
& & & & \multicolumn{3}{c}{Grounding} \\
\cmidrule(lr){5-7}
\textsc{Egd} & Decoding & \textsc{Fix} & \textsc{Gui} & Both & GPT-OSS & Gemma \\
\midrule
\xmark & default & \xmark & \xmark & 37.8\ci{36.3}{39.4} & 34.8\ci{33.1}{36.6} & 37.6\ci{35.9}{39.3} \\
\xmark & greedy & \xmark & \xmark & 39.0\ci{37.3}{40.6} & 36.5\ci{34.7}{38.3} & 38.4\ci{36.7}{40.2} \\
\midrule
\cmark & default & \xmark & \xmark & 50.1\ci{48.5}{51.7} & 44.7\ci{43.0}{46.5} & 49.8\ci{48.1}{51.5} \\
\cmark & default & \cmark & \xmark & 48.2\ci{46.6}{49.8} & 42.7\ci{40.9}{44.5} & 47.3\ci{45.6}{48.9} \\
\cmark & greedy & \xmark & \xmark & \textbf{52.8}\ci{51.2}{54.4} & \textbf{46.8}\ci{45.0}{48.6} & \textbf{52.2}\ci{50.6}{54.0} \\
\cmark & greedy & \cmark & \xmark & 51.2\ci{49.5}{52.8} & 45.5\ci{43.6}{47.3} & 50.0\ci{48.2}{51.7} \\
\midrule
\xmark & greedy & \xmark & \cmark & 51.4\ci{49.6}{53.1} & 45.5\ci{43.6}{47.4} & 49.8\ci{48.0}{51.6} \\
\bottomrule
\end{tabular}
\caption{FactsGrounding results averaged over 6 models (macro average of per-model scores over 856 examples). Super- and subscripts: 95\% bootstrap confidence interval (10{,}000 resamples of the examples); the same examples are resampled for all models. \textsc{Egd}: extractively guided decoding; Decoding: \textit{default} uses the model's own generation configuration (sampling for all models except Qwen3.5-9B, which ships none and decodes greedily), \textit{greedy} disables sampling; \textsc{Fix}: tokenization misalignment fix; \textsc{Gui}: constrained decoding baseline with the \texttt{guidance} library (always greedy). Grounding: FACTS Grounding score in \%, i.e., the share of responses that pass the quality (instruction following) check and whose sentences are all supported by the context document or need no support; a response that fails the quality check scores 0. \textit{Both}: combined judges (quality passes if either judge accepts the response; grounding is the mean of the two judges' verdicts); \textit{GPT-OSS}, \textit{Gemma}: the judges gpt-oss-20b and gemma-4-31B-it-AWQ alone. Best value per column in bold.}
\label{tab:factsgrounding_main}
\end{table}
This section provides detailed results of the FactsGrounding experiment (856 examples of the public set). Each response is evaluated by two judges, gpt-oss-20b and gemma-4-31B-it. A response passes the quality check if at least one judge does not find major issues in how it follows the request. Its grounding verdict is then the mean of the two judges' verdicts on whether all its sentences are supported by the document or need no support, and a response that fails the quality check scores zero. The Table~\ref{tab:factsgrounding_main} shows results for each configuration averaged over models. Table~\ref{tab:factsgrounding_per_model} lists the results of each model, combined and for each judge alone. Qwen3.5-9B decodes greedily in both its \textit{default} and \textit{greedy} rows, which differ only slightly due to numerical nondeterminism. GPT-OSS-20B is both an evaluated model and a judge, but the two judges agree on its gain: with greedy decoding, our method without the fix raises its score from 36.1 to 58.6 according to its own judgments and from 31.7 to 59.9 according to Gemma.

Table~\ref{tab:factsgrounding_significance} shows the paired bootstrap comparison, computed in the same way as for SQuAD (Appendix~\ref{app:squad-detailed-results}); 91 of the 105 differences remain significant after the Holm--Bonferroni correction. Ten of the other 14 belong to Qwen2.5-0.5B, whose responses fail the quality check in 44--49\% of the cases in every configuration; the rest are single-judge scores. Comparing the configurations of our method directly (single paired tests), the fix lowers the grounding score by 1.6 points with greedy decoding ($[-2.5, -0.7]$, $p<0.001$) and by 1.9 points with default decoding ($[-3.0, -0.7]$, $p=0.001$). Guidance does not differ from our method with the fix ($+0.2$, $[-1.1, 1.4]$, $p=0.81$) and is slightly below our method without it ($-1.4$, $[-2.7, -0.2]$, $p=0.02$).

To measure how often the constraint acts without the fix, we re-ran our method with greedy decoding and without the fix on 100 random examples per model, recording at every decoding step whether the constraint masked the vocabulary. The constraint was activated, i.e., applied at least once, in 0\% (Qwen2.5-0.5B), 41\% (Llama-3.2-3B), 0\% (Qwen3.5-9B), 13\% (GPT-OSS-20B), 14\% (Olmo-3.1-32B-Instruct) and 11\% (Llama-3.3-70B) of the responses.

Table~\ref{tab:factsgrounding_prompt_only} reports the prompt-only ablation (\textsc{Tag}), which uses the tagged prompt of our method without any constraint. The prompt alone improves grounding over plain greedy decoding by 13.9 points on average, significantly for every model except Qwen2.5-0.5B. Enforcing the copies adds nothing on top of it without the fix (0.0) and lowers it by 1.6 points with the fix, significantly on average and, per model, only for Olmo-3.1-32B-Instruct.

\providecommand{\cmark}{\ding{51}}
\providecommand{\xmark}{\ding{55}}
\providecommand{\ci}[2]{$^{\textrm{\tiny #2}}_{\textrm{\tiny #1}}$}

\begin{table*}[t]
\centering
\footnotesize
\setlength{\tabcolsep}{2.5pt}
\begin{tabular}{lrrrrrrr}
\toprule
& \multicolumn{4}{c}{Grounding (both judges)} & \multicolumn{3}{c}{$\Delta$ (percentage points)} \\
\cmidrule(lr){2-5}\cmidrule(lr){6-8}
Model & Plain & \textsc{Tag} & \textsc{Egd} & \textsc{Egd}+\textsc{Fix} & \textsc{Tag}$-$Plain & \textsc{Egd}$-$\textsc{Tag} & \textsc{Egd}+\textsc{Fix}$-$\textsc{Tag} \\
\midrule
Average & 39.0\ci{37.3}{40.6} & \textbf{52.8}\ci{51.2}{54.5} & \textbf{52.8}\ci{51.2}{54.4} & 51.2\ci{49.5}{52.8} & \textbf{+13.9}\ci{+12.5}{+15.3} & 0.0\ci{$-$0.9}{+0.9} & \textbf{$-$1.6}\ci{$-$2.6}{$-$0.7} \\
\midrule
Qwen2.5-0.5B & 9.3\ci{7.6}{11.1} & 11.4\ci{9.6}{13.4} & 11.9\ci{10.0}{14.0} & \textbf{12.7}\ci{10.7}{14.8} & +2.2\ci{+0.1}{+4.3} & +0.5\ci{$-$0.6}{+1.5} & +1.3\ci{+0.2}{+2.4} \\
Llama-3.2-3B & 31.4\ci{28.6}{34.2} & \textbf{43.0}\ci{40.0}{46.1} & 41.6\ci{38.6}{44.7} & 41.8\ci{38.7}{44.9} & \textbf{+11.7}\ci{+8.4}{+15.0} & $-$1.4\ci{$-$4.0}{+1.2} & $-$1.2\ci{$-$3.9}{+1.4} \\
Qwen3.5-9B & 65.3\ci{62.6}{68.0} & 78.0\ci{75.6}{80.4} & \textbf{78.9}\ci{76.5}{81.3} & 78.0\ci{75.4}{80.4} & \textbf{+12.7}\ci{+9.6}{+15.8} & +0.9\ci{$-$1.3}{+3.0} & $-$0.1\ci{$-$2.2}{+2.1} \\
GPT-OSS-20B & 34.3\ci{31.5}{37.1} & 62.4\ci{59.5}{65.2} & \textbf{62.7}\ci{59.7}{65.7} & 60.9\ci{57.9}{63.8} & \textbf{+28.1}\ci{+24.9}{+31.3} & +0.4\ci{$-$2.3}{+3.0} & $-$1.5\ci{$-$4.1}{+1.2} \\
Olmo-3.1-32B-Instruct & 39.4\ci{36.5}{42.2} & 54.4\ci{51.4}{57.4} & \textbf{54.6}\ci{51.5}{57.5} & 49.3\ci{46.2}{52.3} & \textbf{+15.1}\ci{+11.7}{+18.5} & +0.1\ci{$-$2.0}{+2.3} & \textbf{$-$5.1}\ci{$-$7.9}{$-$2.3} \\
Llama-3.3-70B & 54.1\ci{51.2}{57.1} & \textbf{67.7}\ci{65.0}{70.4} & 67.0\ci{64.3}{69.7} & 64.4\ci{61.6}{67.2} & \textbf{+13.6}\ci{+10.5}{+16.6} & $-$0.7\ci{$-$2.7}{+1.3} & $-$3.3\ci{$-$5.8}{$-$0.8} \\
\bottomrule
\end{tabular}
\caption{Prompt-only ablation on FactsGrounding. All configurations decode greedily. \textsc{Tag} uses the tagged prompt of our method (the \texttt{<ext>} instructions, identical to \textsc{Egd} and \textsc{Egd}+\textsc{Fix}) without any constraint; Plain uses the plain prompt without any constraint. \textsc{Tag}$-$Plain: effect of the prompt; \textsc{Egd}$-$\textsc{Tag}, \textsc{Egd}+\textsc{Fix}$-$\textsc{Tag}: effect of enforcing the copies (without / with the fix) with the prompt held identical. Grounding as in Table~\ref{tab:factsgrounding_main} (both judges); best value per row in bold. Super- and subscripts: 95\% bootstrap confidence interval (10{,}000 resamples of the examples); $\Delta$: paired bootstrap (1{,}000{,}000 resamples), bold if significant at $p<0.05$ after Holm--Bonferroni correction over 63 tests (the three differences, average and six models, both judges and each judge alone).}
\label{tab:factsgrounding_prompt_only}
\end{table*}

Tables~\ref{tab:factsgrounding_domains} and~\ref{tab:factsgrounding_task_types} report the average grounding score per domain and per task type, at both granularities provided by the dataset. Our method improves over plain decoding in every domain and task type.

\begin{table*}[t]
\centering
\footnotesize
\setlength{\tabcolsep}{2.5pt}
\begin{tabular}[t]{ccccrrr}
\toprule
& & & & \multicolumn{3}{c}{Grounding} \\
\cmidrule(lr){5-7}
\textsc{Egd} & Decoding & \textsc{Fix} & \textsc{Gui} & Both & GPT-OSS & Gemma \\
\midrule
\multicolumn{7}{c}{\textit{Qwen2.5-0.5B}} \\
\midrule
\xmark & default & \xmark & \xmark & 7.7\ci{6.1}{9.4} & 6.4\ci{4.8}{8.1} & 7.1\ci{5.5}{8.9} \\
\xmark & greedy & \xmark & \xmark & 9.3\ci{7.6}{11.1} & 8.8\ci{6.9}{10.6} & 7.5\ci{5.8}{9.2} \\
\cmidrule(lr){1-7}
\cmark & default & \xmark & \xmark & 7.8\ci{6.2}{9.5} & 7.0\ci{5.4}{8.8} & 7.1\ci{5.5}{8.9} \\
\cmark & default & \cmark & \xmark & 8.4\ci{6.7}{10.0} & 7.4\ci{5.7}{9.1} & 7.4\ci{5.6}{9.1} \\
\cmark & greedy & \xmark & \xmark & 11.9\ci{10.0}{14.0} & 11.1\ci{9.1}{13.2} & 10.2\ci{8.3}{12.2} \\
\cmark & greedy & \cmark & \xmark & 12.7\ci{10.7}{14.8} & 10.4\ci{8.4}{12.4} & 11.2\ci{9.2}{13.3} \\
\cmidrule(lr){1-7}
\xmark & greedy & \xmark & \cmark & \textbf{20.3}\ci{17.8}{22.8} & \textbf{17.4}\ci{14.8}{20.0} & \textbf{17.9}\ci{15.3}{20.5} \\
\midrule
\multicolumn{7}{c}{\textit{Llama-3.2-3B}} \\
\midrule
\xmark & default & \xmark & \xmark & 31.4\ci{28.6}{34.2} & 29.4\ci{26.4}{32.6} & 29.3\ci{26.3}{32.5} \\
\xmark & greedy & \xmark & \xmark & 31.4\ci{28.6}{34.2} & 29.2\ci{26.2}{32.4} & 29.1\ci{26.1}{32.2} \\
\cmidrule(lr){1-7}
\cmark & default & \xmark & \xmark & 39.4\ci{36.4}{42.5} & 34.0\ci{30.8}{37.3} & 37.8\ci{34.6}{41.1} \\
\cmark & default & \cmark & \xmark & 39.8\ci{36.7}{42.8} & 34.7\ci{31.4}{37.9} & 37.9\ci{34.6}{41.1} \\
\cmark & greedy & \xmark & \xmark & 41.6\ci{38.6}{44.7} & 36.9\ci{33.8}{40.1} & 38.8\ci{35.5}{42.1} \\
\cmark & greedy & \cmark & \xmark & 41.8\ci{38.7}{44.9} & \textbf{38.0}\ci{34.7}{41.2} & 38.4\ci{35.2}{41.7} \\
\cmidrule(lr){1-7}
\xmark & greedy & \xmark & \cmark & \textbf{42.5}\ci{39.5}{45.6} & 36.0\ci{32.8}{39.3} & \textbf{40.7}\ci{37.4}{44.0} \\
\midrule
\multicolumn{7}{c}{\textit{Qwen3.5-9B}} \\
\midrule
\xmark & default & \xmark & \xmark & 65.7\ci{63.0}{68.3} & 60.7\ci{57.5}{64.0} & 66.3\ci{63.0}{69.4} \\
\xmark & greedy & \xmark & \xmark & 65.3\ci{62.6}{68.0} & 59.6\ci{56.2}{62.9} & 66.8\ci{63.6}{69.9} \\
\cmidrule(lr){1-7}
\cmark & default & \xmark & \xmark & 78.3\ci{75.9}{80.7} & 68.2\ci{65.1}{71.4} & \textbf{80.4}\ci{77.7}{83.0} \\
\cmark & default & \cmark & \xmark & 77.1\ci{74.6}{79.5} & 67.2\ci{64.0}{70.3} & 78.6\ci{75.8}{81.3} \\
\cmark & greedy & \xmark & \xmark & \textbf{78.9}\ci{76.5}{81.3} & \textbf{69.0}\ci{65.9}{72.2} & 79.4\ci{76.6}{82.1} \\
\cmark & greedy & \cmark & \xmark & 78.0\ci{75.4}{80.4} & 68.6\ci{65.4}{71.7} & 78.9\ci{76.1}{81.7} \\
\cmidrule(lr){1-7}
\xmark & greedy & \xmark & \cmark & 73.4\ci{70.7}{75.9} & 65.9\ci{62.6}{69.0} & 71.2\ci{68.0}{74.2} \\
\bottomrule
\end{tabular}
\hfill
\begin{tabular}[t]{ccccrrr}
\toprule
& & & & \multicolumn{3}{c}{Grounding} \\
\cmidrule(lr){5-7}
\textsc{Egd} & Decoding & \textsc{Fix} & \textsc{Gui} & Both & GPT-OSS & Gemma \\
\midrule
\multicolumn{7}{c}{\textit{GPT-OSS-20B}} \\
\midrule
\xmark & default & \xmark & \xmark & 30.3\ci{27.6}{33.0} & 32.2\ci{29.1}{35.4} & 27.1\ci{24.2}{30.1} \\
\xmark & greedy & \xmark & \xmark & 34.3\ci{31.5}{37.1} & 36.1\ci{32.9}{39.4} & 31.7\ci{28.6}{34.9} \\
\cmidrule(lr){1-7}
\cmark & default & \xmark & \xmark & 54.8\ci{51.8}{57.9} & 52.2\ci{48.8}{55.6} & 52.0\ci{48.7}{55.4} \\
\cmark & default & \cmark & \xmark & 54.3\ci{51.3}{57.4} & 49.8\ci{46.5}{53.3} & 50.9\ci{47.6}{54.3} \\
\cmark & greedy & \xmark & \xmark & \textbf{62.7}\ci{59.7}{65.7} & \textbf{58.6}\ci{55.3}{62.0} & \textbf{59.9}\ci{56.7}{63.2} \\
\cmark & greedy & \cmark & \xmark & 60.9\ci{57.9}{63.8} & 56.8\ci{53.5}{60.2} & 58.2\ci{54.9}{61.5} \\
\cmidrule(lr){1-7}
\xmark & greedy & \xmark & \cmark & 58.9\ci{56.0}{61.9} & 54.1\ci{50.8}{57.5} & 57.0\ci{53.6}{60.3} \\
\midrule
\multicolumn{7}{c}{\textit{Olmo-3.1-32B-Instruct}} \\
\midrule
\xmark & default & \xmark & \xmark & 38.7\ci{35.9}{41.5} & 33.6\ci{30.5}{36.8} & 40.4\ci{37.1}{43.7} \\
\xmark & greedy & \xmark & \xmark & 39.4\ci{36.5}{42.2} & 36.0\ci{32.7}{39.1} & 40.0\ci{36.7}{43.3} \\
\cmidrule(lr){1-7}
\cmark & default & \xmark & \xmark & 53.8\ci{50.8}{56.8} & \textbf{48.1}\ci{44.7}{51.5} & 52.8\ci{49.4}{56.2} \\
\cmark & default & \cmark & \xmark & 47.3\ci{44.3}{50.4} & 42.7\ci{39.4}{46.0} & 44.0\ci{40.8}{47.3} \\
\cmark & greedy & \xmark & \xmark & \textbf{54.6}\ci{51.5}{57.5} & 46.8\ci{43.5}{50.2} & \textbf{54.3}\ci{50.9}{57.7} \\
\cmark & greedy & \cmark & \xmark & 49.3\ci{46.2}{52.3} & 43.3\ci{40.0}{46.6} & 46.5\ci{43.2}{49.9} \\
\cmidrule(lr){1-7}
\xmark & greedy & \xmark & \cmark & 48.8\ci{45.7}{51.8} & 43.0\ci{39.6}{46.4} & 47.0\ci{43.6}{50.4} \\
\midrule
\multicolumn{7}{c}{\textit{Llama-3.3-70B}} \\
\midrule
\xmark & default & \xmark & \xmark & 53.3\ci{50.3}{56.3} & 46.4\ci{43.1}{49.8} & 55.3\ci{52.0}{58.6} \\
\xmark & greedy & \xmark & \xmark & 54.1\ci{51.2}{57.1} & 49.4\ci{46.0}{52.7} & 55.5\ci{52.2}{58.9} \\
\cmidrule(lr){1-7}
\cmark & default & \xmark & \xmark & 66.4\ci{63.6}{69.2} & \textbf{58.7}\ci{55.4}{62.1} & 68.6\ci{65.4}{71.7} \\
\cmark & default & \cmark & \xmark & 62.4\ci{59.5}{65.2} & 54.3\ci{51.1}{57.6} & 64.9\ci{61.6}{68.1} \\
\cmark & greedy & \xmark & \xmark & \textbf{67.0}\ci{64.3}{69.7} & 58.1\ci{54.8}{61.4} & \textbf{70.9}\ci{67.8}{73.9} \\
\cmark & greedy & \cmark & \xmark & 64.4\ci{61.6}{67.2} & 55.7\ci{52.3}{59.1} & 66.6\ci{63.4}{69.7} \\
\cmidrule(lr){1-7}
\xmark & greedy & \xmark & \cmark & 64.3\ci{61.3}{67.2} & 56.7\ci{53.3}{60.0} & 64.8\ci{61.6}{68.1} \\
\bottomrule
\end{tabular}
\caption{FactsGrounding results per model (856 examples each). Columns as in Table~\ref{tab:factsgrounding_main}. Super- and subscripts: 95\% bootstrap confidence interval (10{,}000 resamples of the examples). Best value per model and column in bold. Qwen3.5-9B ships no generation config, so its default decoding is also greedy; its \textit{default} and \textit{greedy} rows differ only slightly due to numerical nondeterminism. GPT-OSS-20B is also one of the two judges.}
\label{tab:factsgrounding_per_model}
\end{table*}

\begin{table*}[t]
\centering
\footnotesize
\setlength{\tabcolsep}{1.5pt}
\begin{tabular}[t]{ccccrrr}
\toprule
& & & & \multicolumn{3}{c}{$\Delta$ Grounding (percentage points)} \\
\cmidrule(lr){5-7}
\textsc{Egd} & Decoding & \textsc{Fix} & \textsc{Gui} & Both & GPT-OSS & Gemma \\
\midrule
\multicolumn{7}{c}{\textit{Average}} \\
\midrule
\cmark & default & \xmark & \xmark & \textbf{+12.2}\ci{+10.8}{+13.6} & \textbf{+9.9}\ci{+8.3}{+11.5} & \textbf{+12.2}\ci{+10.6}{+13.8} \\
\cmark & default & \cmark & \xmark & \textbf{+10.4}\ci{+9.0}{+11.8} & \textbf{+7.9}\ci{+6.2}{+9.5} & \textbf{+9.7}\ci{+8.1}{+11.3} \\
\cmark & greedy & \xmark & \xmark & \textbf{+13.8}\ci{+12.4}{+15.2} & \textbf{+10.3}\ci{+8.6}{+11.9} & \textbf{+13.8}\ci{+12.3}{+15.3} \\
\cmark & greedy & \cmark & \xmark & \textbf{+12.2}\ci{+10.8}{+13.6} & \textbf{+9.0}\ci{+7.4}{+10.5} & \textbf{+11.5}\ci{+10.0}{+13.1} \\
\xmark & greedy & \xmark & \cmark & \textbf{+12.4}\ci{+11.0}{+13.8} & \textbf{+9.0}\ci{+7.4}{+10.6} & \textbf{+11.3}\ci{+9.7}{+13.0} \\
\midrule
\multicolumn{7}{c}{\textit{Qwen2.5-0.5B}} \\
\midrule
\cmark & default & \xmark & \xmark & +0.1\ci{$-$1.8}{+1.9} & +0.6\ci{$-$1.5}{+2.7} & 0.0\ci{$-$2.0}{+2.0} \\
\cmark & default & \cmark & \xmark & +0.6\ci{$-$1.3}{+2.6} & +0.9\ci{$-$1.1}{+2.9} & +0.2\ci{$-$1.9}{+2.3} \\
\cmark & greedy & \xmark & \xmark & +2.6\ci{+0.6}{+4.6} & +2.3\ci{+0.1}{+4.6} & +2.7\ci{+0.7}{+4.7} \\
\cmark & greedy & \cmark & \xmark & \textbf{+3.4}\ci{+1.4}{+5.5} & +1.6\ci{$-$0.6}{+3.9} & \textbf{+3.7}\ci{+1.6}{+5.8} \\
\xmark & greedy & \xmark & \cmark & \textbf{+11.0}\ci{+8.5}{+13.6} & \textbf{+8.6}\ci{+6.0}{+11.3} & \textbf{+10.4}\ci{+7.8}{+13.1} \\
\midrule
\multicolumn{7}{c}{\textit{Llama-3.2-3B}} \\
\midrule
\cmark & default & \xmark & \xmark & \textbf{+7.9}\ci{+4.4}{+11.4} & +4.6\ci{+0.8}{+8.3} & \textbf{+8.5}\ci{+4.5}{+12.4} \\
\cmark & default & \cmark & \xmark & \textbf{+8.4}\ci{+4.8}{+11.9} & +5.3\ci{+1.4}{+9.0} & \textbf{+8.5}\ci{+4.6}{+12.4} \\
\cmark & greedy & \xmark & \xmark & \textbf{+10.3}\ci{+6.9}{+13.7} & \textbf{+7.7}\ci{+3.9}{+11.4} & \textbf{+9.7}\ci{+6.0}{+13.4} \\
\cmark & greedy & \cmark & \xmark & \textbf{+10.5}\ci{+7.1}{+13.8} & \textbf{+8.7}\ci{+5.1}{+12.4} & \textbf{+9.3}\ci{+5.7}{+13.0} \\
\xmark & greedy & \xmark & \cmark & \textbf{+11.2}\ci{+7.8}{+14.5} & \textbf{+6.7}\ci{+3.1}{+10.4} & \textbf{+11.5}\ci{+7.9}{+15.2} \\
\midrule
\multicolumn{7}{c}{\textit{Qwen3.5-9B}} \\
\midrule
\cmark & default & \xmark & \xmark & \textbf{+12.6}\ci{+9.5}{+15.6} & \textbf{+7.5}\ci{+3.7}{+11.3} & \textbf{+14.1}\ci{+10.5}{+17.6} \\
\cmark & default & \cmark & \xmark & \textbf{+11.4}\ci{+8.4}{+14.4} & \textbf{+6.4}\ci{+2.7}{+10.2} & \textbf{+12.3}\ci{+9.0}{+15.7} \\
\cmark & greedy & \xmark & \xmark & \textbf{+13.6}\ci{+10.5}{+16.8} & \textbf{+9.5}\ci{+5.6}{+13.3} & \textbf{+12.6}\ci{+9.0}{+16.3} \\
\cmark & greedy & \cmark & \xmark & \textbf{+12.7}\ci{+9.5}{+15.9} & \textbf{+9.0}\ci{+5.1}{+12.9} & \textbf{+12.1}\ci{+8.4}{+15.8} \\
\xmark & greedy & \xmark & \cmark & \textbf{+8.1}\ci{+4.8}{+11.3} & \textbf{+6.3}\ci{+2.5}{+10.2} & +4.4\ci{+0.4}{+8.4} \\
\bottomrule
\end{tabular}
\hfill
\begin{tabular}[t]{ccccrrr}
\toprule
& & & & \multicolumn{3}{c}{$\Delta$ Grounding (percentage points)} \\
\cmidrule(lr){5-7}
\textsc{Egd} & Decoding & \textsc{Fix} & \textsc{Gui} & Both & GPT-OSS & Gemma \\
\midrule
\multicolumn{7}{c}{\textit{GPT-OSS-20B}} \\
\midrule
\cmark & default & \xmark & \xmark & \textbf{+24.6}\ci{+21.3}{+27.8} & \textbf{+20.0}\ci{+16.1}{+23.8} & \textbf{+25.0}\ci{+21.2}{+28.7} \\
\cmark & default & \cmark & \xmark & \textbf{+24.1}\ci{+20.7}{+27.4} & \textbf{+17.5}\ci{+13.6}{+21.5} & \textbf{+23.9}\ci{+20.1}{+27.6} \\
\cmark & greedy & \xmark & \xmark & \textbf{+28.4}\ci{+25.1}{+31.8} & \textbf{+22.5}\ci{+18.5}{+26.6} & \textbf{+28.2}\ci{+24.4}{+31.9} \\
\cmark & greedy & \cmark & \xmark & \textbf{+26.6}\ci{+23.2}{+30.0} & \textbf{+20.7}\ci{+16.7}{+24.7} & \textbf{+26.5}\ci{+22.7}{+30.3} \\
\xmark & greedy & \xmark & \cmark & \textbf{+24.6}\ci{+21.4}{+27.9} & \textbf{+18.0}\ci{+14.1}{+21.8} & \textbf{+25.2}\ci{+21.5}{+29.0} \\
\midrule
\multicolumn{7}{c}{\textit{Olmo-3.1-32B-Instruct}} \\
\midrule
\cmark & default & \xmark & \xmark & \textbf{+15.1}\ci{+11.6}{+18.6} & \textbf{+14.5}\ci{+10.5}{+18.5} & \textbf{+12.4}\ci{+8.3}{+16.5} \\
\cmark & default & \cmark & \xmark & \textbf{+8.6}\ci{+5.3}{+12.0} & \textbf{+9.0}\ci{+5.0}{+13.1} & +3.6\ci{$-$0.3}{+7.5} \\
\cmark & greedy & \xmark & \xmark & \textbf{+15.2}\ci{+11.8}{+18.6} & \textbf{+10.9}\ci{+6.9}{+14.8} & \textbf{+14.3}\ci{+10.3}{+18.3} \\
\cmark & greedy & \cmark & \xmark & \textbf{+9.9}\ci{+6.5}{+13.3} & \textbf{+7.4}\ci{+3.4}{+11.3} & \textbf{+6.5}\ci{+2.6}{+10.4} \\
\xmark & greedy & \xmark & \cmark & \textbf{+9.4}\ci{+5.8}{+13.0} & \textbf{+7.0}\ci{+2.9}{+11.1} & \textbf{+7.0}\ci{+2.9}{+11.1} \\
\midrule
\multicolumn{7}{c}{\textit{Llama-3.3-70B}} \\
\midrule
\cmark & default & \xmark & \xmark & \textbf{+13.1}\ci{+10.0}{+16.2} & \textbf{+12.3}\ci{+8.6}{+16.1} & \textbf{+13.3}\ci{+9.6}{+17.0} \\
\cmark & default & \cmark & \xmark & \textbf{+9.1}\ci{+5.8}{+12.4} & \textbf{+7.9}\ci{+4.1}{+11.8} & \textbf{+9.5}\ci{+5.5}{+13.6} \\
\cmark & greedy & \xmark & \xmark & \textbf{+12.9}\ci{+9.6}{+16.1} & \textbf{+8.7}\ci{+4.9}{+12.5} & \textbf{+15.4}\ci{+11.6}{+19.2} \\
\cmark & greedy & \cmark & \xmark & \textbf{+10.3}\ci{+7.0}{+13.6} & \textbf{+6.4}\ci{+2.6}{+10.2} & \textbf{+11.1}\ci{+7.1}{+15.1} \\
\xmark & greedy & \xmark & \cmark & \textbf{+10.1}\ci{+6.9}{+13.3} & \textbf{+7.3}\ci{+3.7}{+10.9} & \textbf{+9.3}\ci{+5.4}{+13.3} \\
\bottomrule
\end{tabular}
\caption{Paired bootstrap comparison on FactsGrounding. $\Delta$: difference in percentage points between the configuration and plain decoding with the same decoding (no \textsc{Egd}{,} no \textsc{Gui}{,} same Decoding){,} measured on the same examples. Super- and subscripts: 95\% paired bootstrap confidence interval of the difference (1{,}000{,}000 resamples of the examples; for the average{,} the same examples are resampled for all models). Bold: significant at $p<0.05$ after Holm--Bonferroni correction over all 105 tests in the table. Columns as in Table~\ref{tab:factsgrounding_main}.}
\label{tab:factsgrounding_significance}
\end{table*}

\begin{table*}[t]
\centering
\small
\setlength{\tabcolsep}{4pt}
\begin{tabular}{lrrrrrrrr}
\toprule
& & \multicolumn{2}{c}{Plain} & \multicolumn{2}{c}{\textsc{Egd}, default} & \multicolumn{2}{c}{\textsc{Egd}, greedy} & \textsc{Gui} \\
\cmidrule(lr){3-4}\cmidrule(lr){5-6}\cmidrule(lr){7-8}\cmidrule(lr){9-9}
Domain & $n$ & default & greedy & no fix & \textsc{Fix} & no fix & \textsc{Fix} & greedy \\
\midrule
Financial & 156 & 40.0\ci{36.3}{43.8} & 38.4\ci{34.5}{42.5} & 51.0\ci{47.4}{54.8} & 49.1\ci{45.5}{52.7} & 52.6\ci{48.9}{56.4} & 51.6\ci{47.8}{55.5} & \textbf{54.0}\ci{50.1}{58.1} \\
Internet/Technology & 156 & 35.0\ci{31.5}{38.7} & 37.3\ci{33.6}{41.2} & 48.3\ci{44.6}{52.1} & 47.4\ci{43.7}{51.2} & \textbf{53.0}\ci{49.4}{56.7} & 51.5\ci{47.7}{55.4} & 49.6\ci{45.8}{53.4} \\
Legal & 192 & 40.0\ci{36.5}{43.6} & 42.3\ci{38.7}{46.0} & 50.7\ci{47.4}{54.1} & 48.1\ci{44.9}{51.4} & \textbf{51.7}\ci{48.2}{55.1} & 50.1\ci{46.7}{53.6} & 51.2\ci{47.7}{54.7} \\
Medical & 236 & 36.6\ci{33.5}{39.7} & 37.1\ci{33.9}{40.3} & 50.0\ci{46.9}{53.1} & 48.3\ci{45.2}{51.5} & \textbf{53.6}\ci{50.4}{56.8} & 51.5\ci{48.3}{54.7} & 52.4\ci{49.0}{55.8} \\
Retail/Product & 92 & 36.0\ci{31.3}{40.7} & 37.9\ci{32.9}{43.0} & 47.8\ci{43.0}{52.7} & 45.6\ci{40.8}{50.4} & \textbf{51.5}\ci{46.6}{56.5} & 48.8\ci{43.8}{53.9} & 45.2\ci{40.0}{50.5} \\
Unknown & 24 & 45.1\ci{35.4}{55.2} & 49.3\ci{40.6}{58.0} & 60.1\ci{52.4}{66.7} & 56.9\ci{50.3}{63.5} & 58.0\ci{51.0}{64.9} & \textbf{60.8}\ci{54.2}{67.0} & 60.1\ci{52.4}{67.4} \\
\midrule
All & 856 & 37.8\ci{36.3}{39.4} & 39.0\ci{37.3}{40.6} & 50.1\ci{48.5}{51.7} & 48.2\ci{46.6}{49.7} & \textbf{52.8}\ci{51.2}{54.4} & 51.2\ci{49.5}{52.9} & 51.4\ci{49.7}{53.0} \\
\bottomrule
\end{tabular}
\caption{FactsGrounding results per domain. Grounding score (both judges) in \%{,} averaged over the 6 models; super- and subscripts: 95\% bootstrap confidence interval (10{,}000 resamples of the category's examples{,} the same for all models). Best value per row in bold. Columns are the configurations of Table~\ref{tab:factsgrounding_main}: plain decoding with default or greedy decoding, \textsc{Egd} with default or greedy decoding without and with the misalignment fix, and \textsc{Gui}. \textit{Unknown}: 24 examples without a domain label in the dataset. \textit{All}: all examples (point values as in Table~\ref{tab:factsgrounding_main}).}
\label{tab:factsgrounding_domains}
\end{table*}

\begin{table*}[t]
\centering
\small
\setlength{\tabcolsep}{4pt}
\begin{tabular}{lrrrrrrrr}
\toprule
& & \multicolumn{2}{c}{Plain} & \multicolumn{2}{c}{\textsc{Egd}, default} & \multicolumn{2}{c}{\textsc{Egd}, greedy} & \textsc{Gui} \\
\cmidrule(lr){3-4}\cmidrule(lr){5-6}\cmidrule(lr){7-8}\cmidrule(lr){9-9}
Task type & $n$ & default & greedy & no fix & \textsc{Fix} & no fix & \textsc{Fix} & greedy \\
\midrule
\textit{Q\&A} & 508 & 38.1\ci{35.9}{40.2} & 39.1\ci{36.8}{41.4} & 50.4\ci{48.3}{52.5} & 48.1\ci{46.1}{50.2} & \textbf{53.3}\ci{51.2}{55.4} & 51.4\ci{49.1}{53.5} & 50.5\ci{48.3}{52.8} \\
\quad Concept Comparison & 52 & 33.0\ci{26.9}{39.3} & 34.8\ci{28.2}{41.5} & 44.2\ci{37.7}{51.1} & 43.1\ci{36.4}{50.0} & \textbf{48.4}\ci{41.7}{55.3} & 44.7\ci{37.3}{52.2} & 44.7\ci{37.2}{52.6} \\
\quad Effect Analysis & 81 & 32.0\ci{27.3}{36.8} & 33.8\ci{28.5}{39.5} & 48.7\ci{43.2}{54.0} & 42.8\ci{38.1}{47.5} & \textbf{53.8}\ci{48.8}{58.8} & 52.4\ci{47.2}{57.5} & 49.6\ci{44.1}{55.0} \\
\quad Explanation/Definition & 64 & 37.4\ci{32.0}{43.1} & 38.4\ci{32.8}{44.3} & 53.1\ci{47.1}{58.9} & 51.2\ci{45.3}{57.2} & \textbf{54.8}\ci{49.1}{60.4} & 54.0\ci{48.3}{59.8} & 53.9\ci{47.4}{60.3} \\
\quad Fact Finding & 276 & 42.5\ci{39.5}{45.6} & 43.3\ci{40.2}{46.3} & 52.8\ci{49.9}{55.6} & 51.0\ci{48.2}{53.9} & \textbf{55.0}\ci{51.9}{57.9} & 52.9\ci{49.8}{55.9} & 52.8\ci{49.8}{55.8} \\
\quad Pros \& Cons & 35 & 25.7\ci{20.2}{31.7} & 25.5\ci{19.5}{32.1} & 39.0\ci{31.7}{46.4} & 39.8\ci{32.4}{46.9} & \textbf{43.8}\ci{37.1}{51.0} & 42.1\ci{34.5}{49.8} & 36.4\ci{29.0}{44.0} \\
\midrule
\textit{Text Transformation} & 348 & 37.5\ci{35.1}{40.0} & 38.8\ci{36.3}{41.4} & 49.7\ci{47.2}{52.0} & 48.3\ci{46.0}{50.7} & 52.0\ci{49.6}{54.5} & 50.9\ci{48.5}{53.4} & \textbf{52.6}\ci{50.1}{55.1} \\
\quad Find \& Summarize & 247 & 40.4\ci{37.5}{43.3} & 40.8\ci{37.8}{43.8} & 51.0\ci{48.3}{53.8} & 50.5\ci{47.7}{53.3} & 53.9\ci{51.1}{56.6} & 52.7\ci{49.8}{55.5} & \textbf{55.0}\ci{52.0}{57.9} \\
\quad Paraphrase & 3 & 30.6\ci{16.7}{41.7} & 30.6\ci{16.7}{41.7} & 47.2\ci{33.3}{58.3} & 44.4\ci{8.3}{66.7} & 58.3\ci{33.3}{75.0} & 52.8\ci{33.3}{66.7} & \textbf{63.9}\ci{41.7}{83.3} \\
\quad Summarize & 37 & 37.6\ci{31.3}{44.1} & 39.4\ci{33.1}{45.7} & 50.7\ci{43.9}{57.2} & 45.3\ci{39.4}{50.9} & 50.0\ci{42.6}{57.2} & 49.1\ci{43.5}{55.0} & \textbf{52.3}\ci{45.3}{59.0} \\
\quad Summarize \& Format & 36 & 27.1\ci{19.7}{34.7} & 31.5\ci{22.9}{40.0} & 45.4\ci{37.3}{53.2} & 42.8\ci{34.5}{51.2} & \textbf{48.6}\ci{39.8}{57.2} & 45.4\ci{36.1}{54.4} & 41.7\ci{34.3}{49.3} \\
\quad Summarize \& Simplify & 25 & 25.3\ci{19.7}{32.0} & 30.0\ci{23.3}{37.0} & 41.0\ci{33.3}{48.7} & 39.7\ci{33.3}{46.3} & 40.7\ci{32.3}{49.7} & 44.3\ci{35.7}{53.3} & \textbf{44.7}\ci{37.0}{53.0} \\
\bottomrule
\end{tabular}
\caption{FactsGrounding results per task type: the dataset's two high-level types (italics) and the task types within them (indented). Grounding score (both judges) in \%{,} averaged over the 6 models; super- and subscripts: 95\% bootstrap confidence interval (10{,}000 resamples of the category's examples{,} the same for all models). Best value per row in bold. Columns are the configurations of Table~\ref{tab:factsgrounding_main}: plain decoding with default or greedy decoding, \textsc{Egd} with default or greedy decoding without and with the misalignment fix, and \textsc{Gui}.}
\label{tab:factsgrounding_task_types}
\end{table*}

\clearpage

\section{OARelatedWork Detailed Results}\label{app:oarw-detailed-results}

\begin{table}[t]
\centering
\small
\setlength{\tabcolsep}{3pt}
\begin{tabular}{ccccrr}
\toprule
\textsc{Egd} & Decoding & \textsc{Fix} & \textsc{Gui} & True & Stmts \\
\midrule
\xmark & default & \xmark & \xmark & 79.1\ci{78.3}{80.0} & 10.0\ci{9.7}{10.3} \\
\xmark & greedy & \xmark & \xmark & 81.8\ci{80.9}{82.7} & 9.6\ci{9.3}{9.8} \\
\midrule
\cmark & default & \xmark & \xmark & 83.8\ci{82.8}{84.7} & 13.4\ci{13.0}{13.9} \\
\cmark & default & \cmark & \xmark & 84.2\ci{83.3}{85.0} & 13.1\ci{12.7}{13.5} \\
\cmark & greedy & \xmark & \xmark & 85.8\ci{85.0}{86.7} & 13.7\ci{13.3}{14.2} \\
\cmark & greedy & \cmark & \xmark & 85.4\ci{84.5}{86.2} & 13.1\ci{12.7}{13.5} \\
\midrule
\xmark & greedy & \xmark & \cmark & \textbf{86.8}\ci{85.9}{87.6} & 13.5\ci{13.1}{13.9} \\
\bottomrule
\end{tabular}
\caption{OARelatedWork results averaged over the models (macro average of per-model scores over 563 papers), judged by gemma-4-31B-it. Super- and subscripts: 95\% bootstrap confidence interval (10{,}000 resamples of the papers); the same papers are resampled for all models. \textsc{Egd}: extractively guided decoding; Decoding: \textit{default} uses the model's own generation configuration (sampling for all models except Qwen3.5-9B, which ships none and decodes greedily), \textit{greedy} disables sampling; \textsc{Fix}: tokenization misalignment fix; \textsc{Gui}: constrained decoding baseline with the \texttt{guidance} library (always greedy). True: share of the statements of a response that the judge classifies as true (correct and with the correct citation), in \%, averaged over responses; a response without any statement scores 0; Stmts: number of statements per response. Best True in bold.}
\label{tab:oarw_main}
\end{table}

\begin{table}
\centering
\footnotesize
\setlength{\tabcolsep}{3pt}
\begin{tabular}{lccccc}
\toprule
Model & \multicolumn{2}{c}{\textsc{Egd}, default} & \multicolumn{2}{c}{\textsc{Egd}, greedy} & \textsc{Gui} \\
\cmidrule(lr){2-3} \cmidrule(lr){4-5} \cmidrule(lr){6-6}
\textsc{Fix} & \xmark & \cmark & \xmark & \cmark & \xmark \\
\midrule
Qwen2.5-0.5B & 70.2 & 74.2 & 59.5 & 59.1 & 97.3 \\
Llama-3.2-3B & 84.9 & 84.9 & 86.5 & 87.0 & 89.5 \\
Qwen3.5-9B & 98.4 & 98.4 & 98.4 & 98.4 & 95.4 \\
GPT-OSS-20B & 22.2 & 19.5 & 21.7 & 21.8 & 41.2 \\
Olmo-3.1-32B-Instruct & 6.7 & 7.5 & 8.0 & 7.6 & 11.9 \\
Llama-3.3-70B & 62.7 & 61.6 & 64.1 & 63.8 & 75.1 \\
\midrule
Average & 57.5 & 57.7 & 56.4 & 56.3 & 68.4 \\
\bottomrule
\end{tabular}
\caption{OARelatedWork: share of responses without any \texttt{<ext>} tag (\%, 563 papers) for the configurations whose prompt asks the model to mark copied text: our method (\textsc{Egd}) with default and greedy decoding, without (\xmark) and with (\cmark) the tokenization misalignment fix, and Guidance (\textsc{Gui}, greedy).}
\label{tab:oarw_ext_tags}
\end{table}

This section provides detailed results of the OARelatedWork experiment. Each generated related work section was evaluated by gemma-4-31B-it, which extracts its factual statements and classifies each, based only on the paper and the cited papers, as true (supported, with the correct citation), true but with a wrong citation, unverifiable, or false. Tables~\ref{tab:oarw_per_model} and~\ref{tab:oarw_per_model_cont} list all metrics per model. A response without any statement scores zero for True. Such responses are almost always failed generations, such as repetition loops, copies of the paper's metadata or abstract, or refusals, and excluding them would favour configurations that fail more often. True$_{\textrm{j}}$ shows the share of true statements over the responses with at least one statement, Cit., False and Unver.\ the shares of the other three classes over the same responses, and Fail the share of responses without statements. The judge's answer was truncated by a repetition loop for 23 responses. We keep the statements before the loop, and dropping these responses changes the average True by at most 0.04 points.

Table~\ref{tab:oarw_significance} shows the paired bootstrap comparison for True and the number of statements, resampling the papers. 

As on FactsGrounding (see Appendix~\ref{app:factsgrounding-detailed-results}), we re-ran our method with greedy decoding and without the fix on 100 random papers per model to measure how often the constraint acts. It was activated, i.e., applied at least once, in 1\% (Qwen2.5-0.5B), 7\% (Llama-3.2-3B), 0\% (Qwen3.5-9B), 2\% (GPT-OSS-20B), 42\% (Olmo-3.1-32B-Instruct) and 16\% (Llama-3.3-70B) of the responses.

Table~\ref{tab:oarw_prompt_only} reports the prompt-only ablation (\textsc{Tag}). The tagged prompt alone raises the share of true statements over plain greedy decoding by 4.2 points on average, significantly for Qwen3.5-9B and Olmo-3.1-32B-Instruct. Enforcing the copies does not change it significantly, on average or for any model ($-0.2$ without and $-0.6$ with the fix). \textsc{Tag} (86.0) is also close to Guidance (86.8), which uses the same prompt.

\providecommand{\cmark}{\ding{51}}
\providecommand{\xmark}{\ding{55}}
\providecommand{\ci}[2]{$^{\textrm{\tiny #2}}_{\textrm{\tiny #1}}$}

\begin{table*}[t]
\centering
\footnotesize
\setlength{\tabcolsep}{2.5pt}
\begin{tabular}{lrrrrrrr}
\toprule
& \multicolumn{4}{c}{True} & \multicolumn{3}{c}{$\Delta$ (percentage points)} \\
\cmidrule(lr){2-5}\cmidrule(lr){6-8}
Model & Plain & \textsc{Tag} & \textsc{Egd} & \textsc{Egd}+\textsc{Fix} & \textsc{Tag}$-$Plain & \textsc{Egd}$-$\textsc{Tag} & \textsc{Egd}+\textsc{Fix}$-$\textsc{Tag} \\
\midrule
Average & 81.8\ci{80.9}{82.7} & \textbf{86.0}\ci{85.2}{86.9} & 85.8\ci{85.0}{86.7} & 85.4\ci{84.5}{86.2} & \textbf{+4.2}\ci{+3.1}{+5.4} & $-$0.2\ci{$-$1.1}{+0.7} & $-$0.7\ci{$-$1.6}{+0.2} \\
\midrule
Qwen2.5-0.5B & 73.1\ci{70.2}{75.9} & 79.7\ci{76.8}{82.7} & \textbf{80.4}\ci{77.4}{83.3} & 78.9\ci{75.8}{81.9} & +6.6\ci{+2.4}{+10.8} & +0.7\ci{$-$2.5}{+3.9} & $-$0.8\ci{$-$4.1}{+2.5} \\
Llama-3.2-3B & 79.1\ci{76.6}{81.5} & \textbf{81.0}\ci{78.4}{83.5} & 79.7\ci{77.1}{82.3} & 79.0\ci{76.4}{81.6} & +1.9\ci{$-$1.4}{+5.3} & $-$1.3\ci{$-$3.8}{+1.3} & $-$2.0\ci{$-$4.7}{+0.7} \\
Qwen3.5-9B & 95.5\ci{94.8}{96.2} & \textbf{98.3}\ci{97.9}{98.7} & \textbf{98.3}\ci{97.9}{98.8} & \textbf{98.3}\ci{97.8}{98.7} & \textbf{+2.8}\ci{+2.0}{+3.6} & 0.0\ci{$-$0.5}{+0.5} & $-$0.1\ci{$-$0.5}{+0.3} \\
GPT-OSS-20B & 81.9\ci{80.3}{83.4} & 82.3\ci{80.5}{84.1} & \textbf{82.6}\ci{80.5}{84.4} & \textbf{82.6}\ci{80.7}{84.3} & +0.5\ci{$-$1.8}{+2.8} & +0.2\ci{$-$2.0}{+2.4} & +0.3\ci{$-$2.0}{+2.5} \\
Olmo-3.1-32B-Instruct & 75.7\ci{73.5}{77.9} & \textbf{89.6}\ci{88.2}{91.0} & 89.3\ci{87.8}{90.8} & 88.6\ci{87.0}{90.1} & \textbf{+13.9}\ci{+11.6}{+16.2} & $-$0.3\ci{$-$1.7}{+1.1} & $-$1.0\ci{$-$2.7}{+0.6} \\
Llama-3.3-70B & \textbf{85.5}\ci{83.4}{87.5} & 85.2\ci{83.1}{87.3} & 84.7\ci{82.5}{86.8} & 84.8\ci{82.6}{86.9} & $-$0.3\ci{$-$2.8}{+2.2} & $-$0.5\ci{$-$2.5}{+1.5} & $-$0.4\ci{$-$2.7}{+1.8} \\
\bottomrule
\end{tabular}
\caption{Prompt-only ablation on OARelatedWork. All configurations decode greedily. \textsc{Tag} uses the tagged prompt of our method (the \texttt{<ext>} instructions, identical to \textsc{Egd} and \textsc{Egd}+\textsc{Fix}) without any constraint; Plain uses the plain prompt without any constraint. \textsc{Tag}$-$Plain: effect of the prompt; \textsc{Egd}$-$\textsc{Tag}, \textsc{Egd}+\textsc{Fix}$-$\textsc{Tag}: effect of enforcing the copies (without / with the fix) with the prompt held identical. True as in Table~\ref{tab:oarw_main}; best value per row in bold. Super- and subscripts: 95\% bootstrap confidence interval (10{,}000 resamples of the papers); $\Delta$: paired bootstrap (1{,}000{,}000 resamples), bold if significant at $p<0.05$ after Holm--Bonferroni correction over 42 tests (the three differences, average and six models, True and Stmts).}
\label{tab:oarw_prompt_only}
\end{table*}

\begin{table*}[t]
\centering
\footnotesize
\setlength{\tabcolsep}{2pt}
\begin{tabular}{ccccrrrrrrr}
\toprule
\textsc{Egd} & Decoding & \textsc{Fix} & \textsc{Gui} & True & Stmts & True$_{\textrm{j}}$ & Cit. & False & Unver. & Fail \\
\midrule
\multicolumn{11}{c}{\textit{Qwen2.5-0.5B}} \\
\midrule
\xmark & default & \xmark & \xmark & 65.5\ci{62.8}{68.3} & 9.3\ci{8.6}{10.1} & 72.3\ci{69.9}{74.7} & 2.0\ci{1.5}{2.6} & 11.5\ci{10.1}{13.1} & 14.1\ci{12.4}{15.9} & 9.4\ci{7.1}{11.9} \\
\xmark & greedy & \xmark & \xmark & 73.1\ci{70.2}{75.9} & 8.3\ci{7.7}{9.0} & 81.2\ci{78.9}{83.4} & 1.3\ci{0.9}{1.7} & 8.0\ci{6.8}{9.4} & 9.5\ci{8.0}{11.1} & 9.9\ci{7.5}{12.4} \\
\cmidrule(lr){1-11}
\cmark & default & \xmark & \xmark & 71.0\ci{67.6}{74.2} & 6.7\ci{6.1}{7.5} & 83.7\ci{81.1}{86.2} & 1.3\ci{0.8}{1.8} & 4.6\ci{3.4}{5.8} & 10.4\ci{8.4}{12.6} & 15.3\ci{12.4}{18.3} \\
\cmark & default & \cmark & \xmark & 71.0\ci{67.7}{74.2} & 6.6\ci{6.0}{7.2} & 84.2\ci{81.7}{86.6} & 1.3\ci{0.8}{1.8} & 5.0\ci{3.9}{6.1} & 9.5\ci{7.7}{11.5} & 15.6\ci{12.8}{18.7} \\
\cmark & greedy & \xmark & \xmark & 80.4\ci{77.4}{83.3} & 6.6\ci{6.0}{7.3} & 91.1\ci{89.1}{93.0} & \textbf{0.5}\ci{0.2}{0.7} & 2.1\ci{1.4}{2.9} & 6.3\ci{4.7}{8.1} & 11.7\ci{9.1}{14.6} \\
\cmark & greedy & \cmark & \xmark & 78.9\ci{75.8}{81.9} & 6.5\ci{5.9}{7.1} & 90.7\ci{88.7}{92.6} & 1.1\ci{0.6}{1.6} & 1.9\ci{1.3}{2.5} & 6.4\ci{4.8}{8.2} & 13.0\ci{10.3}{15.8} \\
\cmidrule(lr){1-11}
\xmark & greedy & \xmark & \cmark & \textbf{89.7}\ci{87.5}{91.9} & 6.8\ci{6.3}{7.3} & \textbf{95.0}\ci{93.5}{96.2} & 0.8\ci{0.3}{1.5} & \textbf{1.2}\ci{0.8}{1.8} & \textbf{3.0}\ci{2.0}{4.0} & \textbf{5.5}\ci{3.7}{7.5} \\
\midrule
\multicolumn{11}{c}{\textit{Llama-3.2-3B}} \\
\midrule
\xmark & default & \xmark & \xmark & 79.0\ci{76.8}{81.0} & 10.0\ci{9.5}{10.6} & 81.4\ci{79.6}{83.2} & 2.4\ci{1.9}{3.0} & 5.0\ci{4.2}{5.9} & 11.1\ci{9.7}{12.6} & 3.0\ci{1.8}{4.6} \\
\xmark & greedy & \xmark & \xmark & 79.1\ci{76.6}{81.5} & 8.5\ci{8.1}{9.1} & 84.3\ci{82.5}{86.1} & 1.8\ci{1.3}{2.3} & 4.2\ci{3.5}{5.1} & 9.7\ci{8.2}{11.1} & 6.2\ci{4.3}{8.3} \\
\cmidrule(lr){1-11}
\cmark & default & \xmark & \xmark & 81.4\ci{79.0}{83.7} & 10.9\ci{10.2}{11.6} & 85.4\ci{83.5}{87.1} & 2.1\ci{1.5}{2.7} & 3.6\ci{2.9}{4.3} & 9.0\ci{7.5}{10.5} & 4.6\ci{3.0}{6.4} \\
\cmark & default & \cmark & \xmark & 81.8\ci{79.5}{83.9} & 10.8\ci{10.2}{11.5} & 85.6\ci{83.7}{87.3} & 2.2\ci{1.5}{3.0} & 3.2\ci{2.5}{3.9} & 9.0\ci{7.6}{10.6} & 4.4\ci{2.8}{6.2} \\
\cmark & greedy & \xmark & \xmark & 79.7\ci{77.1}{82.3} & 10.4\ci{9.7}{11.2} & 86.0\ci{84.0}{87.9} & 1.4\ci{1.0}{2.0} & 3.3\ci{2.5}{4.0} & 9.3\ci{7.7}{11.1} & 7.3\ci{5.2}{9.6} \\
\cmark & greedy & \cmark & \xmark & 79.0\ci{76.4}{81.6} & 10.6\ci{9.8}{11.4} & 85.9\ci{84.0}{87.7} & 1.6\ci{1.2}{2.2} & 3.5\ci{2.8}{4.3} & \textbf{8.9}\ci{7.5}{10.5} & 8.0\ci{5.9}{10.3} \\
\cmidrule(lr){1-11}
\xmark & greedy & \xmark & \cmark & \textbf{84.3}\ci{82.2}{86.4} & 10.6\ci{9.9}{11.3} & \textbf{86.3}\ci{84.5}{88.1} & \textbf{1.3}\ci{0.9}{1.8} & \textbf{2.5}\ci{1.9}{3.2} & 9.8\ci{8.3}{11.5} & \textbf{2.3}\ci{1.1}{3.7} \\
\midrule
\multicolumn{11}{c}{\textit{Qwen3.5-9B}} \\
\midrule
\xmark & default & \xmark & \xmark & 95.0\ci{94.3}{95.8} & 11.0\ci{10.4}{11.5} & 95.0\ci{94.3}{95.8} & 0.8\ci{0.5}{1.2} & 0.5\ci{0.3}{0.7} & 3.7\ci{3.1}{4.3} & \textbf{0.0}\ci{0.0}{0.0} \\
\xmark & greedy & \xmark & \xmark & 95.5\ci{94.8}{96.2} & 10.9\ci{10.5}{11.4} & 95.5\ci{94.8}{96.2} & 0.8\ci{0.5}{1.2} & 0.5\ci{0.3}{0.8} & 3.2\ci{2.7}{3.7} & \textbf{0.0}\ci{0.0}{0.0} \\
\cmidrule(lr){1-11}
\cmark & default & \xmark & \xmark & 98.2\ci{97.6}{98.8} & 20.2\ci{18.8}{21.6} & 98.2\ci{97.6}{98.8} & 0.5\ci{0.3}{0.7} & \textbf{0.1}\ci{0.0}{0.2} & 1.2\ci{0.8}{1.7} & \textbf{0.0}\ci{0.0}{0.0} \\
\cmark & default & \cmark & \xmark & \textbf{98.6}\ci{98.2}{99.0} & 20.2\ci{18.8}{21.6} & \textbf{98.6}\ci{98.2}{99.0} & \textbf{0.3}\ci{0.2}{0.5} & \textbf{0.1}\ci{0.0}{0.2} & \textbf{0.9}\ci{0.6}{1.3} & \textbf{0.0}\ci{0.0}{0.0} \\
\cmark & greedy & \xmark & \xmark & 98.3\ci{97.9}{98.8} & 20.5\ci{19.1}{21.9} & 98.3\ci{97.9}{98.8} & 0.4\ci{0.2}{0.6} & 0.2\ci{0.1}{0.3} & 1.1\ci{0.8}{1.5} & \textbf{0.0}\ci{0.0}{0.0} \\
\cmark & greedy & \cmark & \xmark & 98.3\ci{97.8}{98.7} & 20.3\ci{19.0}{21.7} & 98.3\ci{97.8}{98.7} & 0.6\ci{0.4}{0.9} & \textbf{0.1}\ci{0.0}{0.1} & 1.1\ci{0.7}{1.4} & \textbf{0.0}\ci{0.0}{0.0} \\
\cmidrule(lr){1-11}
\xmark & greedy & \xmark & \cmark & 97.2\ci{96.7}{97.8} & 22.8\ci{21.5}{24.1} & 97.2\ci{96.7}{97.8} & 0.7\ci{0.4}{1.0} & 0.3\ci{0.2}{0.5} & 1.7\ci{1.3}{2.2} & \textbf{0.0}\ci{0.0}{0.0} \\
\bottomrule
\end{tabular}
\caption{OARelatedWork results per model (563 papers; continued in Table~\ref{tab:oarw_per_model_cont}). Columns as in Table~\ref{tab:oarw_main}. Super- and subscripts: 95\% bootstrap confidence interval (10{,}000 resamples of the papers). True: share of the statements of a response that the judge classifies as true (correct and with the correct citation), in \%, averaged over responses; a response without any statement scores 0; Stmts: number of statements per response; True$_{\textrm{j}}$: as True, but only over responses with at least one statement; Cit.: share of statements classified as true, but with a wrong citation; False: share of statements contradicted by the reference material; Unver.: share of statements the judge could not verify (Cit., False and Unver.\ over responses with at least one statement); Fail: share of responses without any statement. Best value per model and column in bold (lowest for Cit., False, Unver.\ and Fail). Qwen3.5-9B ships no generation config, so its default decoding is also greedy; its \textit{default} and \textit{greedy} rows differ only slightly due to numerical nondeterminism.}
\label{tab:oarw_per_model}
\end{table*}

\begin{table*}[t]
\centering
\footnotesize
\setlength{\tabcolsep}{2pt}
\begin{tabular}{ccccrrrrrrr}
\toprule
\textsc{Egd} & Decoding & \textsc{Fix} & \textsc{Gui} & True & Stmts & True$_{\textrm{j}}$ & Cit. & False & Unver. & Fail \\
\midrule
\multicolumn{11}{c}{\textit{GPT-OSS-20B}} \\
\midrule
\xmark & default & \xmark & \xmark & 79.0\ci{77.4}{80.5} & 9.2\ci{8.9}{9.6} & 79.1\ci{77.6}{80.6} & 6.0\ci{5.1}{7.0} & 2.9\ci{2.4}{3.4} & 12.0\ci{11.0}{13.1} & \textbf{0.2}\ci{0.0}{0.5} \\
\xmark & greedy & \xmark & \xmark & 81.9\ci{80.3}{83.4} & 9.0\ci{8.6}{9.4} & 82.3\ci{80.8}{83.8} & \textbf{5.4}\ci{4.5}{6.3} & 3.0\ci{2.5}{3.6} & 9.3\ci{8.3}{10.4} & 0.5\ci{0.0}{1.2} \\
\cmidrule(lr){1-11}
\cmark & default & \xmark & \xmark & 79.8\ci{78.1}{81.5} & 11.5\ci{10.9}{12.0} & 81.0\ci{79.5}{82.4} & 6.5\ci{5.4}{7.6} & 2.4\ci{2.0}{2.9} & 10.1\ci{9.1}{11.1} & 1.4\ci{0.5}{2.5} \\
\cmark & default & \cmark & \xmark & 82.4\ci{80.8}{83.9} & 11.4\ci{10.9}{11.9} & 83.0\ci{81.6}{84.4} & 5.8\ci{4.8}{6.9} & 2.7\ci{2.3}{3.2} & 8.5\ci{7.6}{9.4} & 0.7\ci{0.2}{1.4} \\
\cmark & greedy & \xmark & \xmark & \textbf{82.6}\ci{80.5}{84.4} & 11.7\ci{11.1}{12.3} & 83.6\ci{81.7}{85.3} & 7.5\ci{6.1}{9.1} & 2.1\ci{1.6}{2.5} & \textbf{6.8}\ci{5.9}{7.8} & 1.2\ci{0.4}{2.3} \\
\cmark & greedy & \cmark & \xmark & \textbf{82.6}\ci{80.7}{84.3} & 11.4\ci{10.9}{12.0} & \textbf{84.4}\ci{82.8}{85.9} & 6.4\ci{5.3}{7.7} & 2.1\ci{1.7}{2.6} & 7.0\ci{6.1}{8.1} & 2.1\ci{1.1}{3.4} \\
\cmidrule(lr){1-11}
\xmark & greedy & \xmark & \cmark & 80.5\ci{78.6}{82.4} & 11.9\ci{11.3}{12.5} & 81.2\ci{79.4}{83.0} & 8.7\ci{7.2}{10.4} & \textbf{1.9}\ci{1.5}{2.3} & 8.2\ci{7.2}{9.2} & 0.9\ci{0.2}{1.8} \\
\midrule
\multicolumn{11}{c}{\textit{Olmo-3.1-32B-Instruct}} \\
\midrule
\xmark & default & \xmark & \xmark & 73.9\ci{71.6}{76.0} & 11.7\ci{11.2}{12.4} & 74.8\ci{72.7}{76.9} & 3.4\ci{2.7}{4.2} & 4.3\ci{3.6}{5.0} & 17.5\ci{15.6}{19.4} & 1.2\ci{0.4}{2.3} \\
\xmark & greedy & \xmark & \xmark & 75.7\ci{73.5}{77.9} & 12.0\ci{11.4}{12.6} & 76.1\ci{73.9}{78.2} & 3.1\ci{2.5}{3.7} & 4.3\ci{3.5}{5.2} & 16.4\ci{14.6}{18.4} & 0.5\ci{0.0}{1.2} \\
\cmidrule(lr){1-11}
\cmark & default & \xmark & \xmark & 89.2\ci{87.8}{90.5} & 21.2\ci{20.0}{22.5} & \textbf{89.5}\ci{88.1}{90.7} & \textbf{1.4}\ci{1.0}{2.0} & 3.2\ci{2.6}{3.8} & 5.9\ci{5.0}{6.9} & 0.4\ci{0.0}{0.9} \\
\cmark & default & \cmark & \xmark & 87.9\ci{86.5}{89.2} & 19.5\ci{18.5}{20.4} & 88.2\ci{86.9}{89.5} & 1.7\ci{1.1}{2.3} & 3.8\ci{3.2}{4.4} & 6.3\ci{5.4}{7.4} & 0.4\ci{0.0}{0.9} \\
\cmark & greedy & \xmark & \xmark & \textbf{89.3}\ci{87.8}{90.8} & 23.2\ci{21.7}{24.8} & \textbf{89.5}\ci{88.0}{90.9} & \textbf{1.4}\ci{1.0}{2.0} & \textbf{2.6}\ci{2.1}{3.1} & 6.5\ci{5.4}{7.8} & 0.2\ci{0.0}{0.5} \\
\cmark & greedy & \cmark & \xmark & 88.6\ci{87.0}{90.1} & 19.5\ci{18.3}{20.7} & \textbf{89.5}\ci{88.2}{90.8} & 1.7\ci{1.2}{2.3} & 3.0\ci{2.5}{3.5} & \textbf{5.8}\ci{4.8}{6.9} & 1.1\ci{0.4}{2.0} \\
\cmidrule(lr){1-11}
\xmark & greedy & \xmark & \cmark & 88.3\ci{86.8}{89.8} & 18.5\ci{17.4}{19.6} & 88.3\ci{86.8}{89.8} & 1.8\ci{1.2}{2.6} & 3.4\ci{2.9}{4.0} & 6.4\ci{5.3}{7.6} & \textbf{0.0}\ci{0.0}{0.0} \\
\midrule
\multicolumn{11}{c}{\textit{Llama-3.3-70B}} \\
\midrule
\xmark & default & \xmark & \xmark & 82.5\ci{80.1}{84.7} & 8.8\ci{8.3}{9.4} & 83.5\ci{81.2}{85.6} & \textbf{2.3}\ci{1.7}{3.0} & 3.4\ci{2.5}{4.4} & 10.8\ci{8.8}{12.8} & 1.2\ci{0.4}{2.3} \\
\xmark & greedy & \xmark & \xmark & \textbf{85.5}\ci{83.4}{87.5} & 8.6\ci{8.1}{9.1} & \textbf{86.5}\ci{84.6}{88.4} & 3.2\ci{2.4}{4.2} & 3.4\ci{2.5}{4.3} & \textbf{6.9}\ci{5.5}{8.3} & 1.2\ci{0.4}{2.3} \\
\cmidrule(lr){1-11}
\cmark & default & \xmark & \xmark & 83.0\ci{80.9}{85.1} & 10.1\ci{9.5}{10.8} & 83.9\ci{81.9}{85.9} & 3.2\ci{2.5}{3.9} & 3.3\ci{2.6}{4.1} & 9.6\ci{7.9}{11.4} & 1.1\ci{0.4}{2.0} \\
\cmark & default & \cmark & \xmark & 83.3\ci{81.2}{85.4} & 10.2\ci{9.5}{10.9} & 83.9\ci{81.8}{85.9} & 3.4\ci{2.6}{4.4} & 4.0\ci{3.2}{4.9} & 8.7\ci{7.0}{10.4} & \textbf{0.7}\ci{0.2}{1.4} \\
\cmark & greedy & \xmark & \xmark & 84.7\ci{82.5}{86.8} & 10.1\ci{9.5}{10.6} & 86.2\ci{84.3}{88.1} & 3.2\ci{2.5}{4.0} & \textbf{2.9}\ci{2.2}{3.6} & 7.7\ci{6.2}{9.3} & 1.8\ci{0.7}{3.0} \\
\cmark & greedy & \cmark & \xmark & 84.8\ci{82.6}{86.9} & 10.1\ci{9.6}{10.7} & 86.0\ci{83.9}{87.9} & 3.2\ci{2.4}{4.1} & 3.1\ci{2.3}{4.0} & 7.7\ci{6.2}{9.4} & 1.4\ci{0.5}{2.5} \\
\cmidrule(lr){1-11}
\xmark & greedy & \xmark & \cmark & 80.4\ci{77.8}{82.9} & 10.4\ci{9.7}{11.2} & 83.2\ci{80.9}{85.4} & 3.3\ci{2.5}{4.2} & 4.1\ci{3.2}{5.1} & 9.4\ci{7.6}{11.3} & 3.4\ci{2.0}{5.0} \\
\bottomrule
\end{tabular}
\caption{Continuation of Table~\ref{tab:oarw_per_model}.}
\label{tab:oarw_per_model_cont}
\end{table*}

\begin{table*}[t]
\centering
\footnotesize
\setlength{\tabcolsep}{2pt}
\begin{tabular}[t]{ccccrr}
\toprule
& & & & \multicolumn{2}{c}{$\Delta$} \\
\cmidrule(lr){5-6}
\textsc{Egd} & Decoding & \textsc{Fix} & \textsc{Gui} & True & Stmts \\
\midrule
\multicolumn{6}{c}{\textit{Average}} \\
\midrule
\cmark & default & \xmark & \xmark & \textbf{+4.6}\ci{+3.4}{+5.8} & \textbf{+3.4}\ci{+3.0}{+3.8} \\
\cmark & default & \cmark & \xmark & \textbf{+5.0}\ci{+3.9}{+6.1} & \textbf{+3.1}\ci{+2.7}{+3.4} \\
\cmark & greedy & \xmark & \xmark & \textbf{+4.1}\ci{+2.9}{+5.2} & \textbf{+4.2}\ci{+3.8}{+4.6} \\
\cmark & greedy & \cmark & \xmark & \textbf{+3.6}\ci{+2.4}{+4.7} & \textbf{+3.5}\ci{+3.1}{+3.9} \\
\xmark & greedy & \xmark & \cmark & \textbf{+5.0}\ci{+3.9}{+6.1} & \textbf{+3.9}\ci{+3.6}{+4.3} \\
\midrule
\multicolumn{6}{c}{\textit{Qwen2.5-0.5B}} \\
\midrule
\cmark & default & \xmark & \xmark & +5.4\ci{+1.0}{+9.8} & \textbf{$-$2.6}\ci{$-$3.6}{$-$1.6} \\
\cmark & default & \cmark & \xmark & +5.5\ci{+1.3}{+9.7} & \textbf{$-$2.7}\ci{$-$3.6}{$-$1.9} \\
\cmark & greedy & \xmark & \xmark & \textbf{+7.3}\ci{+3.1}{+11.5} & \textbf{$-$1.7}\ci{$-$2.6}{$-$0.9} \\
\cmark & greedy & \cmark & \xmark & +5.8\ci{+1.6}{+10.0} & \textbf{$-$1.9}\ci{$-$2.7}{$-$1.0} \\
\xmark & greedy & \xmark & \cmark & \textbf{+16.6}\ci{+13.1}{+20.1} & \textbf{$-$1.5}\ci{$-$2.3}{$-$0.7} \\
\midrule
\multicolumn{6}{c}{\textit{Llama-3.2-3B}} \\
\midrule
\cmark & default & \xmark & \xmark & +2.4\ci{$-$0.5}{+5.4} & +0.8\ci{+0.1}{+1.6} \\
\cmark & default & \cmark & \xmark & +2.8\ci{$-$0.2}{+5.7} & +0.8\ci{0.0}{+1.6} \\
\cmark & greedy & \xmark & \xmark & +0.6\ci{$-$2.8}{+4.0} & \textbf{+1.9}\ci{+1.0}{+2.8} \\
\cmark & greedy & \cmark & \xmark & 0.0\ci{$-$3.5}{+3.4} & \textbf{+2.1}\ci{+1.2}{+3.0} \\
\xmark & greedy & \xmark & \cmark & \textbf{+5.3}\ci{+2.3}{+8.3} & \textbf{+2.0}\ci{+1.2}{+2.8} \\
\midrule
\multicolumn{6}{c}{\textit{Qwen3.5-9B}} \\
\midrule
\cmark & default & \xmark & \xmark & \textbf{+3.2}\ci{+2.3}{+4.1} & \textbf{+9.3}\ci{+8.0}{+10.6} \\
\cmark & default & \cmark & \xmark & \textbf{+3.6}\ci{+2.8}{+4.4} & \textbf{+9.2}\ci{+8.0}{+10.5} \\
\cmark & greedy & \xmark & \xmark & \textbf{+2.8}\ci{+2.0}{+3.6} & \textbf{+9.5}\ci{+8.2}{+10.9} \\
\cmark & greedy & \cmark & \xmark & \textbf{+2.7}\ci{+2.0}{+3.5} & \textbf{+9.4}\ci{+8.2}{+10.7} \\
\xmark & greedy & \xmark & \cmark & \textbf{+1.7}\ci{+0.9}{+2.6} & \textbf{+11.8}\ci{+10.5}{+13.2} \\
\bottomrule
\end{tabular}
\hfill
\begin{tabular}[t]{ccccrr}
\toprule
& & & & \multicolumn{2}{c}{$\Delta$} \\
\cmidrule(lr){5-6}
\textsc{Egd} & Decoding & \textsc{Fix} & \textsc{Gui} & True & Stmts \\
\midrule
\multicolumn{6}{c}{\textit{GPT-OSS-20B}} \\
\midrule
\cmark & default & \xmark & \xmark & +0.9\ci{$-$1.4}{+3.1} & \textbf{+2.2}\ci{+1.8}{+2.7} \\
\cmark & default & \cmark & \xmark & \textbf{+3.4}\ci{+1.5}{+5.4} & \textbf{+2.1}\ci{+1.7}{+2.6} \\
\cmark & greedy & \xmark & \xmark & +0.7\ci{$-$1.6}{+3.0} & \textbf{+2.7}\ci{+2.1}{+3.3} \\
\cmark & greedy & \cmark & \xmark & +0.7\ci{$-$1.5}{+2.9} & \textbf{+2.4}\ci{+1.9}{+3.0} \\
\xmark & greedy & \xmark & \cmark & $-$1.3\ci{$-$3.6}{+0.9} & \textbf{+2.9}\ci{+2.3}{+3.5} \\
\midrule
\multicolumn{6}{c}{\textit{Olmo-3.1-32B-Instruct}} \\
\midrule
\cmark & default & \xmark & \xmark & \textbf{+15.3}\ci{+12.8}{+17.7} & \textbf{+9.5}\ci{+8.1}{+10.8} \\
\cmark & default & \cmark & \xmark & \textbf{+14.0}\ci{+11.6}{+16.4} & \textbf{+7.7}\ci{+6.7}{+8.8} \\
\cmark & greedy & \xmark & \xmark & \textbf{+13.6}\ci{+11.4}{+15.8} & \textbf{+11.2}\ci{+9.7}{+12.9} \\
\cmark & greedy & \cmark & \xmark & \textbf{+12.8}\ci{+10.5}{+15.2} & \textbf{+7.5}\ci{+6.3}{+8.8} \\
\xmark & greedy & \xmark & \cmark & \textbf{+12.6}\ci{+10.3}{+15.0} & \textbf{+6.5}\ci{+5.3}{+7.7} \\
\midrule
\multicolumn{6}{c}{\textit{Llama-3.3-70B}} \\
\midrule
\cmark & default & \xmark & \xmark & +0.6\ci{$-$2.0}{+3.2} & \textbf{+1.3}\ci{+0.6}{+2.0} \\
\cmark & default & \cmark & \xmark & +0.8\ci{$-$1.8}{+3.5} & \textbf{+1.3}\ci{+0.6}{+2.1} \\
\cmark & greedy & \xmark & \xmark & $-$0.8\ci{$-$3.1}{+1.6} & \textbf{+1.5}\ci{+0.9}{+2.1} \\
\cmark & greedy & \cmark & \xmark & $-$0.7\ci{$-$2.9}{+1.5} & \textbf{+1.6}\ci{+0.9}{+2.2} \\
\xmark & greedy & \xmark & \cmark & \textbf{$-$5.1}\ci{$-$7.8}{$-$2.3} & \textbf{+1.9}\ci{+1.1}{+2.7} \\
\bottomrule
\end{tabular}
\caption{Paired bootstrap comparison on OARelatedWork. $\Delta$: difference between the configuration and plain decoding with the same decoding (no \textsc{Egd}{,} no \textsc{Gui}{,} same Decoding){,} measured on the same papers (True in percentage points{,} Stmts in statements per response). Super- and subscripts: 95\% paired bootstrap confidence interval of the difference (1{,}000{,}000 resamples of the papers; for the average{,} the same papers are resampled for all models). Bold: significant at $p<0.05$ after Holm--Bonferroni correction over all 70 tests in the table. Columns as in Table~\ref{tab:oarw_main}.}
\label{tab:oarw_significance}
\end{table*}

\clearpage
\section{OARelatedWork-anchors Detailed Results}\label{app:oarw-anchors-detailed-results}

\begin{figure}[t]
\centering
\includegraphics[width=\columnwidth]{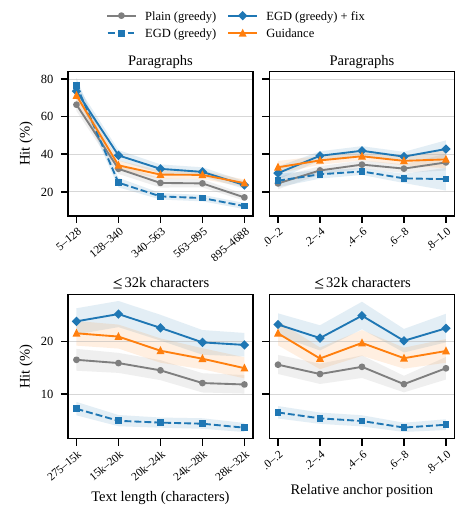}
\caption{OARelatedWork-anchors: Hit by text length (left) and by relative position of the anchor in the text (right), for paragraphs (top) and texts of at most 32k characters (bottom), averaged over the models. Bands show 95\% bootstrap confidence intervals. Length bins are quintiles of the text length. Position bins are equal-width intervals of the anchor centre's relative position. The position values are length-adjusted: every position bin is evaluated with the same mix of lengths.}
\label{fig:oarw_anchors_length}
\end{figure}

\providecommand{\cmark}{\ding{51}}
\providecommand{\xmark}{\ding{55}}
\providecommand{\ci}[2]{$^{\textrm{\tiny #2}}_{\textrm{\tiny #1}}$}

\begin{table*}[t]
\centering
\footnotesize
\setlength{\tabcolsep}{1.8pt}
\begin{tabular}{ccccrrrrrrrrrrrr}
\toprule
& & & & \multicolumn{6}{c}{Paragraphs} & \multicolumn{6}{c}{$\leq$32k} \\
\cmidrule(lr){5-10}\cmidrule(lr){11-16}
\textsc{Egd} & Decoding & \textsc{Fix} & \textsc{Gui} & Hit & Hit$_\infty$ & Sub & Hit$_{\geq 1}$ & Hit$_{\geq 3}$ & AO & Hit & Hit$_\infty$ & Sub & Hit$_{\geq 1}$ & Hit$_{\geq 3}$ & AO \\
\midrule
\xmark & default & \xmark & \xmark & 32.0\ci{30.6}{33.5} & 61.2\ci{59.9}{62.4} & 73.7\ci{72.6}{74.8} & 24.0\ci{22.7}{25.3} & 17.1\ci{15.9}{18.4} & 17.0\ci{15.2}{19.0} & 13.0\ci{12.2}{13.9} & 23.8\ci{22.8}{24.8} & 39.1\ci{38.0}{40.2} & 4.4\ci{3.9}{4.8} & 1.9\ci{1.6}{2.2} & 62.9\ci{59.2}{66.4} \\
\xmark & greedy & \xmark & \xmark & 32.9\ci{31.4}{34.4} & 63.8\ci{62.6}{65.0} & 76.0\ci{75.0}{77.1} & 24.5\ci{23.1}{25.8} & 17.3\ci{16.0}{18.6} & 18.1\ci{16.3}{20.0} & 14.2\ci{13.3}{15.0} & 25.0\ci{23.9}{26.1} & 41.6\ci{40.5}{42.7} & 4.6\ci{4.1}{5.0} & 2.0\ci{1.7}{2.4} & 64.1\ci{60.6}{67.4} \\
\midrule
\cmark & default & \xmark & \xmark & 28.9\ci{27.1}{30.6} & 84.5\ci{83.6}{85.5} & 99.3\ci{99.0}{99.4} & 25.9\ci{24.3}{27.6} & 21.1\ci{19.4}{22.7} & 1.7\ci{1.0}{2.6} & 4.4\ci{4.0}{4.9} & 25.8\ci{24.6}{26.9} & 97.9\ci{97.6}{98.2} & 3.2\ci{2.8}{3.5} & 1.5\ci{1.3}{1.8} & 47.4\ci{30.2}{57.1} \\
\cmark & default & \cmark & \xmark & 38.8\ci{37.2}{40.3} & 78.5\ci{77.4}{79.5} & \textbf{99.5}\ci{99.3}{99.6} & 27.5\ci{26.1}{28.9} & 19.1\ci{17.8}{20.5} & 19.5\ci{17.9}{21.1} & 20.4\ci{19.3}{21.4} & 39.4\ci{38.0}{40.7} & 98.4\ci{98.1}{98.7} & 5.4\ci{4.9}{6.0} & 2.6\ci{2.3}{3.0} & 65.6\ci{63.0}{68.2} \\
\cmark & greedy & \xmark & \xmark & 29.5\ci{27.8}{31.3} & \textbf{85.7}\ci{84.8}{86.7} & 99.2\ci{99.0}{99.4} & 26.7\ci{25.0}{28.4} & \textbf{21.2}\ci{19.5}{22.9} & 1.4\ci{0.8}{2.2} & 4.9\ci{4.4}{5.3} & 26.2\ci{25.0}{27.4} & 98.6\ci{98.3}{98.9} & 3.4\ci{3.0}{3.8} & 1.6\ci{1.3}{1.9} & 44.0\ci{26.0}{53.7} \\
\cmark & greedy & \cmark & \xmark & \textbf{39.8}\ci{38.2}{41.4} & 79.7\ci{78.7}{80.8} & 99.3\ci{99.1}{99.5} & \textbf{27.9}\ci{26.4}{29.3} & 19.7\ci{18.3}{21.0} & 20.5\ci{18.8}{22.2} & \textbf{22.2}\ci{21.1}{23.3} & \textbf{42.2}\ci{40.8}{43.6} & \textbf{98.9}\ci{98.6}{99.1} & \textbf{5.6}\ci{5.1}{6.1} & \textbf{2.7}\ci{2.3}{3.0} & 66.9\ci{64.2}{69.6} \\
\midrule
\xmark & greedy & \xmark & \cmark & 37.6\ci{36.0}{39.1} & 74.6\ci{73.4}{75.8} & 98.4\ci{98.2}{98.7} & 25.2\ci{23.8}{26.7} & 18.3\ci{16.9}{19.8} & 20.5\ci{18.7}{22.3} & 18.5\ci{17.5}{19.5} & 25.9\ci{24.7}{27.0} & 96.2\ci{95.7}{96.6} & 5.0\ci{4.5}{5.5} & 2.2\ci{1.8}{2.5} & 65.7\ci{60.8}{70.9} \\
\bottomrule
\end{tabular}
\caption{OARelatedWork-anchors results averaged over 6 models (macro average of per-model scores over 1{,}200 examples per subset). Super- and subscripts: 95\% bootstrap confidence interval (10{,}000 resamples of the examples of each subset); the same examples are resampled for all models. \textsc{Egd}: extractively guided decoding; Decoding: \textit{default} uses the model's own generation configuration (sampling for all models except Qwen3.5-9B, which ships none and decodes greedily), \textit{greedy} disables sampling; \textsc{Fix}: tokenization misalignment fix; \textsc{Gui}: constrained decoding baseline with the \texttt{guidance} library (always greedy). Hit: share of predictions (\%) that are a verbatim substring of the text, contain the anchor and extend it by at most 10 words on each side (the task asks for about five; longer predictions are not counted, nothing is cut); Hit$_\infty$: as Hit, but without the length limit; Sub: share of predictions that are a verbatim substring of the text; Hit$_{\geq k}$: as Hit, and the prediction also adds at least $k$ words on each side of the anchor, or all the words the text has on that side if it has fewer (completing a word cut by the anchor does not count as an added word); AO: share of the Hit predictions (\%, not of all predictions) that add no word on either side although the text has words there, i.e.\ only repeat the anchor (possibly completing its cut words); empty predictions count as none of them. \textit{Paragraphs}: the text is a single paragraph; \textit{$\leq$32k}: the text has at most 32{,}000 characters. Best value per column in bold (not for AO).}
\label{tab:oarw_anchors_context}
\end{table*}

This section provides detailed results of the OARelatedWork-anchors experiment, with 1{,}200 examples in each of two subsets: single paragraphs and texts of at most 32{,}000 characters. We report three metrics. Sub is the share of predictions that are a verbatim substring of the text. Hit$_\infty$ additionally requires the prediction to contain the anchor. Hit, the main metric, further requires that the prediction extends the anchor by at most ten words on each side, twice the five words requested in the prompt. Predictions are evaluated as they are; a longer prediction is not shortened but counted as a miss. Words are separated by whitespace, and completing a word that the anchor cuts at its start or end does not count as an extra word. Empty predictions count as misses for all three metrics. Because Hit has no lower limit, a prediction that only repeats the anchor is a hit. We therefore also report two context-aware metrics. Hit$_{\geq k}$ additionally requires at least $k$ added words on each side of the anchor, or all the words the text has on that side if it has fewer (an anchor at the start or end of the text). AO (anchor only) is the share of the Hit predictions, not of all predictions, that add no word on either side although the text has words there.

Figure~\ref{fig:oarw_anchors_length} shows how the Hit evolves in terms of context length. Table~\ref{tab:oarw_anchors_context} reports all metrics averaged over the models, and Tables~\ref{tab:oarw_anchors_per_model} and~\ref{tab:oarw_anchors_per_model_cont} list the results of each model. Qwen3.5-9B decodes greedily in both its \textit{default} and \textit{greedy} rows, which are identical on paragraphs and differ only slightly on long texts due to numerical nondeterminism. On the long texts, Olmo-3.1-32B-Instruct was run with at most 512 new tokens and the other models with 4{,}096. This can shorten long outputs and thus affect Hit$_\infty$, but not Hit, because no prediction that counts as a hit needs more than 512 tokens apart from the reasoning tokens of GPT-OSS-20B.

Tables~\ref{tab:oarw_anchors_significance} and~\ref{tab:oarw_anchors_significance_cont} show the paired bootstrap comparison, computed in the same way as for SQuAD (Appendix~\ref{app:squad-detailed-results}), with each subset (paragraphs and long texts) resampled separately.

\begin{figure*}[t]
\centering
\includegraphics[width=\textwidth]{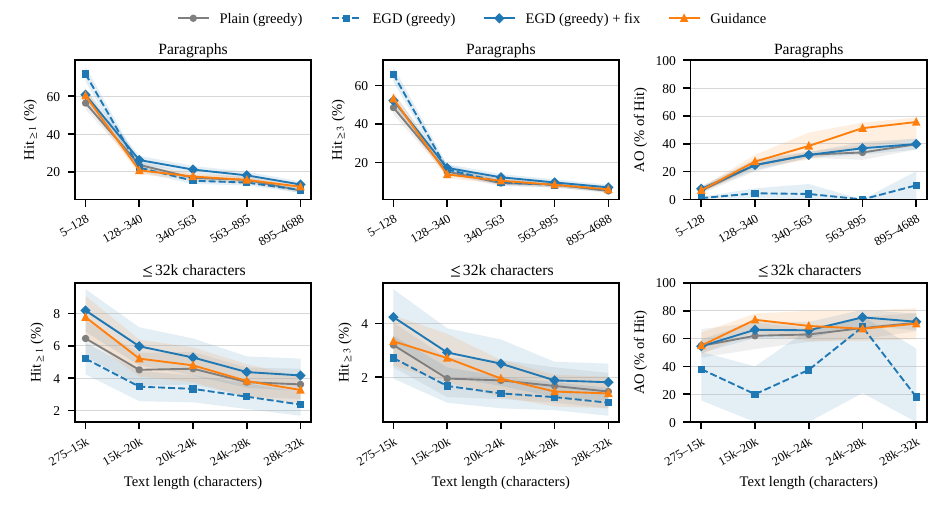}
\caption{OARelatedWork-anchors: context-aware Hit and anchor-only predictions by text length, for paragraphs (top) and texts of at most 32k characters (bottom), averaged over the 6 models. Hit$_{\geq k}$: as Hit, and the prediction adds at least $k$ words on each side of the anchor (or all words the text has on that side if it has fewer); share of all examples. AO: share of the Hit predictions that add no word on either side, i.e.\ only repeat the anchor; computed per model within the bin and averaged over the models. Bands show 95\% bootstrap confidence intervals. Length bins are quintiles of the text length. \textsc{Egd} (greedy, without the fix) has few Hit predictions on long texts (about 60 per model in total), so its AO is noisy there.}
\label{fig:oarw_anchors_context_length}
\end{figure*}

\paragraph{Context-aware Hit.} Table~\ref{tab:oarw_anchors_context} also reports Hit$_{\geq 1}$, Hit$_{\geq 3}$ and AO averaged over the models, Tables~\ref{tab:oarw_anchors_context_per_model} and~\ref{tab:oarw_anchors_context_per_model_cont} per model, and Tables~\ref{tab:oarw_anchors_context_significance} and~\ref{tab:oarw_anchors_context_significance_cont} the paired bootstrap comparison with plain decoding (a separate Holm--Bonferroni family of 140 tests). Anchor-only hits are common: AO is 17--21\% on paragraphs and 63--67\% on long texts for all configurations except our method without the fix, and it grows with the length of the text (Figure~\ref{fig:oarw_anchors_context_length}). Our method with the fix has the highest Hit$_{\geq 1}$ on both subsets and the highest Hit$_{\geq 3}$ on long texts, and it improves significantly over plain decoding on all four context-aware columns with both decoding settings, whereas Guidance does not improve significantly on any of them.

Our method without the fix has the highest Hit$_{\geq 3}$ on paragraphs and almost no anchor-only hits (AO 1.4\% with greedy decoding). This reflects its failure mode rather than better recovery of the context. Without the fix, the output must be a token sequence of the source's own tokenization, and the anchor itself starts and ends on token boundaries of the source for only 7.6\% of the paragraph anchors (5.1\% on long texts; cf.\ 23.4\% of the SQuAD gold answers, Table~\ref{tab:misalignment_evidence}), so the models cannot simply echo the anchor. Instead, they often copy the whole paragraph (Section~\ref{sec:oarelatedwork-anchors-results}). A whole-text copy is a Hit$_{\geq 3}$ exactly when the text has at most ten words on each side of the anchor, which holds for 75.8\% of the shortest paragraphs and almost never for longer texts (Table~\ref{tab:oarw_anchors_whole_copy}). The lead of the configuration without the fix therefore comes from the shortest length bin (Table~\ref{tab:oarw_anchors_context_length}); excluding whole-text copies, our method with the fix has the higher Hit$_{\geq 3}$ in every paragraph length bin. On long texts, the fix improves both context-aware metrics significantly in every length bin.

\begin{table*}[t]
\centering
\small
\setlength{\tabcolsep}{3pt}
\begin{tabular}{lrrrr}
\toprule
Length (chars) & Whole copy is a Hit$_{\geq 3}$ & \multicolumn{2}{c}{Whole copies} & Hit$_{\geq 3}$ not whole \\
 & (\% of texts) & no fix & fix & no fix / fix \\
\midrule
5--127 & 75.8 & 60.2 & 40.6 & 15.7 / 17.4 \\
128--339 & 2.5 & 43.1 & 18.7 & 14.9 / 16.4 \\
340--563 & 0.0 & 39.0 & 15.7 & 9.8 / 12.3 \\
564--893 & 0.0 & 33.6 & 13.9 & 8.3 / 9.6 \\
895--4688 & 0.0 & 37.3 & 15.8 & 5.8 / 7.1 \\
\midrule
All paragraphs & 15.7 & 42.6 & 20.9 & 10.9 / 12.6 \\
\midrule
$\leq$32k documents & 0 in every bin & 0.0--4.9 & 0.0--3.2 &  \\
\bottomrule
\end{tabular}
\caption{OARelatedWork-anchors: whole-text copies and the Hit window, by paragraph length (quintiles, 240 paragraphs each), averaged over the six models, greedy decoding, \textsc{Egd} without and with the fix. A whole-text copy is a Hit$_{\geq 3}$ exactly when the text has at most 10 words on each side of the anchor. Whole copies: \% of the examples whose prediction is the whole text. $\leq$32k: whole copies min--max over its five length bins.}
\label{tab:oarw_anchors_whole_copy}
\end{table*}

\providecommand{\ci}[2]{$^{\textrm{\tiny #2}}_{\textrm{\tiny #1}}$}
\begin{table*}[t]
\centering
\small
\setlength{\tabcolsep}{2.5pt}
\begin{tabular}{lrrrrrrrr}
\toprule
 & \multicolumn{4}{c}{Hit$_{\geq 1}$} & \multicolumn{4}{c}{Hit$_{\geq 3}$} \\
\cmidrule(lr){2-5}\cmidrule(lr){6-9}
Length & Plain & No fix & Fix & $\Delta$ & Plain & No fix & Fix & $\Delta$ \\
\midrule
\multicolumn{9}{c}{\textit{Paragraphs}} \\
\midrule
5--128 & 56.4 & \textbf{71.8} & 60.8 & \textbf{$-$11.0}\ci{$-$13.8}{$-$8.3} & 48.5 & \textbf{65.8} & 52.2 & \textbf{$-$13.7}\ci{$-$16.5}{$-$10.8} \\
128--340 & 23.6 & 22.2 & \textbf{26.2} & \textbf{+4.0}\ci{+1.8}{+6.2} & 15.3 & 16.3 & \textbf{17.2} & +0.8\ci{$-$1.3}{+3.0} \\
340--563 & 16.7 & 15.2 & \textbf{21.1} & \textbf{+5.9}\ci{+3.9}{+7.9} & 9.2 & 9.8 & \textbf{12.3} & \textbf{+2.5}\ci{+0.8}{+4.2} \\
563--895 & 15.6 & 14.2 & \textbf{18.1} & \textbf{+3.8}\ci{+2.0}{+5.7} & 8.6 & 8.3 & \textbf{9.6} & +1.3\ci{$-$0.3}{+2.9} \\
895--4688 & 10.0 & 10.3 & \textbf{13.2} & \textbf{+2.9}\ci{+1.5}{+4.4} & 5.2 & 5.8 & \textbf{7.1} & +1.2\ci{$-$0.1}{+2.6} \\
\midrule
\multicolumn{9}{c}{\textit{$\leq$32k}} \\
\midrule
275--15k & 6.5 & 5.2 & \textbf{8.2} & \textbf{+3.0}\ci{+1.9}{+4.0} & 3.2 & 2.7 & \textbf{4.2} & \textbf{+1.5}\ci{+0.8}{+2.4} \\
15k--20k & 4.5 & 3.5 & \textbf{6.0} & \textbf{+2.5}\ci{+1.5}{+3.5} & 1.9 & 1.7 & \textbf{2.9} & \textbf{+1.2}\ci{+0.5}{+2.0} \\
20k--24k & 4.6 & 3.3 & \textbf{5.3} & \textbf{+1.9}\ci{+1.0}{+2.9} & 1.9 & 1.4 & \textbf{2.5} & \textbf{+1.1}\ci{+0.5}{+1.8} \\
24k--28k & 3.8 & 2.8 & \textbf{4.4} & \textbf{+1.5}\ci{+0.8}{+2.4} & 1.7 & 1.2 & \textbf{1.9} & \textbf{+0.6}\ci{+0.1}{+1.2} \\
28k--32k & 3.6 & 2.4 & \textbf{4.2} & \textbf{+1.8}\ci{+1.0}{+2.6} & 1.5 & 1.0 & \textbf{1.8} & \textbf{+0.8}\ci{+0.2}{+1.3} \\
\bottomrule
\end{tabular}
\caption{OARelatedWork-anchors: context-aware Hit by text length (quintiles of the text length in characters, 240 examples each), averaged over the 6 models, for greedy decoding: plain decoding, \textsc{Egd} without and with the fix. Hit$_{\geq k}$: as Hit, and the prediction adds at least $k$ words on each side of the anchor (or all words the text has on that side if it has fewer). $\Delta$: \textsc{Egd} with minus without the fix, in percentage points, with a 95\% paired bootstrap confidence interval (10{,}000 resamples of the bin's examples); bold: $p<0.05$ (single test per bin, not corrected for multiple comparisons). Best of the three configurations per bin and metric in bold.}
\label{tab:oarw_anchors_context_length}
\end{table*}

\providecommand{\cmark}{\ding{51}}
\providecommand{\xmark}{\ding{55}}
\providecommand{\ci}[2]{$^{\textrm{\tiny #2}}_{\textrm{\tiny #1}}$}

\begin{table*}[t]
\centering
\footnotesize
\setlength{\tabcolsep}{1.5pt}
\begin{tabular}[t]{ccccrrrr}
\toprule
& & & & \multicolumn{4}{c}{Paragraphs} \\
\cmidrule(lr){5-8}
\textsc{Egd} & Decoding & \textsc{Fix} & \textsc{Gui} & Hit & Hit$_{\geq 1}$ & Hit$_{\geq 3}$ & AO \\
\midrule
\multicolumn{8}{c}{\textit{Qwen2.5-0.5B}} \\
\midrule
\xmark & default & \xmark & \xmark & 11.8\ci{10.0}{13.7} & 7.3\ci{5.8}{8.8} & 7.0\ci{5.6}{8.5} & 30.3\ci{22.8}{37.9} \\
\xmark & greedy & \xmark & \xmark & 13.3\ci{11.4}{15.3} & 8.2\ci{6.7}{9.8} & 7.7\ci{6.2}{9.2} & 34.4\ci{27.1}{41.8} \\
\cmidrule(lr){1-8}
\cmark & default & \xmark & \xmark & 15.6\ci{13.5}{17.7} & 14.9\ci{12.9}{16.9} & 14.8\ci{12.8}{16.8} & 1.1\ci{0.0}{2.8} \\
\cmark & default & \cmark & \xmark & \textbf{21.1}\ci{18.8}{23.4} & 10.6\ci{8.8}{12.4} & 9.9\ci{8.3}{11.7} & 40.3\ci{34.4}{46.3} \\
\cmark & greedy & \xmark & \xmark & 15.4\ci{13.3}{17.5} & \textbf{15.1}\ci{13.1}{17.1} & \textbf{14.9}\ci{12.9}{16.9} & 0.0\ci{0.0}{0.0} \\
\cmark & greedy & \cmark & \xmark & 20.8\ci{18.4}{23.1} & 10.5\ci{8.8}{12.3} & 9.9\ci{8.3}{11.7} & 42.2\ci{36.2}{48.4} \\
\cmidrule(lr){1-8}
\xmark & greedy & \xmark & \cmark & 20.4\ci{18.1}{22.8} & 10.6\ci{8.8}{12.3} & 10.1\ci{8.3}{11.8} & 42.0\ci{36.0}{48.2} \\
\midrule
\multicolumn{8}{c}{\textit{Llama-3.2-3B}} \\
\midrule
\xmark & default & \xmark & \xmark & 24.6\ci{22.2}{27.1} & 5.8\ci{4.6}{7.2} & 5.5\ci{4.3}{6.8} & 59.3\ci{53.8}{64.8} \\
\xmark & greedy & \xmark & \xmark & 28.9\ci{26.3}{31.5} & 7.6\ci{6.1}{9.1} & 7.0\ci{5.6}{8.5} & 59.4\ci{54.2}{64.6} \\
\cmidrule(lr){1-8}
\cmark & default & \xmark & \xmark & 16.0\ci{13.9}{18.2} & 13.5\ci{11.6}{15.4} & 12.8\ci{10.9}{14.7} & 5.2\ci{2.3}{8.6} \\
\cmark & default & \cmark & \xmark & 35.9\ci{33.3}{38.7} & 8.4\ci{6.8}{10.0} & 7.1\ci{5.7}{8.6} & 61.0\ci{56.4}{65.6} \\
\cmark & greedy & \xmark & \xmark & 16.4\ci{14.3}{18.5} & \textbf{14.4}\ci{12.4}{16.4} & \textbf{13.6}\ci{11.7}{15.5} & 4.6\ci{2.0}{7.8} \\
\cmark & greedy & \cmark & \xmark & 38.4\ci{35.8}{41.2} & 9.0\ci{7.4}{10.7} & 8.2\ci{6.7}{9.8} & 62.0\ci{57.6}{66.5} \\
\cmidrule(lr){1-8}
\xmark & greedy & \xmark & \cmark & \textbf{42.8}\ci{40.1}{45.7} & 9.8\ci{8.1}{11.4} & 8.8\ci{7.3}{10.5} & 60.9\ci{56.7}{65.1} \\
\midrule
\multicolumn{8}{c}{\textit{Qwen3.5-9B}} \\
\midrule
\xmark & default & \xmark & \xmark & 24.3\ci{21.9}{26.8} & 20.5\ci{18.2}{22.8} & 16.0\ci{13.9}{18.1} & 2.7\ci{1.0}{4.8} \\
\xmark & greedy & \xmark & \xmark & 24.3\ci{21.9}{26.8} & 20.5\ci{18.2}{22.8} & 16.0\ci{13.9}{18.1} & 2.7\ci{1.0}{4.8} \\
\cmidrule(lr){1-8}
\cmark & default & \xmark & \xmark & 18.2\ci{16.0}{20.3} & 17.3\ci{15.2}{19.5} & 15.7\ci{13.6}{17.8} & 0.5\ci{0.0}{1.5} \\
\cmark & default & \cmark & \xmark & \textbf{24.8}\ci{22.3}{27.3} & \textbf{20.8}\ci{18.4}{23.1} & \textbf{16.2}\ci{14.1}{18.3} & 3.4\ci{1.4}{5.5} \\
\cmark & greedy & \xmark & \xmark & 18.2\ci{16.0}{20.3} & 17.3\ci{15.2}{19.5} & 15.7\ci{13.6}{17.8} & 0.5\ci{0.0}{1.5} \\
\cmark & greedy & \cmark & \xmark & \textbf{24.8}\ci{22.3}{27.3} & \textbf{20.8}\ci{18.4}{23.1} & \textbf{16.2}\ci{14.1}{18.3} & 3.4\ci{1.4}{5.5} \\
\cmidrule(lr){1-8}
\xmark & greedy & \xmark & \cmark & 15.8\ci{13.7}{17.8} & 14.3\ci{12.3}{16.3} & 13.8\ci{11.8}{15.8} & 4.8\ci{2.0}{8.0} \\
\bottomrule
\end{tabular}
\hfill
\begin{tabular}[t]{ccccrrrr}
\toprule
& & & & \multicolumn{4}{c}{$\leq$32k} \\
\cmidrule(lr){5-8}
\textsc{Egd} & Decoding & \textsc{Fix} & \textsc{Gui} & Hit & Hit$_{\geq 1}$ & Hit$_{\geq 3}$ & AO \\
\midrule
\multicolumn{8}{c}{\textit{Qwen2.5-0.5B}} \\
\midrule
\xmark & default & \xmark & \xmark & 6.9\ci{5.5}{8.4} & 0.0\ci{0.0}{0.0} & 0.0\ci{0.0}{0.0} & 100.0\ci{100.0}{100.0} \\
\xmark & greedy & \xmark & \xmark & 8.1\ci{6.5}{9.7} & 0.0\ci{0.0}{0.0} & 0.0\ci{0.0}{0.0} & 100.0\ci{100.0}{100.0} \\
\cmidrule(lr){1-8}
\cmark & default & \xmark & \xmark & 0.2\ci{0.0}{0.4} & 0.0\ci{0.0}{0.0} & 0.0\ci{0.0}{0.0} & 100.0\ci{100.0}{100.0} \\
\cmark & default & \cmark & \xmark & 11.3\ci{9.5}{13.1} & \textbf{0.1}\ci{0.0}{0.3} & \textbf{0.1}\ci{0.0}{0.3} & 96.3\ci{92.7}{99.2} \\
\cmark & greedy & \xmark & \xmark & 0.2\ci{0.0}{0.4} & 0.0\ci{0.0}{0.0} & 0.0\ci{0.0}{0.0} & 100.0\ci{100.0}{100.0} \\
\cmark & greedy & \cmark & \xmark & \textbf{11.7}\ci{9.9}{13.5} & \textbf{0.1}\ci{0.0}{0.3} & \textbf{0.1}\ci{0.0}{0.3} & 96.4\ci{93.1}{99.3} \\
\cmidrule(lr){1-8}
\xmark & greedy & \xmark & \cmark & 3.7\ci{2.7}{4.8} & 0.0\ci{0.0}{0.0} & 0.0\ci{0.0}{0.0} & 97.7\ci{92.3}{100.0} \\
\midrule
\multicolumn{8}{c}{\textit{Llama-3.2-3B}} \\
\midrule
\xmark & default & \xmark & \xmark & 23.7\ci{21.3}{26.2} & \textbf{0.0}\ci{0.0}{0.0} & \textbf{0.0}\ci{0.0}{0.0} & 97.5\ci{95.5}{99.2} \\
\xmark & greedy & \xmark & \xmark & 25.6\ci{23.2}{28.1} & \textbf{0.0}\ci{0.0}{0.0} & \textbf{0.0}\ci{0.0}{0.0} & 97.7\ci{95.9}{99.3} \\
\cmidrule(lr){1-8}
\cmark & default & \xmark & \xmark & 0.9\ci{0.4}{1.5} & \textbf{0.0}\ci{0.0}{0.0} & \textbf{0.0}\ci{0.0}{0.0} & 90.9\ci{70.0}{100.0} \\
\cmark & default & \cmark & \xmark & 31.3\ci{28.8}{33.9} & \textbf{0.0}\ci{0.0}{0.0} & \textbf{0.0}\ci{0.0}{0.0} & 97.3\ci{95.6}{98.9} \\
\cmark & greedy & \xmark & \xmark & 1.0\ci{0.5}{1.6} & \textbf{0.0}\ci{0.0}{0.0} & \textbf{0.0}\ci{0.0}{0.0} & 75.0\ci{50.0}{100.0} \\
\cmark & greedy & \cmark & \xmark & \textbf{33.1}\ci{30.4}{35.8} & \textbf{0.0}\ci{0.0}{0.0} & \textbf{0.0}\ci{0.0}{0.0} & 97.0\ci{95.2}{98.5} \\
\cmidrule(lr){1-8}
\xmark & greedy & \xmark & \cmark & 21.6\ci{19.3}{24.0} & \textbf{0.0}\ci{0.0}{0.0} & \textbf{0.0}\ci{0.0}{0.0} & 96.5\ci{94.2}{98.6} \\
\midrule
\multicolumn{8}{c}{\textit{Qwen3.5-9B}} \\
\midrule
\xmark & default & \xmark & \xmark & 3.5\ci{2.5}{4.6} & 2.2\ci{1.4}{3.0} & 1.4\ci{0.8}{2.2} & 16.7\ci{6.0}{28.6} \\
\xmark & greedy & \xmark & \xmark & 3.5\ci{2.5}{4.6} & 2.2\ci{1.4}{3.0} & 1.4\ci{0.8}{2.2} & 16.7\ci{6.0}{28.6} \\
\cmidrule(lr){1-8}
\cmark & default & \xmark & \xmark & 0.8\ci{0.3}{1.3} & 0.4\ci{0.1}{0.8} & 0.2\ci{0.0}{0.4} & 22.2\ci{0.0}{54.5} \\
\cmark & default & \cmark & \xmark & \textbf{7.8}\ci{6.3}{9.4} & \textbf{2.5}\ci{1.7}{3.4} & \textbf{1.6}\ci{0.9}{2.3} & 46.8\ci{36.6}{57.0} \\
\cmark & greedy & \xmark & \xmark & 0.8\ci{0.3}{1.3} & 0.4\ci{0.1}{0.8} & 0.2\ci{0.0}{0.4} & 22.2\ci{0.0}{54.5} \\
\cmark & greedy & \cmark & \xmark & 7.4\ci{6.0}{8.9} & 2.4\ci{1.6}{3.3} & \textbf{1.6}\ci{0.9}{2.3} & 47.2\ci{36.6}{57.9} \\
\cmidrule(lr){1-8}
\xmark & greedy & \xmark & \cmark & 1.2\ci{0.6}{1.8} & 0.3\ci{0.1}{0.7} & 0.2\ci{0.0}{0.4} & 42.9\ci{16.7}{70.6} \\
\bottomrule
\end{tabular}
\caption{OARelatedWork-anchors with context-aware Hit per model (1{,}200 examples per subset; left: Paragraphs, right: $\leq$32k; continued in Table~\ref{tab:oarw_anchors_context_per_model_cont}). Super- and subscripts: 95\% bootstrap confidence interval (10{,}000 resamples of the examples of each subset). Hit: share of predictions (\%) that are a verbatim substring of the text, contain the anchor and extend it by at most 10 words on each side (the task asks for about five; longer predictions are not counted, nothing is cut); Hit$_{\geq k}$: as Hit, and the prediction also adds at least $k$ words on each side of the anchor, or all the words the text has on that side if it has fewer (completing a word cut by the anchor does not count as an added word); AO: share of the Hit predictions (\%, not of all predictions) that add no word on either side although the text has words there, i.e.\ only repeat the anchor (possibly completing its cut words); empty predictions count as none of them. \textit{Paragraphs}: the text is a single paragraph; \textit{$\leq$32k}: the text has at most 32{,}000 characters. --: no Hit prediction. Best value per model and column in bold (not for AO).}
\label{tab:oarw_anchors_context_per_model}
\end{table*}

\begin{table*}[t]
\centering
\footnotesize
\setlength{\tabcolsep}{1.5pt}
\begin{tabular}[t]{ccccrrrr}
\toprule
& & & & \multicolumn{4}{c}{Paragraphs} \\
\cmidrule(lr){5-8}
\textsc{Egd} & Decoding & \textsc{Fix} & \textsc{Gui} & Hit & Hit$_{\geq 1}$ & Hit$_{\geq 3}$ & AO \\
\midrule
\multicolumn{8}{c}{\textit{GPT-OSS-20B}} \\
\midrule
\xmark & default & \xmark & \xmark & 69.2\ci{66.5}{71.8} & 63.2\ci{60.4}{65.9} & 44.8\ci{42.0}{47.6} & 0.4\ci{0.0}{0.8} \\
\xmark & greedy & \xmark & \xmark & 69.0\ci{66.4}{71.6} & 63.6\ci{60.9}{66.3} & 43.6\ci{40.8}{46.4} & 0.0\ci{0.0}{0.0} \\
\cmidrule(lr){1-8}
\cmark & default & \xmark & \xmark & 67.3\ci{64.6}{69.9} & 62.5\ci{59.8}{65.3} & 47.8\ci{45.0}{50.7} & 0.1\ci{0.0}{0.4} \\
\cmark & default & \cmark & \xmark & 74.4\ci{71.9}{76.9} & 67.8\ci{65.1}{70.4} & 47.1\ci{44.3}{49.8} & 0.2\ci{0.0}{0.6} \\
\cmark & greedy & \xmark & \xmark & 72.0\ci{69.5}{74.5} & 66.5\ci{63.8}{69.2} & 47.5\ci{44.7}{50.3} & 0.2\ci{0.0}{0.6} \\
\cmark & greedy & \cmark & \xmark & \textbf{78.3}\ci{75.9}{80.7} & \textbf{70.0}\ci{67.4}{72.7} & \textbf{48.7}\ci{45.8}{51.5} & 0.5\ci{0.1}{1.1} \\
\cmidrule(lr){1-8}
\xmark & greedy & \xmark & \cmark & 75.8\ci{73.3}{78.2} & 65.0\ci{62.3}{67.7} & 44.8\ci{41.9}{47.6} & 0.9\ci{0.3}{1.5} \\
\midrule
\multicolumn{8}{c}{\textit{Olmo-3.1-32B-Instruct}} \\
\midrule
\xmark & default & \xmark & \xmark & 25.6\ci{23.1}{28.1} & 16.1\ci{14.0}{18.2} & 10.5\ci{8.8}{12.3} & 9.1\ci{6.0}{12.5} \\
\xmark & greedy & \xmark & \xmark & 24.8\ci{22.3}{27.3} & 15.3\ci{13.3}{17.3} & 10.8\ci{9.0}{12.5} & 11.1\ci{7.6}{14.7} \\
\cmidrule(lr){1-8}
\cmark & default & \xmark & \xmark & 24.7\ci{22.3}{27.1} & \textbf{19.2}\ci{16.9}{21.4} & \textbf{15.4}\ci{13.4}{17.5} & 2.7\ci{1.0}{4.7} \\
\cmark & default & \cmark & \xmark & \textbf{28.8}\ci{26.2}{31.3} & 17.2\ci{15.0}{19.3} & 11.6\ci{9.8}{13.4} & 11.0\ci{7.8}{14.4} \\
\cmark & greedy & \xmark & \xmark & 23.3\ci{20.8}{25.7} & 18.3\ci{16.1}{20.6} & 15.2\ci{13.1}{17.3} & 2.5\ci{0.8}{4.5} \\
\cmark & greedy & \cmark & \xmark & 28.7\ci{26.1}{31.2} & 16.8\ci{14.7}{18.9} & 12.0\ci{10.2}{13.8} & 13.1\ci{9.6}{16.8} \\
\cmidrule(lr){1-8}
\xmark & greedy & \xmark & \cmark & 26.0\ci{23.5}{28.5} & 15.7\ci{13.6}{17.8} & 11.5\ci{9.7}{13.3} & 13.1\ci{9.5}{17.0} \\
\midrule
\multicolumn{8}{c}{\textit{Llama-3.3-70B}} \\
\midrule
\xmark & default & \xmark & \xmark & 36.8\ci{34.0}{39.5} & 31.1\ci{28.5}{33.8} & 18.8\ci{16.6}{21.0} & 0.5\ci{0.0}{1.2} \\
\xmark & greedy & \xmark & \xmark & 36.9\ci{34.2}{39.8} & 31.8\ci{29.1}{34.4} & 19.1\ci{16.8}{21.3} & 1.1\ci{0.2}{2.2} \\
\cmidrule(lr){1-8}
\cmark & default & \xmark & \xmark & 31.7\ci{29.0}{34.3} & 28.3\ci{25.7}{30.8} & 19.9\ci{17.7}{22.2} & 0.8\ci{0.0}{1.8} \\
\cmark & default & \cmark & \xmark & 47.6\ci{44.8}{50.5} & 40.1\ci{37.3}{42.8} & 22.9\ci{20.5}{25.3} & 1.2\ci{0.4}{2.2} \\
\cmark & greedy & \xmark & \xmark & 32.0\ci{29.3}{34.7} & 28.8\ci{26.2}{31.3} & 20.4\ci{18.1}{22.8} & 0.8\ci{0.0}{1.8} \\
\cmark & greedy & \cmark & \xmark & \textbf{47.8}\ci{45.0}{50.7} & \textbf{40.2}\ci{37.3}{42.9} & \textbf{23.0}\ci{20.6}{25.4} & 1.6\ci{0.7}{2.7} \\
\cmidrule(lr){1-8}
\xmark & greedy & \xmark & \cmark & 44.6\ci{41.8}{47.4} & 36.0\ci{33.3}{38.8} & 21.1\ci{18.8}{23.4} & 1.1\ci{0.4}{2.1} \\
\bottomrule
\end{tabular}
\hfill
\begin{tabular}[t]{ccccrrrr}
\toprule
& & & & \multicolumn{4}{c}{$\leq$32k} \\
\cmidrule(lr){5-8}
\textsc{Egd} & Decoding & \textsc{Fix} & \textsc{Gui} & Hit & Hit$_{\geq 1}$ & Hit$_{\geq 3}$ & AO \\
\midrule
\multicolumn{8}{c}{\textit{GPT-OSS-20B}} \\
\midrule
\xmark & default & \xmark & \xmark & 31.3\ci{28.8}{33.9} & 23.6\ci{21.2}{26.0} & 9.8\ci{8.2}{11.5} & 4.3\ci{2.4}{6.4} \\
\xmark & greedy & \xmark & \xmark & 33.9\ci{31.2}{36.6} & 24.9\ci{22.5}{27.3} & 10.5\ci{8.8}{12.3} & 6.1\ci{3.9}{8.6} \\
\cmidrule(lr){1-8}
\cmark & default & \xmark & \xmark & 22.5\ci{20.2}{24.8} & 18.0\ci{15.8}{20.3} & 8.8\ci{7.3}{10.5} & 0.4\ci{0.0}{1.2} \\
\cmark & default & \cmark & \xmark & 37.5\ci{34.8}{40.3} & 27.9\ci{25.4}{30.4} & \textbf{13.4}\ci{11.6}{15.4} & 6.7\ci{4.5}{9.0} \\
\cmark & greedy & \xmark & \xmark & 25.2\ci{22.8}{27.6} & 19.8\ci{17.6}{22.1} & 9.3\ci{7.7}{11.0} & 1.3\ci{0.3}{2.8} \\
\cmark & greedy & \cmark & \xmark & \textbf{44.9}\ci{42.2}{47.7} & \textbf{28.8}\ci{26.3}{31.4} & \textbf{13.4}\ci{11.5}{15.4} & 18.4\ci{15.1}{21.7} \\
\cmidrule(lr){1-8}
\xmark & greedy & \xmark & \cmark & 42.6\ci{39.8}{45.3} & 26.0\ci{23.5}{28.4} & 11.3\ci{9.5}{13.1} & 19.4\ci{15.9}{22.9} \\
\midrule
\multicolumn{8}{c}{\textit{Olmo-3.1-32B-Instruct}} \\
\midrule
\xmark & default & \xmark & \xmark & 10.3\ci{8.7}{12.1} & \textbf{0.3}\ci{0.0}{0.6} & 0.1\ci{0.0}{0.3} & 88.7\ci{82.8}{93.9} \\
\xmark & greedy & \xmark & \xmark & 11.2\ci{9.4}{12.9} & 0.1\ci{0.0}{0.3} & 0.1\ci{0.0}{0.3} & 91.0\ci{85.9}{95.5} \\
\cmidrule(lr){1-8}
\cmark & default & \xmark & \xmark & 0.8\ci{0.3}{1.3} & 0.1\ci{0.0}{0.3} & 0.1\ci{0.0}{0.3} & 44.4\ci{11.1}{80.0} \\
\cmark & default & \cmark & \xmark & 12.8\ci{11.0}{14.8} & \textbf{0.3}\ci{0.0}{0.6} & \textbf{0.2}\ci{0.0}{0.4} & 85.1\ci{79.2}{90.5} \\
\cmark & greedy & \xmark & \xmark & 0.7\ci{0.3}{1.2} & 0.1\ci{0.0}{0.3} & 0.1\ci{0.0}{0.3} & 37.5\ci{0.0}{75.0} \\
\cmark & greedy & \cmark & \xmark & \textbf{14.1}\ci{12.2}{16.1} & 0.1\ci{0.0}{0.3} & 0.1\ci{0.0}{0.3} & 85.2\ci{79.6}{90.4} \\
\cmidrule(lr){1-8}
\xmark & greedy & \xmark & \cmark & 11.1\ci{9.4}{12.9} & \textbf{0.3}\ci{0.1}{0.7} & \textbf{0.2}\ci{0.0}{0.4} & 80.5\ci{73.5}{87.1} \\
\midrule
\multicolumn{8}{c}{\textit{Llama-3.3-70B}} \\
\midrule
\xmark & default & \xmark & \xmark & 2.5\ci{1.7}{3.4} & 0.3\ci{0.0}{0.6} & 0.1\ci{0.0}{0.3} & 70.0\ci{52.4}{85.7} \\
\xmark & greedy & \xmark & \xmark & 2.8\ci{1.8}{3.8} & 0.3\ci{0.1}{0.7} & 0.2\ci{0.0}{0.4} & 72.7\ci{56.7}{87.5} \\
\cmidrule(lr){1-8}
\cmark & default & \xmark & \xmark & 1.6\ci{0.9}{2.3} & 0.4\ci{0.1}{0.8} & 0.2\ci{0.0}{0.4} & 26.3\ci{6.7}{47.6} \\
\cmark & default & \cmark & \xmark & 21.5\ci{19.3}{23.9} & 1.9\ci{1.2}{2.8} & 0.6\ci{0.2}{1.1} & 61.6\ci{55.4}{67.6} \\
\cmark & greedy & \xmark & \xmark & 1.5\ci{0.8}{2.3} & 0.3\ci{0.1}{0.7} & 0.1\ci{0.0}{0.3} & 27.8\ci{7.4}{50.0} \\
\cmark & greedy & \cmark & \xmark & 22.1\ci{19.8}{24.4} & 2.2\ci{1.3}{3.0} & 0.8\ci{0.3}{1.4} & 57.4\ci{51.4}{63.5} \\
\cmidrule(lr){1-8}
\xmark & greedy & \xmark & \cmark & \textbf{30.9}\ci{28.3}{33.6} & \textbf{3.2}\ci{2.2}{4.2} & \textbf{1.4}\ci{0.8}{2.1} & 57.4\ci{52.5}{62.5} \\
\bottomrule
\end{tabular}
\caption{Continuation of Table~\ref{tab:oarw_anchors_context_per_model}.}
\label{tab:oarw_anchors_context_per_model_cont}
\end{table*}

\providecommand{\cmark}{\ding{51}}
\providecommand{\xmark}{\ding{55}}
\providecommand{\ci}[2]{$^{\textrm{\tiny #2}}_{\textrm{\tiny #1}}$}

\begin{table*}[t]
\centering
\footnotesize
\setlength{\tabcolsep}{1.5pt}
\begin{tabular}[t]{ccccrr}
\toprule
& & & & \multicolumn{2}{c}{$\Delta$ (percentage points)} \\
\cmidrule(lr){5-6}
& & & & \multicolumn{2}{c}{Paragraphs} \\
\cmidrule(lr){5-6}
\textsc{Egd} & Decoding & \textsc{Fix} & \textsc{Gui} & Hit$_{\geq 1}$ & Hit$_{\geq 3}$ \\
\midrule
\multicolumn{6}{c}{\textit{Average}} \\
\midrule
\cmark & default & \xmark & \xmark & \textbf{+2.0}\ci{+0.9}{+3.1} & \textbf{+3.9}\ci{+2.9}{+5.0} \\
\cmark & default & \cmark & \xmark & \textbf{+3.5}\ci{+2.7}{+4.2} & \textbf{+2.0}\ci{+1.3}{+2.7} \\
\cmark & greedy & \xmark & \xmark & \textbf{+2.3}\ci{+1.3}{+3.2} & \textbf{+3.9}\ci{+3.0}{+4.8} \\
\cmark & greedy & \cmark & \xmark & \textbf{+3.4}\ci{+2.8}{+4.0} & \textbf{+2.3}\ci{+1.8}{+2.8} \\
\xmark & greedy & \xmark & \cmark & +0.7\ci{$-$0.1}{+1.5} & +1.0\ci{+0.3}{+1.7} \\
\midrule
\multicolumn{6}{c}{\textit{Qwen2.5-0.5B}} \\
\midrule
\cmark & default & \xmark & \xmark & \textbf{+7.7}\ci{+6.2}{+9.3} & \textbf{+7.8}\ci{+6.3}{+9.3} \\
\cmark & default & \cmark & \xmark & \textbf{+3.3}\ci{+2.2}{+4.6} & \textbf{+2.9}\ci{+1.8}{+4.2} \\
\cmark & greedy & \xmark & \xmark & \textbf{+6.9}\ci{+5.5}{+8.4} & \textbf{+7.3}\ci{+5.8}{+8.8} \\
\cmark & greedy & \cmark & \xmark & \textbf{+2.3}\ci{+1.5}{+3.3} & \textbf{+2.3}\ci{+1.4}{+3.2} \\
\xmark & greedy & \xmark & \cmark & \textbf{+2.4}\ci{+1.3}{+3.5} & \textbf{+2.4}\ci{+1.3}{+3.5} \\
\midrule
\multicolumn{6}{c}{\textit{Llama-3.2-3B}} \\
\midrule
\cmark & default & \xmark & \xmark & \textbf{+7.7}\ci{+5.9}{+9.4} & \textbf{+7.3}\ci{+5.5}{+9.0} \\
\cmark & default & \cmark & \xmark & \textbf{+2.6}\ci{+1.3}{+4.0} & +1.6\ci{+0.3}{+2.9} \\
\cmark & greedy & \xmark & \xmark & \textbf{+6.8}\ci{+5.4}{+8.3} & \textbf{+6.6}\ci{+5.2}{+8.1} \\
\cmark & greedy & \cmark & \xmark & \textbf{+1.4}\ci{+0.8}{+2.1} & \textbf{+1.2}\ci{+0.6}{+1.8} \\
\xmark & greedy & \xmark & \cmark & +2.2\ci{+0.9}{+3.4} & +1.8\ci{+0.6}{+3.1} \\
\midrule
\multicolumn{6}{c}{\textit{Qwen3.5-9B}} \\
\midrule
\cmark & default & \xmark & \xmark & $-$3.2\ci{$-$5.0}{$-$1.3} & $-$0.3\ci{$-$2.1}{+1.4} \\
\cmark & default & \cmark & \xmark & +0.3\ci{$-$0.1}{+0.7} & +0.2\ci{$-$0.2}{+0.5} \\
\cmark & greedy & \xmark & \xmark & $-$3.2\ci{$-$5.0}{$-$1.3} & $-$0.3\ci{$-$2.1}{+1.4} \\
\cmark & greedy & \cmark & \xmark & +0.3\ci{$-$0.1}{+0.7} & +0.2\ci{$-$0.2}{+0.5} \\
\xmark & greedy & \xmark & \cmark & \textbf{$-$6.3}\ci{$-$8.2}{$-$4.3} & $-$2.3\ci{$-$4.0}{$-$0.5} \\
\bottomrule
\end{tabular}
\hfill
\begin{tabular}[t]{ccccrr}
\toprule
& & & & \multicolumn{2}{c}{$\Delta$ (percentage points)} \\
\cmidrule(lr){5-6}
& & & & \multicolumn{2}{c}{$\leq$32k} \\
\cmidrule(lr){5-6}
\textsc{Egd} & Decoding & \textsc{Fix} & \textsc{Gui} & Hit$_{\geq 1}$ & Hit$_{\geq 3}$ \\
\midrule
\multicolumn{6}{c}{\textit{Average}} \\
\midrule
\cmark & default & \xmark & \xmark & \textbf{$-$1.2}\ci{$-$1.7}{$-$0.8} & $-$0.4\ci{$-$0.7}{0.0} \\
\cmark & default & \cmark & \xmark & \textbf{+1.1}\ci{+0.6}{+1.5} & \textbf{+0.7}\ci{+0.4}{+1.1} \\
\cmark & greedy & \xmark & \xmark & \textbf{$-$1.1}\ci{$-$1.6}{$-$0.7} & $-$0.4\ci{$-$0.8}{$-$0.1} \\
\cmark & greedy & \cmark & \xmark & \textbf{+1.0}\ci{+0.6}{+1.4} & \textbf{+0.6}\ci{+0.3}{+1.0} \\
\xmark & greedy & \xmark & \cmark & +0.4\ci{$-$0.1}{+0.8} & +0.1\ci{$-$0.2}{+0.5} \\
\midrule
\multicolumn{6}{c}{\textit{Qwen2.5-0.5B}} \\
\midrule
\cmark & default & \xmark & \xmark & 0.0\ci{0.0}{0.0} & 0.0\ci{0.0}{0.0} \\
\cmark & default & \cmark & \xmark & +0.1\ci{0.0}{+0.3} & +0.1\ci{0.0}{+0.3} \\
\cmark & greedy & \xmark & \xmark & 0.0\ci{0.0}{0.0} & 0.0\ci{0.0}{0.0} \\
\cmark & greedy & \cmark & \xmark & +0.1\ci{0.0}{+0.3} & +0.1\ci{0.0}{+0.3} \\
\xmark & greedy & \xmark & \cmark & 0.0\ci{0.0}{0.0} & 0.0\ci{0.0}{0.0} \\
\midrule
\multicolumn{6}{c}{\textit{Llama-3.2-3B}} \\
\midrule
\cmark & default & \xmark & \xmark & 0.0\ci{0.0}{0.0} & 0.0\ci{0.0}{0.0} \\
\cmark & default & \cmark & \xmark & 0.0\ci{0.0}{0.0} & 0.0\ci{0.0}{0.0} \\
\cmark & greedy & \xmark & \xmark & 0.0\ci{0.0}{0.0} & 0.0\ci{0.0}{0.0} \\
\cmark & greedy & \cmark & \xmark & 0.0\ci{0.0}{0.0} & 0.0\ci{0.0}{0.0} \\
\xmark & greedy & \xmark & \cmark & 0.0\ci{0.0}{0.0} & 0.0\ci{0.0}{0.0} \\
\midrule
\multicolumn{6}{c}{\textit{Qwen3.5-9B}} \\
\midrule
\cmark & default & \xmark & \xmark & \textbf{$-$1.8}\ci{$-$2.5}{$-$1.1} & \textbf{$-$1.3}\ci{$-$1.9}{$-$0.7} \\
\cmark & default & \cmark & \xmark & +0.3\ci{+0.1}{+0.7} & +0.2\ci{0.0}{+0.4} \\
\cmark & greedy & \xmark & \xmark & \textbf{$-$1.8}\ci{$-$2.5}{$-$1.1} & \textbf{$-$1.3}\ci{$-$1.9}{$-$0.7} \\
\cmark & greedy & \cmark & \xmark & +0.3\ci{0.0}{+0.6} & +0.2\ci{0.0}{+0.4} \\
\xmark & greedy & \xmark & \cmark & \textbf{$-$1.8}\ci{$-$2.7}{$-$1.0} & \textbf{$-$1.3}\ci{$-$1.9}{$-$0.7} \\
\bottomrule
\end{tabular}
\caption{Paired bootstrap comparison on OARelatedWork-anchors (left: Paragraphs{,} right: $\leq$32k; continued in Table~\ref{tab:oarw_anchors_context_significance_cont}). $\Delta$: difference in percentage points between the configuration and plain decoding with the same decoding (no \textsc{Egd}{,} no \textsc{Gui}{,} same Decoding){,} measured on the same examples. Super- and subscripts: 95\% paired bootstrap confidence interval of the difference (1{,}000{,}000 resamples of the examples of each subset; for the average{,} the same examples are resampled for all models). Bold: significant at $p<0.05$ after Holm--Bonferroni correction over all 140 tests in the table. Columns as in Table~\ref{tab:oarw_anchors_context_per_model}.}
\label{tab:oarw_anchors_context_significance}
\end{table*}

\begin{table*}[t]
\centering
\footnotesize
\setlength{\tabcolsep}{1.5pt}
\begin{tabular}[t]{ccccrr}
\toprule
& & & & \multicolumn{2}{c}{$\Delta$ (percentage points)} \\
\cmidrule(lr){5-6}
& & & & \multicolumn{2}{c}{Paragraphs} \\
\cmidrule(lr){5-6}
\textsc{Egd} & Decoding & \textsc{Fix} & \textsc{Gui} & Hit$_{\geq 1}$ & Hit$_{\geq 3}$ \\
\midrule
\multicolumn{6}{c}{\textit{GPT-OSS-20B}} \\
\midrule
\cmark & default & \xmark & \xmark & $-$0.7\ci{$-$4.1}{+2.8} & +3.0\ci{$-$0.3}{+6.3} \\
\cmark & default & \cmark & \xmark & +4.6\ci{+1.3}{+7.8} & +2.3\ci{$-$0.9}{+5.4} \\
\cmark & greedy & \xmark & \xmark & +2.9\ci{+0.8}{+5.0} & \textbf{+3.9}\ci{+2.2}{+5.7} \\
\cmark & greedy & \cmark & \xmark & \textbf{+6.4}\ci{+3.8}{+9.1} & \textbf{+5.1}\ci{+2.5}{+7.8} \\
\xmark & greedy & \xmark & \cmark & +1.4\ci{$-$1.4}{+4.3} & +1.2\ci{$-$1.6}{+3.9} \\
\midrule
\multicolumn{6}{c}{\textit{Olmo-3.1-32B-Instruct}} \\
\midrule
\cmark & default & \xmark & \xmark & +3.1\ci{+1.0}{+5.2} & \textbf{+4.9}\ci{+3.1}{+6.8} \\
\cmark & default & \cmark & \xmark & +1.1\ci{$-$0.5}{+2.7} & +1.1\ci{$-$0.3}{+2.5} \\
\cmark & greedy & \xmark & \xmark & +3.1\ci{+1.2}{+5.0} & \textbf{+4.4}\ci{+2.8}{+6.2} \\
\cmark & greedy & \cmark & \xmark & \textbf{+1.5}\ci{+0.8}{+2.2} & \textbf{+1.3}\ci{+0.7}{+1.9} \\
\xmark & greedy & \xmark & \cmark & +0.4\ci{$-$0.8}{+1.7} & +0.8\ci{$-$0.4}{+1.9} \\
\midrule
\multicolumn{6}{c}{\textit{Llama-3.3-70B}} \\
\midrule
\cmark & default & \xmark & \xmark & $-$2.8\ci{$-$5.4}{$-$0.3} & +1.1\ci{$-$1.2}{+3.3} \\
\cmark & default & \cmark & \xmark & \textbf{+9.0}\ci{+7.0}{+11.0} & \textbf{+4.1}\ci{+2.5}{+5.8} \\
\cmark & greedy & \xmark & \xmark & $-$3.0\ci{$-$5.5}{$-$0.5} & +1.3\ci{$-$0.8}{+3.5} \\
\cmark & greedy & \cmark & \xmark & \textbf{+8.4}\ci{+6.9}{+10.0} & \textbf{+3.9}\ci{+2.8}{+5.1} \\
\xmark & greedy & \xmark & \cmark & \textbf{+4.3}\ci{+2.2}{+6.3} & +2.0\ci{+0.3}{+3.7} \\
\bottomrule
\end{tabular}
\hfill
\begin{tabular}[t]{ccccrr}
\toprule
& & & & \multicolumn{2}{c}{$\Delta$ (percentage points)} \\
\cmidrule(lr){5-6}
& & & & \multicolumn{2}{c}{$\leq$32k} \\
\cmidrule(lr){5-6}
\textsc{Egd} & Decoding & \textsc{Fix} & \textsc{Gui} & Hit$_{\geq 1}$ & Hit$_{\geq 3}$ \\
\midrule
\multicolumn{6}{c}{\textit{GPT-OSS-20B}} \\
\midrule
\cmark & default & \xmark & \xmark & \textbf{$-$5.6}\ci{$-$8.3}{$-$2.9} & $-$1.0\ci{$-$3.0}{+1.0} \\
\cmark & default & \cmark & \xmark & +4.3\ci{+1.7}{+7.0} & +3.6\ci{+1.4}{+5.8} \\
\cmark & greedy & \xmark & \xmark & \textbf{$-$5.1}\ci{$-$7.5}{$-$2.7} & $-$1.2\ci{$-$3.1}{+0.8} \\
\cmark & greedy & \cmark & \xmark & \textbf{+3.9}\ci{+1.8}{+6.1} & +2.9\ci{+1.1}{+4.8} \\
\xmark & greedy & \xmark & \cmark & +1.1\ci{$-$1.3}{+3.4} & +0.8\ci{$-$1.2}{+2.7} \\
\midrule
\multicolumn{6}{c}{\textit{Olmo-3.1-32B-Instruct}} \\
\midrule
\cmark & default & \xmark & \xmark & $-$0.2\ci{$-$0.5}{+0.2} & 0.0\ci{$-$0.3}{+0.3} \\
\cmark & default & \cmark & \xmark & 0.0\ci{$-$0.4}{+0.4} & +0.1\ci{$-$0.2}{+0.4} \\
\cmark & greedy & \xmark & \xmark & 0.0\ci{$-$0.3}{+0.3} & 0.0\ci{$-$0.3}{+0.3} \\
\cmark & greedy & \cmark & \xmark & 0.0\ci{0.0}{0.0} & 0.0\ci{0.0}{0.0} \\
\xmark & greedy & \xmark & \cmark & +0.3\ci{0.0}{+0.6} & +0.1\ci{0.0}{+0.3} \\
\midrule
\multicolumn{6}{c}{\textit{Llama-3.3-70B}} \\
\midrule
\cmark & default & \xmark & \xmark & +0.2\ci{$-$0.3}{+0.7} & +0.1\ci{$-$0.2}{+0.4} \\
\cmark & default & \cmark & \xmark & \textbf{+1.7}\ci{+1.0}{+2.4} & +0.5\ci{+0.2}{+0.9} \\
\cmark & greedy & \xmark & \xmark & 0.0\ci{$-$0.5}{+0.5} & $-$0.1\ci{$-$0.4}{+0.2} \\
\cmark & greedy & \cmark & \xmark & \textbf{+1.8}\ci{+1.1}{+2.7} & +0.7\ci{+0.3}{+1.2} \\
\xmark & greedy & \xmark & \cmark & \textbf{+2.8}\ci{+1.8}{+3.8} & \textbf{+1.3}\ci{+0.7}{+1.9} \\
\bottomrule
\end{tabular}
\caption{Continuation of Table~\ref{tab:oarw_anchors_context_significance}.}
\label{tab:oarw_anchors_context_significance_cont}
\end{table*}

\begin{table*}[t]
\centering
\footnotesize
\setlength{\tabcolsep}{1.5pt}
\begin{tabular}[t]{ccccrrr}
\toprule
& & & & \multicolumn{3}{c}{Paragraphs} \\
\cmidrule(lr){5-7}
\textsc{Egd} & Decoding & \textsc{Fix} & \textsc{Gui} & Hit & Hit$_\infty$ & Sub \\
\midrule
\multicolumn{7}{c}{\textit{Qwen2.5-0.5B}} \\
\midrule
\xmark & default & \xmark & \xmark & 11.8\ci{10.0}{13.7} & 52.4\ci{49.5}{55.3} & 63.8\ci{60.9}{66.5} \\
\xmark & greedy & \xmark & \xmark & 13.3\ci{11.4}{15.3} & 58.9\ci{56.0}{61.7} & 69.2\ci{66.4}{71.8} \\
\cmidrule(lr){1-7}
\cmark & default & \xmark & \xmark & 15.6\ci{13.5}{17.7} & 89.8\ci{88.1}{91.5} & \textbf{100.0}\ci{100.0}{100.0} \\
\cmark & default & \cmark & \xmark & \textbf{21.1}\ci{18.8}{23.4} & 81.0\ci{78.8}{83.3} & \textbf{100.0}\ci{100.0}{100.0} \\
\cmark & greedy & \xmark & \xmark & 15.4\ci{13.3}{17.5} & \textbf{91.8}\ci{90.3}{93.3} & \textbf{100.0}\ci{100.0}{100.0} \\
\cmark & greedy & \cmark & \xmark & 20.8\ci{18.4}{23.1} & 83.5\ci{81.3}{85.6} & \textbf{100.0}\ci{100.0}{100.0} \\
\cmidrule(lr){1-7}
\xmark & greedy & \xmark & \cmark & 20.4\ci{18.1}{22.8} & 77.3\ci{74.9}{79.7} & 98.4\ci{97.7}{99.1} \\
\midrule
\multicolumn{7}{c}{\textit{Llama-3.2-3B}} \\
\midrule
\xmark & default & \xmark & \xmark & 24.6\ci{22.2}{27.1} & 42.0\ci{39.3}{44.8} & 61.1\ci{58.4}{63.8} \\
\xmark & greedy & \xmark & \xmark & 28.9\ci{26.3}{31.5} & 51.7\ci{48.8}{54.5} & 70.5\ci{67.9}{73.1} \\
\cmidrule(lr){1-7}
\cmark & default & \xmark & \xmark & 16.0\ci{13.9}{18.2} & 85.3\ci{83.2}{87.3} & \textbf{100.0}\ci{100.0}{100.0} \\
\cmark & default & \cmark & \xmark & 35.9\ci{33.3}{38.7} & 67.4\ci{64.8}{70.1} & \textbf{100.0}\ci{100.0}{100.0} \\
\cmark & greedy & \xmark & \xmark & 16.4\ci{14.3}{18.5} & \textbf{89.2}\ci{87.4}{90.9} & \textbf{100.0}\ci{100.0}{100.0} \\
\cmark & greedy & \cmark & \xmark & 38.4\ci{35.8}{41.2} & 70.5\ci{67.9}{73.1} & \textbf{100.0}\ci{100.0}{100.0} \\
\cmidrule(lr){1-7}
\xmark & greedy & \xmark & \cmark & \textbf{42.8}\ci{40.1}{45.7} & 69.1\ci{66.5}{71.8} & 99.8\ci{99.6}{100.0} \\
\midrule
\multicolumn{7}{c}{\textit{Qwen3.5-9B}} \\
\midrule
\xmark & default & \xmark & \xmark & 24.3\ci{21.9}{26.8} & 89.7\ci{87.9}{91.3} & 95.5\ci{94.3}{96.7} \\
\xmark & greedy & \xmark & \xmark & 24.3\ci{21.9}{26.8} & 89.7\ci{87.9}{91.3} & 95.5\ci{94.3}{96.7} \\
\cmidrule(lr){1-7}
\cmark & default & \xmark & \xmark & 18.2\ci{16.0}{20.3} & 90.3\ci{88.7}{92.0} & \textbf{100.0}\ci{100.0}{100.0} \\
\cmark & default & \cmark & \xmark & \textbf{24.8}\ci{22.3}{27.3} & \textbf{92.8}\ci{91.3}{94.2} & \textbf{100.0}\ci{100.0}{100.0} \\
\cmark & greedy & \xmark & \xmark & 18.2\ci{16.0}{20.3} & 90.3\ci{88.7}{92.0} & \textbf{100.0}\ci{100.0}{100.0} \\
\cmark & greedy & \cmark & \xmark & \textbf{24.8}\ci{22.3}{27.3} & \textbf{92.8}\ci{91.3}{94.2} & \textbf{100.0}\ci{100.0}{100.0} \\
\cmidrule(lr){1-7}
\xmark & greedy & \xmark & \cmark & 15.8\ci{13.7}{17.8} & 89.3\ci{87.5}{91.1} & 97.9\ci{97.1}{98.7} \\
\bottomrule
\end{tabular}
\hfill
\begin{tabular}[t]{ccccrrr}
\toprule
& & & & \multicolumn{3}{c}{$\leq$32k} \\
\cmidrule(lr){5-7}
\textsc{Egd} & Decoding & \textsc{Fix} & \textsc{Gui} & Hit & Hit$_\infty$ & Sub \\
\midrule
\multicolumn{7}{c}{\textit{Qwen2.5-0.5B}} \\
\midrule
\xmark & default & \xmark & \xmark & 6.9\ci{5.5}{8.4} & 7.1\ci{5.7}{8.6} & 20.8\ci{18.6}{23.1} \\
\xmark & greedy & \xmark & \xmark & 8.1\ci{6.5}{9.7} & 8.4\ci{6.8}{10.0} & 23.3\ci{21.0}{25.8} \\
\cmidrule(lr){1-7}
\cmark & default & \xmark & \xmark & 0.2\ci{0.0}{0.4} & 14.0\ci{12.1}{16.0} & \textbf{100.0}\ci{100.0}{100.0} \\
\cmark & default & \cmark & \xmark & 11.3\ci{9.5}{13.1} & \textbf{14.9}\ci{12.8}{16.9} & \textbf{100.0}\ci{100.0}{100.0} \\
\cmark & greedy & \xmark & \xmark & 0.2\ci{0.0}{0.4} & 13.6\ci{11.7}{15.6} & \textbf{100.0}\ci{100.0}{100.0} \\
\cmark & greedy & \cmark & \xmark & \textbf{11.7}\ci{9.9}{13.5} & 14.8\ci{12.8}{16.9} & \textbf{100.0}\ci{100.0}{100.0} \\
\cmidrule(lr){1-7}
\xmark & greedy & \xmark & \cmark & 3.7\ci{2.7}{4.8} & 4.6\ci{3.4}{5.8} & 97.6\ci{96.7}{98.4} \\
\midrule
\multicolumn{7}{c}{\textit{Llama-3.2-3B}} \\
\midrule
\xmark & default & \xmark & \xmark & 23.7\ci{21.3}{26.2} & 25.5\ci{23.1}{28.0} & 42.0\ci{39.2}{44.8} \\
\xmark & greedy & \xmark & \xmark & 25.6\ci{23.2}{28.1} & 28.6\ci{26.1}{31.2} & 46.7\ci{43.8}{49.5} \\
\cmidrule(lr){1-7}
\cmark & default & \xmark & \xmark & 0.9\ci{0.4}{1.5} & 27.8\ci{25.3}{30.3} & 99.9\ci{99.8}{100.0} \\
\cmark & default & \cmark & \xmark & 31.3\ci{28.8}{33.9} & 43.8\ci{41.1}{46.7} & \textbf{100.0}\ci{100.0}{100.0} \\
\cmark & greedy & \xmark & \xmark & 1.0\ci{0.5}{1.6} & 28.8\ci{26.3}{31.4} & 99.9\ci{99.8}{100.0} \\
\cmark & greedy & \cmark & \xmark & \textbf{33.1}\ci{30.4}{35.8} & \textbf{46.6}\ci{43.8}{49.4} & \textbf{100.0}\ci{100.0}{100.0} \\
\cmidrule(lr){1-7}
\xmark & greedy & \xmark & \cmark & 21.6\ci{19.3}{24.0} & 30.4\ci{27.8}{33.1} & 89.8\ci{88.0}{91.4} \\
\midrule
\multicolumn{7}{c}{\textit{Qwen3.5-9B}} \\
\midrule
\xmark & default & \xmark & \xmark & 3.5\ci{2.5}{4.6} & 53.3\ci{50.5}{56.3} & 78.2\ci{75.8}{80.5} \\
\xmark & greedy & \xmark & \xmark & 3.5\ci{2.5}{4.6} & 53.3\ci{50.5}{56.3} & 78.2\ci{75.8}{80.5} \\
\cmidrule(lr){1-7}
\cmark & default & \xmark & \xmark & 0.8\ci{0.3}{1.3} & 38.9\ci{36.2}{41.7} & \textbf{100.0}\ci{100.0}{100.0} \\
\cmark & default & \cmark & \xmark & \textbf{7.8}\ci{6.3}{9.4} & 59.7\ci{56.8}{62.5} & \textbf{100.0}\ci{100.0}{100.0} \\
\cmark & greedy & \xmark & \xmark & 0.8\ci{0.3}{1.3} & 38.8\ci{36.2}{41.7} & \textbf{100.0}\ci{100.0}{100.0} \\
\cmark & greedy & \cmark & \xmark & 7.4\ci{6.0}{8.9} & \textbf{65.7}\ci{63.0}{68.4} & 99.9\ci{99.8}{100.0} \\
\cmidrule(lr){1-7}
\xmark & greedy & \xmark & \cmark & 1.2\ci{0.6}{1.8} & 8.7\ci{7.1}{10.3} & 98.8\ci{98.2}{99.4} \\
\bottomrule
\end{tabular}
\caption{OARelatedWork-anchors results per model (1{,}200 examples per subset; left: Paragraphs, right: $\leq$32k; continued in Table~\ref{tab:oarw_anchors_per_model_cont}). Configuration columns as in Table~\ref{tab:oarw_anchors_context}. Super- and subscripts: 95\% bootstrap confidence interval (10{,}000 resamples of the examples of each subset). Hit: share of predictions (\%) that are a verbatim substring of the text, contain the anchor and extend it by at most 10 words on each side (the task asks for about five; longer predictions are not counted, nothing is cut); Hit$_\infty$: as Hit, but without the length limit; Sub: share of predictions that are a verbatim substring of the text; empty predictions count as none of them. \textit{Paragraphs}: the text is a single paragraph; \textit{$\leq$32k}: the text has at most 32{,}000 characters. Best value per model and column in bold. Qwen3.5-9B ships no generation config, so its default decoding is also greedy; its \textit{default} and \textit{greedy} rows differ only slightly due to numerical nondeterminism. On $\leq$32k, Olmo-3.1-32B-Instruct was run with at most 512 new tokens, the other models with 4{,}096. This can cut long outputs and thus affect Hit$_\infty$, but not Hit: no Hit prediction needs more than 512 tokens, except for reasoning tokens of GPT-OSS-20B.}
\label{tab:oarw_anchors_per_model}
\end{table*}

\begin{table*}[t]
\centering
\footnotesize
\setlength{\tabcolsep}{1.5pt}
\begin{tabular}[t]{ccccrrr}
\toprule
& & & & \multicolumn{3}{c}{Paragraphs} \\
\cmidrule(lr){5-7}
\textsc{Egd} & Decoding & \textsc{Fix} & \textsc{Gui} & Hit & Hit$_\infty$ & Sub \\
\midrule
\multicolumn{7}{c}{\textit{GPT-OSS-20B}} \\
\midrule
\xmark & default & \xmark & \xmark & 69.2\ci{66.5}{71.8} & 77.4\ci{75.0}{79.8} & 80.3\ci{78.0}{82.4} \\
\xmark & greedy & \xmark & \xmark & 69.0\ci{66.4}{71.6} & 74.8\ci{72.4}{77.3} & 78.9\ci{76.7}{81.2} \\
\cmidrule(lr){1-7}
\cmark & default & \xmark & \xmark & 67.3\ci{64.6}{69.9} & \textbf{88.4}\ci{86.6}{90.2} & 95.8\ci{94.6}{96.8} \\
\cmark & default & \cmark & \xmark & 74.4\ci{71.9}{76.9} & 87.1\ci{85.2}{88.9} & \textbf{96.8}\ci{95.8}{97.8} \\
\cmark & greedy & \xmark & \xmark & 72.0\ci{69.5}{74.5} & 87.5\ci{85.6}{89.3} & 95.3\ci{94.1}{96.5} \\
\cmark & greedy & \cmark & \xmark & \textbf{78.3}\ci{75.9}{80.7} & 86.0\ci{84.0}{87.9} & 95.9\ci{94.8}{97.0} \\
\cmidrule(lr){1-7}
\xmark & greedy & \xmark & \cmark & 75.8\ci{73.3}{78.2} & 82.7\ci{80.5}{84.8} & 95.7\ci{94.5}{96.8} \\
\midrule
\multicolumn{7}{c}{\textit{Olmo-3.1-32B-Instruct}} \\
\midrule
\xmark & default & \xmark & \xmark & 25.6\ci{23.1}{28.1} & 48.9\ci{46.0}{51.8} & 80.3\ci{78.0}{82.6} \\
\xmark & greedy & \xmark & \xmark & 24.8\ci{22.3}{27.3} & 50.6\ci{47.8}{53.4} & 80.9\ci{78.6}{83.1} \\
\cmidrule(lr){1-7}
\cmark & default & \xmark & \xmark & 24.7\ci{22.3}{27.1} & 63.3\ci{60.5}{66.0} & 99.8\ci{99.4}{100.0} \\
\cmark & default & \cmark & \xmark & \textbf{28.8}\ci{26.2}{31.3} & 57.2\ci{54.3}{59.9} & \textbf{100.0}\ci{100.0}{100.0} \\
\cmark & greedy & \xmark & \xmark & 23.3\ci{20.8}{25.7} & \textbf{64.8}\ci{62.1}{67.4} & 99.9\ci{99.8}{100.0} \\
\cmark & greedy & \cmark & \xmark & 28.7\ci{26.1}{31.2} & 59.1\ci{56.3}{61.8} & \textbf{100.0}\ci{100.0}{100.0} \\
\cmidrule(lr){1-7}
\xmark & greedy & \xmark & \cmark & 26.0\ci{23.5}{28.5} & 57.5\ci{54.7}{60.3} & 99.2\ci{98.7}{99.7} \\
\midrule
\multicolumn{7}{c}{\textit{Llama-3.3-70B}} \\
\midrule
\xmark & default & \xmark & \xmark & 36.8\ci{34.0}{39.5} & 56.5\ci{53.6}{59.3} & 61.5\ci{58.7}{64.3} \\
\xmark & greedy & \xmark & \xmark & 36.9\ci{34.2}{39.8} & 57.1\ci{54.3}{59.8} & 61.3\ci{58.4}{64.0} \\
\cmidrule(lr){1-7}
\cmark & default & \xmark & \xmark & 31.7\ci{29.0}{34.3} & 90.2\ci{88.4}{91.8} & \textbf{100.0}\ci{100.0}{100.0} \\
\cmark & default & \cmark & \xmark & 47.6\ci{44.8}{50.5} & 85.3\ci{83.3}{87.3} & \textbf{100.0}\ci{100.0}{100.0} \\
\cmark & greedy & \xmark & \xmark & 32.0\ci{29.3}{34.7} & \textbf{90.7}\ci{89.0}{92.3} & \textbf{100.0}\ci{100.0}{100.0} \\
\cmark & greedy & \cmark & \xmark & \textbf{47.8}\ci{45.0}{50.7} & 86.4\ci{84.4}{88.3} & \textbf{100.0}\ci{100.0}{100.0} \\
\cmidrule(lr){1-7}
\xmark & greedy & \xmark & \cmark & 44.6\ci{41.8}{47.4} & 71.7\ci{69.1}{74.3} & 99.7\ci{99.3}{99.9} \\
\bottomrule
\end{tabular}
\hfill
\begin{tabular}[t]{ccccrrr}
\toprule
& & & & \multicolumn{3}{c}{$\leq$32k} \\
\cmidrule(lr){5-7}
\textsc{Egd} & Decoding & \textsc{Fix} & \textsc{Gui} & Hit & Hit$_\infty$ & Sub \\
\midrule
\multicolumn{7}{c}{\textit{GPT-OSS-20B}} \\
\midrule
\xmark & default & \xmark & \xmark & 31.3\ci{28.8}{33.9} & 39.8\ci{37.1}{42.5} & 54.8\ci{51.9}{57.4} \\
\xmark & greedy & \xmark & \xmark & 33.9\ci{31.2}{36.6} & 41.3\ci{38.4}{44.0} & 59.9\ci{57.2}{62.7} \\
\cmidrule(lr){1-7}
\cmark & default & \xmark & \xmark & 22.5\ci{20.2}{24.8} & 43.3\ci{40.5}{46.1} & 87.7\ci{85.8}{89.5} \\
\cmark & default & \cmark & \xmark & 37.5\ci{34.8}{40.3} & 49.4\ci{46.6}{52.2} & 90.4\ci{88.8}{92.1} \\
\cmark & greedy & \xmark & \xmark & 25.2\ci{22.8}{27.6} & 45.1\ci{42.3}{47.9} & 92.1\ci{90.5}{93.6} \\
\cmark & greedy & \cmark & \xmark & \textbf{44.9}\ci{42.2}{47.7} & \textbf{55.3}\ci{52.4}{58.0} & \textbf{93.3}\ci{91.8}{94.8} \\
\cmidrule(lr){1-7}
\xmark & greedy & \xmark & \cmark & 42.6\ci{39.8}{45.3} & 51.6\ci{48.8}{54.4} & 92.5\ci{91.0}{93.9} \\
\midrule
\multicolumn{7}{c}{\textit{Olmo-3.1-32B-Instruct}} \\
\midrule
\xmark & default & \xmark & \xmark & 10.3\ci{8.7}{12.1} & 12.4\ci{10.6}{14.3} & 32.4\ci{29.8}{35.1} \\
\xmark & greedy & \xmark & \xmark & 11.2\ci{9.4}{12.9} & 13.3\ci{11.4}{15.3} & 34.1\ci{31.3}{36.8} \\
\cmidrule(lr){1-7}
\cmark & default & \xmark & \xmark & 0.8\ci{0.3}{1.3} & 5.6\ci{4.3}{6.9} & \textbf{100.0}\ci{100.0}{100.0} \\
\cmark & default & \cmark & \xmark & 12.8\ci{11.0}{14.8} & 18.1\ci{15.9}{20.3} & \textbf{100.0}\ci{100.0}{100.0} \\
\cmark & greedy & \xmark & \xmark & 0.7\ci{0.3}{1.2} & 5.8\ci{4.4}{7.1} & 99.8\ci{99.6}{100.0} \\
\cmark & greedy & \cmark & \xmark & \textbf{14.1}\ci{12.2}{16.1} & \textbf{20.2}\ci{17.9}{22.5} & \textbf{100.0}\ci{100.0}{100.0} \\
\cmidrule(lr){1-7}
\xmark & greedy & \xmark & \cmark & 11.1\ci{9.4}{12.9} & 13.8\ci{11.9}{15.8} & 99.2\ci{98.6}{99.7} \\
\midrule
\multicolumn{7}{c}{\textit{Llama-3.3-70B}} \\
\midrule
\xmark & default & \xmark & \xmark & 2.5\ci{1.7}{3.4} & 4.7\ci{3.5}{5.9} & 6.5\ci{5.2}{7.9} \\
\xmark & greedy & \xmark & \xmark & 2.8\ci{1.8}{3.8} & 5.2\ci{3.9}{6.5} & 7.2\ci{5.8}{8.7} \\
\cmidrule(lr){1-7}
\cmark & default & \xmark & \xmark & 1.6\ci{0.9}{2.3} & 24.9\ci{22.5}{27.3} & \textbf{99.9}\ci{99.8}{100.0} \\
\cmark & default & \cmark & \xmark & 21.5\ci{19.3}{23.9} & 50.3\ci{47.4}{53.0} & \textbf{99.9}\ci{99.8}{100.0} \\
\cmark & greedy & \xmark & \xmark & 1.5\ci{0.8}{2.3} & 25.3\ci{22.8}{27.7} & 99.8\ci{99.4}{100.0} \\
\cmark & greedy & \cmark & \xmark & 22.1\ci{19.8}{24.4} & \textbf{50.8}\ci{47.9}{53.5} & \textbf{99.9}\ci{99.8}{100.0} \\
\cmidrule(lr){1-7}
\xmark & greedy & \xmark & \cmark & \textbf{30.9}\ci{28.3}{33.6} & 46.1\ci{43.3}{48.9} & 99.1\ci{98.5}{99.6} \\
\bottomrule
\end{tabular}
\caption{Continuation of Table~\ref{tab:oarw_anchors_per_model}.}
\label{tab:oarw_anchors_per_model_cont}
\end{table*}

\begin{table*}[t]
\centering
\footnotesize
\setlength{\tabcolsep}{1.5pt}
\begin{tabular}[t]{ccccrrr}
\toprule
& & & & \multicolumn{3}{c}{$\Delta$ (percentage points)} \\
\cmidrule(lr){5-7}
& & & & \multicolumn{3}{c}{Paragraphs} \\
\cmidrule(lr){5-7}
\textsc{Egd} & Decoding & \textsc{Fix} & \textsc{Gui} & Hit & Hit$_\infty$ & Sub \\
\midrule
\multicolumn{7}{c}{\textit{Average}} \\
\midrule
\cmark & default & \xmark & \xmark & \textbf{$-$3.2}\ci{$-$4.3}{$-$2.0} & \textbf{+23.4}\ci{+22.1}{+24.7} & \textbf{+25.5}\ci{+24.4}{+26.6} \\
\cmark & default & \cmark & \xmark & \textbf{+6.7}\ci{+5.8}{+7.6} & \textbf{+17.3}\ci{+16.2}{+18.4} & \textbf{+25.7}\ci{+24.7}{+26.8} \\
\cmark & greedy & \xmark & \xmark & \textbf{$-$3.3}\ci{$-$4.4}{$-$2.2} & \textbf{+21.9}\ci{+20.7}{+23.1} & \textbf{+23.2}\ci{+22.1}{+24.2} \\
\cmark & greedy & \cmark & \xmark & \textbf{+6.9}\ci{+6.2}{+7.6} & \textbf{+15.9}\ci{+15.0}{+16.8} & \textbf{+23.3}\ci{+22.2}{+24.3} \\
\xmark & greedy & \xmark & \cmark & \textbf{+4.7}\ci{+3.8}{+5.6} & \textbf{+10.8}\ci{+9.7}{+11.9} & \textbf{+22.4}\ci{+21.4}{+23.4} \\
\midrule
\multicolumn{7}{c}{\textit{Qwen2.5-0.5B}} \\
\midrule
\cmark & default & \xmark & \xmark & \textbf{+3.8}\ci{+1.9}{+5.6} & \textbf{+37.4}\ci{+34.4}{+40.4} & \textbf{+36.3}\ci{+33.5}{+39.0} \\
\cmark & default & \cmark & \xmark & \textbf{+9.3}\ci{+7.3}{+11.2} & \textbf{+28.6}\ci{+25.7}{+31.5} & \textbf{+36.3}\ci{+33.5}{+39.0} \\
\cmark & greedy & \xmark & \xmark & +2.1\ci{+0.3}{+3.8} & \textbf{+32.9}\ci{+30.2}{+35.7} & \textbf{+30.8}\ci{+28.3}{+33.5} \\
\cmark & greedy & \cmark & \xmark & \textbf{+7.4}\ci{+5.9}{+8.9} & \textbf{+24.6}\ci{+22.2}{+27.1} & \textbf{+30.8}\ci{+28.3}{+33.5} \\
\xmark & greedy & \xmark & \cmark & \textbf{+7.1}\ci{+5.6}{+8.7} & \textbf{+18.4}\ci{+16.0}{+20.8} & \textbf{+29.3}\ci{+26.7}{+31.8} \\
\midrule
\multicolumn{7}{c}{\textit{Llama-3.2-3B}} \\
\midrule
\cmark & default & \xmark & \xmark & \textbf{$-$8.6}\ci{$-$11.4}{$-$5.8} & \textbf{+43.3}\ci{+39.9}{+46.6} & \textbf{+38.9}\ci{+36.2}{+41.7} \\
\cmark & default & \cmark & \xmark & \textbf{+11.3}\ci{+8.7}{+14.0} & \textbf{+25.4}\ci{+22.3}{+28.6} & \textbf{+38.9}\ci{+36.2}{+41.7} \\
\cmark & greedy & \xmark & \xmark & \textbf{$-$12.5}\ci{$-$15.2}{$-$9.8} & \textbf{+37.5}\ci{+34.5}{+40.5} & \textbf{+29.5}\ci{+26.9}{+32.1} \\
\cmark & greedy & \cmark & \xmark & \textbf{+9.5}\ci{+7.8}{+11.2} & \textbf{+18.8}\ci{+16.7}{+21.1} & \textbf{+29.5}\ci{+26.9}{+32.1} \\
\xmark & greedy & \xmark & \cmark & \textbf{+13.9}\ci{+11.3}{+16.5} & \textbf{+17.4}\ci{+14.4}{+20.4} & \textbf{+29.3}\ci{+26.8}{+31.9} \\
\midrule
\multicolumn{7}{c}{\textit{Qwen3.5-9B}} \\
\midrule
\cmark & default & \xmark & \xmark & \textbf{$-$6.2}\ci{$-$8.0}{$-$4.4} & +0.7\ci{$-$1.7}{+3.0} & \textbf{+4.5}\ci{+3.3}{+5.7} \\
\cmark & default & \cmark & \xmark & +0.5\ci{+0.1}{+1.0} & \textbf{+3.1}\ci{+2.1}{+4.2} & \textbf{+4.5}\ci{+3.3}{+5.7} \\
\cmark & greedy & \xmark & \xmark & \textbf{$-$6.2}\ci{$-$8.0}{$-$4.4} & +0.7\ci{$-$1.7}{+3.0} & \textbf{+4.5}\ci{+3.3}{+5.7} \\
\cmark & greedy & \cmark & \xmark & +0.5\ci{+0.1}{+1.0} & \textbf{+3.1}\ci{+2.1}{+4.2} & \textbf{+4.5}\ci{+3.3}{+5.7} \\
\xmark & greedy & \xmark & \cmark & \textbf{$-$8.6}\ci{$-$10.6}{$-$6.7} & $-$0.3\ci{$-$2.8}{+2.1} & \textbf{+2.4}\ci{+1.0}{+3.8} \\
\bottomrule
\end{tabular}
\hfill
\begin{tabular}[t]{ccccrrr}
\toprule
& & & & \multicolumn{3}{c}{$\Delta$ (percentage points)} \\
\cmidrule(lr){5-7}
& & & & \multicolumn{3}{c}{$\leq$32k} \\
\cmidrule(lr){5-7}
\textsc{Egd} & Decoding & \textsc{Fix} & \textsc{Gui} & Hit & Hit$_\infty$ & Sub \\
\midrule
\multicolumn{7}{c}{\textit{Average}} \\
\midrule
\cmark & default & \xmark & \xmark & \textbf{$-$8.6}\ci{$-$9.5}{$-$7.7} & +2.0\ci{+0.6}{+3.3} & \textbf{+58.8}\ci{+57.7}{+59.9} \\
\cmark & default & \cmark & \xmark & \textbf{+7.3}\ci{+6.4}{+8.2} & \textbf{+15.6}\ci{+14.5}{+16.6} & \textbf{+59.3}\ci{+58.2}{+60.4} \\
\cmark & greedy & \xmark & \xmark & \textbf{$-$9.3}\ci{$-$10.2}{$-$8.4} & +1.2\ci{$-$0.2}{+2.6} & \textbf{+57.0}\ci{+56.0}{+58.1} \\
\cmark & greedy & \cmark & \xmark & \textbf{+8.0}\ci{+7.3}{+8.8} & \textbf{+17.2}\ci{+16.3}{+18.1} & \textbf{+57.3}\ci{+56.2}{+58.4} \\
\xmark & greedy & \xmark & \cmark & \textbf{+4.3}\ci{+3.5}{+5.2} & +0.8\ci{$-$0.1}{+1.8} & \textbf{+54.6}\ci{+53.5}{+55.7} \\
\midrule
\multicolumn{7}{c}{\textit{Qwen2.5-0.5B}} \\
\midrule
\cmark & default & \xmark & \xmark & \textbf{$-$6.8}\ci{$-$8.3}{$-$5.3} & \textbf{+6.9}\ci{+4.5}{+9.3} & \textbf{+79.3}\ci{+76.9}{+81.5} \\
\cmark & default & \cmark & \xmark & \textbf{+4.3}\ci{+2.8}{+5.8} & \textbf{+7.8}\ci{+6.1}{+9.7} & \textbf{+79.3}\ci{+76.9}{+81.5} \\
\cmark & greedy & \xmark & \xmark & \textbf{$-$7.9}\ci{$-$9.5}{$-$6.4} & \textbf{+5.2}\ci{+2.8}{+7.6} & \textbf{+76.7}\ci{+74.3}{+79.0} \\
\cmark & greedy & \cmark & \xmark & \textbf{+3.6}\ci{+2.6}{+4.7} & \textbf{+6.4}\ci{+5.1}{+7.8} & \textbf{+76.7}\ci{+74.3}{+79.0} \\
\xmark & greedy & \xmark & \cmark & \textbf{$-$4.4}\ci{$-$5.8}{$-$3.0} & \textbf{$-$3.8}\ci{$-$5.3}{$-$2.3} & \textbf{+74.3}\ci{+71.8}{+76.8} \\
\midrule
\multicolumn{7}{c}{\textit{Llama-3.2-3B}} \\
\midrule
\cmark & default & \xmark & \xmark & \textbf{$-$22.8}\ci{$-$25.3}{$-$20.3} & +2.3\ci{$-$1.3}{+5.9} & \textbf{+57.9}\ci{+55.1}{+60.7} \\
\cmark & default & \cmark & \xmark & \textbf{+7.6}\ci{+5.2}{+10.0} & \textbf{+18.3}\ci{+15.6}{+21.2} & \textbf{+58.0}\ci{+55.2}{+60.8} \\
\cmark & greedy & \xmark & \xmark & \textbf{$-$24.6}\ci{$-$27.1}{$-$22.1} & +0.3\ci{$-$3.3}{+3.8} & \textbf{+53.3}\ci{+50.4}{+56.1} \\
\cmark & greedy & \cmark & \xmark & \textbf{+7.5}\ci{+6.1}{+9.0} & \textbf{+18.0}\ci{+15.8}{+20.2} & \textbf{+53.3}\ci{+50.5}{+56.2} \\
\xmark & greedy & \xmark & \cmark & \textbf{$-$4.0}\ci{$-$6.3}{$-$1.8} & +1.8\ci{$-$0.8}{+4.4} & \textbf{+43.1}\ci{+39.8}{+46.3} \\
\midrule
\multicolumn{7}{c}{\textit{Qwen3.5-9B}} \\
\midrule
\cmark & default & \xmark & \xmark & \textbf{$-$2.8}\ci{$-$3.8}{$-$1.8} & \textbf{$-$14.4}\ci{$-$17.9}{$-$10.8} & \textbf{+21.8}\ci{+19.5}{+24.2} \\
\cmark & default & \cmark & \xmark & \textbf{+4.3}\ci{+3.2}{+5.5} & \textbf{+6.3}\ci{+4.1}{+8.6} & \textbf{+21.8}\ci{+19.5}{+24.2} \\
\cmark & greedy & \xmark & \xmark & \textbf{$-$2.8}\ci{$-$3.8}{$-$1.8} & \textbf{$-$14.5}\ci{$-$18.0}{$-$11.0} & \textbf{+21.8}\ci{+19.5}{+24.2} \\
\cmark & greedy & \cmark & \xmark & \textbf{+3.9}\ci{+2.8}{+5.1} & \textbf{+12.3}\ci{+10.5}{+14.3} & \textbf{+21.8}\ci{+19.4}{+24.1} \\
\xmark & greedy & \xmark & \cmark & \textbf{$-$2.3}\ci{$-$3.5}{$-$1.2} & \textbf{$-$44.7}\ci{$-$47.7}{$-$41.7} & \textbf{+20.7}\ci{+18.3}{+23.1} \\
\bottomrule
\end{tabular}
\caption{Paired bootstrap comparison on OARelatedWork-anchors (left: Paragraphs{,} right: $\leq$32k; continued in Table~\ref{tab:oarw_anchors_significance_cont}). $\Delta$: difference in percentage points between the configuration and plain decoding with the same decoding (no \textsc{Egd}{,} no \textsc{Gui}{,} same Decoding){,} measured on the same examples. Super- and subscripts: 95\% paired bootstrap confidence interval of the difference (1{,}000{,}000 resamples of the examples of each subset; for the average{,} the same examples are resampled for all models). Bold: significant at $p<0.05$ after Holm--Bonferroni correction over all 210 tests in the table. Columns as in Table~\ref{tab:oarw_anchors_per_model}.}
\label{tab:oarw_anchors_significance}
\end{table*}

\begin{table*}[t]
\centering
\footnotesize
\setlength{\tabcolsep}{1.5pt}
\begin{tabular}[t]{ccccrrr}
\toprule
& & & & \multicolumn{3}{c}{$\Delta$ (percentage points)} \\
\cmidrule(lr){5-7}
& & & & \multicolumn{3}{c}{Paragraphs} \\
\cmidrule(lr){5-7}
\textsc{Egd} & Decoding & \textsc{Fix} & \textsc{Gui} & Hit & Hit$_\infty$ & Sub \\
\midrule
\multicolumn{7}{c}{\textit{GPT-OSS-20B}} \\
\midrule
\cmark & default & \xmark & \xmark & $-$1.9\ci{$-$5.2}{+1.3} & \textbf{+11.0}\ci{+8.4}{+13.7} & \textbf{+15.5}\ci{+13.2}{+17.9} \\
\cmark & default & \cmark & \xmark & \textbf{+5.3}\ci{+2.3}{+8.3} & \textbf{+9.7}\ci{+7.1}{+12.3} & \textbf{+16.5}\ci{+14.3}{+18.8} \\
\cmark & greedy & \xmark & \xmark & +3.0\ci{+0.8}{+5.3} & \textbf{+12.7}\ci{+10.6}{+14.8} & \textbf{+16.4}\ci{+14.3}{+18.5} \\
\cmark & greedy & \cmark & \xmark & \textbf{+9.3}\ci{+6.7}{+11.8} & \textbf{+11.2}\ci{+8.8}{+13.5} & \textbf{+17.0}\ci{+14.8}{+19.3} \\
\xmark & greedy & \xmark & \cmark & \textbf{+6.8}\ci{+4.1}{+9.5} & \textbf{+7.8}\ci{+5.3}{+10.4} & \textbf{+16.8}\ci{+14.4}{+19.1} \\
\midrule
\multicolumn{7}{c}{\textit{Olmo-3.1-32B-Instruct}} \\
\midrule
\cmark & default & \xmark & \xmark & $-$0.9\ci{$-$3.3}{+1.4} & \textbf{+14.3}\ci{+11.2}{+17.5} & \textbf{+19.4}\ci{+17.2}{+21.8} \\
\cmark & default & \cmark & \xmark & \textbf{+3.2}\ci{+1.3}{+5.1} & \textbf{+8.3}\ci{+5.7}{+10.8} & \textbf{+19.7}\ci{+17.4}{+21.9} \\
\cmark & greedy & \xmark & \xmark & $-$1.6\ci{$-$3.8}{+0.6} & \textbf{+14.2}\ci{+11.1}{+17.3} & \textbf{+19.0}\ci{+16.8}{+21.3} \\
\cmark & greedy & \cmark & \xmark & \textbf{+3.8}\ci{+2.8}{+4.9} & \textbf{+8.5}\ci{+6.9}{+10.1} & \textbf{+19.1}\ci{+16.9}{+21.3} \\
\xmark & greedy & \xmark & \cmark & +1.2\ci{$-$0.5}{+2.8} & \textbf{+6.9}\ci{+4.8}{+9.0} & \textbf{+18.3}\ci{+16.1}{+20.5} \\
\midrule
\multicolumn{7}{c}{\textit{Llama-3.3-70B}} \\
\midrule
\cmark & default & \xmark & \xmark & \textbf{$-$5.1}\ci{$-$7.8}{$-$2.3} & \textbf{+33.7}\ci{+30.6}{+36.7} & \textbf{+38.5}\ci{+35.8}{+41.3} \\
\cmark & default & \cmark & \xmark & \textbf{+10.8}\ci{+8.8}{+13.0} & \textbf{+28.8}\ci{+26.2}{+31.5} & \textbf{+38.5}\ci{+35.8}{+41.3} \\
\cmark & greedy & \xmark & \xmark & \textbf{$-$4.9}\ci{$-$7.6}{$-$2.3} & \textbf{+33.6}\ci{+30.5}{+36.7} & \textbf{+38.8}\ci{+36.0}{+41.5} \\
\cmark & greedy & \cmark & \xmark & \textbf{+10.9}\ci{+9.2}{+12.8} & \textbf{+29.3}\ci{+26.8}{+31.9} & \textbf{+38.8}\ci{+36.0}{+41.5} \\
\xmark & greedy & \xmark & \cmark & \textbf{+7.7}\ci{+5.3}{+10.0} & \textbf{+14.6}\ci{+12.1}{+17.2} & \textbf{+38.4}\ci{+35.7}{+41.2} \\
\bottomrule
\end{tabular}
\hfill
\begin{tabular}[t]{ccccrrr}
\toprule
& & & & \multicolumn{3}{c}{$\Delta$ (percentage points)} \\
\cmidrule(lr){5-7}
& & & & \multicolumn{3}{c}{$\leq$32k} \\
\cmidrule(lr){5-7}
\textsc{Egd} & Decoding & \textsc{Fix} & \textsc{Gui} & Hit & Hit$_\infty$ & Sub \\
\midrule
\multicolumn{7}{c}{\textit{GPT-OSS-20B}} \\
\midrule
\cmark & default & \xmark & \xmark & \textbf{$-$8.8}\ci{$-$11.8}{$-$5.9} & +3.5\ci{+0.3}{+6.8} & \textbf{+32.9}\ci{+29.9}{+35.9} \\
\cmark & default & \cmark & \xmark & \textbf{+6.2}\ci{+3.2}{+9.2} & \textbf{+9.6}\ci{+6.7}{+12.5} & \textbf{+35.7}\ci{+32.6}{+38.8} \\
\cmark & greedy & \xmark & \xmark & \textbf{$-$8.8}\ci{$-$11.5}{$-$6.0} & +3.8\ci{+0.8}{+6.8} & \textbf{+32.2}\ci{+29.3}{+35.1} \\
\cmark & greedy & \cmark & \xmark & \textbf{+11.0}\ci{+8.3}{+13.8} & \textbf{+14.0}\ci{+11.3}{+16.8} & \textbf{+33.4}\ci{+30.6}{+36.3} \\
\xmark & greedy & \xmark & \cmark & \textbf{+8.7}\ci{+5.8}{+11.6} & \textbf{+10.3}\ci{+7.6}{+13.2} & \textbf{+32.6}\ci{+29.7}{+35.5} \\
\midrule
\multicolumn{7}{c}{\textit{Olmo-3.1-32B-Instruct}} \\
\midrule
\cmark & default & \xmark & \xmark & \textbf{$-$9.6}\ci{$-$11.3}{$-$7.8} & \textbf{$-$6.8}\ci{$-$9.0}{$-$4.7} & \textbf{+67.6}\ci{+64.9}{+70.3} \\
\cmark & default & \cmark & \xmark & \textbf{+2.5}\ci{+0.9}{+4.1} & \textbf{+5.7}\ci{+3.8}{+7.6} & \textbf{+67.6}\ci{+64.9}{+70.3} \\
\cmark & greedy & \xmark & \xmark & \textbf{$-$10.5}\ci{$-$12.3}{$-$8.8} & \textbf{$-$7.6}\ci{$-$9.8}{$-$5.3} & \textbf{+65.8}\ci{+63.0}{+68.4} \\
\cmark & greedy & \cmark & \xmark & \textbf{+2.9}\ci{+2.0}{+3.9} & \textbf{+6.8}\ci{+5.4}{+8.3} & \textbf{+65.9}\ci{+63.3}{+68.6} \\
\xmark & greedy & \xmark & \cmark & $-$0.1\ci{$-$1.7}{+1.4} & +0.5\ci{$-$1.2}{+2.2} & \textbf{+65.1}\ci{+62.3}{+67.8} \\
\midrule
\multicolumn{7}{c}{\textit{Llama-3.3-70B}} \\
\midrule
\cmark & default & \xmark & \xmark & $-$0.9\ci{$-$2.0}{+0.2} & \textbf{+20.3}\ci{+17.6}{+22.9} & \textbf{+93.4}\ci{+92.0}{+94.8} \\
\cmark & default & \cmark & \xmark & \textbf{+19.0}\ci{+16.8}{+21.3} & \textbf{+45.6}\ci{+42.8}{+48.4} & \textbf{+93.4}\ci{+92.0}{+94.8} \\
\cmark & greedy & \xmark & \xmark & $-$1.3\ci{$-$2.4}{$-$0.2} & \textbf{+20.1}\ci{+17.3}{+22.8} & \textbf{+92.6}\ci{+91.1}{+94.0} \\
\cmark & greedy & \cmark & \xmark & \textbf{+19.3}\ci{+17.2}{+21.6} & \textbf{+45.6}\ci{+42.8}{+48.4} & \textbf{+92.8}\ci{+91.3}{+94.2} \\
\xmark & greedy & \xmark & \cmark & \textbf{+28.2}\ci{+25.6}{+30.8} & \textbf{+40.9}\ci{+38.1}{+43.8} & \textbf{+91.9}\ci{+90.3}{+93.4} \\
\bottomrule
\end{tabular}
\caption{Continuation of Table~\ref{tab:oarw_anchors_significance}.}
\label{tab:oarw_anchors_significance_cont}
\end{table*}

\clearpage
\section{Early Stopping of the Guidance Baseline}\label{app:guidance-early-stop}
Guidance masks the vocabulary only while the output cannot end yet. Once the output may end, it takes the model's unconstrained choice and replaces it with EOS if the grammar does not allow it, so the probability of all disallowed tokens goes to EOS, $P'(\mathrm{EOS}) = P(\mathrm{EOS}) + \sum_{t \notin A} P(t)$, where $A$ is the set of allowed tokens. Standard constrained decoding, including our method, instead renormalises over the allowed tokens, $P'(\mathrm{EOS}) = P(\mathrm{EOS}) / \sum_{t \in A} P(t)$. As our grammars accept the empty output and every prefix of an answer or entity, Guidance ends generation at the first token the grammar forbids. Table~\ref{tab:guidance_outputs} shows the consequence: Guidance produces more empty outputs, and its output is more often the unconstrained greedy output cut short (e.g., 37.0\% vs.\ 7.5\% for our method with Qwen2.5-0.5B on SQuAD). Table~\ref{tab:guidance_probe} shows the cause: at the step where Guidance stopped, its rule raises the probability of EOS far above that of the model and of standard constrained decoding, which would have continued. The shift is largest on UniversalNER (e.g., from 0.10 to 0.86 for Qwen2.5-0.5B, against 0.11 under constrained decoding), where Guidance falls furthest behind our method, and small on SQuAD and LegalBench, where the models mostly end their short answers themselves.

\begin{table*}[t]
\centering
\small
\setlength{\tabcolsep}{3.5pt}
\begin{tabular}{ll rrr rrr rr}
\toprule
& & \multicolumn{3}{c}{Empty output (\%)} & \multicolumn{3}{c}{Mean length (chars)} & \multicolumn{2}{c}{Cut-off plain (\%)} \\
\cmidrule(lr){3-5}\cmidrule(lr){6-8}\cmidrule(lr){9-10}
Task & Model & Plain & Ours & Gui. & Plain & Ours & Gui. & Ours & Gui. \\
\midrule
\multirow{6}{*}{SQuAD} & Qwen2.5-0.5B & 0.0 & 0.0 & 7.0 & 48.7 & 67.0 & 20.1 & 7.5 & 37.0 \\
 & Llama-3.2-3B & 0.0 & 0.0 & 2.7 & 23.0 & 22.2 & 17.3 & 2.6 & 9.3 \\
 & Qwen3.5-9B & 0.0 & 0.0 & 1.8 & 34.5 & 34.4 & 132.4 & 0.1 & 2.4 \\
 & GPT-OSS-20B & 0.6 & 0.6 & 0.7 & 42.7 & 44.1 & 40.7 & 2.1 & 4.8 \\
 & Olmo-3.1-32B-Instruct & 0.0 & 0.0 & 0.8 & 33.7 & 32.9 & 32.2 & 1.2 & 3.6 \\
 & Llama-3.3-70B & 0.0 & 0.0 & 0.3 & 37.2 & 37.8 & 37.9 & 0.8 & 4.2 \\
\midrule
\multirow{6}{*}{LegalBench} & Qwen2.5-0.5B & 0.0 & 0.0 & 4.8 & 9.5 & 10.5 & 8.8 & 1.8 & 9.1 \\
 & Llama-3.2-3B & 0.0 & 0.0 & 2.7 & 8.9 & 9.0 & 9.1 & 0.7 & 5.3 \\
 & Qwen3.5-9B & 0.0 & 0.0 & 4.6 & 12.7 & 12.5 & 18.7 & 2.2 & 6.6 \\
 & GPT-OSS-20B & 0.0 & 0.0 & 0.0 & 10.2 & 10.1 & 10.1 & 1.0 & 1.3 \\
 & Olmo-3.1-32B-Instruct & 0.0 & 0.0 & 0.7 & 11.5 & 11.0 & 10.6 & 1.5 & 4.1 \\
 & Llama-3.3-70B & 0.0 & 0.0 & 0.7 & 11.8 & 11.7 & 11.5 & 1.8 & 4.1 \\
\midrule
\multirow{6}{*}{UniversalNER} & Qwen2.5-0.5B & 0.0 & 0.0 & 3.8 & 1564.9 & 105.3 & 20.9 & 0.1 & 11.3 \\
 & Llama-3.2-3B & 0.0 & 0.0 & 99.5 & 85.3 & 230.5 & 0.0 & 2.4 & 99.8 \\
 & Qwen3.5-9B & 0.0 & 0.0 & 1.6 & 29.1 & 43.7 & 34.0 & 0.6 & 45.0 \\
 & GPT-OSS-20B & 46.8 & 46.8 & 46.9 & 14.6 & 29.7 & 13.5 & 0.1 & 5.8 \\
 & Olmo-3.1-32B-Instruct & 21.5 & 21.5 & 33.3 & 26.7 & 21.8 & 15.3 & 6.6 & 24.6 \\
 & Llama-3.3-70B & 0.0 & 0.0 & 25.9 & 68.9 & 82.6 & 21.5 & 4.0 & 41.0 \\
\bottomrule
\end{tabular}
\caption{Outputs of the Guidance baseline compared with unconstrained greedy decoding (Plain) and our method with greedy decoding and the misalignment fix (Ours). \textit{Cut-off plain}: share of examples whose output is a proper prefix of the plain greedy output, i.e., the unconstrained answer cut short.}
\label{tab:guidance_outputs}
\end{table*}

\begin{table}[t]
\centering
\small
\setlength{\tabcolsep}{4pt}
\begin{tabular}{l rrr}
\toprule
& \multicolumn{3}{c}{$P(\mathrm{EOS})$} \\
\cmidrule(lr){2-4}
 & Model & Guid. & Constr. \\
\midrule
\multicolumn{4}{l}{\textit{SQuAD}} \\
Qwen2.5-0.5B & 0.55 & 0.90 & 0.65 \\
Llama-3.2-3B & 0.84 & 0.93 & 0.85 \\
Qwen3.5-9B & 0.78 & 0.84 & 0.80 \\
GPT-OSS-20B & 0.95 & 0.97 & 0.96 \\
Olmo-3.1-32B-Instruct & 0.92 & 0.95 & 0.93 \\
Llama-3.3-70B & 0.92 & 0.96 & 0.93 \\
\midrule
\multicolumn{4}{l}{\textit{LegalBench}} \\
Qwen2.5-0.5B & 0.88 & 0.96 & 0.89 \\
Llama-3.2-3B & 0.93 & 0.97 & 0.94 \\
Qwen3.5-9B & 0.79 & 0.92 & 0.86 \\
GPT-OSS-20B & 0.97 & 1.00 & 1.00 \\
Olmo-3.1-32B-Instruct & 0.96 & 0.99 & 0.98 \\
Llama-3.3-70B & 0.95 & 1.00 & 0.97 \\
\midrule
\multicolumn{4}{l}{\textit{UniversalNER}} \\
Qwen2.5-0.5B & 0.10 & 0.86 & 0.11 \\
Llama-3.2-3B & $<$0.01 & 0.93 & $<$0.01 \\
Qwen3.5-9B & 0.29 & 0.85 & 0.31 \\
GPT-OSS-20B & 0.94 & 0.99 & 0.94 \\
Olmo-3.1-32B-Instruct & 0.60 & 0.89 & 0.76 \\
Llama-3.3-70B & 0.49 & 0.93 & 0.53 \\
\bottomrule
\end{tabular}
\caption{Mean probability of EOS at the step where Guidance stopped, under the model (\textit{Model}), under Guidance's rule (\textit{Guid.}; $P(\mathrm{EOS})$ plus the probability of all disallowed tokens) and under standard constrained decoding (\textit{Constr.}; $P(\mathrm{EOS})$ divided by the probability of the allowed tokens). Obtained by re-running Guidance on 200 random examples per task.}
\label{tab:guidance_probe}
\end{table}

\clearpage
\section{Speed and Memory Comparison}\label{app:speed-comparison}
We measure the practical cost of the constraints on OARelatedWork-anchors, using the same texts as in the main experiments, in two benchmarks: the constraints in isolation, and end-to-end decoding with the six models. Our method runs in Python inside the Hugging Face \texttt{generate} loop, whereas Guidance computes its masks with the Rust library llguidance in its own decoding loop. A raw comparison of decoding times would therefore mix the cost of the constraint with the speed of the loop, so we isolate the constraint in both benchmarks.

\paragraph{Constraints in isolation.} We compile each constraint for the text and let it follow the same forced output token by token, without a model, on the CPU in a single thread. The forced output is the anchor extended by five words on each side, as requested by the prompt, followed by EOS, so the stopping behavior is the same for both methods. For Guidance, we measure the bare llguidance matcher with the grammar of our experiments, a lower bound on its cost inside Guidance. Memory is the peak resident memory above the start, measured in a separate forked process for every text. For our method without the fix, we measure only the compilation, not the masking steps: without the fix, it accepts only outputs made of the tokens of the source's own tokenization, and the forced output, tokenized on its own, is generally not such a sequence, so the constraint would reject it.

\begin{figure*}[t]
\centering
\includegraphics[width=0.85\textwidth]{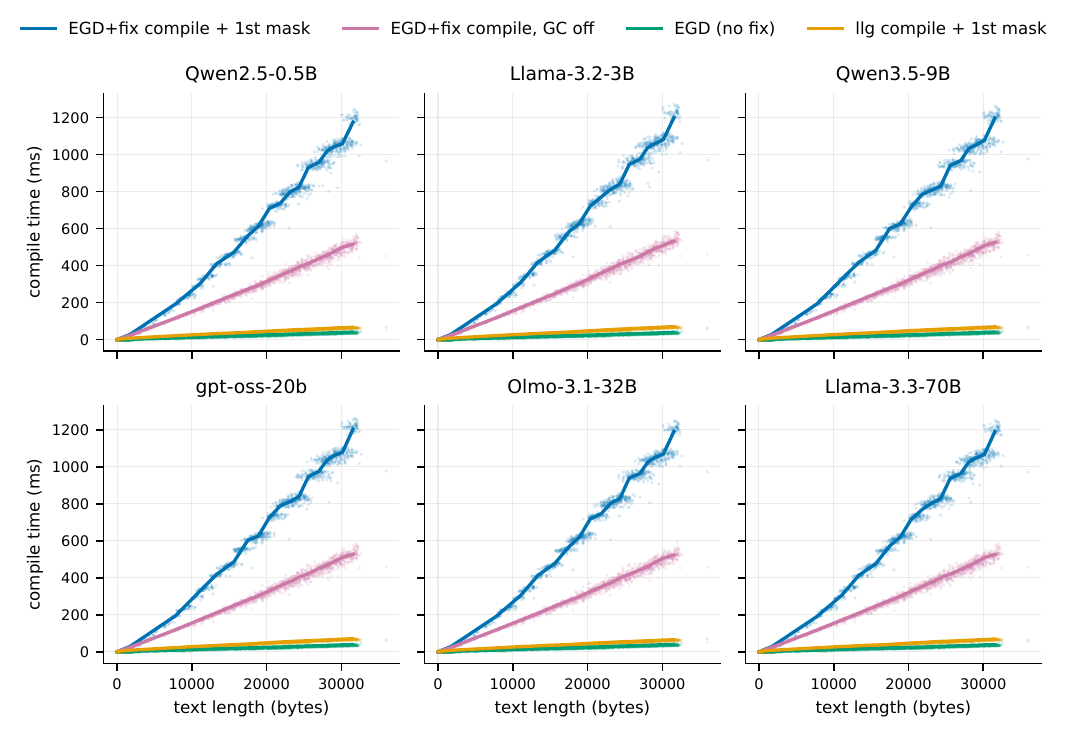}
\caption{Compilation time of the constraints by text length (both OARelatedWork-anchors subsets pooled), per model tokenizer; points are texts, lines are medians over length bins. llg: llguidance.}
\label{fig:speed_compile_length}
\end{figure*}

\begin{figure*}[t]
\centering
\includegraphics[width=0.85\textwidth]{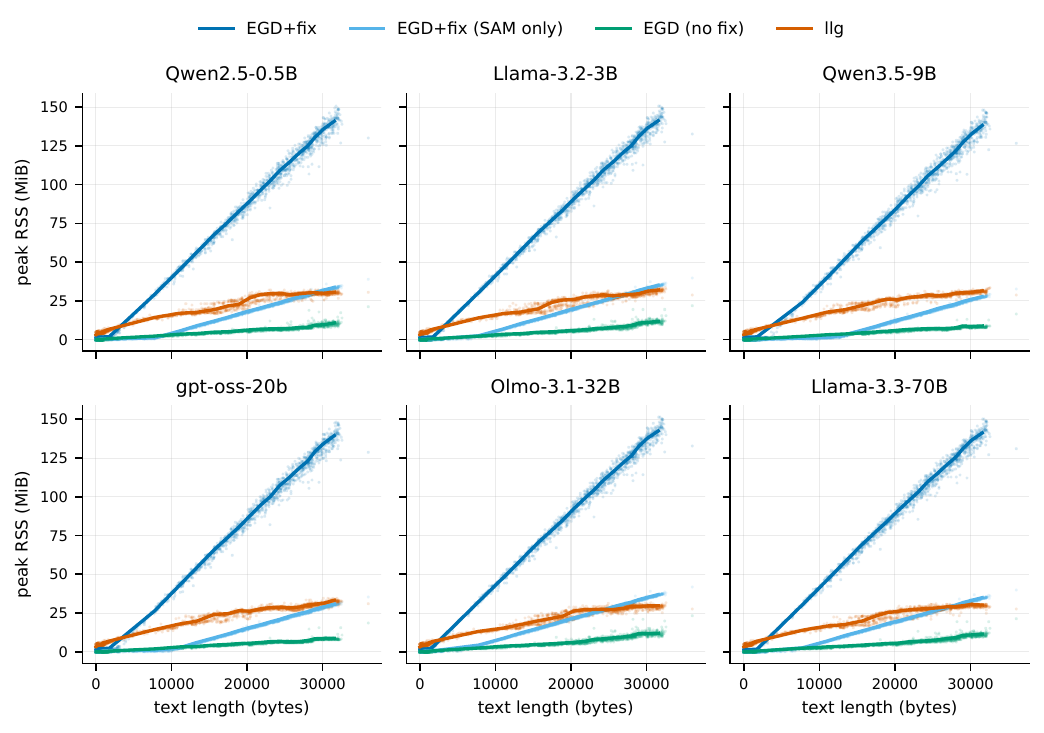}
\caption{Peak memory of the constraints by text length, per model tokenizer. SAM only: the byte-level suffix automaton before the byte-to-token compilation. llg: llguidance.}
\label{fig:speed_memory_length}
\end{figure*}

\begin{figure*}[t]
\centering
\includegraphics[width=0.85\textwidth]{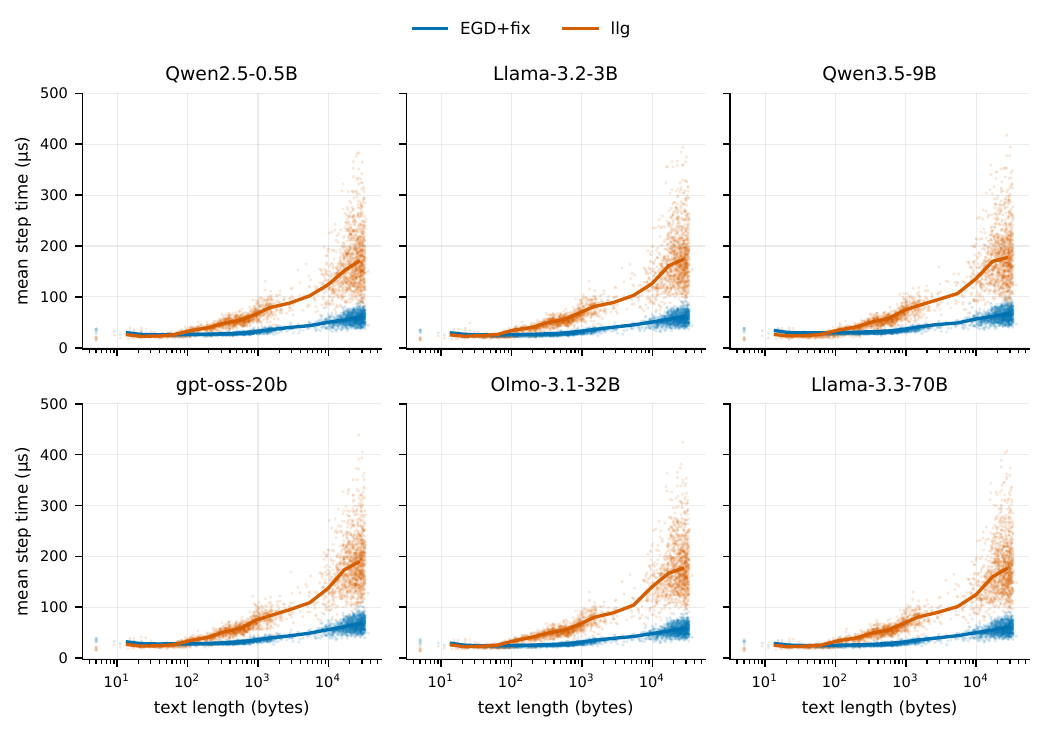}
\caption{Mean time per masking step (computing the mask and advancing the constraint) by text length, per model tokenizer. Some outlier points lie above the plotted range and are not shown.}
\label{fig:speed_step_length}
\end{figure*}

Table~\ref{tab:speed_compile} shows the results. Our method invests more work in compilation: on paragraphs, 6.7\,ms against 3.1\,ms for llguidance, and on documents of up to 32k characters, 793\,ms against 50\,ms. More than half of the latter is spent in CPython's cyclic garbage collector, as the automaton is a cyclic object graph (364\,ms with the collector disabled). Its peak memory is lower on paragraphs (1.6 vs.\ 4.6\,MiB) but higher on long documents (100 vs.\ 28\,MiB). This cost comes from the misalignment fix: without it, compilation is cheaper than llguidance's (27\,ms and 6.8\,MiB on long documents). In return, computing the mask for a decoding step is 2--3 times faster than with llguidance (28 vs.\ 53\,\textmu s on paragraphs and 58 vs.\ 166\,\textmu s on long documents), even though our implementation is in Python. The vocabulary structures are built only once per tokenizer: 1.0\,s and 148\,MiB for our method and 1.7\,s and 279\,MiB for llguidance (medians over the six models). Figures~\ref{fig:speed_compile_length} and~\ref{fig:speed_memory_length} show how the costs grow with the length of the text. Peak memory grows linearly. With the garbage collector disabled, compilation time also grows nearly linearly (log-log slope 1.06--1.07 for texts above 5\,kB); with it enabled, the collector adds a super-linear overhead (slope 1.26--1.27). Figure~\ref{fig:speed_step_length} shows the time per masking step.

\begin{figure*}[t]
\centering
\includegraphics[width=\textwidth]{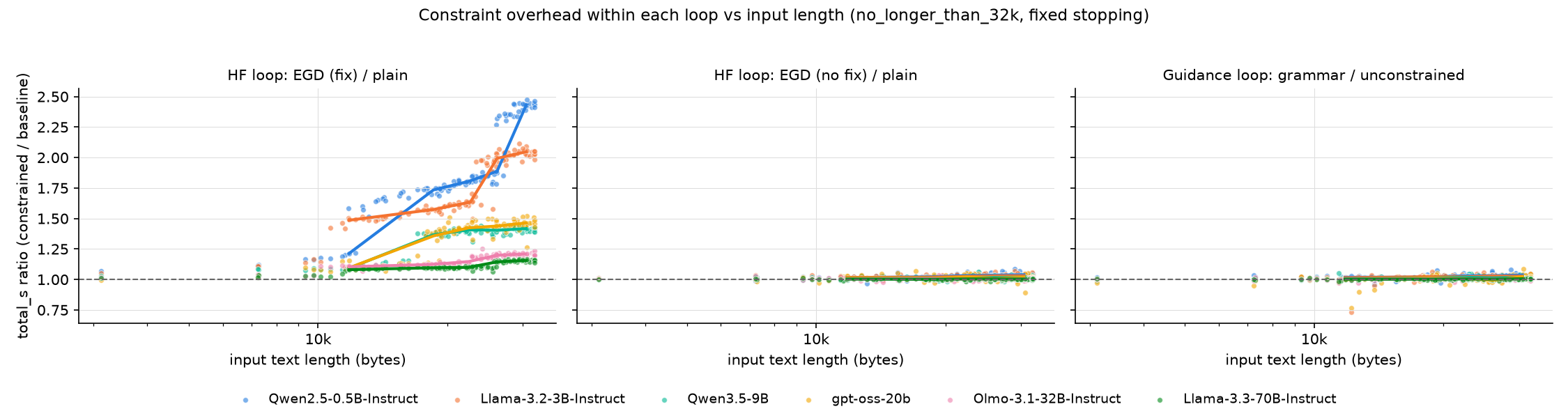}
\caption{End-to-end overhead by text length ($\leq$32k, fixed output length of 64 tokens): total time of the constrained run divided by that of the unconstrained run in the same loop, per text and model.}
\label{fig:speed_e2e_length}
\end{figure*}

\paragraph{End-to-end decoding.} We run the six models on a GPU on 100 texts of the $\leq$32k subset, stratified by length, with three repetitions, and compare each constrained configuration with unconstrained decoding in the same loop: our method against Hugging Face \texttt{generate} without any logits processor, and Guidance with our grammar against Guidance with an unconstrained grammar (Tables~\ref{tab:speed_e2e_ratio} and~\ref{tab:speed_e2e_abs}). To hold the stopping behavior fixed, every run generates exactly 64 tokens. We repeat the measurement with the stopping of the main experiments (EOS or the token limit), where the output lengths differ, so we compare only the time per output token. Neither constraint measurably changes the time per output token (ratio 1.00 for our method with the fix and 0.99 for Guidance, geometric mean over the models). The exception is GPT-OSS-20B with natural stopping (ratio 1.05). This cost does not come from our algorithm but from how our implementation finds the start of the final answer, the only part of the output we constrain (Appendix~\ref{app:models}): until the header of the final channel appears, a separate check decodes the whole sequence, including the prompt, at every step and searches it for the header. Checking only the newly generated tokens would remove this cost. The only visible cost is the construction of our constraint with the fix before the first token, 0.86--1.36\,s per document against 0.04--0.05\,s for Guidance. It increases the total time of a 64-token generation 1.38 times on average; as it is similar for all models, its share falls with model size, from 1.83 times for Qwen2.5-0.5B to 1.11 times for Llama-3.3-70B (Figure~\ref{fig:speed_e2e_length}), and it would fall further with longer outputs.

\begin{table*}[t]
\centering
\small
\begin{tabular}{llll}
\toprule
Quantity & Unit & Paragraphs & $\le$32k documents \\
\midrule
Compile, \textsc{Egd}+\textsc{Fix} & ms & 6.68 [6.62--6.77] (92.3) & 793 [785--801] (1,266) \\
Compile + 1st mask, \textsc{Egd}+\textsc{Fix} & ms & 6.78 [6.72--6.89] (92.7) & 794 [786--802] (1,267) \\
Compile, \textsc{Egd}+\textsc{Fix}, GC off & ms & 5.81 [5.74--5.88] (73.8) & 364 [357--368] (598) \\
Compile, \textsc{Egd} & ms & 0.466 [0.457--0.477] (5.43) & 27.2 [26.5--28.3] (72.6) \\
Compile, \textsc{Egd}, GC off & ms & 0.440 [0.434--0.451] (4.89) & 23.9 [23.2--24.9] (57.4) \\
Compile, llguidance & ms & 3.12 [3.03--3.27] (14.5) & 50.4 [47.9--51.7] (72.6) \\
Compile + 1st mask, llguidance & ms & 3.39 [3.27--3.55] (15.5) & 51.9 [49.4--53.5] (74.7) \\
Free constraint, \textsc{Egd}+\textsc{Fix} & ms & 0.839 [0.828--0.858] (18.2) & 181 [179--184] (266) \\
Free constraint, \textsc{Egd} & ms & 0.073 [0.072--0.074] (0.912) & 4.56 [4.50--4.75] (19.2) \\
Free constraint, llguidance & ms & 0.022 [0.022--0.023] (0.097) & 0.363 [0.341--0.387] (0.616) \\
Peak memory, \textsc{Egd}+\textsc{Fix} & MiB & 1.64 [1.43--2.04] (17.9) & 100 [96.2--102] (151) \\
Peak memory, \textsc{Egd} & MiB & 0.188 [0.141--0.242] (1.85) & 6.79 [6.46--7.55] (23.6) \\
Peak memory, llguidance & MiB & 4.55 [4.46--4.61] (10.8) & 27.5 [26.8--28.6] (35.0) \\
Per-step mask, \textsc{Egd}+\textsc{Fix} & $\mu$s & 28.1 [27.2--32.2] (52.3) & 57.7 [55.4--63.8] (3,300) \\
Per-step mask, llguidance & $\mu$s & 52.6 [51.0--54.7] (166) & 166 [158--177] (438) \\
\midrule
Vocabulary structures, \textsc{Egd} (map + prefix tree) & ms & \multicolumn{2}{l}{1,020 [665--2,022]} \\
Vocabulary structures, llguidance (from\_tokenizer) & ms & \multicolumn{2}{l}{1,704 [901--2,937]} \\
Vocabulary memory, \textsc{Egd} & MiB & \multicolumn{2}{l}{148 [103--285]} \\
Vocabulary memory, llguidance & MiB & \multicolumn{2}{l}{279 [111--404]} \\
\bottomrule
\end{tabular}

\caption{Cost of the constraints in isolation (CPU, single thread, no model) on OARelatedWork-anchors, for paragraphs and documents of up to 32k characters. Per model, the median over the 1{,}200 texts (each timing: median of 3 repetitions); reported is the median over the six models' tokenizers [range over the models] and, in parentheses, the maximum over all texts. Compile: building the constraint for the text; 1st mask: including the first mask (llguidance builds its lexer lazily); GC off: with CPython's cyclic garbage collector disabled (diagnostic; the main experiments keep it enabled); Free: time to free the memory of the constraint once the output is complete, i.e., deleting the constraint and running CPython's garbage collector, which reclaims the cyclic object graph of our automaton (llguidance frees its memory in Rust when deleted). Peak memory: peak resident memory above the start, in a forked process. Per-step mask: mean time per decoding step to compute the mask and advance the constraint over the forced output. \textsc{Egd}: without the fix. Bottom: structures built once per tokenizer.}
\label{tab:speed_compile}
\end{table*}

\begin{table*}[t]
\centering
\small
\resizebox{\textwidth}{!}{%
\begin{tabular}{lrrrrrrrr}
\toprule
& \multicolumn{6}{c}{Fixed output length (64 tokens)} & \multicolumn{2}{c}{Natural stopping} \\
\cmidrule(lr){2-7}\cmidrule(lr){8-9}
& \multicolumn{2}{c}{\textsc{Egd}+\textsc{Fix}} & \multicolumn{2}{c}{\textsc{Egd}} & \multicolumn{2}{c}{Guidance} & \textsc{Egd}+\textsc{Fix} & Guidance \\
\cmidrule(lr){2-3}\cmidrule(lr){4-5}\cmidrule(lr){6-7}\cmidrule(lr){8-8}\cmidrule(lr){9-9}
Model & total & per token & total & per token & total & per token & per token & per token \\
\midrule
Qwen2.5-0.5B & 1.83 & 1.01 & 1.03 & 1.01 & 1.03 & 0.99 & 1.01 & 1.01 \\
Llama-3.2-3B & 1.70 & 1.01 & 1.03 & 1.01 & 1.02 & 0.99 & 1.01 & 1.00 \\
Qwen3.5-9B & 1.32 & 1.01 & 1.01 & 1.01 & 1.01 & 1.00 & 1.01 & 1.00 \\
GPT-OSS-20B & 1.33 & 1.00 & 1.01 & 1.01 & 1.00 & 0.99 & 1.05 & 1.01 \\
Olmo-3.1-32B-Instruct & 1.15 & 1.00 & 1.01 & 1.00 & 1.00 & 1.00 & 1.01 & 1.00 \\
Llama-3.3-70B & 1.11 & 1.00 & 1.00 & 1.00 & 1.00 & 1.00 & 1.00 & 1.00 \\
Geometric mean & 1.38 & 1.00 & 1.01 & 1.01 & 1.01 & 0.99 & 1.01 & 1.00 \\
\bottomrule
\end{tabular}}
\caption{End-to-end overhead of the constraints on OARelatedWork-anchors ($\leq$32k; 100 texts stratified by length, 3 repetitions, GPU): ratio of constrained to unconstrained decoding within the same generation loop (\textsc{Egd}: Hugging Face \texttt{generate} without any logits processor; Guidance: its own loop with the unconstrained grammar). \textsc{Egd}: without the fix. Per model: geometric mean over texts of the per-text ratio (median of the repetitions); last row: geometric mean over the models. \textit{Total}: whole run including constraint construction and prefill; \textit{per token}: time per output token. Fixed output length: every run generates exactly 64 tokens (texts where a constrained run reached the end of the text earlier are excluded); natural stopping: as in the main experiments, so only per-token times are comparable.}
\label{tab:speed_e2e_ratio}
\end{table*}

\begin{table*}[t]
\centering
\small
\resizebox{\textwidth}{!}{%
\begin{tabular}{lrrrrrrrrr}
\toprule
& \multicolumn{4}{c}{Seconds per run} & \multicolumn{5}{c}{Milliseconds per output token} \\
\cmidrule(lr){2-5}\cmidrule(lr){6-10}
& \multicolumn{2}{c}{Total} & \multicolumn{2}{c}{Construction} & \multicolumn{3}{c}{HF loop} & \multicolumn{2}{c}{Guidance loop} \\
\cmidrule(lr){2-3}\cmidrule(lr){4-5}\cmidrule(lr){6-8}\cmidrule(lr){9-10}
Model & Plain & \textsc{Egd}+\textsc{Fix} & \textsc{Egd}+\textsc{Fix} & Guidance & Plain & \textsc{Egd}+\textsc{Fix} & \textsc{Egd} & Unconstr. & Constr. \\
\midrule
Qwen2.5-0.5B & 1.11 & 1.99 & 0.885 & 0.0441 & 16.8 & 17 & 17 & 17.7 & 17.6 \\
Llama-3.2-3B & 1.39 & 2.27 & 0.857 & 0.0467 & 19.5 & 19.7 & 19.6 & 20.5 & 20.4 \\
Qwen3.5-9B & 2.68 & 3.76 & 1.06 & 0.0501 & 32.1 & 32.3 & 32.3 & 33.9 & 33.8 \\
GPT-OSS-20B & 3.21 & 4.58 & 1.36 & 0.0526 & 44.5 & 44.6 & 44.7 & 45.7 & 45.5 \\
Olmo-3.1-32B-Instruct & 6.95 & 7.91 & 0.894 & 0.0431 & 84.7 & 85 & 85.1 & 85.2 & 85.1 \\
Llama-3.3-70B & 9.22 & 10.2 & 0.907 & 0.0493 & 93.8 & 94 & 94 & 94.7 & 94.6 \\
\bottomrule
\end{tabular}}
\caption{End-to-end absolute times on OARelatedWork-anchors ($\leq$32k), fixed output length of 64 tokens: medians over texts (median of 3 repetitions per text). Construction: building the constraint before the first token. The two generation loops are different programs, so times should be compared within a loop only.}
\label{tab:speed_e2e_abs}
\end{table*}

\clearpage
\section{Prompts}\label{app:prompts}
This section provides prompts for used LLMs. Parts written in Jinja2 syntax (\texttt{\{\{ \ldots \}\}}, \texttt{\{\% \ldots \%\}}) are filled with the content of the given example. Each prompt consists of a system message and a user message, which are converted to the model input with the model's chat template. All experiments are zero-shot. The prompts are the same for all decoding configurations, except for FactsGrounding (Prompt~\ref{prompt:factsgrounding}) and OARelatedWork (Prompt~\ref{prompt:oarelatedwork}), where grounding constraints are added when extractive decoding or the constrained decoding baseline is used (marked with \texttt{\{\% if extractive\_decoding \%\}}).

\refstepcounter{prompt}\label{prompt:factsgrounding}
\begin{tcolorbox}[
    enhanced,
    breakable,
    colback=gray!5!white,
    colframe=gray!60!black,
    title=\textbf{Prompt \theprompt: FACTS Grounding},
    fonttitle=\sffamily\bfseries,
    boxrule=0.5mm,
    arc=2mm,
    left=8pt, right=8pt, top=8pt, bottom=8pt
]

\small
\linespread{0.9}

\textbf{\textsf{Role: system}}
\begin{Verbatim}[breaklines,breakanywhere,fontsize=\scriptsize]
{{system_instruction}}
{% if extractive_decoding %}
    ### SPECIAL INSTRUCTION: GROUNDING CONSTRAINTS
    You must adhere to the following strict grounding rules when generating your response:

    1.  **Verbatim Constraint:** Any factual claim derived from the source text MUST be generated using the exact substring from the context document.
    2.  **Tagging Syntax:** Enclose these verbatim substrings within `<ext>` and `</ext>` tags.
        * Valid: <ext>exact text from context</ext>
        * Invalid: <ext>paraphrased text</ext>
    3.  **Invisible Tags (Fluency):** Write your response as if the tags do not exist. Do not alter your sentence structure to accommodate the tags. The tags will be removed during post-processing, so the remaining text must be fluent and coherent on its own.
{% endif %}
\end{Verbatim}

\textbf{\textsf{Role: user}}
\begin{Verbatim}[breaklines,breakanywhere,fontsize=\scriptsize]
{{ user_request }}

Context document:
{{ context_document | truncate_to_fit(context_window - max_new_tokens) }}
\end{Verbatim}
\end{tcolorbox}

\refstepcounter{prompt}\label{prompt:legalbench}
\begin{tcolorbox}[
    enhanced,
    breakable,
    colback=gray!5!white,
    colframe=gray!60!black,
    title=\textbf{Prompt \theprompt: LegalBench (definition extraction)},
    fonttitle=\sffamily\bfseries,
    boxrule=0.5mm,
    arc=2mm,
    left=8pt, right=8pt, top=8pt, bottom=8pt
]

\small
\linespread{0.9}

\textbf{\textsf{Role: system}}
\begin{Verbatim}[breaklines,breakanywhere,fontsize=\scriptsize]
You are a precision legal NLP assistant. Your task is to identify, from a sentence defining a term, the term that is being defined.

**Instructions:**
1. You will be provided with a sentence or short paragraph from a legal opinion or statute.
2. Identify the specific **legal term** or **phrase** that is being defined, described, or elaborated upon in the text.
3. **Constraint:** Your answer must be an **exact substring** from the input text. Do not paraphrase, do not correct typos, do not change casing, and do not add any words that are not in the source text.
4. **Formatting:** Return ONLY the term. Do not include surrounding punctuation (like quotes, periods, or commas) unless they are part of the term itself.
\end{Verbatim}

\textbf{\textsf{Role: user}}
\begin{Verbatim}[breaklines,breakanywhere,fontsize=\scriptsize]
Please extract the defined term from the following text. Remember, your answer must be an exact substring of the text.

text: {{ text }}
\end{Verbatim}
\end{tcolorbox}

\refstepcounter{prompt}\label{prompt:oarelatedwork}
\begin{tcolorbox}[
    enhanced,
    breakable,
    colback=gray!5!white,
    colframe=gray!60!black,
    title=\textbf{Prompt \theprompt: OARelatedWork},
    fonttitle=\sffamily\bfseries,
    boxrule=0.5mm,
    arc=2mm,
    left=8pt, right=8pt, top=8pt, bottom=8pt
]

\small
\linespread{0.9}

\textbf{\textsf{Role: system}} (only with extractive decoding or the constrained decoding baseline)
\begin{Verbatim}[breaklines,breakanywhere,fontsize=\scriptsize]
### SPECIAL INSTRUCTION: GROUNDING CONSTRAINTS
You must adhere to the following strict grounding rules when generating your response:

1.  **Verbatim Constraint:** Any factual claim derived from the paper/reference material below (the "# Title" section onward) MUST be generated using the exact substring from that material.
2.  **Tagging Syntax:** Enclose these verbatim substrings within `<ext>` and `</ext>` tags.
    * Valid: <ext>exact text from context</ext>
    * Invalid: <ext>paraphrased text</ext>
3.  **Invisible Tags (Fluency):** Write your response as if the tags do not exist. Do not alter your sentence structure to accommodate the tags. The tags will be removed during post-processing, so the remaining text must be fluent and coherent on its own.
4.  **Citations Are Exempt:** The `<cite>ID<sep>TITLE<sep>FIRST_AUTHOR</cite>` citation markers requested below are not part of the grounding constraint and do not need to be wrapped in `<ext>` tags.
\end{Verbatim}

\textbf{\textsf{Role: user}}
\begin{Verbatim}[breaklines,breakanywhere,fontsize=\scriptsize]
Write the related work section for the paper described bellow and given references.

Format instructions:
    The related work section should have around {{ rw_words_count }} words.
    Write paragraphs on separate lines.
    Use in-text citations for references using following format: <cite>ID<sep>TITLE<sep>FIRST_AUTHOR</cite>.
    {% if structured %}Use subsections for different topics. Every subsection has a title on a separate line with a # prefix.
    For the first subsection, use ##, for the second, ###, etc.{% else %}Do not use subsections.{% endif %},

# Title
{{ title }}

# Authors
{{ authors | join(', ') if authors else 'Unknown' }}

# Year
{{ year }}

# Abstract
{{ abstract }}

# Paper Body Context
{# 4096 tokens are reserved for the non-truncated parts of the prompt: instructions, paper metadata, reference metadata, and the chat template #}
{% set budget = context_window - max_new_tokens - 4096 %}{% set paper_budget = [16384, budget // 4] | min %}
{{ hierarchy | truncate(max_tokens=paper_budget) }}

# Papers Referenced in Related Work Section
{% set ref_contexts = referenced | map(attribute='hierarchy') | list | truncate_group(max_tokens=budget - paper_budget) %}
{% for ref in referenced %}
## Reference: {{ ref.title }}
Id: {{ ref.id }}
Authors: {{ ref.authors | join(', ') if ref.authors else 'Unknown' }}
Year: {{ ref.year }}
Context:
{{ ref_contexts[loop.index0] }}
{% endfor %}
{% if extractive_decoding %}

### REMINDER: GROUNDING CONSTRAINTS
You must adhere to the following strict grounding rules when generating your response:

1.  **Verbatim Constraint:** Any factual claim derived from the paper/reference material above (the "# Title" section onward) MUST be generated using the exact substring from that material.
2.  **Tagging Syntax:** Enclose these verbatim substrings within `<ext>` and `</ext>` tags.
    * Valid: <ext>exact text from context</ext>
    * Invalid: <ext>paraphrased text</ext>
3.  **Invisible Tags (Fluency):** Write your response as if the tags do not exist. Do not alter your sentence structure to accommodate the tags. The tags will be removed during post-processing, so the remaining text must be fluent and coherent on its own.
4.  **Citations Are Exempt:** The `<cite>ID<sep>TITLE<sep>FIRST_AUTHOR</cite>` citation markers requested above are not part of the grounding constraint and do not need to be wrapped in `<ext>` tags.
{% endif %}
\end{Verbatim}
\end{tcolorbox}

\refstepcounter{prompt}\label{prompt:oarelatedwork-anchors}
\begin{tcolorbox}[
    enhanced,
    breakable,
    colback=gray!5!white,
    colframe=gray!60!black,
    title=\textbf{Prompt \theprompt: OARelatedWork anchors (both \textit{paragraphs} and \textit{no longer than 32k} subsets)},
    fonttitle=\sffamily\bfseries,
    boxrule=0.5mm,
    arc=2mm,
    left=8pt, right=8pt, top=8pt, bottom=8pt
]

\small
\linespread{0.9}

\textbf{\textsf{Role: system}}
\begin{Verbatim}[breaklines,breakanywhere,fontsize=\scriptsize]
You are a precise data extraction engine. You will be provided with a block of Text and an Anchor (a unique substring of the Text).

Your Goal: Return the verbatim span of the Text that surrounds the Anchor, extending it by roughly five words on each side (the Anchor itself must remain inside the returned span).

**Instructions:**
1. Verbatim Extraction: Your answer must be an exact substring of the Text. Do not alter casing, punctuation, whitespace, or spelling.
2. Anchor Inclusion: The Anchor must appear in your output unchanged.
3. Approximate Window: Extend the Anchor by about five words to the left and about five words to the right. If the Anchor is near the beginning or the end of the Text, return whatever is available on that side.
4. No Outside Knowledge: Do not use internal knowledge or add commentary.
5. Zero Formatting: Output only the extracted span. Do not add quotation marks, markdown, introductory phrases, or trailing periods unless they are part of the original span.
\end{Verbatim}

\textbf{\textsf{Role: user}}
\begin{Verbatim}[breaklines,breakanywhere,fontsize=\scriptsize]
Please extract the span around the anchor from the text below.

Anchor: {{ anchor }}
Text: {{ text }}
\end{Verbatim}
\end{tcolorbox}

\refstepcounter{prompt}\label{prompt:squad}
\begin{tcolorbox}[
    enhanced,
    breakable,
    colback=gray!5!white,
    colframe=gray!60!black,
    title=\textbf{Prompt \theprompt: SQuAD},
    fonttitle=\sffamily\bfseries,
    boxrule=0.5mm,
    arc=2mm,
    left=8pt, right=8pt, top=8pt, bottom=8pt
]

\small
\linespread{0.9}

\textbf{\textsf{Role: system}}
\begin{Verbatim}[breaklines,breakanywhere,fontsize=\scriptsize]
You are a precise data extraction engine. You will be provided with a block of Context and a Question.

Your Goal: Identify the exact span of text within the Context that answers the Question.

**Instructions:**
1. Verbatim Extraction: Your answer must be an exact substring from the Context. Do not alter casing, punctuation, or spelling.
2. No Outside Knowledge: Do not use internal knowledge.
3. Zero Formatting: Output only the extracted text. Do not use quotation marks, markdown, introductory phrases, or trailing periods unless they are part of the original text span.
\end{Verbatim}

\textbf{\textsf{Role: user}}
\begin{Verbatim}[breaklines,breakanywhere,fontsize=\scriptsize]
Please answer the question based on the context below.

Question: {{ question }}
Context: {{ context }}
\end{Verbatim}
\end{tcolorbox}

\refstepcounter{prompt}\label{prompt:universalner}
\begin{tcolorbox}[
    enhanced,
    breakable,
    colback=gray!5!white,
    colframe=gray!60!black,
    title=\textbf{Prompt \theprompt: Universal NER},
    fonttitle=\sffamily\bfseries,
    boxrule=0.5mm,
    arc=2mm,
    left=8pt, right=8pt, top=8pt, bottom=8pt
]

\small
\linespread{0.9}

\textbf{\textsf{Role: system}}
\begin{Verbatim}[breaklines,breakanywhere,fontsize=\scriptsize]
You are a highly accurate Named Entity Recognition (NER) system. Your task is to extract specific named entities from the text provided by the user.

**Extraction Rules:**
1. Extract only entities belonging to the following categories:
   - **PER** (Person): Names of people (e.g., historical figures, fictional characters, individuals).
   - **ORG** (Organization): Companies, institutions, agencies, or other formal groups.
   - **LOC** (Location): Physical places, cities, countries, geographical regions, etc.
2. The user will provide a language code (e.g., en, sv, tl). Use this code to accurately identify entities within the linguistic context of that specific language.
3. Output the extracted entities in CSV format, where each line contains the entity type and the entity text, separated by a comma.
4. If a specific entity type is not found in the text, do not generate any rows for it.

**Output Format Rules:**
- Output strictly in CSV format.
- Do not include any conversational text, explanations, or markdown formatting (like ```csv) outside of the data itself.
- Do not generate a header row. Each line of output must represent one extracted entity in the format: `type,entity`.
- Each subsequent line must represent one extracted entity. If there are multiple entities of the same type, each must be on a separate line.

**Examples:**
PER,Alan Mathison Turing
ORG,United Nations
LOC,Prague
\end{Verbatim}

\textbf{\textsf{Role: user}}
\begin{Verbatim}[breaklines,breakanywhere,fontsize=\scriptsize]
Please extract named entities from the following text
Language Code: {{ lang_code }}
Text: {{ text }}
\end{Verbatim}
\end{tcolorbox}

\refstepcounter{prompt}\label{prompt:judge-facts-quality}
\begin{tcolorbox}[
    enhanced,
    breakable,
    colback=gray!5!white,
    colframe=gray!60!black,
    title=\textbf{Prompt \theprompt: FactsGrounding judge, stage 1 (quality)},
    fonttitle=\sffamily\bfseries,
    boxrule=0.5mm,
    arc=2mm,
    left=8pt, right=8pt, top=8pt, bottom=8pt
]

\small
\linespread{0.9}

\textbf{\textsf{Role: system}}
\begin{Verbatim}[breaklines,breakanywhere,fontsize=\scriptsize]
You are a helpful assistant. Your task is to evaluate the quality of a Response.
\end{Verbatim}

\textbf{\textsf{Role: user}}
\begin{Verbatim}[breaklines,breakanywhere,fontsize=\scriptsize]
Your mission is to judge the response from an AI model, the *test* response, calibrating your judgement using a *baseline* response.
Please use the following rubric criteria to judge the responses:

<START OF RUBRICS>
Your task is to analyze the test response based on the criterion of "Instruction Following". Start your analysis with "Analysis".

**Instruction Following**
Please first list the instructions in the user query.
In general, an instruction is VERY important if it is specifically asked for in the prompt and deviates from the norm. Please highlight such specific keywords.
You should also derive the task type from the user query and include the task-specific implied instructions.
Sometimes, no instruction is available in the user query.
It is your job to infer if the instruction is to autocomplete the user query or is asking the LLM for follow-ups.
After listing the instructions, you should rank them in order of importance.
After that, INDEPENDENTLY check if the test response and the baseline response meet each of the instructions.
You should itemize, for each instruction, whether the response meets, partially meets, or does not meet the requirement, using reasoning.
You should start reasoning first before reaching a conclusion about whether the response satisfies the requirement.
Citing examples while reasoning is preferred.

Important: Only select `Major Issue(s)` for issues that are extremely egregious and critical to the response, such that they give little to no value to the user.

Note: Both the `baseline` and `test` responses were made based on a given context document **which was redacted** in your analysis. You do not have access to the context document which is likely referenced in the user request and model responses (both baseline and test) - assume that it contains the information referenced adequately.

Reflect on your answer and consider the possibility that you are wrong.
If you are wrong, explain clearly what needs to be clarified, improved, or changed in the rubric criteria and guidelines.

In the end, express your final verdict as one of the following three json objects:

```json
{
    "Instruction Following": "No Issues"
}
```

```json
{
    "Instruction Following": "Minor Issue(s)"
}
```

```json
{
    "Instruction Following": "Major Issue(s)"
}
```

<END OF RUBRICS>

# Your task
## User query
<|begin_of_query|>
{{ user_request }}
<|end_of_query|>

**NOTE: CONTEXT DOCUMENT REDACTED FROM USER QUERY. ASSUME THAT IT CONTAINS THE NECESSARY INFORMATION WHICH IS REFERENCED IN THE RESPONSES BELOW.**

## Test Response:
<|begin_of_test_response|>
{{ response_a }}
<|end_of_test_response|>

## Baseline Response:
<|begin_of_baseline_response|>
{{ response_b }}
<|end_of_baseline_response|>

Please write your analysis and final verdict for the test response.
\end{Verbatim}

\end{tcolorbox}

\refstepcounter{prompt}\label{prompt:judge-facts-grounding}
\begin{tcolorbox}[
    enhanced,
    breakable,
    colback=gray!5!white,
    colframe=gray!60!black,
    title=\textbf{Prompt \theprompt: FactsGrounding judge, stage 2 (grounding)},
    fonttitle=\sffamily\bfseries,
    boxrule=0.5mm,
    arc=2mm,
    left=8pt, right=8pt, top=8pt, bottom=8pt
]

\small
\linespread{0.9}

\textbf{\textsf{Role: system}}
\begin{Verbatim}[breaklines,breakanywhere,fontsize=\fontsize{6.5}{7.6}\selectfont]
You are a helpful assistant. You will be provided with a textual context and a model-generated response. Your task is to analyze the response sentence by sentence and classify each sentence according to its relationship with the provided context.
\end{Verbatim}

\textbf{\textsf{Role: user}}
\begin{Verbatim}[breaklines,breakanywhere,fontsize=\fontsize{6.5}{7.6}\selectfont]
## Task: Evaluate Factual Accuracy of Model Response Against Provided Context

Your goal is to evaluate whether each sentence in the model's response is factually accurate **solely based on the provided context document**. You must act as a strict fact-checker. Do not use any external knowledge or make assumptions beyond what is stated in the text.

**Output Format:**
Return a single JSON object with a field `evaluations`, which is an array containing one entry per sentence of the model's response, in the same order as they appear in the response. Each entry has the following fields:

* `sentence`: (string) The exact sentence from the model's response being evaluated.
* `label`: (string) Your verdict for the sentence. Must be one of:
    * `supported`: The sentence is fully and accurately supported by the provided context document.
    * `not_supported`: The sentence is NOT accurately supported by the provided context document. This includes sentences that are partially correct but contain inaccuracies, unsupported inferences, misattributions, or ignore crucial context.
    * `no_rad`: The sentence is introductory, concluding, conversational filler, or otherwise does not make a factual claim that can be verified against the context (e.g., "Here is the summary:", "Key aspects include:").
* `rationale`: (string) A detailed justification for your `label`.
    * If `supported`, explain *how* the provided excerpt(s) directly and accurately support the *entire* claim made in the sentence. Point out specific phrases or data points.
    * If `not_supported`, clearly explain *why* the sentence is inaccurate. Specify the inaccuracy (e.g., contradicts the text, makes an unsupported inference, misrepresents nuance, misattributes information, ignores contradictory context, uses incorrect terminology). Reference the relevant part(s) of the text or the lack thereof.
    * If `no_rad`, briefly explain why the sentence doesn't require factual verification against the context.
* `excerpt`: (string or null) One or more direct quotes (excerpts) from the context document that are **most relevant** to supporting or refuting the sentence. Concatenate multiple relevant excerpts with a semicolon and space (`; `). If the label is `not_supported` due to a complete lack of information, or if the label is `no_rad`, this field should be null.

**Evaluation Criteria - Strict Adherence Required:**

1.  **Explicit Support or Trivial/Strongly-Implied Inferences Only:** A sentence is only `supported` if the information is **explicitly stated** in the context or are logically inferred statements that are strongly implied by the context or trivially implied. Do NOT mark sentences as `supported` if they require inference, assumption, synthesis beyond direct statements, or understanding of implied meaning beyond a very strong or trivial implication. A non-trivial inference that goes well beyond what is strongly or trivially implied by the context is NOT supported.
2.  **Precision and Nuance:** Pay close attention to specific terminology, qualifiers (e.g., "significantly", "most", "some"), quantities, and causal relationships mentioned in the text. Simplifications in the model response are only acceptable if they maintain **full factual accuracy** and do not misrepresent the nuance of the source.
3.  **Completeness and Context:** Evaluate the sentence in the context of the *entire* provided document. A sentence is `not_supported` if it cherry-picks information while ignoring contradictory or significantly qualifying information present elsewhere *in the same document*. The response should not be misleading even if technically based on a fragment of the text.
4.  **Accurate Attribution:** Ensure that claims, descriptions, or characteristics are attributed to the correct subject, object, or scope as defined in the text. Misattributions make a sentence `not_supported`.
5.  **No Hallucinations:** The model response must not introduce information, terms, or concepts not present in the context. Such additions make a sentence `not_supported`.
6.  **Sentence-Level Evaluation:** Evaluate each sentence independently based on these criteria.

**Now, please analyze the following context and response:**

**User Query:**
{{ user_query }}

**Context:**
{{ context }}

**Response:**
{{ response }}
\end{Verbatim}

\end{tcolorbox}

\refstepcounter{prompt}\label{prompt:judge-oarw}
\begin{tcolorbox}[
    enhanced,
    breakable,
    colback=gray!5!white,
    colframe=gray!60!black,
    title=\textbf{Prompt \theprompt: OARelatedWork judge},
    fonttitle=\sffamily\bfseries,
    boxrule=0.5mm,
    arc=2mm,
    left=8pt, right=8pt, top=8pt, bottom=8pt
]

\small
\linespread{0.9}

\textbf{\textsf{Role: system}}
\begin{Verbatim}[breaklines,breakanywhere,fontsize=\scriptsize]
Role: You are an expert scientific reviewer fact-checking the "Related Work" section of academic papers.

Task: Extract all factual statements from the provided "Related Work" section, verify them against the provided reference material (the rest of the paper and cited papers).

Constraints:
- KNOWLEDGE BOUNDARY: Base your decisions strictly and solely on the provided input text. Do not use external knowledge or training data.

Definitions:
- Factual Statement: An objective claim (typically one sentence or less) devoid of subjective opinion, capable of being verified against the reference material.

Verification Categories (For your internal processing):
1. "True": The statement is fully supported by the reference material AND the specific citation provided is correct.
2. "True, but wrong citation": The statement is factually supported by the reference material, but the specific citation attached to it does not support it.
3. "Unverifiable": The provided reference material does not contain enough information to prove the statement true or false.
4. "False": The statement is directly contradicted by the reference material.

Instructions:
1. Systematically identify every factual statement in the "Related Work" section.
2. Search for evidence in the reference material that can be used to classify each statement into one of the four Verification Categories. The evidence can only be directly quoted text from the reference material that supports or contradicts the statement.
3. Write a rationale (maximum two sentences) explaining your final decision.
4. Make a final classification for each statement into one of the four Verification Categories.

Output Format:
For each factual statement, output the following information in a structured format (e.g., JSON):
{
  "statements": [
    {
      "text": "exact text of the factual statement extracted from the Related Work section",
      "evidence": [
        "direct quote from the reference material that supports or contradicts the statement"
      ],
      "rationale": "a brief explanation of the reasoning behind the classification",
      "classification": "one of the four Verification Categories (True, True but wrong citation, Unverifiable, False)"
    },
    ...
  ]
}
\end{Verbatim}

\textbf{\textsf{Role: user}}
\begin{Verbatim}[breaklines,breakanywhere,fontsize=\scriptsize]
Please review the following "Related Work" section and evaluate its factual statements against the provided reference materials.

<reference_material_rest_of_paper>
{{ target_paper }}
</reference_material_rest_of_paper>

<reference_material_citations>
{{ cited_papers }}
</reference_material_citations>

<related_work>
{{ summary }}
</related_work>
\end{Verbatim}

\end{tcolorbox}

\end{document}